\documentclass[10pt, a4paper]{article}

\usepackage{tgadventor}

\usepackage[T1]{fontenc}
\usepackage[utf8]{inputenc}
\usepackage[english]{babel}

\usepackage[top=2cm, bottom=2.2cm, left=2cm, right=2cm]{geometry}

\usepackage{setspace}
\usepackage{lineno}

\usepackage[dvipsnames, table]{xcolor}

\definecolor{raidiumNavy}{HTML}{191829}       
\definecolor{raidiumYellow}{RGB}{255,251,218} 
\definecolor{raidiumGray}{HTML}{6b7280}       
\definecolor{raidiumLightBg}{HTML}{f9f9f9}    

\colorlet{creambox}{raidiumYellow}
\colorlet{linkblue}{raidiumNavy}
\colorlet{captioncolor}{raidiumGray}

\usepackage{hyperref}
\hypersetup{
  colorlinks  = true,
  urlcolor    = linkblue,
  linkcolor   = linkblue,
  citecolor   = black,
  anchorcolor = linkblue,
  filecolor   = linkblue,
}
\newcommand{\RaidiumURL}[2]{%
  \textcolor{linkblue}{\underline{\href{#1}{#2}}}%
}

\usepackage{graphicx}

\usepackage[most]{tcolorbox}

\usepackage{booktabs}    
\usepackage{array}
\usepackage{tabularx}
\usepackage{multirow}

\usepackage[
  font       = {color=raidiumGray, small},
  labelfont  = bf,
  labelsep   = period,
  justification = justified,
]{caption}
\DeclareCaptionFont{captionsz}{\fontsize{7}{9}\selectfont}
\usepackage[bottom]{footmisc}
\renewcommand{\footnotesize}{\fontsize{7}{9}\selectfont}

\usepackage[final]{microtype}
\usepackage{ragged2e}
\usepackage{lipsum}
\usepackage{amsmath}
\usepackage{amssymb}
\usepackage{xspace}

\usepackage{parskip}
\usepackage{titlesec}
\titleformat{\section}
  {\fontsize{9}{11}\bfseries\selectfont}
  {\thesection}{0.5em}{}
\titlespacing*{\section}{0pt}{1.6ex plus .3ex minus .2ex}{0.5ex}

\titleformat{\subsection}
  {\fontsize{8}{10}\bfseries\selectfont}
  {\thesubsection}{0.5em}{}
\titlespacing*{\subsection}{0pt}{1.2ex plus .2ex}{0.4ex}

\titleformat{\subsubsection}
  {\fontsize{8}{10}\itshape\selectfont}
  {\thesubsubsection}{0.5em}{}
\titlespacing*{\subsubsection}{0pt}{1.0ex}{0.3ex}

\usepackage[super, square, sort&compress, numbers]{natbib}

\usepackage{fancyhdr}
\fancypagestyle{plain}{
  \fancyhf{}
  \fancyfoot[R]{\fontsize{8}{10}\selectfont\thepage}
  
}

\date{}

\begin{document}

\DeclareRobustCommand\onedot{\futurelet\@let@token\@onedot}
\def\@onedot{\ifx\@let@token.\else.\null\fi\xspace}
\def\eg{\emph{e.g}\onedot} \def\Eg{\emph{E.g}\onedot}

\newcommand{\dataset}{LesionLoc-BodyCT\xspace}
\newcommand{\method}{LesionCompass\xspace}

\definecolor{upgreen}{HTML}{008000}
\newcommand{\up}[1]{\textcolor{upgreen}{\tiny $\uparrow$#1}}
\newcommand{\down}[1]{\textcolor{red}{\tiny $\downarrow$#1}}

\newcommand{\cmark}{\ding{51}}
\newcommand{\xmark}{\ding{55}}

\newcommand{\PaperTitle}{\method: Probing Location Understanding in Text-Prompted 3D Medical Models}

\newcommand{\maketitlesupplementary}{%
  \clearpage
  \twocolumn[{\centering\Large\textbf{\PaperTitle}\\[0.5em]
    Supplementary Material\\[1em]}]%
}

\newcommand{\PaperDate}{December 14th, 2026}

\newcommand{\PaperKeywords}{
text-prompted segmentation, medical visual question answering, spatial grounding, vision-language models, benchmark, computed tomography, CT, deep learning}

\newcommand{\CorrespondingEmail}{theo.danielou@raidium.eu}

\begin{tcolorbox}[
  colback  = creambox,
  colframe = creambox,
  arc      = 8pt,
  boxrule  = 0pt,
  left     = 12pt,
  right    = 12pt,
  top      = 28pt,
  bottom   = 12pt,
  width    = \linewidth,
]

  {\noindent\fontsize{16}{20}\bfseries\selectfont
    \PaperTitle
  \par}

  \vspace{12pt}

  {\noindent\fontsize{7}{9}\bfseries\selectfont
    Théo Danielou\textsuperscript{1} ,
    Antoine Saporta\textsuperscript{1} ,
    Pierre Manceron\textsuperscript{1} ,
    Corentin Dancette\textsuperscript{1}
  \par}

  \vspace{5pt}

  {\noindent\fontsize{7}{9}\mdseries\selectfont
    1~Raidium, 27 rue du faubourg Saint-Jacques, Paris, 75014, France.
  \par}

  \vspace{5pt}

  {\noindent\fontsize{7}{9}\mdseries\selectfont
    *Corresponding author(s). E-mail(s):
    \RaidiumURL{mailto:\CorrespondingEmail}{\CorrespondingEmail};\\
    \textsuperscript{†}These authors contributed equally to this work.
  \par}

  \vspace{8pt}
  \noindent\textcolor{raidiumGray!60}{\rule{\linewidth}{0.4pt}}
  \vspace{6pt}

  {\noindent\fontsize{8}{10}\bfseries\selectfont Abstract\par}
  \vspace{3pt}

  {\noindent\fontsize{8}{11}\mdseries\selectfont\justifying
    In medical imaging, text-prompted 3D segmentation models and 3D vision--language models (VLMs) promise natural-language interaction for radiologists, yet their benchmarks name organs or lesion classes or use whole reports, so whether they use anything beyond a class name remains untested. We test this with prompts that differ only in the location they state, following radiological conventions. \textbf{\method} converts lesion segmentation datasets into prompts and questions built so that each designates exactly its target lesions, and a model ignoring the location is penalized. Applied to AbdomenAtlas~3.0 and LIDC-IDRI, it yields \textbf{\dataset}: 4,257 CT scans, 14,737 lesions across five thoracic and abdominal organs, 60,877 text--mask pairs and 37,167 questions. 
Zero-shot, most dedicated models we tested fail to use the stated location, whereas a frontier LLM agent can, and training on \dataset partly closes this gap.
\method{}' code and \dataset{}'s data are publicly available at \RaidiumURL{https://github.com/raidium-med/LesionCompass}{https://github.com/raidium-med/LesionCompass}.
  \par}

  \vspace{7pt}

  {\noindent\fontsize{8}{11}\selectfont
    \textbf{Keywords}: \PaperKeywords
  \par}

  \vspace{4pt}

  {\noindent\fontsize{8}{11}\selectfont
    \textbf{Date}: \PaperDate
  \par}

  \vspace{8pt}

  \noindent\hfill
  \includegraphics[width=2.5cm]{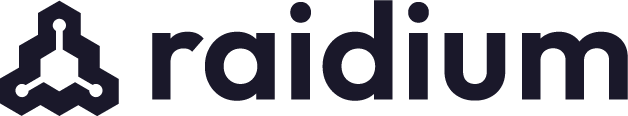}

\end{tcolorbox}

\vspace{14pt}

\fontsize{8}{11}\selectfont

%
%
%
\captionsetup[figure]{hypcap=false}
\begin{center}
    \includegraphics[width=\textwidth]{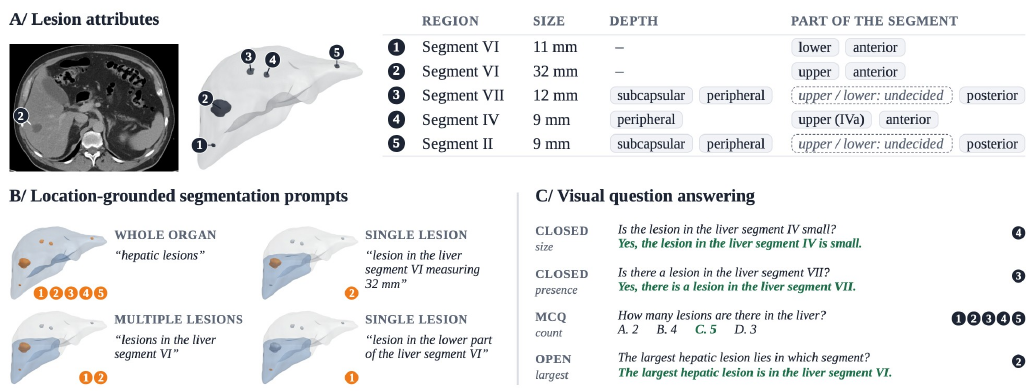}
    \captionof{figure}{\textbf{Overview of \method}, applied on a liver from AbdomenAtlas 3.0. A/~Segmented lesion instances are characterized with a set of attributes based on anatomical context. B/~Lesion masks are grouped based on their attributes and grounded in radiological terminologies. C/~Visual questions are derived from the same attributes and answered from the scan alone.}
    \label{fig:teaser}
\end{center}
\captionsetup[figure]{hypcap=true}
\twocolumn
\section{Introduction}
\label{sec:intro}
Text-prompted segmentation models~\cite{zhao2025sat,du2024segvol,zhao2025biomedparse,rokuss2025voxtell}, vision-language models~\cite{bai2024m3d,wu2025radfm,blankemeier2026merlin,hamamci2026ctrate}, and, more recently, frontier LLMs acting as agents that drive interactive tools~\cite{isensee2025nninteractive,isensee2026nninteractiveagent} have received growing attention in medical imaging, and with them has come the promise that radiologists can interact with their tools in natural language to reason about the findings and segment them in a 3D scan. 
Yet whether these models use anything beyond the class named in the prompt remains untested: they could rely on shortcuts~\cite{monon2026ctspatialvqa}, such as class-level priors, rather than on the meaning of the text.

Existing benchmarks do not address this question. Indeed, they operate at a coarser level, either asking models to segment organs or anatomical structures from their names~\cite{zhao2025sat,du2024segvol,bai2024m3d} or operating on complete reports~\cite{wu2025radfm,blankemeier2026merlin,hamamci2026ctrate,bai2024m3d}. On ReXGroundingCT~\cite{baharoon2026rexgroundingct}, a model that receives no text at all matches VoxTell~\cite{rokuss2025voxtell}, a free-text promptable segmenter, on findings alone in their category~\cite{bu2026igra}. 
To the best of our knowledge, no benchmark is built around singling out one lesion among others of the same type in the same volume, the setting in which the text beyond the class name becomes necessary.

Testing this requires prompts that meet three conditions: each must designate exactly its target lesions, so that a model ignoring the location is penalized; each must follow the vocabulary of radiology reports where one
exists, so that a failure is unlikely to come from unusual phrasing; and the wording must vary, so that results do not hinge on a single phrasing. Such controlled wording also makes the test conservative, since it is simpler than the free text these models are meant to handle.



Our key idea is to describe each lesion by where it lies and to derive from these descriptions prompts and questions that single out lesions by their location, so that a model ignoring the location gets a mask no better than its location-free one, or answers no better than chance or the answer statistics.
Such prompts can be generated automatically: lesion segmentation datasets provide the masks, and anatomical segmentation models~\cite{wasserthal2023totalsegmentator} describe the surrounding anatomy.
By computing where each lesion is located with respect to anatomical structures, we can formalize its position based on radiological conventions (e.g., \emph{lesion in hepatic segment~IVb}) and ensure that each characterization unambiguously designates the lesions at this specific location. Concretely, we propose \method, a method that operates on lesion semantic segmentation datasets to build per-lesion characterizations. As illustrated in Fig.~\ref{fig:teaser}, it then gives each volume with several lesions both a variety of prompts, each designating a different set of lesions, and a set of question-answer pairs for which localization capabilities are required.
We apply \method to AbdomenAtlas 3.0~\cite{bassi2025radgpt} and LIDC-IDRI~\cite{armato2011lidc,armato2015lidcdata} to build \dataset, a public benchmark for text-prompted segmentation and visual question answering (VQA), on which we evaluate zero-shot dedicated text-prompted segmenters, 3D VLMs and, as a contrast, frontier LLM agents, which bring general-purpose language understanding and inspect the scan over several views; its training split also lets us test whether supervision fixes what we find.
In summary, our contributions are:
\begin{enumerate}
\item We introduce \method, which converts lesion segmentation datasets into prompts and questions designating exactly their targets, and we release \dataset (4,257 CT scans, 60,877 text--mask pairs, 37,167 questions), built using our method.
\item We show that current text-prompted 3D segmenters often do not properly leverage the location stated in their prompts: for three of the four that can segment these lesions, stating it yields worse masks of the designated lesions than omitting it, several gain up to tens of Dice points when the same request uses their own wording, and the only one that benefits, VoxTell, does so in every prompt category, though not in volumes with a single lesion. An LLM agent, tested on a subset of these prompts, benefits from the location in every prompt category.
\item We show a similar gap in VQA: three of five 3D VLMs are at or below chance even on basic questions about a single large lesion, and the passing two remain at chance when asked about a lesion's position within its region.
\end{enumerate}

\section{Related Work}
\label{sec:rw}
\subsection{Text-prompted segmentation}
Text-prompted segmentation extends the semantic-segmentation paradigm of nnU-Net~\cite{isensee2021nnu} to targets named in natural language. Models differ mostly in the text they are trained on: SAT~\cite{zhao2025sat} uses anatomical terminology, SegVol~\cite{du2024segvol} category names alongside spatial prompts, and MedSAM3~\cite{liu2025medsam3} short concept phrases on top of SAM~3~\cite{carion2026sam3}, while BiomedParse v2~\cite{zhao2025biomedparse,biomedparsev2026,zhao2025boltzformer} and Text3DSAM~\cite{xin2025text3dsam} were fine-tuned or built for the CVPR 2025 text-guided 3D segmentation challenge~\cite{ma2026medsegfm}, whose prompts are class-level. VoxTell~\cite{rokuss2025voxtell} is presented as free-text promptable and merges text embeddings at several decoder stages of a ResEnc U-Net~\cite{isensee2024nnu}.
Yet these models are trained and evaluated mostly with class-level prompts, which designate every instance of a class, so whether they use the rest of the text is rarely tested.
VoxTell's supplementary is an exception on the training side: it builds an instance-focused training set, partly by converting semantic lesion datasets into localized prompts anchored on TotalSegmentator \cite{wasserthal2023totalsegmentator} regions, though the procedure is only outlined. \method is complementary: its prompts are built to designate exactly their targets, which is what turns them into a test of whether a model reads the location.
A recent alternative leverages a general-purpose LLM agent to operate an interactive segmentation model: nnInteractive Agent~\cite{isensee2026nninteractiveagent} inspects rendered views, prompts a promptable segmentation model~\cite{isensee2025nninteractive} and corrects the 3D result. We compare its performance to dedicated models.

\subsection{3D medical VLMs}
3D medical VLMs learn from paired volumes and reports with recipes from natural images: contrastive alignment as in CLIP~\cite{radford2021clip}, used by Merlin~\cite{blankemeier2026merlin}, or a visual encoder feeding a language model as in Flamingo~\cite{alayrac2022flamingo} and LLaVA~\cite{liu2023llava}. The models we evaluate follow the second recipe and differ mainly in their encoder: contrastively pretrained for M3D~\cite{bai2024m3d} and Med3DVLM~\cite{xin2025med3dvlm}, trained jointly with the language model for RadFM~\cite{wu2025radfm}, shared across 2D, 3D and video inputs for Hulu-Med~\cite{jiang2025hulumed}, and initialized from COLIPRI~\cite{wald2026colipri} for NV-Reason-CT~\cite{myronenko2026nvreasonct}; MedGemma~\cite{sellergren2025medgemma,medgemma15} and CT-CHAT~\cite{hamamci2026ctrate} follow the same recipe.
They are trained and evaluated mainly on report generation, classification, retrieval and VQA, that is, on what a study contains as a whole rather than on telling similar findings apart by where they lie.
M3D is a partial exception: it also supports referring-expression comprehension and segmentation, the latter by delegating to a promptable segmentation model, SegVol~\cite{du2024segvol}, although most of its referring supervision derives from class labels.
Finally, while general-purpose frontier models are not specialized for medical imaging, agents built on them can browse a scan and answer from what they see~\cite{shen2026medopenclaw}. Our VQA agent follows a similar approach.

\subsection{Grounding and referring datasets}
Few datasets link free text to 3D masks. Close to our work, M3D-Seg~\cite{bai2024m3d} adapts 25 public segmentation datasets by converting their label sets into text; its prompts remain semantic categories, and its companion M3D-RefSeg adds descriptions of abnormalities written by doctors for only 210 volumes. 
AbdomenAtlas 3.0~\cite{bassi2025radgpt} pairs radiologist-revised oncological lesion masks with reports generated from them by RadGPT, which locate each tumor down to liver and pancreas sub-segments, but at the level of the volume rather than as per-lesion prompts.
RadGenome-ChestCT~\cite{zhang2024radgenome} and CT-GLIP~\cite{lin2024ctglip} align report sentences with anatomical regions, but at the level of organs and structures rather than of individual findings.
Closest in goal, ReXGroundingCT~\cite{baharoon2026rexgroundingct} grounds findings extracted from CT-RATE~\cite{hamamci2026ctrate} chest CT reports in manually annotated 3D masks, one mask per finding. Yet, its prompts are inherited from the reports and, as every instance of a finding is labeled in the evaluation splits, they mostly reduce to a category: a prompt rarely has to single out one instance among others, and a model that receives no text at inference matches the text-conditioned VoxTell on findings that are alone in their category~\cite{bu2026igra}. 
Many of its findings are also out of domain for current text-prompted segmenters, which then need fine-tuning~\cite{baharoon2026rexgroundingct}; \dataset instead uses lesion types that most of these models were trained on, which helps a zero-shot evaluation isolate the text.
In natural images, referring-expression datasets face the same requirement: expressions must single out one object among similar ones~\cite{yu2016refcoco,mao2016refcocog}, CLEVR-Ref+~\cite{liu2019clevrref} generates them programmatically with uniqueness checks, as \method does, and gRefCOCO~\cite{liu2023gres} extends them to several targets and to expressions that match no object.

\subsection{Probing text understanding}
Whether models read the text they are given has been probed extensively in natural images. Referring-expression models perform well even when the words of the expression are shuffled or partly discarded~\cite{cirik2018visual,akula2020words}, and contrastive VLMs often behave like bags of words, insensitive to word order and relations~\cite{thrush2022winoground,yuksekgonul2023aro}. In VQA, models answering from language priors rather than from the image motivated balanced datasets~\cite{goyal2017vqav2} and prior-shifted splits~\cite{agrawal2018vqacp}, and our per-question-type prior follows this line~\cite{antol2015vqa,johnson2017clevr}. In 3D medical imaging, such probes are recent and target VLMs: DeepTumorVQA~\cite{chen2026deeptumorvqa} asks about abdominal tumors through recognition, measurement and reasoning questions, and CT-SpatialVQA~\cite{monon2026ctspatialvqa} about localization, laterality and relations between structures in chest CT, with questions derived from reports. Their questions mostly concern a lesion category as a whole or where a reported finding lies, and, to our knowledge, text-prompted segmenters have not been probed beyond the indirect evidence on ReXGroundingCT. \method brings this kind of probe to both tasks: its prompts and questions differ only in the location they state and designate exactly their targets, so that ignoring the location has a measurable cost.
\section[\method: Generating Location-Grounded Prompts and Questions]{\method: Generating Location-Grounded\\* Prompts and Questions}
\label{sec:method}

\method turns a lesion segmentation dataset into prompts and questions that test whether a model uses the location it is given (Fig.~\ref{fig:teaser}). It characterizes each lesion by its anatomical context (Sec.~\ref{sec:method:instances}), builds prompts that each designate exactly their target lesions, so that only the stated location or size tells the targets of a scan apart (Sec.~\ref{sec:method:prompts}), and derives questions from the same attributes (Sec.~\ref{sec:method:vqa}).

\subsection{Lesion instances and anatomical context}
\label{sec:method:instances}

\noindent\textbf{Lesion instances.} The source masks are binary; the instance of each lesion must be recovered. We extract the connected components of the binary mask, with 26-connectivity and without dilation. The resulting pieces below 8\,mm$^3$ are, depending on their size and their distance, either attached to a nearby lesion, considered a lesion, or rejected. In the case where the input dataset already provides the annotations in the form of instances, this step is skipped.

\noindent\textbf{Anatomical context.} We segment the different organs of the image as well as the regions of these organs with TotalSegmentator \cite{wasserthal2023totalsegmentator}. Among the available organ regions, we use in particular the 8 Couinaud segments \cite{tian2019couinaud} for liver lesions, the different lung lobes, and the right and left kidneys. If the datasets already give the information on the organ where the lesion is located, we only consider the regions of this organ, and only these regions are segmented by TotalSegmentator.

\noindent\textbf{Assigning instances to regions.} For an instance $I$ and a region $R$, let $o(I,R)=|I\cap R|/|I|$ be the fraction of $I$ lying in $R$. To assign one or more regions, we apply the following rules of this decision cascade (Tab.~\ref{tab:cascade-thresholds} and~\ref{tab:cascade-rules}):
(i)~the region with $o\geq 0.5$; if a second region has $o\geq 0.35$, then the instance is assigned to both;
(ii)~otherwise, the best pair of regions for which the sum is at least $o(I, R_1) + o(I,R_2) \geq 0.5$;
(iii)~otherwise, the only region with $o\geq 0.3$;
(iv)~otherwise, the regions abutting the instance: by dilating the instance by 5\,mm, we apply rules (i) and (ii) again on the shell obtained by this dilation;
(v)~otherwise, the instance is rejected.
When an instance is shared over at least three regions, that is, each containing at least 10\% of the instance, we label it \textit{spread} and we record the different regions it overlaps. 

\noindent\textbf{Lesion measurements and position.} 
Each instance also receives measurements. 
Its size is the length of its longest bounding-box axis, in millimeters, 
and this definition is used throughout the paper.
For the organs for which we have segmentations of their subregions, such as the lungs and the liver here, we also measure its position within the organ, such as its distance to the organ surface and the relative depth of its centroid. The organ is considered to be the union of its regions and assigned lesions, with holes filled; thus, a lesion carved out of the TotalSegmentator mask does not generate its own surface. These measurements are then mapped to radiological terms (\eg \emph{subpleural}, \emph{subcapsular}; App.~\ref{sec:app-method-att}). Assignments to a radiological term are protected by margins, within which no term is assigned. Finally, for each scan, we record the set of structures present, that is, those for which TotalSegmentator segments at least 1\,cm$^3$.

\subsection{Location-grounded prompt generation}
\label{sec:method:prompts}

\noindent\textbf{Grouping by location.} Lesions are described one by one, and a prompt designates them by describing where they lie. All lesions assigned to the same set of regions are merged into a single mask, under one prompt, which may therefore designate a \emph{single lesion} or \emph{multiple lesions}. Prompts are also defined at different scales: the whole organ, a group of TotalSegmentator regions, a single region, or a relative position within a region. A lesion shared by two regions is named after both (\textit{``lesion in the liver segments V and VIII''}), and a \textit{spread} lesion after the smallest group of regions containing it (\textit{``lesion in the right hepatic lobe''}). A group of regions is a part of an organ defined by the regions it contains: a lung, made up of its lobes (\textit{``nodules in the left lung''}), a hepatic lobe or section, made up of Couinaud segments (\textit{``lesions in the right hepatic lobe''}), or a pair of symmetric regions (\textit{``lesions in both upper lobes''}). A lesion is included in the prompt of a group only if the regions to which it was assigned all belong to this group. As reports use both forms, the whole organ is named in two forms, a noun form and an adjectival form (\textit{``lesions in the liver''}, \textit{``hepatic lesions''}); these prompts form the \emph{whole organ} category, whatever the number of lesions they cover.
Since the target of a prompt is exactly the set of annotated lesions whose attributes match its wording, a prediction that covers any other lesion of the organ is penalized.

\noindent\textbf{Singling out a lesion.} 
The core of the test is to single out one lesion among others in
the same region. Lesions can first be told apart by their size.
A prompt specifying the size of a lesion is generated if this size makes it possible to differentiate it from the other lesions, that is, if its size differs by at least 5\,mm from those of the others. If size does not tell them apart, they can also be told apart by their relative position within the region
: for each region, we take the set of terms, size first, that differentiates a lesion from the others. To limit the ambiguity of the prompts, uncertainty bands are used to determine whether a lesion lies in a relative zone, just as a 5\,mm threshold was set to decide whether two lesions could be distinguished by their size.

\noindent\textbf{Clinical wording.} Prompt templates are based on descriptions of findings in radiology reports from ReXGroundingCT~\cite{baharoon2026rexgroundingct}. Each anatomical region has its own vocabulary (\eg, ``hepatic'', ``renal''), and the same region can have several wordings; thus, the same mask can be described by several synonymous templates. In the lung, the name of the finding also depends on its size: it is called a \emph{nodule} below 30\,mm and a \emph{mass} above, according to the limit of the Fleischner Society glossary~\cite{bankier2024fleischner}. 
Position terms are either conventional radiological descriptors (lobes, Couinaud segments, segments IVa and IVb, the hepatic dome, apical, basal, subpleural, subcapsular, peripheral, central) or geometric halves of a region (upper or lower, anterior or posterior, medial or lateral part).
Examples of generated prompts are shown in App.~\ref{sec:app-method-seg}.

\noindent\textbf{Measuring the use of location.} 
For each prompt that names specific lesions, we compare the model's prediction with the one it gives for the whole-organ prompt, which states no location, both scored against the designated lesions; we call the difference the \emph{grounding benefit}. Since the whole-organ prediction also covers the lesions that the prompt excludes, a model that reads the location improves on it whenever other lesions are present, whereas a model that ignores the location gains nothing, or even loses. Both predictions come from the same model, so the benefit separates the use of location from segmentation quality.

\subsection{VQA generation}
\label{sec:method:vqa}
Questions are also generated from the lesion attributes, together with the information on the various structures present in the scan. 
These questions are yes/no, multiple-choice with a single correct
option, or open with a short answer: a count, a side or a region.

\noindent\textbf{Answering from the scan alone.} Since the model does not see the mask, a question must be understandable on its own as to what it designates, and its answer must agree with what the scan actually shows; questions and answers are therefore built to limit ambiguity as far as possible. A lesion is designated by the places (a region, a group of regions, the whole organ) that it occupies with no other lesion, never by its size alone. No question gives or asks for a size in millimeters, since not all models use the voxel spacing. However, a size attribute such as \emph{small} or \emph{large} can be associated with a lesion, by comparing its size with thresholds set for each organ. As for the segmentation prompts, margins are added, so lesions close to a threshold are not considered for this size attribute. 
The method assumes that every lesion of the organs of interest is annotated, and therefore takes as input the scope of the dataset, the organs in which all lesions are annotated; an empty mask is informative only about these organs.
TotalSegmentator \cite{wasserthal2023totalsegmentator} masks are also used to ensure that the organ in question is present.

\noindent\textbf{Answer priors.} A model may be biased and favor one answer over another whatever the scan, such as \emph{yes}, or a single lesion when asked to count. 
Answers are balanced within each split, so that such a bias earns nothing on yes/no questions; multiple-choice and open answers remain partly predictable from the question alone, which we
measure with a per-question-type prior~\cite{antol2015vqa,johnson2017clevr}
(Sec.~\ref{sec:vqa-ft}).
There are as many \emph{yes} as \emph{no} answers to yes/no questions, and no letter of a multiple-choice question is correct more often than the others. For multiple-choice questions, no answer is correct more than 40\% of the time for a given organ, and the wrong counts offered are drawn at random between 1 and 5.

\noindent\textbf{Simple questions.} 
In addition to the main questions, simple questions act as a gate: they concern scans with a single large lesion in an organ entirely present in the scan, and ask whether an organ contains a lesion, which organ does, and on which side of a paired organ it
lies. A model that fails them cannot inform the location questions.
\section{\dataset: Location-Grounded Chest and Abdominal CT Lesion Dataset}
\label{sec:dataset}
\noindent\textbf{Sources.} We apply \method to two public lesion segmentation datasets to build \dataset. AbdomenAtlas~3.0~\cite{bassi2025radgpt} provides abdominal CT scans with per-voxel masks of liver, kidney, colon and pancreatic oncological lesions, revised by radiologists. LIDC-IDRI~\cite{armato2011lidc,armato2015lidcdata} provides thoracic CT scans in which lung nodules were annotated by four radiologists in a two-phase process, without forced consensus. Processing is detailed in App.~\ref{sec:app-dataset-processing}.

\begin{figure}
    \centering
    \includegraphics[width=0.95\linewidth]{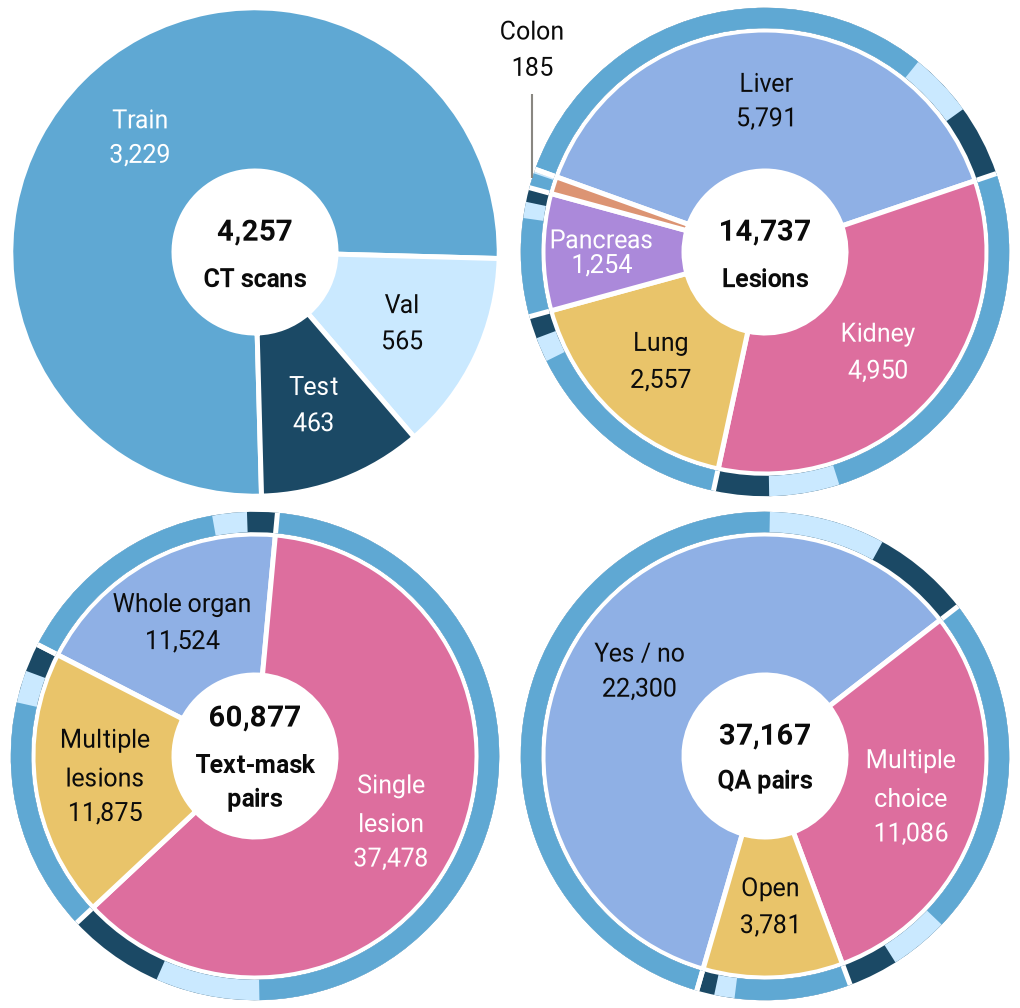}
    \caption{\textbf{Overview of \dataset.} The outer ring details train, val, and test splits for each segment (details in App.~\ref{sec:app-dataset}).}
    \label{fig:dataset}
\end{figure}

\noindent\textbf{Statistics.} Fig.~\ref{fig:dataset} reports the number of scans per split, lesions per organ, prompts per block (whole organ, single lesion, multiple lesions) and questions per format. Single-lesion prompts make up 62\% of the 60,877 prompts, and lung and liver 81\% (detailed statistics in App.~\ref{sec:app-dataset-stats}).

\noindent\textbf{Splits.} Scans are split into 3,229 training, 565 validation and 463 test scans (2,543/483/381 abdominal and 686/82/82 thoracic; Tab.~\ref{tab:dataset-sizes}): AbdomenAtlas~3.0 keeps its official test split, and LIDC-IDRI, which has none, is split at random by patient. We also add a fixed \emph{short val-and-test split} for quick evaluation of text-prompted segmentation: for each organ of a validation or test scan, one prompt per prompt block it has (whole organ, single lesion, multiple lesions), selected deterministically without reading the prompt text. It holds 1,567 validation and 1,284 test prompts, about one fifth of val-and-test prompts, while keeping every scan and 99.9\% of the lesions; the VQA has no short split. 

\noindent\textbf{Release.} Along with the text--mask and QA pairs, the lesion attributes (sizes, overlaps, positions) will be publicly released, so that lesions can be filtered by type, size or location, without recomputing the anatomy.

\section{Benchmark and Results}
\label{sec:results}
\subsection{Text-Prompted Segmentation}
\subsubsection{Setup}
In this task, models are asked to output a binary mask from an input 3D volume and a free-text prompt, designating a non-empty set of lesions of the volume.
By construction, prompts can designate every lesion of an organ (called \emph{whole-organ} prompts, e.g., ``lesions in the liver''), one lesion, or a group of lesions, and specify where they lie within the volume: the organ, its side, a lobe or segment, etc.
Prompts can also single out lesions by their size or their relative position within the specified location.
There are no negative prompts: every prompt designates at least one lesion, so the task measures prompt understanding, localization, and segmentation, not the rejection of absent findings.

\subsubsection{Evaluation Protocol}
\noindent\textbf{Zero-shot.} Off-the-shelf text-prompted segmentation models are evaluated on the test split following the processing pipelines of their original papers.
Prompts are passed to the models verbatim. For fairness, models also receive one more whole-organ prompt that uses their own term for the organ's lesions, when their vocabulary has one. These model-specific prompts are scored separately and left out of the pooled score.
Note that some models may have seen the test scans in training, as AbdomenAtlas~3.0~\cite{bassi2025radgpt} is a compilation of public datasets, and LIDC-~\cite{armato2011lidc} is explicitly part of the training data of some evaluated models. We do not exclude these scans from the evaluations.

\noindent\textbf{Fine-tuned.} Some models are further fine-tuned from their released weights, following their original training procedure but keeping their text encoder frozen, on the training split of the dataset.  The test split is then scored exactly as in the zero-shot setting. See App.~\ref{sec:app-seg-ft-setup} for details.

\noindent \textbf{Metrics.} Metrics focus on Dice for segmentation quality and F1 for lesion detection. Those metrics are computed and aggregated as described in App.~\ref{sec:app-seg-metrics}. The grounding benefit measures whether a model uses the location.

\noindent\textbf{Models.}
We evaluate three kinds of models on the benchmark. First, six public text-promptable state-of-the-art models, namely VoxTell~\cite{rokuss2025voxtell}, SAT-Pro~\cite{zhao2025sat}, SegVol~\cite{du2024segvol}, BiomedParse v2~\cite{zhao2025biomedparse,biomedparsev2026,zhao2025boltzformer}, Text3DSAM~\cite{xin2025text3dsam}, and MedSAM3~\cite{liu2025medsam3}, all evaluated in the zero-shot setting, and with VoxTell, SAT-Pro and SegVol also fine-tuned.
Second, an LLM agent, nnInteractive Agent~\cite{isensee2025nninteractive,isensee2026nninteractiveagent,anthropic2026opus55}, evaluated zero-shot. Note the agent cannot call an anatomical segmentation model and that at about three minutes and one dollar per text prompt, we run it once per text prompt, on the short split of the dataset only. Finally, a trained baseline based on nnFoundation-CNN~\cite{ulrich2026nnfoundation}: its ResEnc-L~\cite{isensee2024nnu} encoder-decoder architecture is fully fine-tuned, and its final  1$\times$1$\times$1 convolution is replaced by a dot product between the voxel-wise decoder features and a projection of the embedding obtained from a frozen text encoder, so that text and image interact only through this final product. The text encoder, EmbeddingGemma-300M (medical)~\cite{vera2025embeddinggemma,aarsen2025embeddinggemmamedical}, has been chosen through an ablation with other text encoders~\cite{gu2021pubmedbert,neuml2023pubmedbertembeddings,microsoft2020biomedbert,vera2025embeddinggemma,zhang2025qwen3embedding} (details in App.~\ref{sec:app-seg-te}).
We also include a ``text-free'' nnU-Net model~\cite{isensee2021nnu} trained on the training split of \dataset, casting the whole-organ task as semantic segmentation with one class per organ.
More details in App.~\ref{sec:app-seg-models}.

\subsubsection{Zero-Shot Results}
\begin{table}[t]
    \centering

    \caption{\textbf{Zero-shot segmentation results.} Dice / F1 (\%). \emph{Whole organ}: prompts naming all lesions of an organ; \emph{Grounded}: prompts naming specific lesions; \emph{Grounded (whole-organ pred.)}: Whole organ predictions scored on the Grounded prompts; \emph{Grounding benefit}: Grounded minus Grounded (whole-organ pred.). Best in \textbf{bold}, second \underline{underlined}. \textbf{\dag} Short split.}
    \fontsize{8}{9.6}\selectfont
    \setlength{\tabcolsep}{1pt}
    \resizebox{\ifdim\width>\columnwidth\columnwidth\else\width\fi}{!}{%
    \begin{tabular}{l|ccc|cc}
        \toprule
        \multicolumn{1}{c|}{\multirow{2}{*}[-\dimexpr(\aboverulesep+\cmidrulewidth+\belowrulesep)*0/2+1.3pt\relax]{\normalsize\textbf{Dice / F1}}} & \multirow{2}{*}[-\dimexpr(\aboverulesep+\cmidrulewidth+\belowrulesep)*0/2+1.3pt\relax]{\textbf{All prompts}} & \multirow{2}{*}[-\dimexpr(\aboverulesep+\cmidrulewidth+\belowrulesep)*0/2+1.3pt\relax]{\textbf{Whole organ}} & \multirow{2}{*}[-\dimexpr(\aboverulesep+\cmidrulewidth+\belowrulesep)*0/2+1.3pt\relax]{\textbf{Grounded}} & \textbf{Grounded} & \cellcolor{blue!5}\textbf{Grounding} \\
         &  &  &  & \textbf{(whole-organ pred.)} & \cellcolor{blue!5}\textbf{benefit} \\
        \midrule
        SAT-Pro~\cite{zhao2025sat} & 1.7 / 1.7 & 7.6 / 8.1 & 0.4 / 0.3 & 5.8 / 6.5 & \cellcolor{blue!5}\textcolor{red}{$-$5.4} / \textcolor{red}{$-$6.2} \\
        Text3DSAM~\cite{xin2025text3dsam} & 3.4 / 2.1 & 5.4 / 2.5 & 2.9 / 2.1 & 2.1 / 1.1 & \cellcolor{blue!5}+0.8 / +1.0 \\
        SegVol~\cite{du2024segvol} & 5.4 / 3.9 & 12.8 / 9.9 & 3.8 / 2.6 & 7.8 / 5.9 & \cellcolor{blue!5}\textcolor{red}{$-$4.0} / \textcolor{red}{$-$3.3} \\
        MedSAM3~\cite{liu2025medsam3} & 6.3 / 3.3 & 11.7 / 6.3 & 5.1 / 2.7 & 5.2 / 3.5 & \cellcolor{blue!5}\textcolor{red}{$-$0.1} / \textcolor{red}{$-$0.8} \\
        BiomedParse~v2~\cite{zhao2025biomedparse,zhao2025boltzformer,biomedparsev2026} & 10.6 / 5.1 & 24.2 / 9.2 & 7.5 / 4.2 & 12.5 / 5.1 & \cellcolor{blue!5}\textcolor{red}{$-$5.0} / \textcolor{red}{$-$0.9} \\
        VoxTell~\cite{rokuss2025voxtell} & \underline{35.1} / \underline{40.3} & \underline{41.8} / \underline{43.7} & \underline{33.6} / \underline{39.6} & \underline{24.9} / \underline{28.2} & \cellcolor{blue!5}\underline{+8.7} / \underline{+11.4} \\
        \midrule
        nnInteractive Agent~\cite{isensee2026nninteractiveagent,isensee2025nninteractive,anthropic2026opus55}\textbf{\dag} & \textbf{47.5} / \textbf{56.5} & \textbf{48.1} / \textbf{54.3} & \textbf{47.1} / \textbf{58.2} & \textbf{35.5} / \textbf{43.3} & \cellcolor{blue!5}\textbf{+11.6} / \textbf{+14.9} \\
        \bottomrule
    \end{tabular}
    }
    \label{tab:zero-shot-single}
\end{table}

\begin{table*}[t]
    \centering

    \caption{\textbf{Grounding benefit on F1 by segmentation prompt category.} F1 (\%). \emph{Grounding benefit}: Grounded minus Grounded (whole-organ pred.). \emph{Single-lesion / Multi-lesion volume}: Single lesion prompts of the volumes with one lesion in total / with several. \emph{Optional}: the lesion is the only one of its region; \emph{required}: the position singles one lesion out of a region holding several. \textbf{\dag} Short split.}
    \fontsize{8}{9.6}\selectfont
    \setlength{\tabcolsep}{2pt}
    \resizebox{\ifdim\width>\textwidth\textwidth\else\width\fi}{!}{%
    \begin{tabular}{l|cc|cccc|cccc}
        \toprule
         & \multicolumn{6}{c|}{\textbf{Single lesion}} & \multicolumn{4}{c}{\textbf{Multiple lesions}} \\
        \cmidrule(lr){2-7} \cmidrule(lr){8-11}
        \multicolumn{1}{c|}{\normalsize\textbf{Grounding Benefit (F1)}} & \cellcolor{blue!5}\tiny Single-lesion & \cellcolor{blue!5}\tiny Multi-lesion & \tiny Region & \tiny Reg.~+~Pos. & \tiny Reg.~+~Pos. & \tiny Reg.~+~Size & \tiny Region & \tiny Reg.~+~Pos. & \tiny Bilateral & \tiny Multiple \\
         & \cellcolor{blue!5}\tiny volume & \cellcolor{blue!5}\tiny volume &  & \tiny (optional) & \tiny (required) &  &  &  &  & \tiny (stated) \\
        \midrule
        SAT-Pro~\cite{zhao2025sat} & \cellcolor{blue!5}\textcolor{red}{$-$11.2} & \cellcolor{blue!5}\textcolor{red}{$-$4.7} & \textcolor{red}{$-$6.3} & \textcolor{red}{$-$8.7} & \textcolor{red}{$-$5.5} & \textcolor{red}{$-$5.4} & \textcolor{red}{$-$7.2} & \textcolor{red}{$-$8.8} & \textcolor{red}{$-$10.6} & \textcolor{red}{$-$3.6} \\
        Text3DSAM~\cite{xin2025text3dsam} & \cellcolor{blue!5}\underline{+3.6} & \cellcolor{blue!5}+0.5 & +1.5 & \textcolor{red}{$-$0.1} & 0.0 & +1.3 & +0.4 & 0.0 & +0.1 & +3.5 \\
        SegVol~\cite{du2024segvol} & \cellcolor{blue!5}\textcolor{red}{$-$5.0} & \cellcolor{blue!5}\textcolor{red}{$-$2.8} & \textcolor{red}{$-$3.5} & \textcolor{red}{$-$3.3} & \textcolor{red}{$-$1.9} & \textcolor{red}{$-$3.6} & \textcolor{red}{$-$6.3} & \textcolor{red}{$-$2.6} & \textcolor{red}{$-$3.6} & +0.9 \\
        MedSAM3~\cite{liu2025medsam3} & \cellcolor{blue!5}\textcolor{red}{$-$0.9} & \cellcolor{blue!5}0.0 & \textcolor{red}{$-$0.2} & \textcolor{red}{$-$0.1} & +0.3 & \textcolor{red}{$-$0.3} & \textcolor{red}{$-$1.7} & +0.3 & +0.4 & \textcolor{red}{$-$4.5} \\
        BiomedParse~v2~\cite{zhao2025biomedparse,zhao2025boltzformer,biomedparsev2026} & \cellcolor{blue!5}+2.1 & \cellcolor{blue!5}\textcolor{red}{$-$1.0} & +1.8 & \textcolor{red}{$-$2.5} & \textcolor{red}{$-$1.6} & \textcolor{red}{$-$1.4} & \textcolor{red}{$-$0.9} & \textcolor{red}{$-$2.3} & \textcolor{red}{$-$0.9} & +1.6 \\
        VoxTell~\cite{rokuss2025voxtell} & \cellcolor{blue!5}\textcolor{red}{$-$2.0} & \cellcolor{blue!5}\underline{+11.4} & \textbf{+11.6} & \underline{+15.9} & \underline{+8.9} & \underline{+4.0} & \textbf{+12.1} & \underline{+16.1} & \underline{+5.1} & \textbf{+24.9} \\
        \midrule
        nnInteractive Agent~\cite{isensee2026nninteractiveagent,isensee2025nninteractive,anthropic2026opus55}\textbf{\dag} & \cellcolor{blue!5}\textbf{+11.7} & \cellcolor{blue!5}\textbf{+17.9} & \underline{+10.6} & \textbf{+25.5} & \textbf{+17.9} & \textbf{+16.1} & \underline{+7.8} & \textbf{+17.2} & \textbf{+18.0} & \underline{+19.9} \\
        \bottomrule
    \end{tabular}
    }
    \label{tab:benefit-categories-single-f1}
\end{table*}

Most text-prompted models do not use the stated location. Text3DSAM barely segments these lesions even with its own term for them (at most 11\% Dice per organ, Tab.~\ref{tab:per-organ-single-dice}; App.~\ref{sec:app-seg-zs}), and MedSAM3, whose vocabulary has no such term, reaches at most 15\% with ours, so their results say little about language. Of the four other models, three score lower on grounded prompts than their own whole-organ predictions do on the same targets, and only VoxTell gains substantially (+8.7\% Dice, +11.4\% F1; Tab.~\ref{tab:zero-shot-single}). These models also depend on wording: with its own term for the organ's lesions, SAT-Pro gains 16\% to 63\% Dice per organ, and SegVol and BiomedParse~v2 up to 22\%, whereas VoxTell, the only one that uses the location, moves by 9\% at most (Tab.~\ref{tab:per-organ-single-dice}; App.~\ref{sec:app-seg-zs}). 
The grounding benefit per prompt category shows how each model uses the location (Tab.~\ref{tab:benefit-categories-single-f1}).
In volumes with a single lesion, the location can only help by narrowing where the model looks: none of the dedicated models truly improve by leveraging the grounding. Yet, VoxTell gains in volumes with several lesions (+11.4\%), which suggests that it uses the location to choose among the lesions it detects rather than to guide its search.
nnInteractive Agent shows that the stated locations can be resolved from the scan. On the short split, where it was evaluated, its grounding benefit (+11.6\% Dice, +14.9\% F1; Tab.~\ref{tab:zero-shot-short}; App.~\ref{sec:app-seg-zs}) is far larger than VoxTell's (+4.3\% Dice, +7.6\% F1), 
also refining its predictions in single-lesion volumes (+11.7\% grounding benefit F1) where VoxTell doesn't ($-2.8\%$ F1) (Tab.~\ref{tab:ft-benefit-categories-short}; App.~\ref{sec:app-seg-zs}), 
and it is the strongest approach overall (47.5\% Dice and 56.5\% F1, against 37.6\% and 42.6\% for VoxTell; App.~\ref{sec:app-seg-zs}).
Small lesions remain hard for every model, whatever the prompt (Tab.~\ref{tab:sizes-single-f1}; App.~\ref{sec:app-seg-zs}): below 8\,mm, VoxTell reaches 21.4\% F1 and no other text-prompted model exceeds 2.3\%, so overall scores also reflect detection, which the grounding benefit largely factors out.
More results in App.~\ref{sec:app-seg-zs}.

\subsubsection{Supervised Results}
\label{sec:seg-ft}
Fine-tuning on \dataset makes the segmenters use the location (Tab.~\ref{tab:ft-results-single}): the grounding benefit turns positive for SAT-Pro and SegVol (+7.2\% and +7.5\% Dice, from $-5.4\%$ and $-4.0\%$) and nearly doubles for VoxTell (+16.8\%, from +8.7\%), which suggests that the zero-shot gap stems largely from missing location-grounded training data. On the short split, fine-tuned VoxTell matches the grounding benefit of nnInteractive Agent (+12.1\% Dice and +13.8\% F1, against +11.6\% and +14.9\%) and surpasses its overall scores (56.6\% Dice and 62.2\% F1, against 47.5\% and 56.5\%; App.~\ref{sec:app-seg-ft}). The two supervised baselines frame these gains: nnU-Net, which reads no text, reaches 31.9\% Dice on grounded prompts, against 51.9\% for fine-tuned VoxTell, and nnFoundation-CNN gains as much from the location as SAT-Pro (+8.0\% Dice). 
Per prompt category, the benefit becomes positive almost everywhere (Tab.~\ref{tab:ft-benefit-categories-full}; App.~\ref{sec:app-seg-ft}). All text-prompted models still gain more in volumes with several lesions than in volumes with a single one (+21.6\% against +9.0\% F1 for VoxTell), suggesting that they learn above all to choose among the lesions they detect, although VoxTell now also uses the location to narrow its search.
More details in App.~\ref{sec:app-seg-ft}.
\begin{table*}[t]
    \centering

    \caption{\textbf{Fine-tuned segmentation results.} Dice / F1 (\%). \emph{Whole organ}: prompts naming all lesions of an organ; \emph{Grounded}: prompts naming specific lesions; \emph{Grounded (whole-organ pred.)}: Whole organ predictions scored on the Grounded prompts; \emph{Grounding benefit}: Grounded minus Grounded (whole-organ pred.). Best in \textbf{bold}, second \underline{underlined}. \up{} / \down{}: change compared to the zero-shot model.}
    \fontsize{8}{9.6}\selectfont
    \setlength{\tabcolsep}{1pt}
    \resizebox{\ifdim\width>\textwidth\textwidth\else\width\fi}{!}{%
    \begin{tabular}{l|ccc|cc}
        \toprule
        \multicolumn{1}{c|}{\multirow{2}{*}[-\dimexpr(\aboverulesep+\cmidrulewidth+\belowrulesep)*0/2+1.3pt\relax]{\normalsize\textbf{Dice / F1}}} & \multirow{2}{*}[-\dimexpr(\aboverulesep+\cmidrulewidth+\belowrulesep)*0/2+1.3pt\relax]{\textbf{All prompts}} & \multirow{2}{*}[-\dimexpr(\aboverulesep+\cmidrulewidth+\belowrulesep)*0/2+1.3pt\relax]{\textbf{Whole organ}} & \multirow{2}{*}[-\dimexpr(\aboverulesep+\cmidrulewidth+\belowrulesep)*0/2+1.3pt\relax]{\textbf{Grounded}} & \textbf{Grounded} & \cellcolor{blue!5}\textbf{Grounding} \\
         &  &  &  & \textbf{(whole-organ pred.)} & \cellcolor{blue!5}\textbf{benefit} \\
        \midrule
        nnU-Net~\cite{isensee2021nnu,isensee2024nnu} & 35.4 / 35.8 & 51.5 / 51.1 & 31.9 / 32.5 & 31.9 / 32.5 & \cellcolor{blue!5}0.0 / 0.0 \\
        \midrule
        nnFoundation-CNN~\cite{ulrich2026nnfoundation,vera2025embeddinggemma,aarsen2025embeddinggemmamedical} & \underline{42.8} / 44.5 & \underline{53.7} / 55.3 & \underline{40.4} / 42.1 & \underline{32.4} / 34.6 & \cellcolor{blue!5}\underline{+8.0} / +7.5 \\
        \midrule
        SAT-Pro~\cite{zhao2025sat} & 41.6\,\up{39.9} / \underline{48.3}\,\up{46.6} & 52.0\,\up{44.4} / \underline{59.4}\,\up{51.3} & 39.2\,\up{38.8} / \underline{45.8}\,\up{45.5} & 32.0\,\up{26.2} / \underline{38.0}\,\up{31.5} & \cellcolor{blue!5}+7.2\,\up{12.6} / \underline{+7.8}\,\up{14.0} \\
        SegVol~\cite{du2024segvol} & 34.5\,\up{29.1} / 33.0\,\up{29.1} & 42.5\,\up{29.7} / 39.5\,\up{29.6} & 32.7\,\up{28.9} / 31.6\,\up{29.0} & 25.2\,\up{17.4} / 24.2\,\up{18.3} & \cellcolor{blue!5}+7.5\,\up{11.5} / +7.4\,\up{10.7} \\
        VoxTell~\cite{rokuss2025voxtell} & \textbf{52.9}\,\up{17.8} / \textbf{57.9}\,\up{17.6} & \textbf{57.5}\,\up{15.7} / \textbf{61.5}\,\up{17.8} & \textbf{51.9}\,\up{18.3} / \textbf{57.1}\,\up{17.5} & \textbf{35.1}\,\up{10.2} / \textbf{38.9}\,\up{10.7} & \cellcolor{blue!5}\textbf{+16.8}\,\up{8.1} / \textbf{+18.2}\,\up{6.8} \\
        \bottomrule
    \end{tabular}
    }
    \label{tab:ft-results-single}
\end{table*}

\subsection{Visual Question Answering}

\subsubsection{Evaluation Protocol}
\label{sec:vqa-setup}

\noindent\textbf{Models.} We evaluate five 3D medical vision--language models with public weights: M3D-LaMed~\cite{bai2024m3d},
Med3DVLM~\cite{xin2025med3dvlm}, RadFM~\cite{wu2025radfm}, Hulu-Med-7B~\cite{jiang2025hulumed} and
NV-Reason-CT~\cite{myronenko2026nvreasonct}. All five answer in free text. Beside them, the VQA Agent is Claude Opus~5.5~\cite{anthropic2026opus55}
with a scan viewer: inspired by nnInteractive Agent~\cite{isensee2026nninteractiveagent}, it answers each question in a
session of its own, browsing the scan (overview, montages, maximum-intensity projections, slices it can zoom on, three
planes); it is asked to answer within 20 views, and uses 9 on average. The agent cannot call an anatomical segmentation model.

\noindent\textbf{Setup.}
The VQA test set of \dataset comprises 3{,}650 main questions (2{,}168 closed, 1{,}049 multiple-choice and
433 open) and 428 simple questions, on 462 scans in all. Each model is asked as in its original
evaluation, with its prompt templates and preprocessing.
Answers are read strictly: an answer to a closed question is read from its first words if they contain \textit{yes} or
\textit{no}; for a multiple-choice answer, we look at the letter if it is given, or else at whether one of the options
appears. An answer that cannot be read counts as wrong, which leaves at most 2.7\% of the multiple choices of M3D-LaMed,
Med3DVLM and Hulu-Med-7B unread, and 3 of the VQA Agent's 3{,}217 answers. Never trained on multiple-choice questions with
lettered options, NV-Reason-CT names none of the possible options for 32\% of its multiple choices. For these questions
only, we complete its answers by likelihood: the model scores each option as its answer, and the likeliest one is taken
as its choice, rather than matching its words. Without this adaptation, its multiple-choice accuracy would be 36.1\%
instead of 47.5\%.
Open questions on the number of lesions or the regions where they lie are read strictly, by a parser that reads the
number or the region from the answer. An answer that cannot be read counts as wrong.

\noindent\textbf{Metrics.} We report the accuracy on each format (Closed, MCQ, Open), which we compare with chance and with the per-question-type
prior~\cite{antol2015vqa,johnson2017clevr}, the training split's most frequent answers. We report the simple questions,
which serve as an entry check, apart from the main questions; on the main questions we also compute two averages: micro,
over the questions, and macro, over the three formats, given the preponderance of closed questions.

\subsubsection{Zero-Shot Results}

\begin{table}[t]
    \centering

    \caption{\textbf{Zero-shot VQA results.} Accuracy (\%) on the test split. Closed: yes/no
questions; MCQ: multiple choice. Micro: over the main questions; Macro: mean of the three formats.}
    \fontsize{8}{9.6}\selectfont
    \setlength{\tabcolsep}{5pt}
    \resizebox{\ifdim\width>\columnwidth\columnwidth\else\width\fi}{!}{%
    \begin{tabular}{l|c|ccc|cc}
        \toprule
        \multicolumn{1}{c|}{\multirow{2}{*}[-\dimexpr(\aboverulesep+\cmidrulewidth+\belowrulesep)*1/2+1.3pt\relax]{\normalsize\textbf{Model}}} & \multicolumn{1}{c|}{\multirow{2}{*}[-\dimexpr(\aboverulesep+\cmidrulewidth+\belowrulesep)*1/2+1.3pt\relax]{\textbf{Simple}}} & \multicolumn{3}{c|}{\textbf{Main}} & \multicolumn{2}{c}{\textbf{Avg.}} \\
        \cmidrule(lr){3-5}\cmidrule(lr){6-7}
         &  & Closed & MCQ & Open & Micro & Macro \\
        \midrule
        Chance & 50.0 & 50.0 & 31.0 & -- & -- & -- \\
        \midrule
        RadFM~\cite{wu2025radfm} & 31.5 & 48.9 & 5.8 & 25.2 & 33.7 & 26.6 \\
        M3D-LaMed~\cite{bai2024m3d} & 49.8 & 51.0 & 28.2 & 27.7 & 41.7 & 35.6 \\
        Med3DVLM~\cite{xin2025med3dvlm} & 45.8 & 50.8 & 31.6 & 32.3 & 43.1 & 38.2 \\
        Hulu-Med-7B~\cite{jiang2025hulumed} & 65.4 & 56.5 & 43.3 & \underline{38.8} & 50.6 & \underline{46.2} \\
        NV-Reason-CT~\cite{myronenko2026nvreasonct} & \underline{65.9} & \underline{58.4} & \underline{47.5} & 30.9 & \underline{52.0} & 45.6 \\
        \midrule
        VQA Agent~\cite{anthropic2026opus55} & \textbf{75.9} & \textbf{69.1} & \textbf{55.0} & \textbf{45.0} & \textbf{62.2} & \textbf{56.4} \\
        \bottomrule
    \end{tabular}
    }
    \label{tab:vqa-main-pooled}
\end{table}
The simple questions act as a gate (Tab.~\ref{tab:vqa-main-pooled}): only Hulu-Med-7B and NV-Reason-CT pass them, with 65.4\% and 65.9\%, while the other three VLMs stay at or below chance (at most 49.8\%). Yet, even they cannot tell where a lesion lies within its region: they are well above chance when asked on which side a lesion lies (67.6\% and 64.0\%, against 40.2\%), but at chance on its relative position within a stated region (46.1\% and 47.8\%; App.~\ref{sec:app-vqa-zs}). Open questions are also hard for both, NV-Reason-CT giving a number for only 12\% of count questions. The VQA Agent shows that these questions can be answered from the scan: it reaches 68.9\% on relative position and leads the best VLM by about 10 points on the simple questions (75.9\%) and on both averages (62.2\% micro, 56.4\% macro), although it counts poorly (29.5\% on open count questions).

\subsubsection{Supervised Results}
\label{sec:vqa-ft}
\begin{table}[t]
    \centering

    \caption{\textbf{Fine-tuned VQA results.} Accuracy (\%) on the test split; columns as in Tab.~\ref{tab:vqa-main-pooled}. 
    Per-question-type prior: the training split's most frequent answer for the question's family and organ~\cite{antol2015vqa,johnson2017clevr} (Tab.~\ref{tab:vqa-prior}). 
    \up{} / \down{}: change compared to the zero-shot model.}
    \fontsize{8}{9.6}\selectfont
    \setlength{\tabcolsep}{1pt}
    \resizebox{\ifdim\width>\columnwidth\columnwidth\else\width\fi}{!}{%
    \begin{tabular}{l|c|ccc|cc}
        \toprule
        \multicolumn{1}{c|}{\multirow{2}{*}[-\dimexpr(\aboverulesep+\cmidrulewidth+\belowrulesep)*1/2+1.3pt\relax]{\normalsize\textbf{Model}}} & \multicolumn{1}{c|}{\multirow{2}{*}[-\dimexpr(\aboverulesep+\cmidrulewidth+\belowrulesep)*1/2+1.3pt\relax]{\textbf{Simple}}} & \multicolumn{3}{c|}{\textbf{Main}} & \multicolumn{2}{c}{\textbf{Avg.}} \\
        \cmidrule(lr){3-5}\cmidrule(lr){6-7}
         &  & Closed & MCQ & Open & Micro & Macro \\
        \midrule
        Per-question-type prior~\cite{antol2015vqa,johnson2017clevr} & 50.0 & 50.0 & 46.5 & 48.5 & 48.8 & 48.3 \\
        \midrule
        M3D-LaMed~\cite{bai2024m3d} & 69.9\,\up{20.1} & 60.0\,\up{9.0} & 50.1\,\up{21.9} & 47.8\,\up{20.1} & 55.7\,\up{14.0} & 52.7\,\up{17.1} \\
        Med3DVLM~\cite{xin2025med3dvlm} & 69.4\,\up{23.6} & 59.2\,\up{8.4} & 52.5\,\up{20.9} & 47.8\,\up{15.5} & 55.9\,\up{12.8} & 53.2\,\up{15.0} \\
        Hulu-Med-7B~\cite{jiang2025hulumed} & \textbf{81.1}\,\up{15.7} & \underline{69.3}\,\up{12.8} & \underline{59.6}\,\up{16.3} & \underline{55.7}\,\up{16.9} & \underline{64.9}\,\up{14.3} & \underline{61.5}\,\up{15.3} \\
        NV-Reason-CT~\cite{myronenko2026nvreasonct} & \underline{79.4}\,\up{14.0} & \textbf{73.1}\,\up{12.6} & \textbf{63.8}\,\up{17.7} & \textbf{59.1}\,\up{24.2} & \textbf{68.8}\,\up{15.5} & \textbf{65.3}\,\up{18.1} \\
        \midrule
        nnFoundation-CNN~\cite{ulrich2026nnfoundation,vera2025embeddinggemma,aarsen2025embeddinggemmamedical} & 63.3 & 58.8 & 48.9 & -- & -- & -- \\
        \bottomrule
    \end{tabular}
    }
    \label{tab:vqa-ft-results}
\end{table}

We fine-tune NV-Reason-CT, M3D-LaMed, Med3DVLM and Hulu-Med-7B with LoRA~\cite{hu2022lora} under the same setup (App.~\ref{sec:app-vqa-ft}): rank 16 on the linear layers of the language model, with the vision encoder frozen, for one epoch. As a baseline, a ResEnc-L encoder~\cite{isensee2024nnu} initialized from the nnFoundation weights~\cite{ulrich2026nnfoundation} reads the image, while a frozen EmbeddingGemma-300M (medical) encoder~\cite{vera2025embeddinggemma,aarsen2025embeddinggemmamedical} embeds the question and the options; the model then learns to score the answers (yes/no and multiple-choice questions only). It is trained for 100 epochs. As a reference, the per-question-type prior~\cite{antol2015vqa,johnson2017clevr} gives the score that the answer statistics of the training split alone yield.

The prior shows how much of the answers can be predicted from the question alone: it comes close to the best zero-shot VLM on multiple choices (46.5\% against 47.5\%) and exceeds every zero-shot model, the VQA Agent included, on open questions (Tab.~\ref{tab:vqa-main-pooled} and~\ref{tab:vqa-ft-results}). Fine-tuning lifts every VLM above it on yes/no and multiple-choice questions, and Hulu-Med-7B and NV-Reason-CT also on open questions; these two now outperform the zero-shot VQA Agent overall (micro averages of 64.9\% and 68.8\%, against 62.2\%). Part of this gain may come from learned answer statistics rather than from the image: M3D-LaMed and Med3DVLM end only 4 to 5 macro points above the prior, and open counts stay within 3 points of it (App.~\ref{sec:app-vqa-ft}). Without a language model, the nnFoundation-CNN baseline learns yes/no questions from the image (58.8\%) but not multiple choices (48.9\%, near the prior). The prior and this baseline give a floor for the benchmark; its ceiling is bounded by \method's limitations.

\section{Limitations and Conclusion}
\label{sec:conclusion}
Most of the text-prompted 3D models we tested fail to use the location stated in their prompts. We showed it with \textbf{\method}, which turns lesion segmentation datasets into prompts and questions that designate exactly their targets, and \textbf{\dataset}, the chest and abdominal CT dataset built with it. Among the segmenters that can find these lesions, only VoxTell~\cite{rokuss2025voxtell} benefits from being told where they li,
while the two 3D VLMs that pass our simple questions remain close to per-question-type statistical priors.
A frontier LLM agent does use the location, showing that it can be resolved from the scan.  Fine-tuning on \dataset makes the segmenters use the location too, suggesting that the gap stems largely from missing training data, and the two strongest fine-tuned VLMs overtake the agent in VQA, although part of their gain may come from answer statistics rather than the image. 

Still, our approach has limitations. 
Although attribute definitions and templates follow radiological conventions, the prompts and questions were not systematically validated by radiologists: they rely on TotalSegmentator~\cite{wasserthal2023totalsegmentator} regions, hand-set thresholds and templated wording. The templated wording makes the zero-shot conclusion conservative, since it is simpler than free text, but fine-tuned models may learn the templates rather than the language, so their gains should be confirmed on held-out phrasings. The generated data also inherit their sources' annotations, which we assume to be exhaustive.
Since \method outputs the lesion attributes, prompts can be re-worded and validated, and the method can be extended to further organs and modalities. 
We hope our work will help the community improve grounded visual understanding.

\section*{Acknowledgments}
\label{sec:ack}
This work was granted access to the HPC resources of IDRIS (Jean Zay) under the allocation A0201017510 made by GENCI. We acknowledge the EuroHPC Joint Undertaking for awarding the project ID EHPC-EXT2025E02-048 access to JUPITER Booster hosted by JSC, Germany. The authors acknowledge the National Cancer Institute and the Foundation for the National Institutes of Health and their critical role in the creation of the free publicly available LIDC/IDRI Database used in this study. We thank the creators of AbdomenAtlas~3.0 for making their dataset publicly available.
{
    \small
    \bibliographystyle{unsrtnat}
    \bibliography{main}
}

\clearpage
\appendix
\setcounter{page}{1}
\maketitlesupplementary

\section{Details on \method}
\subsection{Lesion Attributes}
\label{sec:app-method-att}

For each organ, Tab.~\ref{tab:dataset-lesion-attributes} lists the attributes LesionCompass can give a lesion. The region comes from the decision cascade of Sec.~3.1, and Tab.~\ref{tab:cascade-rules} shows how lesions are placed at each of its steps. Rule (i) places most lesions directly: they are small (median 9.9\,mm) and lie entirely in the TotalSegmentator~\cite{wasserthal2023totalsegmentator} masks. Larger lesions more often straddle two regions (5\% of liver lesions, with a median size of 18 to 24\,mm). In the kidney, many lesions lie partly outside the organ's mask, either because they are exophytic or because the mask leaves them out: rules (iii) and (iv) place 28\% of them, and those placed by the shell have a median of 10\% of their volume in the kidney. Rule (iv) thus places lesions at the surface of the segmented organ, or inside the organ but outside its mask. Tab.~\ref{tab:cascade-thresholds} shows that the chosen thresholds are robust: changing one of them reassigns at most about 1\% of an organ's lesions, except for the second region (up to 4.1\% of liver lesions), the share of the shell in the organ (4.3\% of kidney lesions at 0.2) and the number of regions of a \textit{spread} lesion. These thresholds are parameters of the method, and some are set per organ, such as that of rule (iii), lowered to 0.1 in the lung; the values reported here are those we used for LIDC-IDRI~\cite{armato2011lidc,armato2015lidcdata} and AbdomenAtlas 3.0~\cite{bassi2025radgpt} and may need adapting to other datasets.

\begin{table}[t]
    \centering
    \caption{\textbf{Effect of each threshold of the decision cascade on \dataset.} Lesions reassigned: share (\%) of each organ's lesions whose regions change when one threshold takes the tested value. Over all splits of \dataset. First column: each threshold with its value in the method. Candidate region: the least $o$ of a region that rules (i) to (iii) name, alone or in a pair. Shell in organ: fraction of the 5\,mm shell lying in the organ's regions, below which the lesion is rejected; on the shell, (iv) reuses the thresholds of (i) and (ii). Cover: fraction of the lesion's part inside the organ that the regions naming a \textit{spread} lesion must hold. Only the liver's regions are grouped (into sections and lobes), so the \textit{spread} rule only applies to it. --: does not apply.}
    \fontsize{8}{9.6}\selectfont
    \setlength{\tabcolsep}{4pt}
    \resizebox{\ifdim\width>\linewidth\linewidth\else\width\fi}{!}{%
    \begin{tabular}{l|c|ccc}
        \toprule
        \multicolumn{1}{c|}{\multirow{2}{*}[-\dimexpr(\aboverulesep+\cmidrulewidth+\belowrulesep)*1/2+1.3pt\relax]{\normalsize\textbf{Threshold}}} & \multicolumn{1}{c|}{\multirow{2}{*}[-\dimexpr(\aboverulesep+\cmidrulewidth+\belowrulesep)*1/2+1.3pt\relax]{\textbf{Tested}}} & \multicolumn{3}{c}{\textbf{Lesions reassigned (\%)}} \\
        \cmidrule(lr){3-5}
         &  & Lung & Liver & Kidney \\
        \midrule
        (i)--(ii) $o \geq 0.5$ & 0.4 & 0.1 & 0.3 & 0.0 \\
         & 0.6 & 0.1 & 0.6 & 0.0 \\
        (i) second, $o \geq 0.35$ & 0.25 & 1.0 & 4.1 & 0.0 \\
         & 0.45 & 0.9 & 3.5 & 0.0 \\
        Candidate region, $o \geq 0.1$ & 0.05 & 0.0 & $<$0.1 & 0.0 \\
         & 0.2 & 0.1 & 0.2 & 0.0 \\
        \midrule
        (iii) $o \geq 0.3$ & 0.2 & -- & 0.1 & 0.1 \\
         & 0.4 & -- & $<$0.1 & 0.1 \\
        (iii) lung, $o \geq 0.1$ & 0.05 & 0.0 & -- & -- \\
         & 0.2 & 0.1 & -- & -- \\
        \midrule
        (iv) shell, 5\,mm & 3\,mm & $<$0.1 & 0.1 & 0.8 \\
         & 10\,mm & $<$0.1 & 0.2 & 0.9 \\
        (iv) shell in organ $\geq 0.1$ & 0.05 & 0.0 & 0.2 & 1.0 \\
         & 0.2 & 0.1 & 0.1 & 4.3 \\
        \midrule
        \textit{Spread}, $\geq 3$ regions & 2 & -- & 14.6 & -- \\
         & 4 & -- & 2.2 & -- \\
        \textit{Spread}, $o \geq 0.1$ each & 0.05 & -- & 1.3 & -- \\
         & 0.15 & -- & 1.1 & -- \\
        \textit{Spread}, cover $\geq 0.9$ & 0.8 & -- & 0.6 & -- \\
         & 0.95 & --& 0.1 & -- \\
        \bottomrule
    \end{tabular}
    }
    \label{tab:cascade-thresholds}
\end{table}
\begin{table}[t]
    \centering
    \caption{\textbf{Lesions placed by each rule of the decision cascade on \dataset.} Share (\%) of each organ's lesions that each rule places, or (v) rejects, over all splits of \dataset. All lesions: their number. Size: longest bounding-box axis (mm); In organ: fraction of the lesion lying in the segmented organ's regions; both are medians over the lesions of the three organs. Pancreatic and colon lesions are named after the organ given by the dataset source and do not enter the cascade. \textsuperscript{a}$o \geq 0.1$ in the lung. --: none; the \textit{spread} rule only applies to the liver.}
    \fontsize{8}{9.6}\selectfont
    \setlength{\tabcolsep}{4pt}
    \resizebox{\ifdim\width>\linewidth\linewidth\else\width\fi}{!}{%
    \begin{tabular}{l|ccc|cc}
        \toprule
        \multicolumn{1}{c|}{\multirow{2}{*}[-\dimexpr(\aboverulesep+\cmidrulewidth+\belowrulesep)*1/2+1.3pt\relax]{\normalsize\textbf{Rule}}} & \multicolumn{3}{c|}{\textbf{Lesions}} & \multicolumn{2}{c}{\textbf{Median}} \\
        \cmidrule(lr){2-4}\cmidrule(lr){5-6}
         & Lung & Liver & Kidney & Size & In organ \\
        \midrule
        All lesions & 2{,}557 & 5{,}904 & 5{,}246 & 10.5 & 100 \\
        \midrule
        (i) $o \geq 0.5$ & 94.9 & 88.5 & 69.3 & 9.9 & 100 \\
        \quad + second, $o \geq 0.35$ & 1.1 & 4.8 & -- & 18.1 & 100 \\
        (ii) $o_1 + o_2 \geq 0.5$ & $<$0.1 & 0.5 & -- & 24.2 & 68 \\
        (iii) $o \geq 0.3$\textsuperscript{a} & 3.5 & 0.5 & 9.9 & 13.8 & 40 \\
        (iv) shell, 5\,mm & 0.5 & 1.1 & 18.2 & 22.5 & 10 \\
        (v) Rejected & -- & 1.9 & 2.6 & 21.7 & 0 \\
        \midrule
        \textit{Spread} & -- & 2.6 & -- & 72.0 & 100 \\
        \bottomrule
    \end{tabular}
    }
    \label{tab:cascade-rules}
\end{table}
\begin{table}[t]
    \centering

    \caption{\textbf{Lesion attributes generated by \method.} From the lesion mask and the TotalSegmentator~\cite{wasserthal2023totalsegmentator} regions, with the words of each organ. An organ missing from a row has no word for that attribute.}
    \fontsize{8}{9.6}\selectfont
    \setlength{\tabcolsep}{1pt}
    \resizebox{\ifdim\width>\columnwidth\columnwidth\else\width\fi}{!}{%
    \begin{tabular}{l|l}
        \toprule
        \textbf{Attribute} & \textbf{Definition and words} \\
        \midrule
        \rowcolor{gray!12} \textbf{Organ} & from the source class or the annotated site \\
        ~~Noun & \emph{lung}, \emph{liver}, \emph{kidney}, \emph{pancreas}, \emph{colon} \\
        ~~Adjective & \emph{pulmonary}, \emph{hepatic}, \emph{renal}, \emph{pancreatic}, \emph{colonic} \\
        \rowcolor{gray!12} \textbf{Side} & side of the region holding the lesion \\
        ~~Lung, kidney & \emph{left}, \emph{right}, \emph{both} \\
        \rowcolor{gray!12} \textbf{Region} & TotalSegmentator regions holding the lesion, up to two \\
        ~~Lung & \shortstack[l]{\emph{right upper lobe}, \emph{right middle lobe}, \emph{right lower lobe}, \\ \emph{left upper lobe}, \emph{left lower lobe}} \\
        ~~Liver & \shortstack[l]{\emph{liver segment I} to \emph{liver segment VIII} \\ 7 lobes and sections, e.g. \emph{right hepatic lobe}} \\
        ~~Kidney & \emph{left kidney}, \emph{right kidney} \\
        ~~Pancreas, colon & the whole organ \\
        \rowcolor{gray!12} \textbf{Depth} & center in the outer or inner third; surface within 5\,mm \\
        ~~Lung & \emph{peripheral}, \emph{central}, \emph{subpleural} \\
        ~~Liver & \emph{peripheral}, \emph{central}, \emph{subcapsular} \\
        \rowcolor{gray!12} \textbf{Position} & which side of the middle of its region the center lies on \\
        ~~Lung & \shortstack[l]{\emph{apical}, \emph{upper}, \emph{lower}, \emph{basal} \\ \emph{anterior}, \emph{posterior} \\ \emph{medial}, \emph{lateral}} \\
        ~~Liver & \shortstack[l]{\emph{upper}, \emph{lower} \\ \emph{anterior}, \emph{posterior} \\ \emph{at the hepatic dome} (VII, VIII); \emph{IVa}, \emph{IVb}} \\
        \rowcolor{gray!12} \textbf{Size} & longest bounding-box axis of the lesion, rounded to the mm \\
        ~~All & \shortstack[l]{\emph{measuring 8 mm}, for a lesion alone in its region \\ or whose size differs by $\geq$5\,mm from the others} \\
        ~~Lung & \emph{nodule} ($<$30\,mm), \emph{mass} ($\geq$30\,mm) \\
        \rowcolor{gray!12} \textbf{Number} & lesions the text names \\
        ~~Lung, kidney & \emph{lesion}, \emph{lesions}, \emph{multiple lesions} ($\geq$3) \\
        ~~Liver, pancreas, colon & \emph{lesion}, \emph{lesions} \\
        \bottomrule
    \end{tabular}
    }
    \label{tab:dataset-lesion-attributes}
\end{table}

\subsection{Location-Grounded Prompts}
\label{sec:app-method-seg}
Tab.~\ref{tab:dataset-prompt-types} details the various prompt types generated by \method. 

Each prompt is built so that the annotated lesions matching its words are exactly its target. Position words exist only for the lungs and liver, whose regions are lobes and segments, so the prompts that need a position to single a lesion out (e.g., ``lesion in the anterior part of the right upper lobe'') come from these two organs: 3,162 prompts, 5.2\% of the dataset (Tab.~14). A kidney lesion can be singled out only by its side or its size, and a pancreatic or colonic lesion by its size alone.

\subsection{VQA}
Tab.~\ref{tab:vqa-examples} details the various question-answer pairs generated by \method.

Yes/no questions make up 60\% of the 37{,}167 questions, multiple choices 30\% and open questions 10\% (Tab.~\ref{tab:dataset-questions}). Presence questions alone account for 76\% of the yes/no questions (16{,}986 of 22{,}300), whereas size comparisons are few: 384 yes/no and 394 multiple-choice questions, 2\% of the total, about half of them between two organs (Tab.~\ref{tab:dataset-questions-organ}). The 3{,}410 simple questions (9\%) come from three families only: presence (2{,}096), organ choice (935) and side (379).

The families follow the attributes of each organ (Tab.~\ref{tab:dataset-lesion-attributes} and~\ref{tab:dataset-questions-organ}). Only the lungs and liver, which have lobes or segments and position words, receive relative-position, region-with-a-lesion, region-without-a-lesion and region-of-the-lesion questions, and only the paired organs, the lungs and kidneys, receive side questions. Apart from comparisons between two organs, the pancreas and colon are only asked whether they hold a lesion, which organ does and how many lesions there are, and the pancreas also the size category of its lesion. No organ choice concerns the lungs: an option must be an organ whose lesions are all annotated, and no source dataset annotates the lesions of both the lungs and an abdominal organ. Questions are spread more evenly across organs than prompts: the lungs and liver receive 53\% of the questions, against 81\% of the prompts and 57\% of the lesions, and the kidneys 32\%, against 13\% and 34\% (Tab.~\ref{tab:dataset-lesions}, ~\ref{tab:dataset-prompts-organ} and ~\ref{tab:dataset-questions-organ}).

Yes/no answers are balanced within each family and organ, not only overall: on the test split, the per-question-type prior, which gives each question type the training split's most frequent answer, scores exactly 50.0\% on the presence, size-category and relative-position questions of every organ (Tab.~\ref{tab:vqa-prior}). Only the yes/no size comparisons, 48 test questions, depart from it, within the kidneys (66.7\%) and between two organs (46.4\%). Within each split, family and organ, no answer is right on more than 40\% of the multiple-choice and open questions taken together, size comparisons aside; the cap is 50\% when only three answers occur, as for laterality (left, right, both), and 75\% when only two do, as for the kidney holding the largest lesion.
\section{Details on \dataset}
\label{sec:app-dataset}

\begin{table}[t]
    \centering

    \caption{\textbf{Text prompt types generated by LesionCompass.} With an example of each from LIDC-IDRI. \emph{Whole organ}: prompts naming every lesion of an organ; \emph{Single lesion}, \emph{Multiple lesions}: prompts naming one or several. \emph{Required}: the position singles one lesion out of a region holding several; \emph{optional}: the lesion is the only one of its region.}
    \fontsize{8}{9.6}\selectfont
    \setlength{\tabcolsep}{1pt}
    \resizebox{\ifdim\width>\columnwidth\columnwidth\else\width\fi}{!}{%
    \begin{tabular}{l|l}
        \toprule
        \textbf{Prompt type} & \textbf{Example} \\
        \midrule
        \rowcolor{gray!12} \textbf{Whole organ} &  \\
        ~~Organ (name) & \emph{lesions in the lung} \\
        ~~Organ (adjective) & \emph{pulmonary lesions} \\
        ~~Bilateral & \emph{lesions in both lungs} \\
        \rowcolor{gray!12} \textbf{Single lesion} &  \\
        ~~Region & \emph{lesion in the right upper lobe} \\
        ~~Region + Position (optional) & \emph{lesion in the lateral part of the right upper lobe} \\
        ~~Region + Position (required) & \emph{lesion in the anterior part of the right upper lobe} \\
        ~~Region + Size & \emph{lesion in the right upper lobe measuring 5 mm} \\
        \rowcolor{gray!12} \textbf{Multiple lesions} &  \\
        ~~Region & \emph{lesions in the right upper lobe} \\
        ~~Region + Position & \emph{lesions in the lateral part of the right upper lobe} \\
        ~~Bilateral & \emph{lesions in both upper lobes} \\
        ~~Multiple (stated) & \emph{multiple lesions in the right upper lobe} \\
        \bottomrule
    \end{tabular}
    }
    \label{tab:dataset-prompt-types}
\end{table}

\begin{table}[t]
    \centering

    \caption{\textbf{Example questions of \dataset.} One test question of each family, with its answer. Relative position questions use a depth or position word of Tab.~\ref{tab:dataset-lesion-attributes}. Each model receives the question in its own wording (App.~C.2.1).}
    \fontsize{8}{9.6}\selectfont
    \setlength{\tabcolsep}{3pt}
    \resizebox{\ifdim\width>\linewidth\linewidth\else\width\fi}{!}{%
    \begin{tabular}{p{1.6cm}|p{4.3cm}|l}
        \toprule
        \multicolumn{1}{c|}{\multirow{2}{*}[-\dimexpr(\aboverulesep+\cmidrulewidth+\belowrulesep)*1/2+1.3pt\relax]{\normalsize\textbf{Family}}} & \multicolumn{1}{c|}{\multirow{2}{*}[-\dimexpr(\aboverulesep+\cmidrulewidth+\belowrulesep)*1/2+1.3pt\relax]{\textbf{Example}}} & \multicolumn{1}{c}{\multirow{2}{*}[-\dimexpr(\aboverulesep+\cmidrulewidth+\belowrulesep)*1/2+1.3pt\relax]{\textbf{Answer}}} \\
        
         &  &  \\
        \midrule
        \rowcolor{gray!12} \multicolumn{3}{l}{\textbf{Yes / no (Closed)}} \\
        Presence & Is there a lesion in the liver? & No \\
        Size category & Is the lesion in the left lower lobe small? & No \\
        Relative position & Is the lesion in the liver segment II peripheral? & No \\
        Size compare & Is the colonic lesion bigger than the pancreatic lesion? & Yes \\
        \rowcolor{gray!12} \multicolumn{3}{l}{\textbf{Multiple choice (MCQ)}} \\
        Organ choice & Which organ below shows a lesion? A. kidneys; B. liver; C. colon & C \\
        Count & Count the lesions in the liver. A. 4; B. 3; C. 2; D. 1 & C \\
        Region choice & In which of these segments is there a lesion? A. liver segment VII; B. liver segment I; C. liver segment III & A \\
        Laterality & On which side is the pulmonary lesion? A. the left lung; B. the right lung & B \\
        Absence choice & Select the segment without any lesion. A. liver segment V; B. liver segment IV; C. liver segment VI & B \\
        Size compare & Which of the following is larger? A. the lesion in the left kidney; B. the pancreatic lesion & A \\
        Location & Which segment contains the hepatic lesion? A. liver segment VI; B. liver segment I; C. liver segment III; D. liver segment VII & D \\
        Largest & Which segment contains the largest hepatic lesion? A. liver segment VIII; B. liver segment IV; C. liver segment I; D. liver segment II & B \\
        \rowcolor{gray!12} \multicolumn{3}{l}{\textbf{Open}} \\
        Count & Count the lesions in the liver. & 2 \\
        Laterality & Which side is the pulmonary lesion on? & right \\
        Largest & In which kidney is the largest renal lesion? & left kidney \\
        Location & Which segment contains the hepatic lesion? & liver segment VII \\
        \bottomrule
    \end{tabular}
    }
    \label{tab:vqa-examples}
\end{table}

\subsection{Source Data Processing}
\label{sec:app-dataset-processing}

\noindent\textbf{LIDC-IDRI~\cite{armato2011lidc,armato2015lidcdata}.} Each scan comes with the outlines of up to four readers, matched into nodules. We keep every nodule of at least 3\,mm that one reader or more outlined, 2,557 nodules, 748 of them outlined by a single reader, rather than the 1,338 that at least three readers agree on: we prefer not to miss a lesion, since a lesion absent from the annotations makes the reference answer of the questions on its region wrong (its presence, the count, the side). Each nodule's mask holds the voxels that at least half of the readers who marked it outlined. We keep one scan per patient and split the patients at random: 80\% for training, 10\% each for validation and testing.

\noindent\textbf{AbdomenAtlas 3.0~\cite{bassi2025radgpt}.} The release stores some CT scans twice, under two identifiers and in two orientations: once reoriented, the copies hold the same voxels, or the same within 1\,HU. We found them by comparing the scans of the same shape and voxel size by their mean absolute difference (below 5\,HU, a copy; up to 100\,HU, the same exam if their bones overlap at a Dice of at least 0.9), then by an image search, across splits, for other reconstructions and phases of the same patient: scans with liver and kidney volumes within 15\% of each other, resampled to 4\,mm, aligned by phase correlation and compared by the Pearson correlation of the body (from 0.9 the same exam, from 0.7 probably the same patient, from 0.6 a gray zone). The release holds 423 sets of copies, 153 of them across the official splits: 73 of the 381 test scans with lesions (19\%) had a copy in the training or validation split, and the official out-of-distribution split leaks the same way. We keep the official test split unchanged and remove from training and validation every scan linked to a test scan (139 and 24 scans), then every training scan linked to a validation scan (120), then the extra copies within a split (265). The copies are not always annotated alike: 169 of the 372 pairs checked differ, one copy being more exhaustive (small lesions, wider contours), never naming another organ, and a visual review found no false positive in either; a kept scan therefore takes the union of its copies' lesion masks, test scans included (37 of them gain lesion voxels). We also remove 25 training and validation scans whose lesion masks of two organs overlap, or whose lesion lies outside its organ, and read on the CT's grid the masks of 996 scans whose header flips an axis against their CT. The dataset goes from 9,262 to 8,689 scans: 6,554 for training, 1,209 for validation and the 926 of the official test split. The release has no validation split: ours is a random 15\% of the official training split, drawn before these removals. The 3,407 scans whose lesions receive at least one prompt enter LesionLoc-BodyCT (2,543, 483 and 381; Tab.~\ref{tab:dataset-sizes}).

\subsection{\dataset Statistics}
\label{sec:app-dataset-stats}
\begin{figure*}[t]
  \centering
  \includegraphics[width=\textwidth]{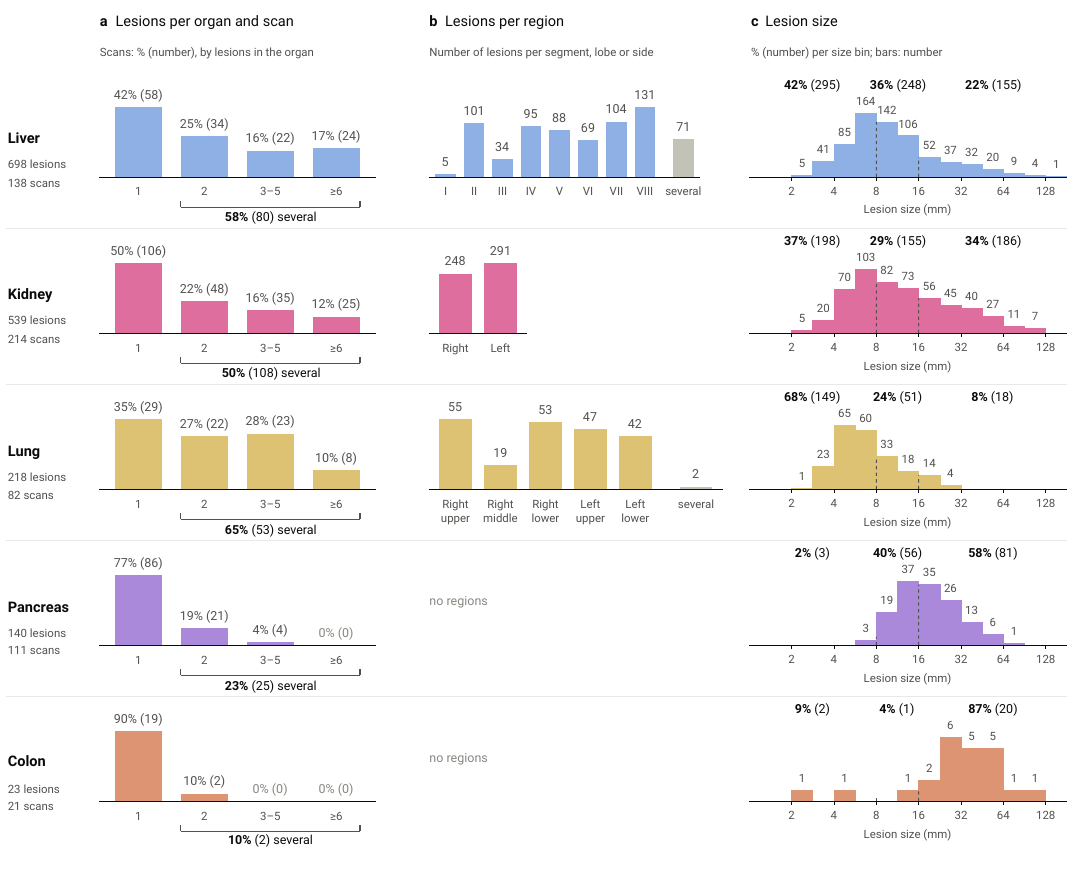}
    \caption{\textbf{Lesions per organ.} Test split; each row gives an organ's test lesions and the scans holding them, and each plot is scaled to its tallest bar. (a) Scans by number of lesions in the organ, \% (number); the bracket gives the share with several. (b) Lesions per region: Couinaud segment, kidney side or lung lobe; \textit{several}: lesions in more than one region. (c) Lesion size (longest bounding-box axis, log scale), bars per half-octave; above, the share of each size bin of the results ($<$8, 8--16, $\geq$16\,mm; dashed lines), \% (number).}
  \label{fig:app-dataset-lesions}
\end{figure*}

\begin{figure}[t]
  \centering
  \includegraphics[width=\columnwidth]{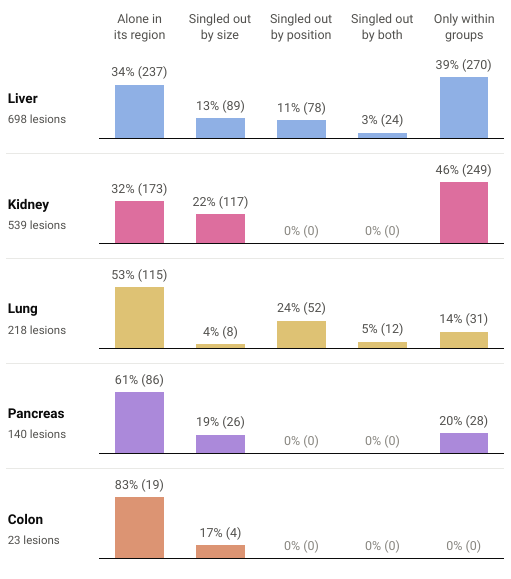}
    \caption{\textbf{Designation of lesions.} How a prompt can designate each test lesion, per organ: alone in its region (for the pancreas and colon, the organ); otherwise singled out by its size, by its position or by both, the terms being tried size first; or only within groups, by prompts naming several lesions. \% (number) of the organ's lesions; each row is scaled to its tallest bar.}
  \label{fig:app-dataset-designation}
\end{figure}

Fig.~\ref{fig:app-dataset-lesions} and~\ref{fig:app-dataset-designation}, as well as Tab.~\ref{tab:dataset-sizes} to~\ref{tab:dataset-questions-organ}, give detailed statistics of \dataset, the dataset built from AbdomenAtlas~3.0 and LIDC-IDRI using \method. More specifically:
\begin{itemize}
    \item Fig.~\ref{fig:app-dataset-lesions} shows, for each organ of the test split, how many lesions a scan holds, where they lie and how large they are.
    \item Tab.~\ref{tab:dataset-sizes} details the number of volumes extracted from each of the original datasets.
    \item Tab.~\ref{tab:dataset-lesions} details the distribution of lesions between organs and across splits.
    \item Fig.~\ref{fig:app-dataset-designation} shows how a prompt can designate each test lesion.
    \item Tab.~\ref{tab:dataset-prompts} details the text prompts per category across splits, while Tab.~\ref{tab:dataset-prompts-organ} gives the distribution by organ.
    \item Tab.~\ref{tab:dataset-questions} details the questions per family across splits, while Tab.~\ref{tab:dataset-questions-organ} gives the distribution by organ.

\end{itemize}
\dataset holds 3.5 lesions per scan on average: 3.0 per LIDC-IDRI scan and 3.6 per AbdomenAtlas~3.0 scan (Tab.~\ref{tab:dataset-sizes}). The liver and kidneys hold most lesions (39\% and 34\%), the lungs 17\%, the pancreas 9\% and the colon 1\% (Tab.~\ref{tab:dataset-lesions}). Prompts follow the regions rather than the lesions (Tab.~\ref{tab:dataset-prompts-organ}): the lungs and liver, which have lobes, segments and position words, hold 57\% of the lesions but 81\% of the prompts, 11.2 and 3.6 per lesion, whereas the kidneys hold 34\% of the lesions and 13\% of the prompts, 1.6 per lesion. The test split holds 11.0\% of the lesions and 10.3\% of the prompts.
\begin{table}[t]
    \centering

    \caption{\textbf{\dataset dataset size.} Scans, lesions, text prompts and VQA questions of \dataset built on AbdomenAtlas~3.0 and LIDC-IDRI, per split. A \emph{lesion} counts when at least one text prompt names it (409 lesions named by none are left out). A \emph{text prompt} is a (scan, text) pair with its own mask, so one text on two scans is two prompts: the 60{,}877 prompts use 2{,}653 distinct texts. Questions: main and simple questions together. \emph{Short split}: for each organ of a val or test scan, one prompt of each category it has (whole organ, single lesion, multiple lesions). Its lesions are those its prompts name; every scan is kept, and the questions have no short split (--).}
    \fontsize{8}{9.6}\selectfont
    \setlength{\tabcolsep}{1pt}
    \resizebox{\ifdim\width>\columnwidth\columnwidth\else\width\fi}{!}{%
    \begin{tabular}{l|ccc|c|cc}
        \toprule
        \multicolumn{1}{c|}{\multirow{2}{*}[-\dimexpr(\aboverulesep+\cmidrulewidth+\belowrulesep)*1/2+1.3pt\relax]{\normalsize\textbf{Count}}} & \multicolumn{3}{c|}{\textbf{Split}} & \multicolumn{1}{c|}{} & \multicolumn{2}{c}{\textbf{Short split}} \\
        \cmidrule(lr){2-4} \cmidrule(lr){6-7}
         & train & val & test & Total & val & test \\
        \midrule
        CT scans & 3{,}229 & 565 & 463 & 4{,}257 & 565 & 463 \\
        ~~AbdomenAtlas~3.0~\cite{bassi2025radgpt} & 2{,}543 & 483 & 381 & 3{,}407 & 483 & 381 \\
        ~~LIDC-IDRI~\cite{armato2011lidc,armato2015lidcdata} & 686 & 82 & 82 & 850 & 82 & 82 \\
        Lesions & 11{,}390 & 1{,}729 & 1{,}618 & 14{,}737 & 1{,}728 & 1{,}615 \\
        Text prompts & 47{,}727 & 6{,}891 & 6{,}259 & 60{,}877 & 1{,}567 & 1{,}284 \\
        VQA questions & 28{,}289 & 4{,}800 & 4{,}078 & 37{,}167 & -- & -- \\
        \bottomrule
    \end{tabular}
    }
    \label{tab:dataset-sizes}
\end{table}

\begin{table}[t]
    \centering

    \caption{\textbf{Lesions per organ in \dataset.} Lesions named by at least one text prompt, per split and organ. Source of each organ's lesions: lung: LIDC-IDRI; liver, kidney, pancreas, colon: AbdomenAtlas~3.0. \emph{Short split}: for each organ of a val or test scan, one prompt of each category it has (whole organ, single lesion, multiple lesions). Its lesions are those its prompts name.}
    \fontsize{8}{9.6}\selectfont
    \setlength{\tabcolsep}{1pt}
    \resizebox{\ifdim\width>\columnwidth\columnwidth\else\width\fi}{!}{%
    \begin{tabular}{l|ccc|c|cc}
        \toprule
        \multicolumn{1}{c|}{\multirow{2}{*}[-\dimexpr(\aboverulesep+\cmidrulewidth+\belowrulesep)*1/2+1.3pt\relax]{\normalsize\textbf{Lesions}}} & \multicolumn{3}{c|}{\textbf{Split}} & \multicolumn{1}{c|}{} & \multicolumn{2}{c}{\textbf{Short split}} \\
        \cmidrule(lr){2-4} \cmidrule(lr){6-7}
         & train & val & test & Total & val & test \\
        \midrule
        Lung & 2{,}100 & 239 & 218 & 2{,}557 & 239 & 218 \\
        Liver & 4{,}464 & 629 & 698 & 5{,}791 & 628 & 695 \\
        Kidney & 3{,}726 & 685 & 539 & 4{,}950 & 685 & 539 \\
        Pancreas & 956 & 158 & 140 & 1{,}254 & 158 & 140 \\
        Colon & 144 & 18 & 23 & 185 & 18 & 23 \\
        \midrule
        Total & 11{,}390 & 1{,}729 & 1{,}618 & 14{,}737 & 1{,}728 & 1{,}615 \\
        \bottomrule
    \end{tabular}
    }
    \label{tab:dataset-lesions}
\end{table}

\begin{table}[t]
    \centering

    \caption{\textbf{Text prompts per category in \dataset.} (Scan, text) pairs per split. \emph{Whole organ}: prompts naming every lesion of an organ; \emph{Single lesion}, \emph{Multiple lesions}: prompts naming one or several. \emph{Required}: the position singles one lesion out of a region holding several; \emph{optional}: the lesion is the only one of its region. \emph{Short split}: for each organ of a val or test scan, one prompt of each category it has (whole organ, single lesion, multiple lesions).}
    \fontsize{8}{9.6}\selectfont
    \setlength{\tabcolsep}{1pt}
    \resizebox{\ifdim\width>\columnwidth\columnwidth\else\width\fi}{!}{%
    \begin{tabular}{l|ccc|c|cc}
        \toprule
        \multicolumn{1}{c|}{\multirow{2}{*}[-\dimexpr(\aboverulesep+\cmidrulewidth+\belowrulesep)*1/2+1.3pt\relax]{\normalsize\textbf{Prompts}}} & \multicolumn{3}{c|}{\textbf{Split}} & \multicolumn{1}{c|}{} & \multicolumn{2}{c}{\textbf{Short split}} \\
        \cmidrule(lr){2-4} \cmidrule(lr){6-7}
         & train & val & test & Total & val & test \\
        \midrule
        \rowcolor{gray!12} \textbf{Whole organ} & 8{,}922 & 1{,}391 & 1{,}211 & 11{,}524 & 685 & 562 \\
        ~~Organ (name) & 3{,}271 & 492 & 428 & 4{,}191 & 195 & 164 \\
        ~~Organ (adjective) & 4{,}542 & 764 & 639 & 5{,}945 & 382 & 300 \\
        ~~Bilateral & 1{,}109 & 135 & 144 & 1{,}388 & 108 & 98 \\
        \rowcolor{gray!12} \textbf{Single lesion} & 29{,}371 & 4{,}196 & 3{,}911 & 37{,}478 & 652 & 529 \\
        ~~Region & 10{,}287 & 1{,}546 & 1{,}396 & 13{,}229 & 196 & 155 \\
        ~~Region + Position (optional) & 9{,}042 & 1{,}152 & 1{,}191 & 11{,}385 & 70 & 57 \\
        ~~Region + Position (required) & 2{,}578 & 305 & 279 & 3{,}162 & 51 & 42 \\
        ~~Region + Size & 7{,}464 & 1{,}193 & 1{,}045 & 9{,}702 & 335 & 275 \\
        \rowcolor{gray!12} \textbf{Multiple lesions} & 9{,}434 & 1{,}304 & 1{,}137 & 11{,}875 & 230 & 193 \\
        ~~Region & 6{,}079 & 862 & 747 & 7{,}688 & 110 & 92 \\
        ~~Region + Position & 2{,}095 & 279 & 241 & 2{,}615 & 46 & 40 \\
        ~~Bilateral & 547 & 51 & 55 & 653 & 12 & 12 \\
        ~~Multiple (stated) & 713 & 112 & 94 & 919 & 62 & 49 \\
        \midrule
        Total & 47{,}727 & 6{,}891 & 6{,}259 & 60{,}877 & 1{,}567 & 1{,}284 \\
        \bottomrule
    \end{tabular}
    }
    \label{tab:dataset-prompts}
\end{table}

\begin{table}[t]
    \centering

    \caption{\textbf{Text prompts per category and organ in \dataset.} (Scan, text) pairs per organ, the three splits together. \emph{Whole organ}: prompts naming every lesion of an organ; \emph{Single lesion}, \emph{Multiple lesions}: prompts naming one or several. \emph{Required}: the position singles one lesion out of a region holding several; \emph{optional}: the lesion is the only one of its region. --: no prompt of this category for the organ.}
    \fontsize{8}{9.6}\selectfont
    \setlength{\tabcolsep}{1pt}
    \resizebox{\ifdim\width>\columnwidth\columnwidth\else\width\fi}{!}{%
    \begin{tabular}{l|ccccc|c}
        \toprule
        \multicolumn{1}{c|}{\multirow{2}{*}[-\dimexpr(\aboverulesep+\cmidrulewidth+\belowrulesep)*1/2+1.3pt\relax]{\normalsize\textbf{Prompts}}} & \multicolumn{5}{c|}{\textbf{Organ}} & \multicolumn{1}{c}{} \\
        \cmidrule(lr){2-6}
         & Lung & Liver & Kidney & Pancreas & Colon & Total \\
        \midrule
        \rowcolor{gray!12} \textbf{Whole organ} & 4{,}057 & 2{,}714 & 2{,}381 & 2{,}014 & 358 & 11{,}524 \\
        ~~Organ (name) & 1{,}648 & 1{,}357 & -- & 1{,}007 & 179 & 4{,}191 \\
        ~~Organ (adjective) & 1{,}648 & 1{,}357 & 1{,}754 & 1{,}007 & 179 & 5{,}945 \\
        ~~Bilateral & 761 & -- & 627 & -- & -- & 1{,}388 \\
        \rowcolor{gray!12} \textbf{Single lesion} & 18{,}458 & 13{,}839 & 3{,}912 & 1{,}084 & 185 & 37{,}478 \\
        ~~Region & 5{,}996 & 5{,}817 & 1{,}416 & -- & -- & 13{,}229 \\
        ~~Region + Position (optional) & 7{,}402 & 3{,}983 & -- & -- & -- & 11{,}385 \\
        ~~Region + Position (required) & 2{,}144 & 1{,}018 & -- & -- & -- & 3{,}162 \\
        ~~Region + Size & 2{,}916 & 3{,}021 & 2{,}496 & 1{,}084 & 185 & 9{,}702 \\
        \rowcolor{gray!12} \textbf{Multiple lesions} & 6{,}036 & 4{,}302 & 1{,}537 & -- & -- & 11{,}875 \\
        ~~Region & 3{,}180 & 3{,}503 & 1{,}005 & -- & -- & 7{,}688 \\
        ~~Region + Position & 1{,}816 & 799 & -- & -- & -- & 2{,}615 \\
        ~~Bilateral & 653 & -- & -- & -- & -- & 653 \\
        ~~Multiple (stated) & 387 & -- & 532 & -- & -- & 919 \\
        \midrule
        Total & 28{,}551 & 20{,}855 & 7{,}830 & 3{,}098 & 543 & 60{,}877 \\
        \bottomrule
    \end{tabular}
    }
    \label{tab:dataset-prompts-organ}
\end{table}

\begin{table}[t]
    \centering

    \caption{\textbf{VQA questions per family in \dataset.} Questions per split, by format and family. \emph{Simple}: the simple tier, sanity-check questions about a large lesion alone in its scan; the other columns include them. --: none.}
    \fontsize{8}{9.6}\selectfont
    \setlength{\tabcolsep}{1pt}
    \resizebox{\ifdim\width>\columnwidth\columnwidth\else\width\fi}{!}{%
    \begin{tabular}{l|ccc|cc}
        \toprule
        \multicolumn{1}{c|}{\multirow{2}{*}[-\dimexpr(\aboverulesep+\cmidrulewidth+\belowrulesep)*1/2+1.3pt\relax]{\normalsize\textbf{Questions}}} & \multicolumn{3}{c|}{\textbf{Split}} & \multicolumn{2}{c}{} \\
        \cmidrule(lr){2-4}
         & train & val & test & Total & Simple \\
        \midrule
        \rowcolor{gray!12} \textbf{Yes / no} & 17{,}030 & 2{,}850 & 2{,}420 & 22{,}300 & 2{,}096 \\
        ~~Presence & 12{,}962 & 2{,}150 & 1{,}874 & 16{,}986 & 2{,}096 \\
        ~~Size category & 2{,}094 & 398 & 318 & 2{,}810 & -- \\
        ~~Relative position & 1{,}684 & 256 & 180 & 2{,}120 & -- \\
        ~~Size compare & 290 & 46 & 48 & 384 & -- \\
        \rowcolor{gray!12} \textbf{Multiple choice} & 8{,}410 & 1{,}451 & 1{,}225 & 11{,}086 & 1{,}314 \\
        ~~Organ choice & 3{,}056 & 538 & 428 & 4{,}022 & 935 \\
        ~~Count & 1{,}363 & 251 & 235 & 1{,}849 & -- \\
        ~~Region choice & 1{,}373 & 216 & 173 & 1{,}762 & -- \\
        ~~Laterality & 1{,}191 & 230 & 195 & 1{,}616 & 379 \\
        ~~Absence choice & 756 & 106 & 104 & 966 & -- \\
        ~~Size compare & 297 & 50 & 47 & 394 & -- \\
        ~~Location & 251 & 45 & 25 & 321 & -- \\
        ~~Largest & 123 & 15 & 18 & 156 & -- \\
        \rowcolor{gray!12} \textbf{Open} & 2{,}849 & 499 & 433 & 3{,}781 & -- \\
        ~~Count & 1{,}383 & 254 & 207 & 1{,}844 & -- \\
        ~~Laterality & 902 & 160 & 139 & 1{,}201 & -- \\
        ~~Largest & 311 & 47 & 55 & 413 & -- \\
        ~~Location & 253 & 38 & 32 & 323 & -- \\
        \midrule
        Total & 28{,}289 & 4{,}800 & 4{,}078 & 37{,}167 & 3{,}410 \\
        \bottomrule
    \end{tabular}
    }
    \label{tab:dataset-questions}
\end{table}

\begin{table}[t]
    \centering

    \caption{\textbf{VQA questions per family and organ in \dataset.} Questions per organ, by format and family, the three splits together: the organ a question is about. \emph{Across}: a comparison between two organs. --: none.}
    \fontsize{8}{9.6}\selectfont
    \setlength{\tabcolsep}{1pt}
    \resizebox{\ifdim\width>\columnwidth\columnwidth\else\width\fi}{!}{%
    \begin{tabular}{l|cccccc|c}
        \toprule
        \multicolumn{1}{c|}{\multirow{2}{*}[-\dimexpr(\aboverulesep+\cmidrulewidth+\belowrulesep)*1/2+1.3pt\relax]{\normalsize\textbf{Questions}}} & \multicolumn{6}{c|}{\textbf{Organ}} & \multicolumn{1}{c}{} \\
        \cmidrule(lr){2-7}
         & Lung & Liver & Kidney & Pancreas & Colon & Across & Total \\
        \midrule
        \rowcolor{gray!12} \textbf{Yes / no} & 4{,}886 & 7{,}237 & 6{,}495 & 2{,}933 & 548 & 201 & 22{,}300 \\
        ~~Presence & 3{,}376 & 5{,}072 & 5{,}387 & 2{,}603 & 548 & -- & 16{,}986 \\
        ~~Size category & 518 & 894 & 1{,}068 & 330 & -- & -- & 2{,}810 \\
        ~~Relative position & 938 & 1{,}182 & -- & -- & -- & -- & 2{,}120 \\
        ~~Size compare & 54 & 89 & 40 & -- & -- & 201 & 384 \\
        \rowcolor{gray!12} \textbf{Multiple choice} & 2{,}411 & 3{,}426 & 3{,}524 & 1{,}274 & 248 & 203 & 11{,}086 \\
        ~~Organ choice & -- & 1{,}104 & 1{,}500 & 1{,}178 & 240 & -- & 4{,}022 \\
        ~~Count & 517 & 373 & 855 & 96 & 8 & -- & 1{,}849 \\
        ~~Region choice & 697 & 1{,}065 & -- & -- & -- & -- & 1{,}762 \\
        ~~Laterality & 489 & -- & 1{,}127 & -- & -- & -- & 1{,}616 \\
        ~~Absence choice & 433 & 533 & -- & -- & -- & -- & 966 \\
        ~~Size compare & 64 & 85 & 42 & -- & -- & 203 & 394 \\
        ~~Location & 126 & 195 & -- & -- & -- & -- & 321 \\
        ~~Largest & 85 & 71 & -- & -- & -- & -- & 156 \\
        \rowcolor{gray!12} \textbf{Open} & 1{,}118 & 651 & 1{,}882 & 118 & 12 & -- & 3{,}781 \\
        ~~Count & 491 & 386 & 837 & 118 & 12 & -- & 1{,}844 \\
        ~~Laterality & 415 & -- & 786 & -- & -- & -- & 1{,}201 \\
        ~~Largest & 80 & 74 & 259 & -- & -- & -- & 413 \\
        ~~Location & 132 & 191 & -- & -- & -- & -- & 323 \\
        \midrule
        Total & 8{,}415 & 11{,}314 & 11{,}901 & 4{,}325 & 808 & 404 & 37{,}167 \\
        \bottomrule
    \end{tabular}
    }
    \label{tab:dataset-questions-organ}
\end{table}

Several lesions in one organ are common where location matters (Fig.~\ref{fig:app-dataset-lesions}a): 65\% of the test scans with a lung lesion hold several, 58\% for the liver and 50\% for the kidneys, against 23\% for the pancreas and 10\% for the colon, and 17\% of the livers with a lesion hold six or more. Liver lesions lie mostly in the right lobe, with 392 of 698 in segments V to VIII, and 71 (10\%) lie in more than one segment (Fig.~\ref{fig:app-dataset-lesions}b). Small lesions are not mainly lung nodules: 68\% of the nodules measure under 8\,mm, but the liver and kidneys provide 76\% of the 647 test lesions under 8\,mm (Fig.~\ref{fig:app-dataset-lesions}c), while most pancreatic and colon lesions measure 16\,mm or more (58\% and 87\%).

Only 39\% of the test lesions are alone in their region (Fig.~\ref{fig:app-dataset-designation}). Among the other 988, size singles out 244, position 130 and both together 36, while 578, more than a third of all test lesions, can be named only within groups, like nodule~4 of Fig.~\ref{fig:app-example-lung}. The organs differ: in the lungs, position singles out 64 of the 103 nodules not alone in their lobe, alone or with size, against 8 for size alone; the kidneys have no position words, and 249 of their 366 lesions not alone on their side (68\%) can be named only within groups, against 270 of 461 in the liver (59\%).

\subsection{Example Volumes from \dataset}
\label{sec:app-dataset-examples}
Fig.~\ref{fig:app-example-lung} to~\ref{fig:app-example-colon} show one test volume per organ, with the attributes of its lesions, prompts covering every prompt type found in it and questions of each family asked on it: the lung (Fig.~\ref{fig:app-example-lung}), the liver (Fig.~\ref{fig:app-example-liver}), the kidney (Fig.~\ref{fig:app-example-kidney}), the pancreas (Fig.~\ref{fig:app-example-pancreas}) and the colon (Fig.~\ref{fig:app-example-colon}).
\newcommand{\appexample}[2]{%
  \IfFileExists{#1}%
    {\includegraphics[width=\textwidth,height=#2,keepaspectratio]{#1}}%
    {\fbox{\parbox[c][#2][c]{\dimexpr\textwidth-2\fboxsep-2\fboxrule\relax}{\centering\textcolor{gray}{Placeholder: \detokenize{#1}}}}}}

\begin{figure*}[p]
  \centering
  \appexample{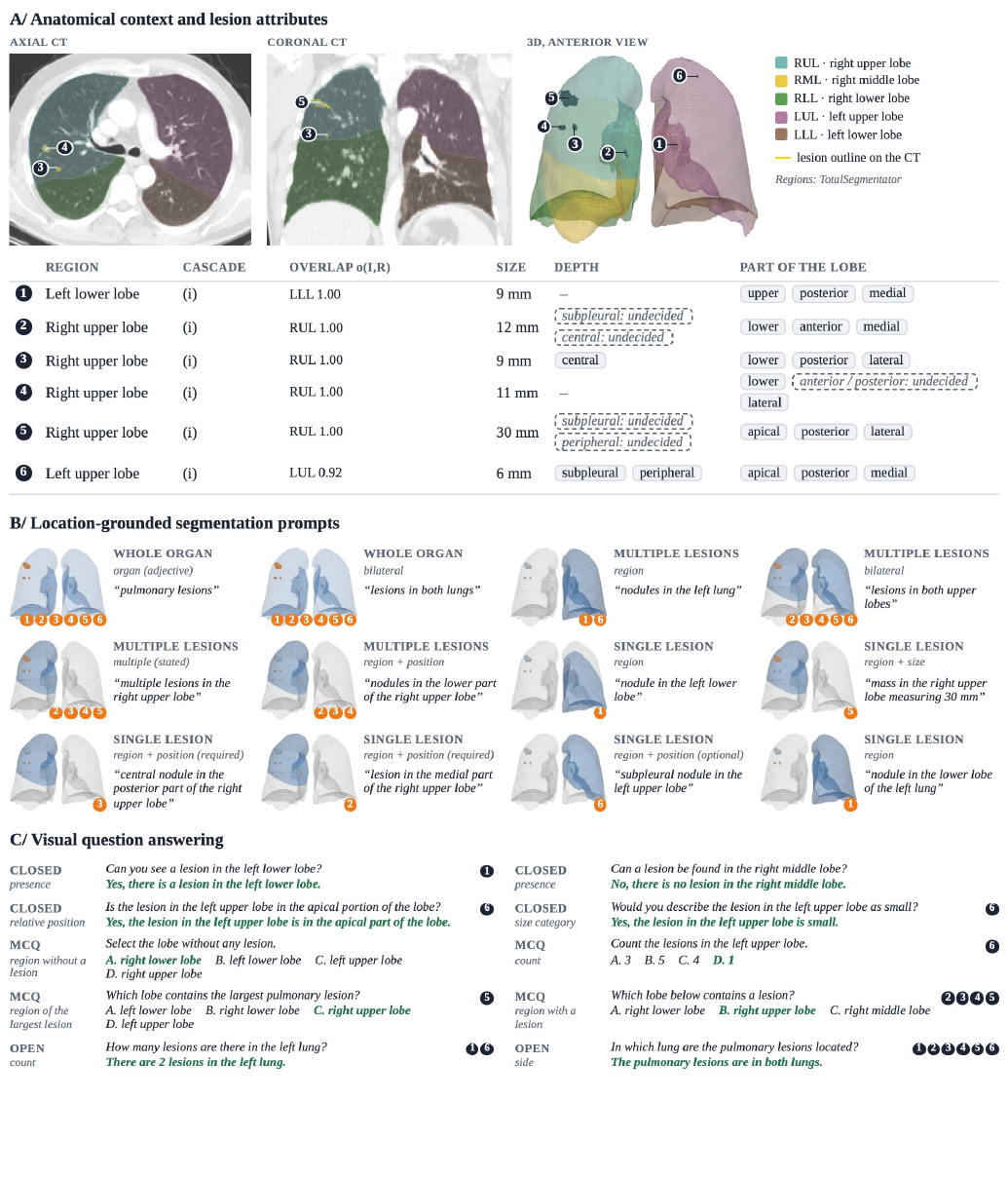}{0.82\textheight}
  \caption{\textbf{Example from \dataset: lung.}  A test scan with six lesions. A/ Axial and coronal CT slices with the five TotalSegmentator~\cite{wasserthal2023totalsegmentator} lobes colored and the lesions outlined in yellow, and an anterior 3D view of the lobes. For each lesion, the table gives its assigned lobe, the rule (i)--(v) of the decision cascade that placed it, its overlap $o(I,R)$ with each lobe it touches, its size (the longest side of its bounding box) and its pwosition words; dashed words fall within a margin, where no word is assigned. B/ Prompts covering every prompt type found in the scan (Tab.~\ref{tab:dataset-prompt-types}), with their category and type: the named place is in blue, the designated lesions in orange, the others in gray. C/ Questions of each family and format found in the scan, with their answer in green and the lesions they rest on.}
  \label{fig:app-example-lung}
\end{figure*}

\begin{figure*}[p]
  \centering
  \appexample{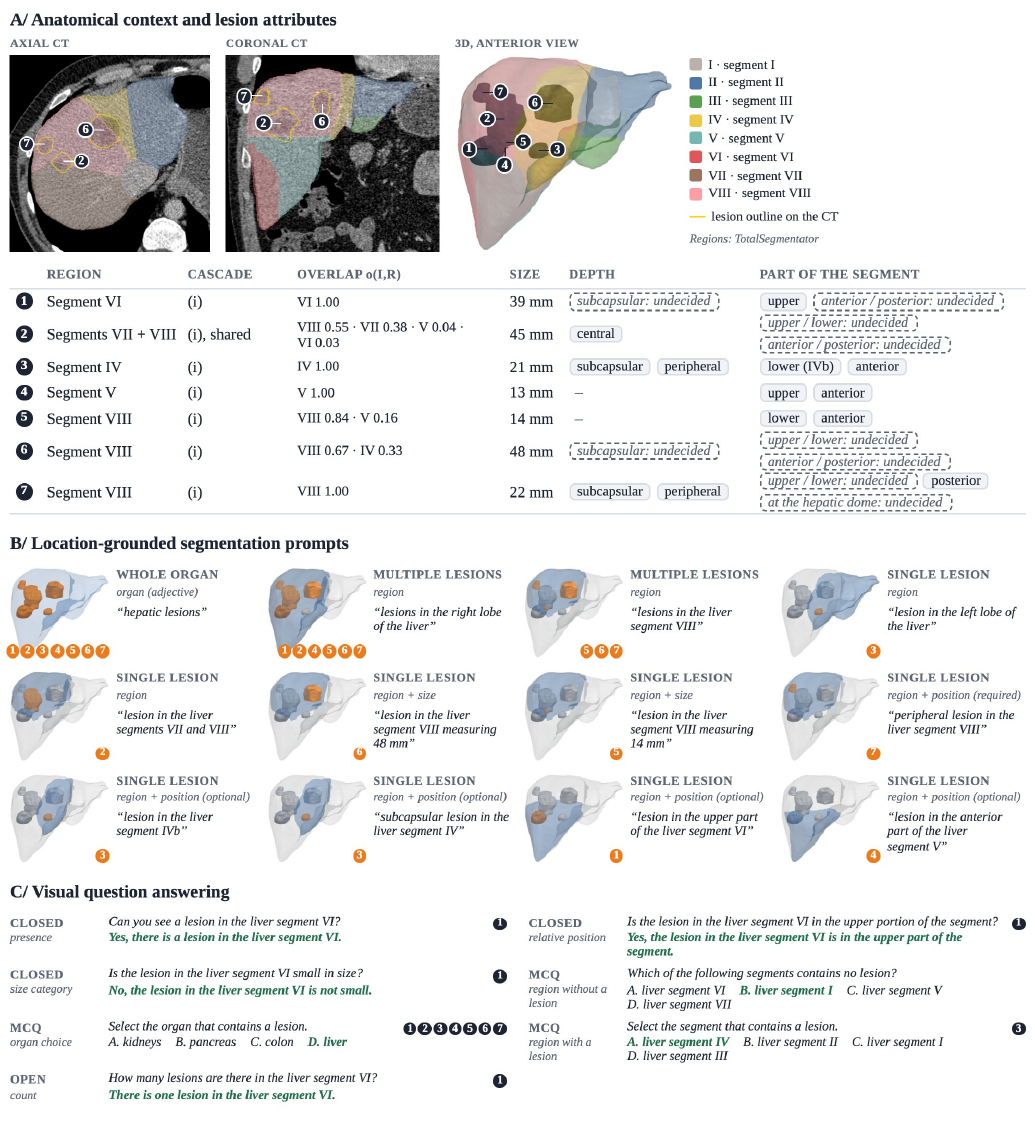}{0.82\textheight}
  \caption{\textbf{Example from \dataset: liver.} A test scan with seven lesions; layout as in Fig.~\ref{fig:app-example-lung}, with the eight Couinaud segments of TotalSegmentator~\cite{wasserthal2023totalsegmentator}.}
  \label{fig:app-example-liver}
\end{figure*}

\begin{figure*}[t]
  \centering
  \appexample{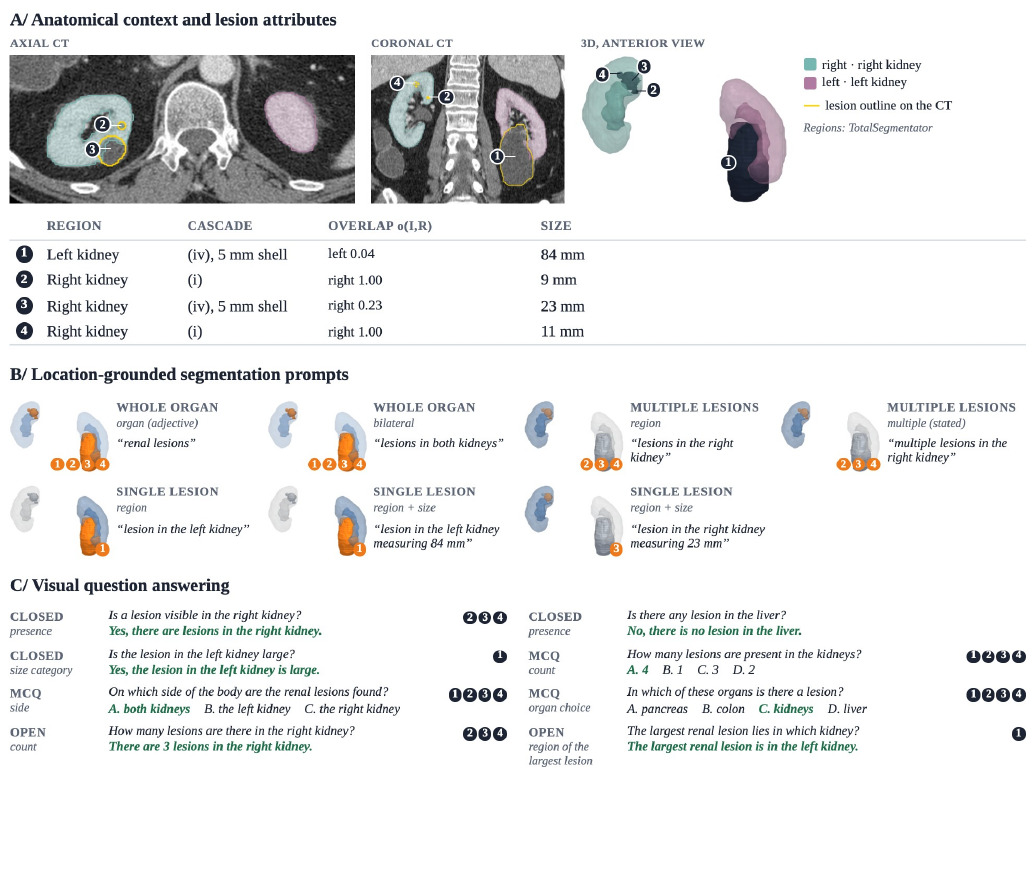}{0.864\textwidth}
  \caption{\textbf{Example from \dataset: kidney.} A test scan with four lesions in both kidneys; layout as in Fig.~\ref{fig:app-example-lung}, with the two kidneys of TotalSegmentator~\cite{wasserthal2023totalsegmentator}. The kidney has no position words.}
  \label{fig:app-example-kidney}
\end{figure*}

\begin{figure*}[t]
  \centering
  \appexample{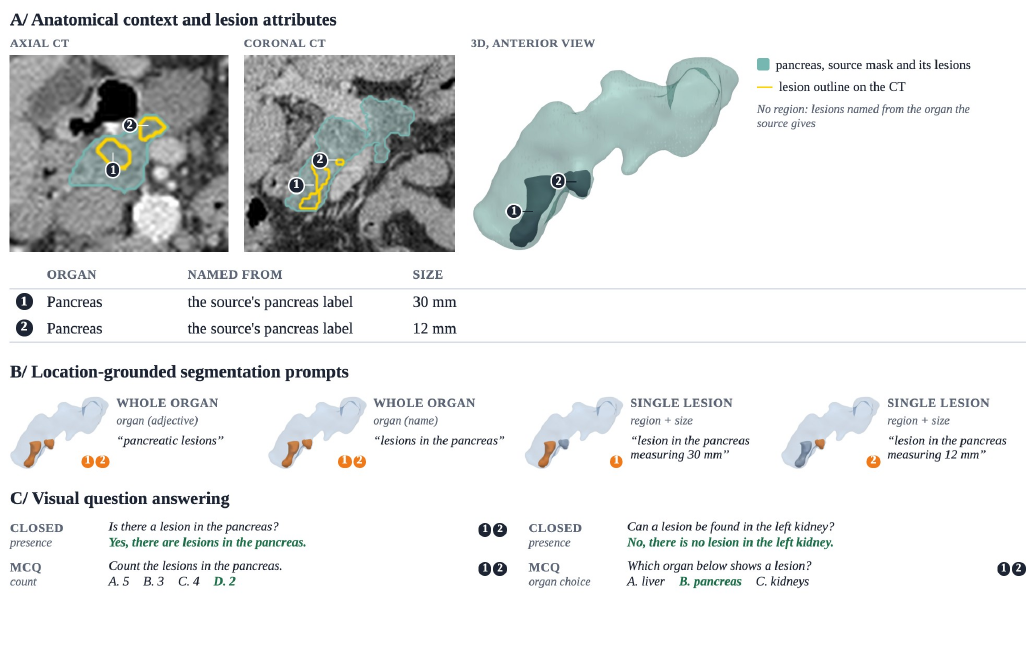}{0.642\textwidth}
  \caption{\textbf{Example from \dataset: pancreas.} A test scan with two pancreatic lesions; layout as in Fig.~\ref{fig:app-example-lung}. TotalSegmentator~\cite{wasserthal2023totalsegmentator} does not divide the pancreas into regions: pancreatic lesions are named after the organ that the source annotation gives.}
  \label{fig:app-example-pancreas}
\end{figure*}

\begin{figure*}[t]
  \centering
  \appexample{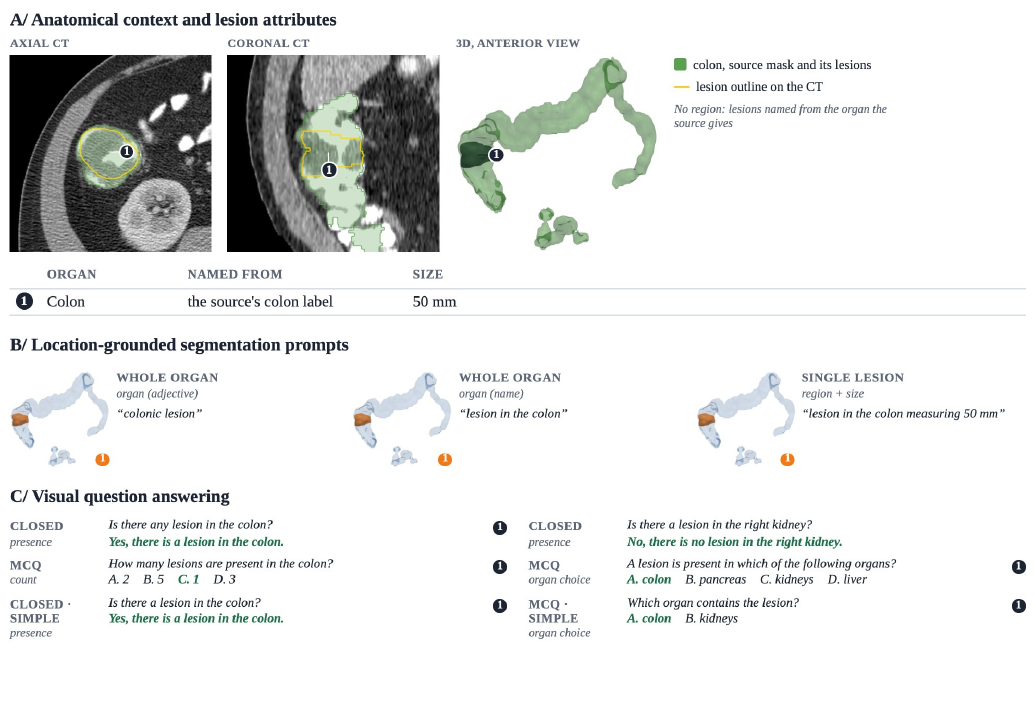}{0.681\textwidth}
  \caption{\textbf{Example from \dataset: colon.} A test scan with a single colonic lesion (50\,mm); layout as in Fig.~\ref{fig:app-example-lung}. As for the pancreas, the lesion is named after the organ that the source annotation gives, and the figure shows the source's colon mask joined with its lesion. With one lesion, the prompts naming the colon belong to the whole-organ category, while the size prompt belongs to the single-lesion category, as in the evaluation. As the scan holds a single large lesion in an organ entirely present in the scan, it also has simple questions (Sec.~3.3), marked \emph{simple}.}
  \label{fig:app-example-colon}
\end{figure*}

\section{Detailed Results}
\subsection{Text-Prompted Segmentation}
\label{sec:app-seg}
\subsubsection{Setup}
\label{sec:app-seg-setup}
In the text-prompted segmentation task, the input is a 3D volume $X$ and a free-text prompt $t$. Models are asked to output a binary mask $\hat M_t$ on the voxel grid of $X$.
A prompt designates a \emph{target} $\mathcal{T}_t$, which is a non-empty set of lesions $\ell$ of the volume $X$. The reference mask $M_t$ the models must predict is their union $M_t=\bigcup\limits_{\ell\in\mathcal T_t}\ell$.
\subsubsection{Metrics}
\label{sec:app-seg-metrics}
\noindent\textbf{Per prompt.}
The model's prediction $\hat M_t$ is split into connected components $\mathcal C_t$ to separate instances. We define a coverage parameter $\tau=0.2$, the minimum coverage required for matches between lesions and predictions. A lesion $\ell\in\mathcal T_t$ is considered \emph{found} if $|\ell\cap\hat M_t|\ge\tau|\ell|$; otherwise it is a false negative. A predicted component $c\in\mathcal C_t$ is considered \emph{correct} if $|c\cap M_t|\ge\tau|c|$; otherwise it is a false positive.

With $\mathcal F_t\subseteq\mathcal T_t$ the lesions found and $\mathcal K_t\subseteq\mathcal C_t$ the correct components, a prompt scores
\begin{equation}
\mathrm{Dice}_t=\frac{2\,|\hat M_t\cap M_t|}{|\hat M_t|+|M_t|}, \quad F_{1,t}=\frac{2R_tP_t}{R_t+P_t},
\end{equation}
\begin{equation}
\text{with }R_t=\frac{|\mathcal F_t|}{|\mathcal T_t|},\quad
P_t=\frac{|\mathcal K_t|}{|\mathcal C_t|}.
\end{equation}
In the event of empty predictions, $F_{1,t}=R_t=P_t=0$.
Note that Dice is the voxel overlap of the whole prediction, so large lesions dominate it; $F_1$ simply counts lesions and components, so a missed small lesion or a spurious small component weighs just as much as a large one. 

\noindent\textbf{Aggregation.}
For each target $\mathcal T$, scores are averaged over the prompts to which it is associated, so that a target named many ways counts once.
The score of a prompt category in an organ is the mean over its targets' averaged scores; pooled over organs, each organ is weighted by its number of targets.
To compute scores across \emph{all lesion prompts}, prompt category scores are averaged for each organ, each counting once, so that a category with many targets does not dominate.

\noindent\textbf{By lesion size.}
We also study the impact of the object size on the models' capabilities to detect and segment lesions. We score each lesion in its own size bin, whichever prompt targets it, based on its size: $<8$, $8-16$, or $\geq16$~mm. For a prompt and a bin, $R_t$ is the share of the bin's lesions found, $P_t$ the share of the components attributed to the bin that are correct, and $F_{1,t}$ their harmonic mean.
A component is attributed to the lesions it overlaps, split in proportion to the overlap, so that an oversized prediction of a small lesion counts against the small bin whatever size it grew to; a component overlapping no lesion is attributed to its own size bin.
The Dice of a bin is the mean Dice of its lesions, a missed lesion counting $0$; the Dice of all sizes is the same mean over all lesions, and equals $\mathrm{Dice}_t$ only under one-lesion prompts.

\noindent{\textbf{Grounding benefit.} For a grounded prompt $t$ on an organ of $X$, let $\hat M_w$ be the model's prediction for the whole-organ prompt of that organ in $X$. With $S$ the Dice or $F_1$, the grounding benefit of $t$ scores both predictions against the grounded target:
\begin{equation}
\Delta S_t=S(\hat M_t,M_t)-S(\hat M_w,M_t).
\end{equation}
It is aggregated as the scores. A model that ignores the location, and whose prediction the extra words leave unchanged, has $\Delta S_t=0$.

\subsubsection{Models}
\label{sec:app-seg-models}
\noindent\textbf{VoxTell}~\cite{rokuss2025voxtell} is a 3D vision-language model trained on over 62K CT, MR and PET volumes and more than 1K anatomical and pathological classes; it embeds the prompt with Qwen3-Embedding-4B~\cite{zhang2025qwen3embedding} and fuses it with the image features at several decoder stages.

\noindent\textbf{SAT-Pro}~\cite{zhao2025sat} is prompted with medical terminologies, embedded by a text encoder pretrained with anatomical knowledge, and trained on the training splits of 72 datasets (22K scans in total, 497 classes).

\noindent\textbf{SegVol}~\cite{du2024segvol} was pretrained on about 90K unlabeled and trained on 6K labeled CT volumes (over 200 categories); it takes text, box or point prompts, of which we use the text only, and it infers a coarse mask on a zoomed-out view, then refines it on zoomed-in windows.

\noindent\textbf{BiomedParse~v2} ~ \cite{zhao2025biomedparse,zhao2025boltzformer,biomedparsev2026} is a 2D model built on the BoltzFormer architecture for small objects; it processes a CT slice by slice, with the neighboring slices as color channels (2.5D), and its released checkpoint is fine-tuned on the data of the CVPR 2025 text-guided 3D segmentation challenge~\cite{ma2026medsegfm}.

\noindent\textbf{Text3DSAM}~\cite{xin2025text3dsam} (59M parameters) is a SAM-inspired 3D model, built for the same challenge. It was trained on stacks of labeled slices rather than whole scans, so it is used here outside its training setting.

\noindent\textbf{MedSAM3}~\cite{liu2025medsam3} adapts SAM~3~\cite{carion2026sam3}, which segments the instances of a concept named in text, to medical images with LoRA adapters~\cite{hu2022lora} (released v1 weights; 658K images, 330 medical concepts); it is 2D, and we stack its slice masks.

\noindent\textbf{nnInteractive Agent}~\cite{isensee2026nninteractiveagent} makes nnInteractive~\cite{isensee2025nninteractive} usable by a general-purpose LLM agent. nnInteractive is a 3D model, trained on over 120 datasets, that segments an object from points, scribbles, boxes, or lassos. Given the volume and a prompt, the agent looks at rendered views of the scan, prompts nnInteractive on relevant objects, mostly with scribbles and occasionally with boxes or points for compact or tiny ones, inspects the 3D results, and corrects them when necessary. We run it with the original authors' MCP tool and skill, through Claude Code with Claude Opus~5.5~\cite{anthropic2026opus55} at medium reasoning effort, as in their benchmark.
At about three minutes and one dollar per text prompt, we run it once per text prompt, on the short split of the dataset only.

\noindent\textbf{nnU-Net}~\cite{isensee2021nnu,isensee2024nnu} is a supervised segmenter, not prompted. It is trained from scratch with the ResEnc-L plans (3D full resolution, automatic target spacing of $2.5{\times}0.785{\times}0.785$\,mm, patches of $80{\times}224{\times}288$ voxels, batch size 2) on five lesion classes (lung, liver, kidney, pancreas and colon), each the union of the lesion prompts of its organ; an organ that a source dataset does not annotate is background in that dataset's scans. Being trained on our training split, it is not evaluated zero-shot and appears only among the supervised models (App.~\ref{sec:app-seg-ft}), with its training schedule in App.~\ref{sec:app-seg-ft-setup}. Every prompt receives the prediction of its organ's class, so its grounded and grounded (whole-organ pred.) scores coincide and its grounding benefit is zero by construction.

\noindent\textbf{Data contamination.} As for the VLMs (App.~\ref{sec:app-vqa-models}), a segmenter may have seen our scans, with their lesion masks, in training. SAT-Pro and SegVol are trained on every source collection of AbdomenAtlas~3.0 but FLARE'23 (they use FLARE'22) and the RSNA trauma challenge, LiTS through the MSD liver task, which reuses its scans; VoxTell and nnInteractive, the agent's segmenter, on the same collections, with CHAOS in MR only. All four thus see the tumor masks of KiTS'23 and of the MSD liver, hepatic-vessel, pancreas and colon tasks. SAT-Pro and SegVol see LIDC-IDRI only through LUNA16, with lung masks but no nodule masks (75 of our 82 LIDC-IDRI test scans belong to it), whereas VoxTell and nnInteractive list 1{,}010 LIDC-IDRI scans with their nodule masks, as many as the collection has patients. nnInteractive's training data also hold the 5{,}195 AbdomenAtlas~1.1 scans outside the RSNA collection, with organ masks; 500 of the 926 scans of AbdomenAtlas~3.0's official test split, from which our test scans are drawn, are among them. BiomedParse~v2 and Text3DSAM are trained on the data of the CVPR 2025 challenge~\cite{ma2026medsegfm}, which hold the nodule masks of 875 LIDC-IDRI patients, the tumor masks of KiTS'23 and of the same MSD tasks, and 804 of the 926 official test scans, with organ masks only. No model lists the lesion masks of AbdomenAtlas~3.0 itself among its training data; MedSAM3 lists no dataset for its released weights, and its paper uses LiTS. Such exposure would raise both terms of the grounding benefit, which compares two predictions of the same model on the same scan. Exposure alone does not make a model segment our lesions: BiomedParse~v2 and Text3DSAM reach 8.7 and 0.0 Dice on whole-organ lung prompts (Tab.~\ref{tab:per-organ-single-dice}), against 38.6 for VoxTell. The fine-tuned VoxTell, SAT-Pro and SegVol start from the same weights. 
Yet, contamination can only inflate absolute scores. It cannot teach a model which lesion a location phrase designates: no model has seen our prompts, and the grounding benefit isolates what they add.

\subsubsection{Zero-Shot Results}
\label{sec:app-seg-zs}
Tab.~\ref{tab:zero-shot-short} to~\ref{tab:sizes-short-by-organ-f1} complete the zero-shot results of Tab.~\ref{tab:zero-shot-single} and~\ref{tab:benefit-categories-single-f1}. Unless stated otherwise, they show test results on the full split, except for the nnInteractive Agent (\dag), which is only evaluated on the short split. More specifically:
\begin{itemize}
    \item Tab.~\ref{tab:zero-shot-short} gives the results of Tab.~\ref{tab:zero-shot-single} on the short split, so that every model is compared with the nnInteractive Agent on the same prompts.
    \item Tab.~\ref{tab:per-organ-grounded-single} details the results of whole-organ and grounded prompts for each organ, while Tab.~\ref{tab:per-organ-single-dice} and \ref{tab:per-organ-single-f1} compare whole-organ prompts with the models' own prompts.
    \item Tab.~\ref{tab:categories-single-by-organ-dice} and~\ref{tab:categories-single-by-organ-f1} detail the Dice and F1 by prompt category for each organ, while Tab.~\ref{tab:categories-single-dice} and~\ref{tab:categories-single-f1} give the Dice and F1 pooled over organs.
    \item Tab.~\ref{tab:categories-short} gives the Dice and F1 by prompt category pooled over organs on the short split, and Tab.~\ref{tab:categories-short-by-organ-dice} and~\ref{tab:categories-short-by-organ-f1} give them for each organ.
    \item Tab.~\ref{tab:sizes-single-by-organ-dice} and~\ref{tab:sizes-single-by-organ-f1} detail the Dice and F1 by lesion size for each organ, while Tab.~\ref{tab:sizes-single-dice} and~\ref{tab:sizes-single-f1} give the Dice and F1 pooled over organs.
    \item Tab.~\ref{tab:sizes-short} gives the Dice and F1 by lesion size pooled over organs on the short split, and Tab.~\ref{tab:sizes-short-by-organ-dice} and~\ref{tab:sizes-short-by-organ-f1} give them for each organ.
\end{itemize}

\noindent\textbf{Wording.} The models' own terms for an organ's lesions (Tab.~\ref{tab:per-organ-single-dice} and~\ref{tab:per-organ-single-f1}) separate two groups. SAT-Pro gains 16.3 to 63.4 Dice points with its own term, the most on the colon (1.8 to 65.2), and SegVol and BiomedParse~v2 gain up to 21.4 and 21.6 points. VoxTell is the only model for which our wording is as good as its own on average: its own term is better on the lungs and colon (+7.5 and +4.5 Dice), ours on the kidneys, pancreas and liver (+8.9, +4.0 and +1.1).

\noindent\textbf{Where the location helps.} VoxTell gains from the location only when the volume holds other lesions to leave out (Tab.~\ref{tab:benefit-categories-single-dice}): +20.7 Dice on prompts stating multiple lesions and +12.6 on several lesions of a region, but $-5.4$ on single lesions of single-lesion volumes, where the extra words lower its score. It uses the position more than the size: +10.9 and +7.8 Dice on optional and required positions, against +1.6 on region-and-size prompts. The nnInteractive Agent gains in every category, single-lesion volumes included (+6.8 Dice), as expected if the location narrows its search.

\noindent\textbf{Hardest prompts.} For the two models that segment these lesions, position-required prompts are the hardest category (Tab.~\ref{tab:categories-single-dice}): 17.2 Dice for VoxTell and 28.1 for the agent. They are hardest in the liver, where the agent reaches 11.8 Dice against 47.8 in the lungs (Tab.~\ref{tab:categories-single-by-organ-dice}), on few prompts. Telling apart the lesions of one Couinaud segment by their position relies on segment boundaries that are not visible on CT, so these prompts may also be the noisiest.

\noindent\textbf{Organs and sizes.} By organ (Tab.~\ref{tab:per-organ-grounded-single}), grounded prompts cost VoxTell most in the liver (54.6 Dice on whole-organ prompts, 30.7 on grounded ones) and in the colon (18.3 and 4.1, on 23 test lesions). On the short split, the agent's lead over VoxTell is largest on lesions under 8\,mm (34.4 against 18.1 $F_1$ over all prompts, 38.7 against 21.7 on grounded prompts) and smallest above 16\,mm (73.2 against 69.7; Tab.~\ref{tab:sizes-short}).

\begin{table}[t]
    \centering

    \caption{\textbf{Zero-shot segmentation results, short split.} Dice / F1 (\%). \emph{Whole organ}: prompts naming all lesions of an organ; \emph{Grounded}: prompts naming specific lesions; \emph{Grounded (whole-organ pred.)}: Whole organ predictions scored on the Grounded prompts; \emph{Grounding benefit}: Grounded minus Grounded (whole-organ pred.). Best in \textbf{bold}, second \underline{underlined}.}
    \fontsize{8}{9.6}\selectfont
    \setlength{\tabcolsep}{1pt}
    \resizebox{\ifdim\width>\columnwidth\columnwidth\else\width\fi}{!}{%
    \begin{tabular}{l|ccc|cc}
        \toprule
        \multicolumn{1}{c|}{\multirow{2}{*}[-\dimexpr(\aboverulesep+\cmidrulewidth+\belowrulesep)*0/2+1.3pt\relax]{\normalsize\textbf{Dice / F1}}} & \multirow{2}{*}[-\dimexpr(\aboverulesep+\cmidrulewidth+\belowrulesep)*0/2+1.3pt\relax]{\textbf{All prompts}} & \multirow{2}{*}[-\dimexpr(\aboverulesep+\cmidrulewidth+\belowrulesep)*0/2+1.3pt\relax]{\textbf{Whole organ}} & \multirow{2}{*}[-\dimexpr(\aboverulesep+\cmidrulewidth+\belowrulesep)*0/2+1.3pt\relax]{\textbf{Grounded}} & \textbf{Grounded} & \cellcolor{blue!5}\textbf{Grounding} \\
         &  &  &  & \textbf{(whole-organ pred.)} & \cellcolor{blue!5}\textbf{benefit} \\
        \midrule
        SAT-Pro~\cite{zhao2025sat} & 3.0 / 3.1 & 6.5 / 6.7 & 0.3 / 0.3 & 4.0 / 4.7 & \cellcolor{blue!5}\textcolor{red}{$-$3.7} / \textcolor{red}{$-$4.4} \\
        Text3DSAM~\cite{xin2025text3dsam} & 5.3 / 2.9 & 5.4 / 2.5 & 5.2 / 3.3 & 3.6 / 1.9 & \cellcolor{blue!5}+1.6 / +1.4 \\
        SegVol~\cite{du2024segvol} & 8.8 / 6.4 & 12.9 / 9.8 & 5.7 / 3.7 & 9.7 / 7.5 & \cellcolor{blue!5}\textcolor{red}{$-$4.0} / \textcolor{red}{$-$3.8} \\
        MedSAM3~\cite{liu2025medsam3} & 9.2 / 4.5 & 11.5 / 6.0 & 7.4 / 3.3 & 7.7 / 4.3 & \cellcolor{blue!5}\textcolor{red}{$-$0.3} / \textcolor{red}{$-$1.0} \\
        BiomedParse~v2~\cite{zhao2025biomedparse,zhao2025boltzformer,biomedparsev2026} & 17.6 / 7.5 & 25.4 / 9.6 & 11.6 / 5.9 & 17.7 / 6.7 & \cellcolor{blue!5}\textcolor{red}{$-$6.1} / \textcolor{red}{$-$0.8} \\
        VoxTell~\cite{rokuss2025voxtell} & \underline{37.6} / \underline{42.6} & \underline{41.6} / \underline{43.6} & \underline{34.5} / \underline{41.8} & \underline{30.2} / \underline{34.2} & \cellcolor{blue!5}\underline{+4.3} / \underline{+7.6} \\
        \midrule
        nnInteractive Agent~\cite{isensee2026nninteractiveagent,isensee2025nninteractive,anthropic2026opus55} & \textbf{47.5} / \textbf{56.5} & \textbf{48.1} / \textbf{54.3} & \textbf{47.1} / \textbf{58.2} & \textbf{35.5} / \textbf{43.3} & \cellcolor{blue!5}\textbf{+11.6} / \textbf{+14.9} \\
        \bottomrule
    \end{tabular}
    }
    \label{tab:zero-shot-short}
\end{table}

\begin{table}[t]
    \centering

    \caption{\textbf{Per-organ segmentation results.} Dice (\%). \emph{Whole organ}: our prompts naming all lesions of an organ. \emph{Own prompt}: the model's own wording of the whole-organ prompt. \textbf{\dag} Short split.}
    \fontsize{8}{9.6}\selectfont
    \setlength{\tabcolsep}{1pt}
    \resizebox{\ifdim\width>\columnwidth\columnwidth\else\width\fi}{!}{%
    \begin{tabular}{l|cc|cc|cc|cc|cc}
        \toprule
         & \multicolumn{2}{c|}{\textbf{Lung}} & \multicolumn{2}{c|}{\textbf{Liver}} & \multicolumn{2}{c|}{\textbf{Kidney}} & \multicolumn{2}{c|}{\textbf{Pancreas}} & \multicolumn{2}{c}{\textbf{Colon}} \\
        \cmidrule(lr){2-3} \cmidrule(lr){4-5} \cmidrule(lr){6-7} \cmidrule(lr){8-9} \cmidrule(lr){10-11}
        \multicolumn{1}{c|}{\normalsize\textbf{Dice}} & \scriptsize Whole & \scriptsize Own & \scriptsize Whole & \scriptsize Own & \scriptsize Whole & \scriptsize Own & \scriptsize Whole & \scriptsize Own & \scriptsize Whole & \scriptsize Own \\
         & \scriptsize organ & \scriptsize prompt & \scriptsize organ & \scriptsize prompt & \scriptsize organ & \scriptsize prompt & \scriptsize organ & \scriptsize prompt & \scriptsize organ & \scriptsize prompt \\
        \midrule
        SAT-Pro~\cite{zhao2025sat} & 14.6 & 30.9 & 18.6 & 47.8 & 0.4 & 34.6 & 3.8 & 20.1 & 1.8 & 65.2 \\
        Text3DSAM~\cite{xin2025text3dsam} & 0.0 & 0.0 & 6.2 & 6.9 & 4.6 & 1.7 & 10.1 & 11.0 & 3.6 & 8.8 \\
        SegVol~\cite{du2024segvol} & 8.3 & 12.8 & 26.9 & 37.9 & 2.5 & 5.7 & 18.1 & 17.3 & 12.9 & 34.3 \\
        MedSAM3~\cite{liu2025medsam3} & 0.8 & -- & 15.1 & -- & 15.1 & -- & 9.5 & -- & 10.4 & -- \\
        BiomedParse~v2~\cite{zhao2025biomedparse,zhao2025boltzformer,biomedparsev2026} & 8.7 & 19.5 & 27.1 & 39.2 & 31.1 & 31.3 & 20.0 & 26.7 & \underline{19.5} & 41.1 \\
        VoxTell~\cite{rokuss2025voxtell} & \underline{38.6} & 46.1 & \underline{54.6} & 53.5 & \underline{44.8} & 35.9 & \textbf{26.9} & 22.9 & 18.3 & 22.8 \\
        \midrule
        nnInteractive Agent~\cite{isensee2026nninteractiveagent,isensee2025nninteractive,anthropic2026opus55}\textbf{\dag} & \textbf{56.4} & -- & \textbf{55.2} & -- & \textbf{55.1} & -- & \underline{21.5} & -- & \textbf{39.8} & -- \\
        \bottomrule
    \end{tabular}
    }
    \label{tab:per-organ-single-dice}
\end{table}

\begin{table}[t]
    \centering

    \caption{\textbf{Per-organ segmentation results.} F1 (\%). \emph{Whole organ}: our prompts naming all lesions of an organ. \emph{Own prompt}: the model's own wording of the whole-organ prompt. \textbf{\dag} Short split.}
    \fontsize{8}{9.6}\selectfont
    \setlength{\tabcolsep}{1pt}
    \resizebox{\ifdim\width>\columnwidth\columnwidth\else\width\fi}{!}{%
    \begin{tabular}{l|cc|cc|cc|cc|cc}
        \toprule
         & \multicolumn{2}{c|}{\textbf{Lung}} & \multicolumn{2}{c|}{\textbf{Liver}} & \multicolumn{2}{c|}{\textbf{Kidney}} & \multicolumn{2}{c|}{\textbf{Pancreas}} & \multicolumn{2}{c}{\textbf{Colon}} \\
        \cmidrule(lr){2-3} \cmidrule(lr){4-5} \cmidrule(lr){6-7} \cmidrule(lr){8-9} \cmidrule(lr){10-11}
        \multicolumn{1}{c|}{\normalsize\textbf{F1}} & \scriptsize Whole & \scriptsize Own & \scriptsize Whole & \scriptsize Own & \scriptsize Whole & \scriptsize Own & \scriptsize Whole & \scriptsize Own & \scriptsize Whole & \scriptsize Own \\
         & \scriptsize organ & \scriptsize prompt & \scriptsize organ & \scriptsize prompt & \scriptsize organ & \scriptsize prompt & \scriptsize organ & \scriptsize prompt & \scriptsize organ & \scriptsize prompt \\
        \midrule
        SAT-Pro~\cite{zhao2025sat} & 16.2 & 34.3 & 19.2 & 50.7 & 0.2 & 32.8 & 4.9 & 25.8 & 0.9 & 73.0 \\
        Text3DSAM~\cite{xin2025text3dsam} & 0.0 & 0.0 & 2.3 & 1.9 & 3.2 & 0.6 & 3.8 & 6.3 & 0.2 & 1.8 \\
        SegVol~\cite{du2024segvol} & 4.9 & 6.7 & 21.1 & 26.4 & 1.4 & 5.7 & 15.2 & 14.6 & \underline{13.0} & 25.8 \\
        MedSAM3~\cite{liu2025medsam3} & 3.5 & -- & 8.5 & -- & 6.7 & -- & 5.8 & -- & 2.9 & -- \\
        BiomedParse~v2~\cite{zhao2025biomedparse,zhao2025boltzformer,biomedparsev2026} & 2.4 & 4.1 & 11.9 & 19.7 & 6.2 & 6.9 & 17.8 & 29.0 & 2.8 & 3.7 \\
        VoxTell~\cite{rokuss2025voxtell} & \underline{41.0} & 49.4 & \underline{58.3} & 55.9 & \underline{41.4} & 33.5 & \textbf{38.1} & 33.0 & 12.6 & 11.6 \\
        \midrule
        nnInteractive Agent~\cite{isensee2026nninteractiveagent,isensee2025nninteractive,anthropic2026opus55}\textbf{\dag} & \textbf{60.9} & -- & \textbf{63.3} & -- & \textbf{60.1} & -- & \underline{27.6} & -- & \textbf{50.8} & -- \\
        \bottomrule
    \end{tabular}
    }
    \label{tab:per-organ-single-f1}
\end{table}

\begin{table*}[t]
    \centering

    \caption{\textbf{Grounding benefit on Dice by segmentation prompt category.} Dice (\%). \emph{Grounding benefit}: Grounded minus Grounded (whole-organ pred.). \emph{Single-lesion / Multi-lesion volume}: Single lesion prompts of the volumes with one lesion in total / with several. \emph{Optional}: the lesion is the only one of its region; \emph{required}: the position singles one lesion out of a region holding several. \textbf{\dag} Short split.}
    \fontsize{8}{9.6}\selectfont
    \setlength{\tabcolsep}{2pt}
    \resizebox{\ifdim\width>\textwidth\textwidth\else\width\fi}{!}{%
    \begin{tabular}{l|cc|cccc|cccc}
        \toprule
         & \multicolumn{6}{c|}{\textbf{Single lesion}} & \multicolumn{4}{c}{\textbf{Multiple lesions}} \\
        \cmidrule(lr){2-7} \cmidrule(lr){8-11}
        \multicolumn{1}{c|}{\normalsize\textbf{Grounding Benefit (Dice)}} & \cellcolor{blue!5}\tiny Single-lesion & \cellcolor{blue!5}\tiny Multi-lesion & \tiny Region & \tiny Reg.~+~Pos. & \tiny Reg.~+~Pos. & \tiny Reg.~+~Size & \tiny Region & \tiny Reg.~+~Pos. & \tiny Bilateral & \tiny Multiple \\
         & \cellcolor{blue!5}\tiny volume & \cellcolor{blue!5}\tiny volume &  & \tiny (optional) & \tiny (required) &  &  &  &  & \tiny (stated) \\
        \midrule
        SAT-Pro~\cite{zhao2025sat} & \cellcolor{blue!5}\textcolor{red}{$-$9.6} & \cellcolor{blue!5}\textcolor{red}{$-$4.0} & \textcolor{red}{$-$5.5} & \textcolor{red}{$-$7.4} & \textcolor{red}{$-$4.4} & \textcolor{red}{$-$4.8} & \textcolor{red}{$-$6.5} & \textcolor{red}{$-$7.3} & \textcolor{red}{$-$8.9} & \textcolor{red}{$-$3.6} \\
        Text3DSAM~\cite{xin2025text3dsam} & \cellcolor{blue!5}\underline{+3.7} & \cellcolor{blue!5}+0.2 & +1.5 & \textcolor{red}{$-$0.8} & 0.0 & +1.3 & 0.0 & 0.0 & +0.1 & +3.6 \\
        SegVol~\cite{du2024segvol} & \cellcolor{blue!5}\textcolor{red}{$-$4.1} & \cellcolor{blue!5}\textcolor{red}{$-$3.5} & \textcolor{red}{$-$4.5} & \textcolor{red}{$-$4.9} & \textcolor{red}{$-$1.6} & \textcolor{red}{$-$3.6} & \textcolor{red}{$-$8.0} & \textcolor{red}{$-$2.9} & \textcolor{red}{$-$6.5} & \textcolor{red}{$-$0.7} \\
        MedSAM3~\cite{liu2025medsam3} & \cellcolor{blue!5}\textcolor{red}{$-$0.2} & \cellcolor{blue!5}+0.5 & +0.5 & +0.1 & +0.4 & +0.6 & \textcolor{red}{$-$0.5} & +0.1 & \underline{+2.0} & \textcolor{red}{$-$2.3} \\
        BiomedParse~v2~\cite{zhao2025biomedparse,zhao2025boltzformer,biomedparsev2026} & \cellcolor{blue!5}\textcolor{red}{$-$11.7} & \cellcolor{blue!5}\textcolor{red}{$-$5.5} & \textcolor{red}{$-$8.1} & \textcolor{red}{$-$6.1} & \textcolor{red}{$-$2.7} & \textcolor{red}{$-$7.6} & \textcolor{red}{$-$3.1} & \textcolor{red}{$-$3.7} & \textcolor{red}{$-$2.5} & \textcolor{red}{$-$0.3} \\
        VoxTell~\cite{rokuss2025voxtell} & \cellcolor{blue!5}\textcolor{red}{$-$5.4} & \cellcolor{blue!5}\underline{+8.2} & \textbf{+7.3} & \underline{+10.9} & \underline{+7.8} & \underline{+1.6} & \textbf{+12.6} & \underline{+12.5} & \textcolor{red}{$-$1.7} & \textbf{+20.7} \\
        \midrule
        nnInteractive Agent~\cite{isensee2026nninteractiveagent,isensee2025nninteractive,anthropic2026opus55}\textbf{\dag} & \cellcolor{blue!5}\textbf{+6.8} & \cellcolor{blue!5}\textbf{+13.1} & \underline{+7.1} & \textbf{+16.8} & \textbf{+14.1} & \textbf{+11.2} & \underline{+7.8} & \textbf{+15.8} & \textbf{+15.4} & \underline{+17.7} \\
        \bottomrule
    \end{tabular}
    }
    \label{tab:benefit-categories-single-dice}
\end{table*}

\begin{table}[t]
    \centering

    \caption{\textbf{Per-organ grounded segmentation results.} Dice (top) and F1 (bottom), in \%. \emph{Whole organ}: prompts naming all lesions of an organ; \emph{Grounded}: prompts naming specific lesions. \textbf{\dag} Short split.}
    \fontsize{8}{9.6}\selectfont
    \setlength{\tabcolsep}{1pt}
    \resizebox{\ifdim\width>\columnwidth\columnwidth\else\width\fi}{!}{%
    \begin{tabular}{l|cc|cc|cc|cc|cc}
        \toprule
         & \multicolumn{2}{c|}{\textbf{Lung}} & \multicolumn{2}{c|}{\textbf{Liver}} & \multicolumn{2}{c|}{\textbf{Kidney}} & \multicolumn{2}{c|}{\textbf{Pancreas}} & \multicolumn{2}{c}{\textbf{Colon}} \\
        \cmidrule(lr){2-3} \cmidrule(lr){4-5} \cmidrule(lr){6-7} \cmidrule(lr){8-9} \cmidrule(lr){10-11}
        \multicolumn{1}{c|}{\normalsize\textbf{Dice}} & \scriptsize Whole &  & \scriptsize Whole &  & \scriptsize Whole &  & \scriptsize Whole &  & \scriptsize Whole &  \\
         & \scriptsize organ & \scriptsize Grounded & \scriptsize organ & \scriptsize Grounded & \scriptsize organ & \scriptsize Grounded & \scriptsize organ & \scriptsize Grounded & \scriptsize organ & \scriptsize Grounded \\
        \midrule
        SAT-Pro~\cite{zhao2025sat} & 14.6 & 0.1 & 18.6 & 0.8 & 0.4 & 0.0 & 3.8 & 0.0 & 1.8 & 0.0 \\
        Text3DSAM~\cite{xin2025text3dsam} & 0.0 & 0.1 & 6.2 & 0.5 & 4.6 & 8.8 & 10.1 & 9.4 & 3.6 & 3.3 \\
        SegVol~\cite{du2024segvol} & 8.3 & 2.8 & 26.9 & 3.7 & 2.5 & 2.9 & 18.1 & 12.5 & 12.9 & 11.7 \\
        MedSAM3~\cite{liu2025medsam3} & 0.8 & 1.0 & 15.1 & 4.4 & 15.1 & 9.6 & 9.5 & 6.9 & 10.4 & 11.2 \\
        BiomedParse~v2~\cite{zhao2025biomedparse,zhao2025boltzformer,biomedparsev2026} & 8.7 & 1.1 & 27.1 & 4.0 & 31.1 & 18.3 & 20.0 & 13.7 & \underline{19.5} & \underline{24.3} \\
        VoxTell~\cite{rokuss2025voxtell} & \underline{38.6} & \underline{33.1} & \underline{54.6} & \underline{30.7} & \underline{44.8} & \underline{42.6} & \textbf{26.9} & \underline{21.9} & 18.3 & 4.1 \\
        \midrule
        nnInteractive Agent~\cite{isensee2026nninteractiveagent,isensee2025nninteractive,anthropic2026opus55}\textbf{\dag} & \textbf{56.4} & \textbf{53.6} & \textbf{55.2} & \textbf{41.6} & \textbf{55.1} & \textbf{55.6} & \underline{21.5} & \textbf{29.2} & \textbf{39.8} & \textbf{32.3} \\
        \bottomrule
    \end{tabular}
    }

    \vspace{0.8em}
    \resizebox{\ifdim\width>\columnwidth\columnwidth\else\width\fi}{!}{%
    \begin{tabular}{l|cc|cc|cc|cc|cc}
        \toprule
         & \multicolumn{2}{c|}{\textbf{Lung}} & \multicolumn{2}{c|}{\textbf{Liver}} & \multicolumn{2}{c|}{\textbf{Kidney}} & \multicolumn{2}{c|}{\textbf{Pancreas}} & \multicolumn{2}{c}{\textbf{Colon}} \\
        \cmidrule(lr){2-3} \cmidrule(lr){4-5} \cmidrule(lr){6-7} \cmidrule(lr){8-9} \cmidrule(lr){10-11}
        \multicolumn{1}{c|}{\normalsize\textbf{F1}} & \scriptsize Whole &  & \scriptsize Whole &  & \scriptsize Whole &  & \scriptsize Whole &  & \scriptsize Whole &  \\
         & \scriptsize organ & \scriptsize Grounded & \scriptsize organ & \scriptsize Grounded & \scriptsize organ & \scriptsize Grounded & \scriptsize organ & \scriptsize Grounded & \scriptsize organ & \scriptsize Grounded \\
        \midrule
        SAT-Pro~\cite{zhao2025sat} & 16.2 & 0.1 & 19.2 & 0.6 & 0.2 & 0.0 & 4.9 & 0.0 & 0.9 & 0.0 \\
        Text3DSAM~\cite{xin2025text3dsam} & 0.0 & 0.0 & 2.3 & 0.2 & 3.2 & 7.1 & 3.8 & 3.6 & 0.2 & 0.1 \\
        SegVol~\cite{du2024segvol} & 4.9 & 2.0 & 21.1 & 2.8 & 1.4 & 2.1 & 15.2 & 4.8 & \underline{13.0} & \underline{7.9} \\
        MedSAM3~\cite{liu2025medsam3} & 3.5 & 2.4 & 8.5 & 2.7 & 6.7 & 2.6 & 5.8 & 3.4 & 2.9 & 3.6 \\
        BiomedParse~v2~\cite{zhao2025biomedparse,zhao2025boltzformer,biomedparsev2026} & 2.4 & 0.6 & 11.9 & 2.2 & 6.2 & 11.0 & 17.8 & 6.3 & 2.8 & 3.9 \\
        VoxTell~\cite{rokuss2025voxtell} & \underline{41.0} & \underline{43.5} & \underline{58.3} & \underline{36.8} & \underline{41.4} & \underline{44.3} & \textbf{38.1} & \underline{27.7} & 12.6 & 2.2 \\
        \midrule
        nnInteractive Agent~\cite{isensee2026nninteractiveagent,isensee2025nninteractive,anthropic2026opus55}\textbf{\dag} & \textbf{60.9} & \textbf{65.4} & \textbf{63.3} & \textbf{58.0} & \textbf{60.1} & \textbf{63.4} & \underline{27.6} & \textbf{38.4} & \textbf{50.8} & \textbf{42.9} \\
        \bottomrule
    \end{tabular}
    }
    \label{tab:per-organ-grounded-single}
\end{table}

\begin{table}[t]
    \centering

    \caption{\textbf{Segmentation results by prompt category.} Dice (\%). \emph{Single-lesion / Multi-lesion volume}: Single lesion prompts of the volumes with one lesion in total / with several. \emph{Optional}: the lesion is the only one of its region; \emph{required}: the position singles one lesion out of a region holding several. \textbf{\dag} Short split.}
    \fontsize{8}{9.6}\selectfont
    \setlength{\tabcolsep}{2pt}
    \resizebox{\ifdim\width>\columnwidth\columnwidth\else\width\fi}{!}{%
    \begin{tabular}{l|cc|cccc|cccc}
        \toprule
         & \multicolumn{6}{c|}{\textbf{Single lesion}} & \multicolumn{4}{c}{\textbf{Multiple lesions}} \\
        \cmidrule(lr){2-7} \cmidrule(lr){8-11}
        \multicolumn{1}{c|}{\normalsize\textbf{Dice}} & \tiny Single-lesion & \tiny Multi-lesion & \tiny Region & \tiny Reg.~+~Pos. & \tiny Reg.~+~Pos. & \tiny Reg.~+~Size & \tiny Region & \tiny Reg.~+~Pos. & \tiny Bilateral & \tiny Multiple \\
         & \tiny volume & \tiny volume &  & \tiny (optional) & \tiny (required) &  &  &  &  & \tiny (stated) \\
        \midrule
        SAT-Pro~\cite{zhao2025sat} & 0.2 & 0.5 & 0.6 & 0.9 & 0.0 & 0.3 & 0.6 & 0.1 & 0.0 & 0.0 \\
        Text3DSAM~\cite{xin2025text3dsam} & 7.5 & 2.0 & 3.6 & 0.1 & 0.1 & 4.6 & 2.5 & 0.2 & 0.1 & 7.2 \\
        SegVol~\cite{du2024segvol} & 5.6 & 3.0 & 2.3 & 3.3 & 2.4 & 4.9 & 3.3 & 2.9 & 2.2 & 5.2 \\
        MedSAM3~\cite{liu2025medsam3} & 12.8 & 4.4 & 7.6 & 3.1 & 1.0 & 7.9 & 5.7 & 1.0 & 2.6 & 5.6 \\
        BiomedParse~v2~\cite{zhao2025biomedparse,zhao2025boltzformer,biomedparsev2026} & 11.8 & 3.6 & 6.0 & 1.1 & 0.3 & 7.5 & 12.8 & 1.8 & 6.9 & 20.8 \\
        VoxTell~\cite{rokuss2025voxtell} & \underline{40.2} & \underline{26.5} & \underline{35.0} & \underline{33.7} & \underline{17.2} & \underline{27.7} & \underline{42.6} & \underline{33.0} & \underline{21.4} & \underline{55.7} \\
        \midrule
        nnInteractive Agent~\cite{isensee2026nninteractiveagent,isensee2025nninteractive,anthropic2026opus55}\textbf{\dag} & \textbf{55.2} & \textbf{41.2} & \textbf{52.7} & \textbf{50.8} & \textbf{28.1} & \textbf{45.4} & \textbf{44.5} & \textbf{45.5} & \textbf{53.1} & \textbf{63.7} \\
        \bottomrule
    \end{tabular}
    }
    \label{tab:categories-single-dice}
\end{table}

\begin{table}[t]
    \centering

    \caption{\textbf{Segmentation results by prompt category.} F1 (\%). \emph{Single-lesion / Multi-lesion volume}: Single lesion prompts of the volumes with one lesion in total / with several. \emph{Optional}: the lesion is the only one of its region; \emph{required}: the position singles one lesion out of a region holding several. \textbf{\dag} Short split.}
    \fontsize{8}{9.6}\selectfont
    \setlength{\tabcolsep}{2pt}
    \resizebox{\ifdim\width>\columnwidth\columnwidth\else\width\fi}{!}{%
    \begin{tabular}{l|cc|cccc|cccc}
        \toprule
         & \multicolumn{6}{c|}{\textbf{Single lesion}} & \multicolumn{4}{c}{\textbf{Multiple lesions}} \\
        \cmidrule(lr){2-7} \cmidrule(lr){8-11}
        \multicolumn{1}{c|}{\normalsize\textbf{F1}} & \tiny Single-lesion & \tiny Multi-lesion & \tiny Region & \tiny Reg.~+~Pos. & \tiny Reg.~+~Pos. & \tiny Reg.~+~Size & \tiny Region & \tiny Reg.~+~Pos. & \tiny Bilateral & \tiny Multiple \\
         & \tiny volume & \tiny volume &  & \tiny (optional) & \tiny (required) &  &  &  &  & \tiny (stated) \\
        \midrule
        SAT-Pro~\cite{zhao2025sat} & 0.1 & 0.4 & 0.5 & 0.7 & 0.0 & 0.2 & 0.6 & 0.0 & 0.0 & 0.0 \\
        Text3DSAM~\cite{xin2025text3dsam} & 5.3 & 1.4 & 2.7 & 0.0 & 0.0 & 2.9 & 1.6 & 0.0 & 0.1 & 6.8 \\
        SegVol~\cite{du2024segvol} & 3.2 & 2.0 & 1.5 & 2.8 & 1.5 & 2.9 & 2.3 & 2.6 & 1.7 & 4.3 \\
        MedSAM3~\cite{liu2025medsam3} & 4.1 & 2.4 & 2.9 & 2.1 & 1.5 & 3.3 & 3.4 & 2.4 & 3.9 & 1.7 \\
        BiomedParse~v2~\cite{zhao2025biomedparse,zhao2025boltzformer,biomedparsev2026} & 8.0 & 2.3 & 4.9 & 0.3 & 0.2 & 3.9 & 7.2 & 1.5 & 2.3 & 10.4 \\
        VoxTell~\cite{rokuss2025voxtell} & \underline{49.2} & \underline{33.5} & \underline{43.5} & \underline{44.5} & \underline{21.6} & \underline{34.0} & \underline{45.6} & \underline{40.7} & \underline{28.3} & \underline{56.1} \\
        \midrule
        nnInteractive Agent~\cite{isensee2026nninteractiveagent,isensee2025nninteractive,anthropic2026opus55}\textbf{\dag} & \textbf{71.4} & \textbf{54.9} & \textbf{68.4} & \textbf{73.7} & \textbf{35.7} & \textbf{58.9} & \textbf{50.9} & \textbf{56.4} & \textbf{68.3} & \textbf{65.4} \\
        \bottomrule
    \end{tabular}
    }
    \label{tab:categories-single-f1}
\end{table}

\begin{table}[t]
    \centering

    \caption{\textbf{Segmentation results by prompt category.} Dice (\%), per organ. \emph{Single-lesion / Multi-lesion volume}: Single lesion prompts of the volumes with one lesion in total / with several. \emph{Optional}: the lesion is the only one of its region; \emph{required}: the position singles one lesion out of a region holding several. \textbf{\dag} Short split.}
    \fontsize{8}{9.6}\selectfont
    \setlength{\tabcolsep}{2pt}
    \resizebox{\ifdim\width>\columnwidth\columnwidth\else\width\fi}{!}{%
    \begin{tabular}{l|cc|cccc|cccc}
        \toprule
         & \multicolumn{6}{c|}{\textbf{Single lesion}} & \multicolumn{4}{c}{\textbf{Multiple lesions}} \\
        \cmidrule(lr){2-7} \cmidrule(lr){8-11}
        \multicolumn{1}{c|}{\normalsize\textbf{Dice}} & \tiny Single-lesion & \tiny Multi-lesion & \tiny Region & \tiny Reg.~+~Pos. & \tiny Reg.~+~Pos. & \tiny Reg.~+~Size & \tiny Region & \tiny Reg.~+~Pos. & \tiny Bilateral & \tiny Multiple \\
         & \tiny volume & \tiny volume &  & \tiny (optional) & \tiny (required) &  &  &  &  & \tiny (stated) \\
        \midrule
        \rowcolor{gray!12}\multicolumn{11}{l}{\textbf{Lung}} \\
        SAT-Pro~\cite{zhao2025sat} & 0.2 & 0.1 & 0.4 & 0.0 & 0.0 & 0.0 & 0.0 & 0.0 & 0.0 & 0.0 \\
        Text3DSAM~\cite{xin2025text3dsam} & 0.0 & 0.1 & 0.1 & 0.0 & 0.1 & 0.1 & 0.1 & 0.3 & 0.1 & 0.1 \\
        SegVol~\cite{du2024segvol} & 2.4 & 1.7 & 2.9 & 1.1 & 1.9 & 1.5 & 5.9 & 1.8 & 2.2 & 5.0 \\
        MedSAM3~\cite{liu2025medsam3} & 0.9 & 1.0 & 0.9 & 0.9 & 1.3 & 1.0 & 0.4 & 0.8 & 2.6 & 0.4 \\
        BiomedParse~v2~\cite{zhao2025biomedparse,zhao2025boltzformer,biomedparsev2026} & 0.4 & 0.1 & 0.1 & 0.1 & 0.1 & 0.2 & 1.1 & 0.2 & 6.9 & 0.2 \\
        VoxTell~\cite{rokuss2025voxtell} & \underline{44.6} & \underline{25.9} & \underline{30.9} & \underline{33.3} & \underline{22.9} & \underline{29.4} & \underline{31.8} & \underline{38.4} & \underline{21.4} & \underline{56.4} \\
        \midrule
        nnInteractive Agent~\cite{isensee2026nninteractiveagent,isensee2025nninteractive,anthropic2026opus55}\textbf{\dag} & \textbf{60.9} & \textbf{49.3} & \textbf{53.0} & \textbf{53.8} & \textbf{47.8} & \textbf{56.4} & \textbf{40.7} & \textbf{62.1} & \textbf{53.1} & \textbf{61.8} \\
        \midrule
        \rowcolor{gray!12}\multicolumn{11}{l}{\textbf{Liver}} \\
        SAT-Pro~\cite{zhao2025sat} & 0.8 & 0.8 & 1.2 & 1.3 & 0.1 & 0.7 & 1.1 & 0.2 & -- & -- \\
        Text3DSAM~\cite{xin2025text3dsam} & 1.2 & 0.5 & 0.5 & 0.1 & 0.1 & 1.4 & 0.7 & 0.0 & -- & -- \\
        SegVol~\cite{du2024segvol} & 7.2 & 4.0 & 2.8 & 4.6 & 2.6 & 6.5 & 2.2 & 3.8 & -- & -- \\
        MedSAM3~\cite{liu2025medsam3} & 11.6 & 4.0 & 5.9 & 4.2 & 0.9 & 6.9 & 7.7 & 1.1 & -- & -- \\
        BiomedParse~v2~\cite{zhao2025biomedparse,zhao2025boltzformer,biomedparsev2026} & 7.4 & 2.1 & 3.5 & 1.7 & 0.5 & 4.3 & 11.0 & 3.0 & -- & -- \\
        VoxTell~\cite{rokuss2025voxtell} & \underline{47.3} & \underline{26.8} & \underline{33.2} & \underline{34.0} & \textbf{13.6} & \underline{31.5} & \textbf{43.1} & \underline{28.8} & -- & -- \\
        \midrule
        nnInteractive Agent~\cite{isensee2026nninteractiveagent,isensee2025nninteractive,anthropic2026opus55}\textbf{\dag} & \textbf{60.9} & \textbf{40.0} & \textbf{47.1} & \textbf{49.1} & \underline{11.8} & \textbf{60.7} & \underline{42.6} & \textbf{38.4} & -- & -- \\
        \midrule
        \rowcolor{gray!12}\multicolumn{11}{l}{\textbf{Kidney}} \\
        SAT-Pro~\cite{zhao2025sat} & 0.0 & 0.0 & 0.0 & -- & -- & 0.0 & 0.0 & -- & -- & 0.0 \\
        Text3DSAM~\cite{xin2025text3dsam} & 15.0 & 6.7 & 10.2 & -- & -- & 8.7 & 7.5 & -- & -- & 8.9 \\
        SegVol~\cite{du2024segvol} & 1.4 & 1.0 & 1.1 & -- & -- & 1.1 & 4.1 & -- & -- & 5.2 \\
        MedSAM3~\cite{liu2025medsam3} & 22.1 & 8.9 & 14.3 & -- & -- & 12.5 & 5.1 & -- & -- & 6.7 \\
        BiomedParse~v2~\cite{zhao2025biomedparse,zhao2025boltzformer,biomedparsev2026} & 17.1 & 9.6 & 13.3 & -- & -- & 10.9 & 23.3 & -- & -- & 25.5 \\
        VoxTell~\cite{rokuss2025voxtell} & \underline{42.5} & \underline{28.6} & \underline{40.2} & -- & -- & \underline{26.5} & \textbf{48.1} & -- & -- & \underline{55.6} \\
        \midrule
        nnInteractive Agent~\cite{isensee2026nninteractiveagent,isensee2025nninteractive,anthropic2026opus55}\textbf{\dag} & \textbf{67.3} & \textbf{48.4} & \textbf{54.8} & -- & -- & \textbf{56.5} & \underline{47.1} & -- & -- & \textbf{64.1} \\
        \midrule
        \rowcolor{gray!12}\multicolumn{11}{l}{\textbf{Pancreas}} \\
        SAT-Pro~\cite{zhao2025sat} & 0.0 & 0.0 & -- & -- & -- & 0.0 & -- & -- & -- & -- \\
        Text3DSAM~\cite{xin2025text3dsam} & 9.5 & 9.4 & -- & -- & -- & 9.4 & -- & -- & -- & -- \\
        SegVol~\cite{du2024segvol} & 16.6 & 8.6 & -- & -- & -- & 12.5 & -- & -- & -- & -- \\
        MedSAM3~\cite{liu2025medsam3} & 8.6 & 5.3 & -- & -- & -- & 6.9 & -- & -- & -- & -- \\
        BiomedParse~v2~\cite{zhao2025biomedparse,zhao2025boltzformer,biomedparsev2026} & 16.9 & 10.8 & -- & -- & -- & 13.7 & -- & -- & -- & -- \\
        VoxTell~\cite{rokuss2025voxtell} & \underline{27.1} & \underline{17.0} & -- & -- & -- & \underline{21.9} & -- & -- & -- & -- \\
        \midrule
        nnInteractive Agent~\cite{isensee2026nninteractiveagent,isensee2025nninteractive,anthropic2026opus55}\textbf{\dag} & \textbf{36.4} & \textbf{20.6} & -- & -- & -- & \textbf{29.2} & -- & -- & -- & -- \\
        \midrule
        \rowcolor{gray!12}\multicolumn{11}{l}{\textbf{Colon}} \\
        SAT-Pro~\cite{zhao2025sat} & 0.0 & 0.0 & -- & -- & -- & 0.0 & -- & -- & -- & -- \\
        Text3DSAM~\cite{xin2025text3dsam} & 4.3 & 1.0 & -- & -- & -- & 3.3 & -- & -- & -- & -- \\
        SegVol~\cite{du2024segvol} & 15.6 & 2.8 & -- & -- & -- & 11.7 & -- & -- & -- & -- \\
        MedSAM3~\cite{liu2025medsam3} & 11.5 & \underline{10.6} & -- & -- & -- & 11.2 & -- & -- & -- & -- \\
        BiomedParse~v2~\cite{zhao2025biomedparse,zhao2025boltzformer,biomedparsev2026} & \underline{28.6} & \textbf{14.3} & -- & -- & -- & \underline{24.3} & -- & -- & -- & -- \\
        VoxTell~\cite{rokuss2025voxtell} & 4.8 & 2.3 & -- & -- & -- & 4.1 & -- & -- & -- & -- \\
        \midrule
        nnInteractive Agent~\cite{isensee2026nninteractiveagent,isensee2025nninteractive,anthropic2026opus55}\textbf{\dag} & \textbf{42.5} & 0.0 & -- & -- & -- & \textbf{32.3} & -- & -- & -- & -- \\
        \bottomrule
    \end{tabular}
    }
    \label{tab:categories-single-by-organ-dice}
\end{table}

\begin{table}[t]
    \centering

    \caption{\textbf{Segmentation results by prompt category.} F1 (\%), per organ. \emph{Single-lesion / Multi-lesion volume}: Single lesion prompts of the volumes with one lesion in total / with several. \emph{Optional}: the lesion is the only one of its region; \emph{required}: the position singles one lesion out of a region holding several. \textbf{\dag} Short split.}
    \fontsize{8}{9.6}\selectfont
    \setlength{\tabcolsep}{2pt}
    \resizebox{\ifdim\width>\columnwidth\columnwidth\else\width\fi}{!}{%
    \begin{tabular}{l|cc|cccc|cccc}
        \toprule
         & \multicolumn{6}{c|}{\textbf{Single lesion}} & \multicolumn{4}{c}{\textbf{Multiple lesions}} \\
        \cmidrule(lr){2-7} \cmidrule(lr){8-11}
        \multicolumn{1}{c|}{\normalsize\textbf{F1}} & \tiny Single-lesion & \tiny Multi-lesion & \tiny Region & \tiny Reg.~+~Pos. & \tiny Reg.~+~Pos. & \tiny Reg.~+~Size & \tiny Region & \tiny Reg.~+~Pos. & \tiny Bilateral & \tiny Multiple \\
         & \tiny volume & \tiny volume &  & \tiny (optional) & \tiny (required) &  &  &  &  & \tiny (stated) \\
        \midrule
        \rowcolor{gray!12}\multicolumn{11}{l}{\textbf{Lung}} \\
        SAT-Pro~\cite{zhao2025sat} & 0.4 & 0.1 & 0.5 & 0.0 & 0.0 & 0.0 & 0.0 & 0.0 & 0.0 & 0.0 \\
        Text3DSAM~\cite{xin2025text3dsam} & 0.1 & 0.0 & 0.0 & 0.0 & 0.0 & 0.1 & 0.0 & 0.0 & 0.1 & 0.0 \\
        SegVol~\cite{du2024segvol} & 2.2 & 1.3 & 2.1 & 1.1 & 1.7 & 1.1 & 3.8 & 1.4 & 1.7 & 3.2 \\
        MedSAM3~\cite{liu2025medsam3} & 2.0 & 1.7 & 1.5 & 1.9 & 2.1 & 1.6 & 0.9 & 3.0 & 3.9 & 3.9 \\
        BiomedParse~v2~\cite{zhao2025biomedparse,zhao2025boltzformer,biomedparsev2026} & 0.1 & 0.1 & 0.1 & 0.1 & 0.1 & 0.1 & 0.8 & 0.5 & 2.3 & 0.6 \\
        VoxTell~\cite{rokuss2025voxtell} & \underline{59.2} & \underline{36.6} & \underline{43.3} & \underline{45.7} & \underline{31.1} & \underline{41.4} & \underline{36.8} & \underline{47.6} & \underline{28.3} & \textbf{74.2} \\
        \midrule
        nnInteractive Agent~\cite{isensee2026nninteractiveagent,isensee2025nninteractive,anthropic2026opus55}\textbf{\dag} & \textbf{80.0} & \textbf{62.7} & \textbf{66.7} & \textbf{75.0} & \textbf{57.9} & \textbf{71.4} & \textbf{43.9} & \textbf{69.4} & \textbf{68.3} & \underline{70.9} \\
        \midrule
        \rowcolor{gray!12}\multicolumn{11}{l}{\textbf{Liver}} \\
        SAT-Pro~\cite{zhao2025sat} & 0.0 & 0.7 & 0.9 & 1.1 & 0.0 & 0.4 & 1.1 & 0.0 & -- & -- \\
        Text3DSAM~\cite{xin2025text3dsam} & 1.4 & 0.1 & 0.0 & 0.0 & 0.1 & 0.7 & 0.3 & 0.0 & -- & -- \\
        SegVol~\cite{du2024segvol} & 5.4 & 2.8 & 2.1 & 3.8 & 1.4 & 4.5 & 1.6 & 3.5 & -- & -- \\
        MedSAM3~\cite{liu2025medsam3} & 4.9 & 2.1 & 2.6 & 2.2 & 1.1 & 3.2 & 5.4 & 1.9 & -- & -- \\
        BiomedParse~v2~\cite{zhao2025biomedparse,zhao2025boltzformer,biomedparsev2026} & 2.2 & 0.6 & 0.9 & 0.5 & 0.3 & 1.1 & 7.9 & 2.4 & -- & -- \\
        VoxTell~\cite{rokuss2025voxtell} & \underline{60.5} & \underline{32.9} & \underline{41.5} & \underline{43.8} & \underline{15.7} & \underline{37.2} & \underline{47.6} & \underline{35.3} & -- & -- \\
        \midrule
        nnInteractive Agent~\cite{isensee2026nninteractiveagent,isensee2025nninteractive,anthropic2026opus55}\textbf{\dag} & \textbf{86.1} & \textbf{57.7} & \textbf{67.6} & \textbf{73.0} & \textbf{17.4} & \textbf{83.8} & \textbf{55.3} & \textbf{50.9} & -- & -- \\
        \midrule
        \rowcolor{gray!12}\multicolumn{11}{l}{\textbf{Kidney}} \\
        SAT-Pro~\cite{zhao2025sat} & 0.0 & 0.0 & 0.0 & -- & -- & 0.0 & 0.0 & -- & -- & 0.0 \\
        Text3DSAM~\cite{xin2025text3dsam} & 11.7 & 5.6 & 8.3 & -- & -- & 6.9 & 5.1 & -- & -- & 8.3 \\
        SegVol~\cite{du2024segvol} & 1.1 & 0.3 & 0.4 & -- & -- & 0.7 & 2.7 & -- & -- & 4.6 \\
        MedSAM3~\cite{liu2025medsam3} & 5.0 & 3.8 & 4.4 & -- & -- & 4.0 & 1.0 & -- & -- & 1.2 \\
        BiomedParse~v2~\cite{zhao2025biomedparse,zhao2025boltzformer,biomedparsev2026} & 16.2 & 8.6 & 13.5 & -- & -- & 8.2 & 9.7 & -- & -- & 12.7 \\
        VoxTell~\cite{rokuss2025voxtell} & \underline{47.8} & \underline{34.5} & \underline{46.4} & -- & -- & \underline{31.6} & \underline{47.1} & -- & -- & \underline{51.9} \\
        \midrule
        nnInteractive Agent~\cite{isensee2026nninteractiveagent,isensee2025nninteractive,anthropic2026opus55}\textbf{\dag} & \textbf{82.4} & \textbf{62.1} & \textbf{69.1} & -- & -- & \textbf{71.1} & \textbf{49.2} & -- & -- & \textbf{64.1} \\
        \midrule
        \rowcolor{gray!12}\multicolumn{11}{l}{\textbf{Pancreas}} \\
        SAT-Pro~\cite{zhao2025sat} & 0.0 & 0.0 & -- & -- & -- & 0.0 & -- & -- & -- & -- \\
        Text3DSAM~\cite{xin2025text3dsam} & 3.2 & 4.0 & -- & -- & -- & 3.6 & -- & -- & -- & -- \\
        SegVol~\cite{du2024segvol} & 4.7 & 4.8 & -- & -- & -- & 4.8 & -- & -- & -- & -- \\
        MedSAM3~\cite{liu2025medsam3} & 4.5 & 2.4 & -- & -- & -- & 3.4 & -- & -- & -- & -- \\
        BiomedParse~v2~\cite{zhao2025biomedparse,zhao2025boltzformer,biomedparsev2026} & 7.7 & 5.1 & -- & -- & -- & 6.3 & -- & -- & -- & -- \\
        VoxTell~\cite{rokuss2025voxtell} & \underline{34.2} & \underline{21.7} & -- & -- & -- & \underline{27.7} & -- & -- & -- & -- \\
        \midrule
        nnInteractive Agent~\cite{isensee2026nninteractiveagent,isensee2025nninteractive,anthropic2026opus55}\textbf{\dag} & \textbf{48.1} & \textbf{26.7} & -- & -- & -- & \textbf{38.4} & -- & -- & -- & -- \\
        \midrule
        \rowcolor{gray!12}\multicolumn{11}{l}{\textbf{Colon}} \\
        SAT-Pro~\cite{zhao2025sat} & 0.0 & 0.0 & -- & -- & -- & 0.0 & -- & -- & -- & -- \\
        Text3DSAM~\cite{xin2025text3dsam} & 0.2 & 0.0 & -- & -- & -- & 0.1 & -- & -- & -- & -- \\
        SegVol~\cite{du2024segvol} & \underline{11.4} & 0.0 & -- & -- & -- & \underline{7.9} & -- & -- & -- & -- \\
        MedSAM3~\cite{liu2025medsam3} & 3.1 & \textbf{4.8} & -- & -- & -- & 3.6 & -- & -- & -- & -- \\
        BiomedParse~v2~\cite{zhao2025biomedparse,zhao2025boltzformer,biomedparsev2026} & 5.2 & \underline{1.1} & -- & -- & -- & 3.9 & -- & -- & -- & -- \\
        VoxTell~\cite{rokuss2025voxtell} & 3.1 & 0.0 & -- & -- & -- & 2.2 & -- & -- & -- & -- \\
        \midrule
        nnInteractive Agent~\cite{isensee2026nninteractiveagent,isensee2025nninteractive,anthropic2026opus55}\textbf{\dag} & \textbf{56.2} & 0.0 & -- & -- & -- & \textbf{42.9} & -- & -- & -- & -- \\
        \bottomrule
    \end{tabular}
    }
    \label{tab:categories-single-by-organ-f1}
\end{table}

\begin{table}[t]
    \centering

    \caption{\textbf{Segmentation results by prompt category, short split.} Dice (top) and F1 (bottom), in \%. \emph{Single-lesion / Multi-lesion volume}: Single lesion prompts of the volumes with one lesion in total / with several. \emph{Optional}: the lesion is the only one of its region; \emph{required}: the position singles one lesion out of a region holding several.}
    \fontsize{8}{9.6}\selectfont
    \setlength{\tabcolsep}{2pt}
    \resizebox{\ifdim\width>\columnwidth\columnwidth\else\width\fi}{!}{%
    \begin{tabular}{l|cc|cccc|cccc}
        \toprule
         & \multicolumn{6}{c|}{\textbf{Single lesion}} & \multicolumn{4}{c}{\textbf{Multiple lesions}} \\
        \cmidrule(lr){2-7} \cmidrule(lr){8-11}
        \multicolumn{1}{c|}{\normalsize\textbf{Dice}} & \tiny Single-lesion & \tiny Multi-lesion & \tiny Region & \tiny Reg.~+~Pos. & \tiny Reg.~+~Pos. & \tiny Reg.~+~Size & \tiny Region & \tiny Reg.~+~Pos. & \tiny Bilateral & \tiny Multiple \\
         & \tiny volume & \tiny volume &  & \tiny (optional) & \tiny (required) &  &  &  &  & \tiny (stated) \\
        \midrule
        SAT-Pro~\cite{zhao2025sat} & 0.1 & 0.2 & 0.1 & 0.9 & 0.0 & 0.0 & 1.4 & 0.1 & 0.0 & 0.0 \\
        Text3DSAM~\cite{xin2025text3dsam} & 9.0 & 4.4 & 6.4 & 0.4 & 0.1 & 8.0 & 3.6 & 0.0 & 0.0 & 7.3 \\
        SegVol~\cite{du2024segvol} & 9.1 & 3.4 & 3.0 & 3.1 & 3.6 & 7.8 & 2.2 & 5.7 & 0.9 & 8.9 \\
        MedSAM3~\cite{liu2025medsam3} & 13.9 & 6.5 & 12.5 & 5.3 & 1.2 & 9.6 & 6.3 & 1.6 & 4.4 & 6.6 \\
        BiomedParse~v2~\cite{zhao2025biomedparse,zhao2025boltzformer,biomedparsev2026} & 14.4 & 6.3 & 9.9 & 2.4 & 0.4 & 11.9 & 16.3 & 1.9 & 9.7 & 22.9 \\
        VoxTell~\cite{rokuss2025voxtell} & \underline{37.5} & \underline{27.5} & \underline{42.3} & \underline{35.7} & \underline{12.0} & \underline{26.8} & \underline{42.6} & \underline{33.8} & \underline{16.4} & \underline{54.0} \\
        \midrule
        nnInteractive Agent~\cite{isensee2026nninteractiveagent,isensee2025nninteractive,anthropic2026opus55} & \textbf{55.2} & \textbf{41.2} & \textbf{52.7} & \textbf{50.8} & \textbf{28.1} & \textbf{45.4} & \textbf{44.5} & \textbf{45.5} & \textbf{53.1} & \textbf{63.7} \\
        \bottomrule
    \end{tabular}
    }

    \vspace{0.8em}
    \resizebox{\ifdim\width>\columnwidth\columnwidth\else\width\fi}{!}{%
    \begin{tabular}{l|cc|cccc|cccc}
        \toprule
         & \multicolumn{6}{c|}{\textbf{Single lesion}} & \multicolumn{4}{c}{\textbf{Multiple lesions}} \\
        \cmidrule(lr){2-7} \cmidrule(lr){8-11}
        \multicolumn{1}{c|}{\normalsize\textbf{F1}} & \tiny Single-lesion & \tiny Multi-lesion & \tiny Region & \tiny Reg.~+~Pos. & \tiny Reg.~+~Pos. & \tiny Reg.~+~Size & \tiny Region & \tiny Reg.~+~Pos. & \tiny Bilateral & \tiny Multiple \\
         & \tiny volume & \tiny volume &  & \tiny (optional) & \tiny (required) &  &  &  &  & \tiny (stated) \\
        \midrule
        SAT-Pro~\cite{zhao2025sat} & 0.0 & 0.3 & 0.0 & 1.8 & 0.0 & 0.0 & 1.8 & 0.0 & 0.0 & 0.0 \\
        Text3DSAM~\cite{xin2025text3dsam} & 5.3 & 2.9 & 5.4 & 0.0 & 0.0 & 4.5 & 1.6 & 0.0 & 0.0 & 6.3 \\
        SegVol~\cite{du2024segvol} & 5.2 & 2.4 & 2.1 & 3.8 & 2.9 & 4.1 & 1.1 & 6.4 & 0.0 & 6.2 \\
        MedSAM3~\cite{liu2025medsam3} & 4.7 & 3.4 & 4.3 & 4.0 & 1.7 & 4.0 & 3.5 & 2.6 & 5.7 & 1.3 \\
        BiomedParse~v2~\cite{zhao2025biomedparse,zhao2025boltzformer,biomedparsev2026} & 8.5 & 4.5 & 8.8 & 0.7 & 0.1 & 6.4 & 6.2 & 2.0 & 2.4 & 11.0 \\
        VoxTell~\cite{rokuss2025voxtell} & \underline{45.8} & \underline{35.4} & \underline{51.8} & \underline{49.6} & \underline{16.3} & \underline{33.3} & \underline{49.9} & \underline{43.5} & \underline{28.1} & \underline{56.8} \\
        \midrule
        nnInteractive Agent~\cite{isensee2026nninteractiveagent,isensee2025nninteractive,anthropic2026opus55} & \textbf{71.4} & \textbf{54.9} & \textbf{68.4} & \textbf{73.7} & \textbf{35.7} & \textbf{58.9} & \textbf{50.9} & \textbf{56.4} & \textbf{68.3} & \textbf{65.4} \\
        \bottomrule
    \end{tabular}
    }
    \label{tab:categories-short}
\end{table}

\begin{table}[t]
    \centering

    \caption{\textbf{Segmentation results by prompt category, short split.} Dice (\%), per organ. \emph{Single-lesion / Multi-lesion volume}: Single lesion prompts of the volumes with one lesion in total / with several. \emph{Optional}: the lesion is the only one of its region; \emph{required}: the position singles one lesion out of a region holding several.}
    \fontsize{8}{9.6}\selectfont
    \setlength{\tabcolsep}{2pt}
    \resizebox{\ifdim\width>\columnwidth\columnwidth\else\width\fi}{!}{%
    \begin{tabular}{l|cc|cccc|cccc}
        \toprule
         & \multicolumn{6}{c|}{\textbf{Single lesion}} & \multicolumn{4}{c}{\textbf{Multiple lesions}} \\
        \cmidrule(lr){2-7} \cmidrule(lr){8-11}
        \multicolumn{1}{c|}{\normalsize\textbf{Dice}} & \tiny Single-lesion & \tiny Multi-lesion & \tiny Region & \tiny Reg.~+~Pos. & \tiny Reg.~+~Pos. & \tiny Reg.~+~Size & \tiny Region & \tiny Reg.~+~Pos. & \tiny Bilateral & \tiny Multiple \\
         & \tiny volume & \tiny volume &  & \tiny (optional) & \tiny (required) &  &  &  &  & \tiny (stated) \\
        \midrule
        \rowcolor{gray!12}\multicolumn{11}{l}{\textbf{Lung}} \\
        SAT-Pro~\cite{zhao2025sat} & 0.0 & 0.0 & 0.0 & 0.0 & 0.0 & 0.0 & 0.0 & 0.0 & 0.0 & 0.0 \\
        Text3DSAM~\cite{xin2025text3dsam} & 0.0 & 0.1 & 0.1 & 0.0 & 0.1 & 0.0 & 0.1 & 0.1 & 0.0 & 0.1 \\
        SegVol~\cite{du2024segvol} & 2.7 & 0.8 & 3.8 & 0.0 & 3.2 & 0.0 & 5.1 & 12.9 & 0.9 & 13.0 \\
        MedSAM3~\cite{liu2025medsam3} & 1.7 & 2.0 & 2.5 & 1.5 & 2.2 & 1.3 & 0.5 & 2.5 & 4.4 & 0.3 \\
        BiomedParse~v2~\cite{zhao2025biomedparse,zhao2025boltzformer,biomedparsev2026} & 0.9 & 0.2 & 1.4 & 0.0 & 0.3 & 0.1 & 2.9 & 1.1 & 9.7 & 0.4 \\
        VoxTell~\cite{rokuss2025voxtell} & \underline{44.7} & \underline{30.4} & \underline{44.9} & \underline{38.6} & \underline{18.9} & \underline{32.6} & \underline{37.3} & \underline{46.4} & \underline{16.4} & \underline{59.4} \\
        \midrule
        nnInteractive Agent~\cite{isensee2026nninteractiveagent,isensee2025nninteractive,anthropic2026opus55} & \textbf{60.9} & \textbf{49.3} & \textbf{53.0} & \textbf{53.8} & \textbf{47.8} & \textbf{56.4} & \textbf{40.7} & \textbf{62.1} & \textbf{53.1} & \textbf{61.8} \\
        \midrule
        \rowcolor{gray!12}\multicolumn{11}{l}{\textbf{Liver}} \\
        SAT-Pro~\cite{zhao2025sat} & 0.9 & 0.6 & 0.5 & 1.4 & 0.0 & 0.3 & 3.5 & 0.1 & -- & -- \\
        Text3DSAM~\cite{xin2025text3dsam} & 2.8 & 1.6 & 2.4 & 0.7 & 0.1 & 3.6 & 1.4 & 0.0 & -- & -- \\
        SegVol~\cite{du2024segvol} & 16.2 & 5.4 & 7.4 & 4.7 & 3.9 & 13.0 & 1.0 & 2.6 & -- & -- \\
        MedSAM3~\cite{liu2025medsam3} & 15.9 & 6.2 & 12.5 & 7.4 & 0.4 & 10.6 & 11.9 & 1.1 & -- & -- \\
        BiomedParse~v2~\cite{zhao2025biomedparse,zhao2025boltzformer,biomedparsev2026} & 7.2 & 3.2 & 4.7 & 3.8 & 0.5 & 6.3 & 17.0 & 2.3 & -- & -- \\
        VoxTell~\cite{rokuss2025voxtell} & \underline{50.8} & \underline{28.3} & \underline{46.9} & \underline{34.1} & \underline{6.2} & \underline{37.8} & \textbf{48.7} & \underline{28.4} & -- & -- \\
        \midrule
        nnInteractive Agent~\cite{isensee2026nninteractiveagent,isensee2025nninteractive,anthropic2026opus55} & \textbf{60.9} & \textbf{40.0} & \textbf{47.1} & \textbf{49.1} & \textbf{11.8} & \textbf{60.7} & \underline{42.6} & \textbf{38.4} & -- & -- \\
        \midrule
        \rowcolor{gray!12}\multicolumn{11}{l}{\textbf{Kidney}} \\
        SAT-Pro~\cite{zhao2025sat} & 0.0 & 0.0 & 0.0 & -- & -- & 0.0 & 0.0 & -- & -- & 0.0 \\
        Text3DSAM~\cite{xin2025text3dsam} & 15.6 & 6.6 & 9.3 & -- & -- & 10.3 & 6.4 & -- & -- & 8.9 \\
        SegVol~\cite{du2024segvol} & 2.1 & 0.8 & 1.1 & -- & -- & 1.3 & 2.3 & -- & -- & 8.0 \\
        MedSAM3~\cite{liu2025medsam3} & 22.3 & 9.3 & 14.6 & -- & -- & 13.6 & 3.3 & -- & -- & 8.0 \\
        BiomedParse~v2~\cite{zhao2025biomedparse,zhao2025boltzformer,biomedparsev2026} & 17.6 & 9.8 & 13.7 & -- & -- & 11.4 & 19.4 & -- & -- & 27.9 \\
        VoxTell~\cite{rokuss2025voxtell} & \underline{44.1} & \underline{30.2} & \underline{40.1} & -- & -- & \underline{30.2} & \underline{39.0} & -- & -- & \underline{52.8} \\
        \midrule
        nnInteractive Agent~\cite{isensee2026nninteractiveagent,isensee2025nninteractive,anthropic2026opus55} & \textbf{67.3} & \textbf{48.4} & \textbf{54.8} & -- & -- & \textbf{56.5} & \textbf{47.1} & -- & -- & \textbf{64.1} \\
        \midrule
        \rowcolor{gray!12}\multicolumn{11}{l}{\textbf{Pancreas}} \\
        SAT-Pro~\cite{zhao2025sat} & 0.0 & 0.0 & -- & -- & -- & 0.0 & -- & -- & -- & -- \\
        Text3DSAM~\cite{xin2025text3dsam} & 9.5 & 10.5 & -- & -- & -- & 9.9 & -- & -- & -- & -- \\
        SegVol~\cite{du2024segvol} & 16.6 & 8.8 & -- & -- & -- & 13.1 & -- & -- & -- & -- \\
        MedSAM3~\cite{liu2025medsam3} & 8.6 & 5.7 & -- & -- & -- & 7.3 & -- & -- & -- & -- \\
        BiomedParse~v2~\cite{zhao2025biomedparse,zhao2025boltzformer,biomedparsev2026} & 16.9 & 12.2 & -- & -- & -- & 14.8 & -- & -- & -- & -- \\
        VoxTell~\cite{rokuss2025voxtell} & \underline{27.1} & \underline{18.4} & -- & -- & -- & \underline{23.2} & -- & -- & -- & -- \\
        \midrule
        nnInteractive Agent~\cite{isensee2026nninteractiveagent,isensee2025nninteractive,anthropic2026opus55} & \textbf{36.4} & \textbf{20.6} & -- & -- & -- & \textbf{29.2} & -- & -- & -- & -- \\
        \midrule
        \rowcolor{gray!12}\multicolumn{11}{l}{\textbf{Colon}} \\
        SAT-Pro~\cite{zhao2025sat} & 0.0 & 0.0 & -- & -- & -- & 0.0 & -- & -- & -- & -- \\
        Text3DSAM~\cite{xin2025text3dsam} & 4.3 & \underline{1.2} & -- & -- & -- & 3.6 & -- & -- & -- & -- \\
        SegVol~\cite{du2024segvol} & 15.6 & 0.0 & -- & -- & -- & 11.9 & -- & -- & -- & -- \\
        MedSAM3~\cite{liu2025medsam3} & 11.5 & 0.0 & -- & -- & -- & 8.8 & -- & -- & -- & -- \\
        BiomedParse~v2~\cite{zhao2025biomedparse,zhao2025boltzformer,biomedparsev2026} & \underline{28.6} & \textbf{1.9} & -- & -- & -- & \underline{22.3} & -- & -- & -- & -- \\
        VoxTell~\cite{rokuss2025voxtell} & 4.8 & 0.0 & -- & -- & -- & 3.7 & -- & -- & -- & -- \\
        \midrule
        nnInteractive Agent~\cite{isensee2026nninteractiveagent,isensee2025nninteractive,anthropic2026opus55} & \textbf{42.5} & 0.0 & -- & -- & -- & \textbf{32.3} & -- & -- & -- & -- \\
        \bottomrule
    \end{tabular}
    }
    \label{tab:categories-short-by-organ-dice}
\end{table}

\begin{table}[t]
    \centering

    \caption{\textbf{Segmentation results by prompt category, short split.} F1 (\%), per organ. \emph{Single-lesion / Multi-lesion volume}: Single lesion prompts of the volumes with one lesion in total / with several. \emph{Optional}: the lesion is the only one of its region; \emph{required}: the position singles one lesion out of a region holding several.}
    \fontsize{8}{9.6}\selectfont
    \setlength{\tabcolsep}{2pt}
    \resizebox{\ifdim\width>\columnwidth\columnwidth\else\width\fi}{!}{%
    \begin{tabular}{l|cc|cccc|cccc}
        \toprule
         & \multicolumn{6}{c|}{\textbf{Single lesion}} & \multicolumn{4}{c}{\textbf{Multiple lesions}} \\
        \cmidrule(lr){2-7} \cmidrule(lr){8-11}
        \multicolumn{1}{c|}{\normalsize\textbf{F1}} & \tiny Single-lesion & \tiny Multi-lesion & \tiny Region & \tiny Reg.~+~Pos. & \tiny Reg.~+~Pos. & \tiny Reg.~+~Size & \tiny Region & \tiny Reg.~+~Pos. & \tiny Bilateral & \tiny Multiple \\
         & \tiny volume & \tiny volume &  & \tiny (optional) & \tiny (required) &  &  &  &  & \tiny (stated) \\
        \midrule
        \rowcolor{gray!12}\multicolumn{11}{l}{\textbf{Lung}} \\
        SAT-Pro~\cite{zhao2025sat} & 0.0 & 0.0 & 0.0 & 0.0 & 0.0 & 0.0 & 0.0 & 0.0 & 0.0 & 0.0 \\
        Text3DSAM~\cite{xin2025text3dsam} & 0.0 & 0.0 & 0.0 & 0.0 & 0.0 & 0.0 & 0.0 & 0.0 & 0.0 & 0.0 \\
        SegVol~\cite{du2024segvol} & 1.0 & 0.7 & 1.4 & 0.0 & 2.6 & 0.0 & 1.9 & 12.5 & 0.0 & 5.9 \\
        MedSAM3~\cite{liu2025medsam3} & 3.5 & 3.0 & 3.2 & 3.4 & 2.7 & 3.1 & 2.1 & 4.1 & 5.7 & 2.1 \\
        BiomedParse~v2~\cite{zhao2025biomedparse,zhao2025boltzformer,biomedparsev2026} & 0.1 & 0.2 & 0.4 & 0.1 & 0.1 & 0.1 & 0.7 & 1.4 & 2.4 & 1.0 \\
        VoxTell~\cite{rokuss2025voxtell} & \underline{61.5} & \underline{39.2} & \underline{56.3} & \underline{53.3} & \underline{19.6} & \underline{47.6} & \textbf{47.5} & \underline{60.0} & \underline{28.1} & \textbf{75.2} \\
        \midrule
        nnInteractive Agent~\cite{isensee2026nninteractiveagent,isensee2025nninteractive,anthropic2026opus55} & \textbf{80.0} & \textbf{62.7} & \textbf{66.7} & \textbf{75.0} & \textbf{57.9} & \textbf{71.4} & \underline{43.9} & \textbf{69.4} & \textbf{68.3} & \underline{70.9} \\
        \midrule
        \rowcolor{gray!12}\multicolumn{11}{l}{\textbf{Liver}} \\
        SAT-Pro~\cite{zhao2025sat} & 0.0 & 1.0 & 0.0 & 2.7 & 0.0 & 0.0 & 4.5 & 0.0 & -- & -- \\
        Text3DSAM~\cite{xin2025text3dsam} & 3.7 & 0.4 & 0.1 & 0.0 & 0.0 & 4.1 & 1.4 & 0.0 & -- & -- \\
        SegVol~\cite{du2024segvol} & 14.5 & 4.9 & 6.8 & 5.8 & 3.1 & 10.3 & 0.7 & 3.8 & -- & -- \\
        MedSAM3~\cite{liu2025medsam3} & 5.7 & 3.7 & 4.1 & 4.4 & 1.0 & 6.1 & 6.9 & 2.0 & -- & -- \\
        BiomedParse~v2~\cite{zhao2025biomedparse,zhao2025boltzformer,biomedparsev2026} & 1.8 & 0.6 & 0.0 & 1.0 & 0.2 & 2.3 & 10.0 & 2.3 & -- & -- \\
        VoxTell~\cite{rokuss2025voxtell} & \underline{65.5} & \underline{38.9} & \underline{58.9} & \underline{47.6} & \underline{13.6} & \underline{50.0} & \textbf{62.5} & \underline{36.5} & -- & -- \\
        \midrule
        nnInteractive Agent~\cite{isensee2026nninteractiveagent,isensee2025nninteractive,anthropic2026opus55} & \textbf{86.1} & \textbf{57.7} & \textbf{67.6} & \textbf{73.0} & \textbf{17.4} & \textbf{83.8} & \underline{55.3} & \textbf{50.9} & -- & -- \\
        \midrule
        \rowcolor{gray!12}\multicolumn{11}{l}{\textbf{Kidney}} \\
        SAT-Pro~\cite{zhao2025sat} & 0.0 & 0.0 & 0.0 & -- & -- & 0.0 & 0.0 & -- & -- & 0.0 \\
        Text3DSAM~\cite{xin2025text3dsam} & 10.7 & 5.8 & 8.6 & -- & -- & 7.1 & 2.2 & -- & -- & 7.7 \\
        SegVol~\cite{du2024segvol} & 2.1 & 0.1 & 0.6 & -- & -- & 1.0 & 1.1 & -- & -- & 6.2 \\
        MedSAM3~\cite{liu2025medsam3} & 5.4 & 3.9 & 4.6 & -- & -- & 4.1 & 1.1 & -- & -- & 1.1 \\
        BiomedParse~v2~\cite{zhao2025biomedparse,zhao2025boltzformer,biomedparsev2026} & 15.7 & 9.2 & 14.0 & -- & -- & 9.0 & 4.6 & -- & -- & 13.3 \\
        VoxTell~\cite{rokuss2025voxtell} & \underline{49.5} & \underline{36.7} & \underline{48.1} & -- & -- & \underline{34.6} & \underline{40.3} & -- & -- & \underline{52.6} \\
        \midrule
        nnInteractive Agent~\cite{isensee2026nninteractiveagent,isensee2025nninteractive,anthropic2026opus55} & \textbf{82.4} & \textbf{62.1} & \textbf{69.1} & -- & -- & \textbf{71.1} & \textbf{49.2} & -- & -- & \textbf{64.1} \\
        \midrule
        \rowcolor{gray!12}\multicolumn{11}{l}{\textbf{Pancreas}} \\
        SAT-Pro~\cite{zhao2025sat} & 0.0 & 0.0 & -- & -- & -- & 0.0 & -- & -- & -- & -- \\
        Text3DSAM~\cite{xin2025text3dsam} & 3.2 & 4.8 & -- & -- & -- & 4.0 & -- & -- & -- & -- \\
        SegVol~\cite{du2024segvol} & 4.7 & 5.0 & -- & -- & -- & 4.8 & -- & -- & -- & -- \\
        MedSAM3~\cite{liu2025medsam3} & 4.5 & 2.7 & -- & -- & -- & 3.7 & -- & -- & -- & -- \\
        BiomedParse~v2~\cite{zhao2025biomedparse,zhao2025boltzformer,biomedparsev2026} & 7.7 & 6.4 & -- & -- & -- & 7.1 & -- & -- & -- & -- \\
        VoxTell~\cite{rokuss2025voxtell} & \underline{34.2} & \underline{23.5} & -- & -- & -- & \underline{29.3} & -- & -- & -- & -- \\
        \midrule
        nnInteractive Agent~\cite{isensee2026nninteractiveagent,isensee2025nninteractive,anthropic2026opus55} & \textbf{48.1} & \textbf{26.7} & -- & -- & -- & \textbf{38.4} & -- & -- & -- & -- \\
        \midrule
        \rowcolor{gray!12}\multicolumn{11}{l}{\textbf{Colon}} \\
        SAT-Pro~\cite{zhao2025sat} & 0.0 & 0.0 & -- & -- & -- & 0.0 & -- & -- & -- & -- \\
        Text3DSAM~\cite{xin2025text3dsam} & 0.2 & 0.0 & -- & -- & -- & 0.1 & -- & -- & -- & -- \\
        SegVol~\cite{du2024segvol} & \underline{11.4} & 0.0 & -- & -- & -- & \underline{8.7} & -- & -- & -- & -- \\
        MedSAM3~\cite{liu2025medsam3} & 3.1 & 0.0 & -- & -- & -- & 2.3 & -- & -- & -- & -- \\
        BiomedParse~v2~\cite{zhao2025biomedparse,zhao2025boltzformer,biomedparsev2026} & 5.2 & 0.0 & -- & -- & -- & 3.9 & -- & -- & -- & -- \\
        VoxTell~\cite{rokuss2025voxtell} & 3.1 & 0.0 & -- & -- & -- & 2.4 & -- & -- & -- & -- \\
        \midrule
        nnInteractive Agent~\cite{isensee2026nninteractiveagent,isensee2025nninteractive,anthropic2026opus55} & \textbf{56.2} & 0.0 & -- & -- & -- & \textbf{42.9} & -- & -- & -- & -- \\
        \bottomrule
    \end{tabular}
    }
    \label{tab:categories-short-by-organ-f1}
\end{table}

\begin{table}[t]
    \centering

    \caption{\textbf{Segmentation results by lesion size.} Dice (\%). Lesions binned by their size. \textbf{\dag} Short split.}
    \fontsize{8}{9.6}\selectfont
    \setlength{\tabcolsep}{1pt}
    \resizebox{\ifdim\width>\columnwidth\columnwidth\else\width\fi}{!}{%
    \begin{tabular}{l|ccc|ccc|ccc}
        \toprule
        \multicolumn{1}{c|}{\multirow{2}{*}[-\dimexpr(\aboverulesep+\cmidrulewidth+\belowrulesep)*1/2+1.3pt\relax]{\normalsize\textbf{Dice}}} & \multicolumn{3}{c|}{\textbf{All prompts}} & \multicolumn{3}{c|}{\textbf{Whole organ}} & \multicolumn{3}{c}{\textbf{Grounded}} \\
        \cmidrule(lr){2-4} \cmidrule(lr){5-7} \cmidrule(lr){8-10}
         & \scriptsize $<$8\,mm & \scriptsize 8--16\,mm & \scriptsize $\geq$16\,mm & \scriptsize $<$8\,mm & \scriptsize 8--16\,mm & \scriptsize $\geq$16\,mm & \scriptsize $<$8\,mm & \scriptsize 8--16\,mm & \scriptsize $\geq$16\,mm \\
        \midrule
        SAT-Pro~\cite{zhao2025sat} & 0.6 & 1.8 & 2.7 & 1.9 & 7.1 & 9.9 & 0.3 & 0.5 & 0.3 \\
        Text3DSAM~\cite{xin2025text3dsam} & 0.1 & 0.5 & 6.9 & 0.1 & 1.1 & 7.9 & 0.0 & 0.3 & 6.6 \\
        SegVol~\cite{du2024segvol} & 0.6 & 4.6 & 12.3 & 1.6 & 10.6 & 22.2 & 0.4 & 3.1 & 9.0 \\
        MedSAM3~\cite{liu2025medsam3} & 2.2 & 11.3 & 29.3 & 5.0 & 26.1 & 53.9 & 1.6 & 7.6 & 21.1 \\
        BiomedParse~v2~\cite{zhao2025biomedparse,zhao2025boltzformer,biomedparsev2026} & 5.5 & 16.4 & 37.7 & \underline{13.4} & \underline{34.1} & \textbf{61.2} & 3.9 & 12.0 & 29.8 \\
        VoxTell~\cite{rokuss2025voxtell} & \underline{12.1} & \underline{33.9} & \underline{52.9} & 7.2 & 31.1 & \underline{58.9} & \underline{13.0} & \underline{34.6} & \underline{50.9} \\
        \midrule
        nnInteractive Agent~\cite{isensee2026nninteractiveagent,isensee2025nninteractive,anthropic2026opus55}\textbf{\dag} & \textbf{20.8} & \textbf{37.1} & \textbf{58.8} & \textbf{14.3} & \textbf{34.3} & 58.5 & \textbf{26.3} & \textbf{39.8} & \textbf{59.2} \\
        \bottomrule
    \end{tabular}
    }
    \label{tab:sizes-single-dice}
\end{table}

\begin{table}[t]
    \centering

    \caption{\textbf{Segmentation results by lesion size.} F1 (\%). Lesions binned by their size. \textbf{\dag} Short split.}
    \fontsize{8}{9.6}\selectfont
    \setlength{\tabcolsep}{1pt}
    \resizebox{\ifdim\width>\columnwidth\columnwidth\else\width\fi}{!}{%
    \begin{tabular}{l|ccc|ccc|ccc}
        \toprule
        \multicolumn{1}{c|}{\multirow{2}{*}[-\dimexpr(\aboverulesep+\cmidrulewidth+\belowrulesep)*1/2+1.3pt\relax]{\normalsize\textbf{F1}}} & \multicolumn{3}{c|}{\textbf{All prompts}} & \multicolumn{3}{c|}{\textbf{Whole organ}} & \multicolumn{3}{c}{\textbf{Grounded}} \\
        \cmidrule(lr){2-4} \cmidrule(lr){5-7} \cmidrule(lr){8-10}
         & \scriptsize $<$8\,mm & \scriptsize 8--16\,mm & \scriptsize $\geq$16\,mm & \scriptsize $<$8\,mm & \scriptsize 8--16\,mm & \scriptsize $\geq$16\,mm & \scriptsize $<$8\,mm & \scriptsize 8--16\,mm & \scriptsize $\geq$16\,mm \\
        \midrule
        SAT-Pro~\cite{zhao2025sat} & 1.0 & 2.3 & 2.8 & 3.7 & 9.9 & 10.5 & 0.5 & 0.4 & 0.2 \\
        Text3DSAM~\cite{xin2025text3dsam} & 0.1 & 1.4 & 9.7 & 0.0 & 2.4 & 11.6 & 0.2 & 1.2 & 9.0 \\
        SegVol~\cite{du2024segvol} & 0.3 & 5.2 & 16.0 & 0.4 & 10.1 & 28.7 & 0.3 & 4.0 & 11.7 \\
        MedSAM3~\cite{liu2025medsam3} & 2.3 & 3.9 & 16.5 & 3.2 & 6.0 & 23.4 & 2.2 & 3.4 & 14.1 \\
        BiomedParse~v2~\cite{zhao2025biomedparse,zhao2025boltzformer,biomedparsev2026} & 0.7 & 9.0 & 29.7 & 2.1 & 18.0 & 45.1 & 0.4 & 6.8 & 24.5 \\
        VoxTell~\cite{rokuss2025voxtell} & \underline{21.4} & \underline{48.2} & \underline{67.7} & \underline{14.3} & \underline{43.1} & \textbf{73.3} & \underline{22.7} & \underline{49.5} & \underline{65.9} \\
        \midrule
        nnInteractive Agent~\cite{isensee2026nninteractiveagent,isensee2025nninteractive,anthropic2026opus55}\textbf{\dag} & \textbf{34.4} & \textbf{52.3} & \textbf{73.2} & \textbf{29.1} & \textbf{48.3} & \underline{71.5} & \textbf{38.7} & \textbf{56.0} & \textbf{74.9} \\
        \bottomrule
    \end{tabular}
    }
    \label{tab:sizes-single-f1}
\end{table}

\begin{table}[t]
    \centering

    \caption{\textbf{Segmentation results by lesion size.} Dice (\%), per organ. Lesions binned by their size. Gray figures: fewer than 5 targets, not ranked. \textbf{\dag} Short split.}
    \fontsize{8}{9.6}\selectfont
    \setlength{\tabcolsep}{1pt}
    \resizebox{\ifdim\width>\columnwidth\columnwidth\else\width\fi}{!}{%
    \begin{tabular}{l|ccc|ccc|ccc}
        \toprule
        \multicolumn{1}{c|}{\multirow{2}{*}[-\dimexpr(\aboverulesep+\cmidrulewidth+\belowrulesep)*1/2+1.3pt\relax]{\normalsize\textbf{Dice}}} & \multicolumn{3}{c|}{\textbf{All prompts}} & \multicolumn{3}{c|}{\textbf{Whole organ}} & \multicolumn{3}{c}{\textbf{Grounded}} \\
        \cmidrule(lr){2-4} \cmidrule(lr){5-7} \cmidrule(lr){8-10}
         & \scriptsize $<$8\,mm & \scriptsize 8--16\,mm & \scriptsize $\geq$16\,mm & \scriptsize $<$8\,mm & \scriptsize 8--16\,mm & \scriptsize $\geq$16\,mm & \scriptsize $<$8\,mm & \scriptsize 8--16\,mm & \scriptsize $\geq$16\,mm \\
        \midrule
        \rowcolor{gray!12}\multicolumn{10}{l}{\textbf{Lung}} \\
        SAT-Pro~\cite{zhao2025sat} & 0.7 & 2.9 & 4.6 & 5.6 & 17.5 & 22.9 & 0.0 & 0.0 & 0.3 \\
        Text3DSAM~\cite{xin2025text3dsam} & 0.0 & 0.1 & 0.4 & 0.0 & 0.1 & 0.1 & 0.0 & 0.2 & 0.5 \\
        SegVol~\cite{du2024segvol} & 0.2 & 3.2 & 21.2 & 0.4 & 4.9 & 38.7 & 0.2 & 2.9 & 17.2 \\
        MedSAM3~\cite{liu2025medsam3} & 4.4 & 12.9 & 32.9 & 13.1 & 29.6 & 49.7 & 3.1 & 9.5 & 29.1 \\
        BiomedParse~v2~\cite{zhao2025biomedparse,zhao2025boltzformer,biomedparsev2026} & 11.2 & 15.7 & 23.6 & \textbf{35.0} & \underline{44.0} & 57.4 & 7.7 & 10.1 & 15.8 \\
        VoxTell~\cite{rokuss2025voxtell} & \underline{18.8} & \underline{43.0} & \underline{66.5} & 11.0 & 41.6 & \underline{67.9} & \underline{20.0} & \underline{43.2} & \underline{66.1} \\
        \midrule
        nnInteractive Agent~\cite{isensee2026nninteractiveagent,isensee2025nninteractive,anthropic2026opus55}\textbf{\dag} & \textbf{35.5} & \textbf{58.6} & \textbf{83.9} & \underline{31.2} & \textbf{54.9} & \textbf{86.8} & \textbf{38.6} & \textbf{61.4} & \textbf{81.2} \\
        \midrule
        \rowcolor{gray!12}\multicolumn{10}{l}{\textbf{Liver}} \\
        SAT-Pro~\cite{zhao2025sat} & 0.7 & 2.1 & 4.0 & 1.2 & 10.8 & 23.7 & 0.7 & 0.9 & 0.5 \\
        Text3DSAM~\cite{xin2025text3dsam} & 0.0 & 0.3 & 2.2 & 0.2 & 1.5 & 8.3 & 0.0 & 0.2 & 1.2 \\
        SegVol~\cite{du2024segvol} & 1.0 & 5.9 & 14.2 & 3.1 & 18.8 & 42.2 & 0.7 & 4.1 & 9.3 \\
        MedSAM3~\cite{liu2025medsam3} & 1.2 & 12.8 & 28.1 & 2.6 & 29.6 & 57.3 & 1.0 & 10.5 & 23.0 \\
        BiomedParse~v2~\cite{zhao2025biomedparse,zhao2025boltzformer,biomedparsev2026} & 2.1 & 14.3 & 25.7 & 7.2 & \underline{38.7} & 63.7 & 1.4 & 10.8 & 19.0 \\
        VoxTell~\cite{rokuss2025voxtell} & \underline{9.3} & \underline{36.7} & \underline{50.7} & \underline{8.5} & \textbf{42.9} & \underline{64.7} & \underline{9.4} & \underline{35.9} & \underline{48.3} \\
        \midrule
        nnInteractive Agent~\cite{isensee2026nninteractiveagent,isensee2025nninteractive,anthropic2026opus55}\textbf{\dag} & \textbf{18.9} & \textbf{39.9} & \textbf{59.8} & \textbf{9.3} & 38.6 & \textbf{65.5} & \textbf{26.9} & \textbf{41.1} & \textbf{53.4} \\
        \midrule
        \rowcolor{gray!12}\multicolumn{10}{l}{\textbf{Kidney}} \\
        SAT-Pro~\cite{zhao2025sat} & 0.0 & 0.0 & 0.2 & 0.0 & 0.0 & 0.6 & 0.0 & 0.0 & 0.0 \\
        Text3DSAM~\cite{xin2025text3dsam} & 0.1 & 0.7 & 11.0 & 0.0 & 0.5 & 5.9 & 0.1 & 0.7 & 12.9 \\
        SegVol~\cite{du2024segvol} & 0.2 & 1.0 & 4.8 & 0.3 & 1.0 & 4.5 & 0.1 & 1.1 & 5.0 \\
        MedSAM3~\cite{liu2025medsam3} & 0.9 & 7.4 & 31.6 & 2.7 & 25.2 & 63.1 & 0.1 & 0.8 & 20.0 \\
        BiomedParse~v2~\cite{zhao2025biomedparse,zhao2025boltzformer,biomedparsev2026} & 3.3 & 22.2 & 54.9 & \underline{6.3} & \textbf{34.5} & \textbf{75.5} & 2.0 & 17.7 & 47.3 \\
        VoxTell~\cite{rokuss2025voxtell} & \underline{5.5} & \underline{27.4} & \underline{60.2} & 2.1 & 18.6 & \underline{67.0} & \underline{7.0} & \underline{30.6} & \underline{57.6} \\
        \midrule
        nnInteractive Agent~\cite{isensee2026nninteractiveagent,isensee2025nninteractive,anthropic2026opus55}\textbf{\dag} & \textbf{11.9} & \textbf{35.5} & \textbf{68.5} & \textbf{9.2} & \underline{31.7} & 65.7 & \textbf{14.4} & \textbf{38.9} & \textbf{71.0} \\
        \midrule
        \rowcolor{gray!12}\multicolumn{10}{l}{\textbf{Pancreas}} \\
        SAT-Pro~\cite{zhao2025sat} & 0.0 & 0.8 & 2.2 & \textcolor{gray}{0.0} & 1.4 & 4.3 & \textcolor{gray}{0.0} & 0.0 & 0.0 \\
        Text3DSAM~\cite{xin2025text3dsam} & 0.3 & 1.3 & 13.6 & \textcolor{gray}{0.4} & 1.3 & 13.5 & \textcolor{gray}{0.2} & 1.3 & 13.8 \\
        SegVol~\cite{du2024segvol} & 0.9 & 4.4 & 20.7 & \textcolor{gray}{1.5} & \underline{6.2} & 23.3 & \textcolor{gray}{0.0} & 2.2 & 18.0 \\
        MedSAM3~\cite{liu2025medsam3} & 0.2 & \underline{6.2} & 22.8 & \textcolor{gray}{0.4} & \textbf{10.9} & \underline{35.0} & \textcolor{gray}{0.0} & 0.7 & 10.2 \\
        BiomedParse~v2~\cite{zhao2025biomedparse,zhao2025boltzformer,biomedparsev2026} & 1.7 & 3.5 & 24.5 & \textcolor{gray}{2.7} & 4.8 & 28.8 & \textcolor{gray}{0.2} & 1.9 & 20.1 \\
        VoxTell~\cite{rokuss2025voxtell} & \textbf{14.7} & 3.8 & \textbf{34.3} & \textcolor{gray}{24.6} & 4.9 & \textbf{36.3} & \textcolor{gray}{0.0} & \underline{2.5} & \underline{32.3} \\
        \midrule
        nnInteractive Agent~\cite{isensee2026nninteractiveagent,isensee2025nninteractive,anthropic2026opus55}\textbf{\dag} & \underline{12.3} & \textbf{7.1} & \underline{32.1} & \textcolor{gray}{0.0} & 5.2 & 26.6 & \textcolor{gray}{30.6} & \textbf{9.9} & \textbf{38.3} \\
        \midrule
        \rowcolor{gray!12}\multicolumn{10}{l}{\textbf{Colon}} \\
        SAT-Pro~\cite{zhao2025sat} & \textcolor{gray}{0.0} & \textcolor{gray}{0.0} & 1.0 & \textcolor{gray}{0.0} & \textcolor{gray}{0.0} & 1.9 & \textcolor{gray}{0.0} & \textcolor{gray}{0.0} & 0.0 \\
        Text3DSAM~\cite{xin2025text3dsam} & \textcolor{gray}{0.0} & \textcolor{gray}{1.0} & 5.3 & \textcolor{gray}{0.0} & \textcolor{gray}{1.8} & 6.8 & \textcolor{gray}{0.0} & \textcolor{gray}{0.3} & 3.8 \\
        SegVol~\cite{du2024segvol} & \textcolor{gray}{0.0} & \textcolor{gray}{0.0} & 13.9 & \textcolor{gray}{0.0} & \textcolor{gray}{0.0} & 14.2 & \textcolor{gray}{0.0} & \textcolor{gray}{0.0} & 13.5 \\
        MedSAM3~\cite{liu2025medsam3} & \textcolor{gray}{0.0} & \textcolor{gray}{0.0} & 17.4 & \textcolor{gray}{0.1} & \textcolor{gray}{0.0} & 21.8 & \textcolor{gray}{0.0} & \textcolor{gray}{0.0} & 12.9 \\
        BiomedParse~v2~\cite{zhao2025biomedparse,zhao2025boltzformer,biomedparsev2026} & \textcolor{gray}{0.0} & \textcolor{gray}{0.6} & \underline{36.1} & \textcolor{gray}{0.0} & \textcolor{gray}{1.2} & \textbf{44.2} & \textcolor{gray}{0.0} & \textcolor{gray}{0.0} & \underline{27.9} \\
        VoxTell~\cite{rokuss2025voxtell} & \textcolor{gray}{0.1} & \textcolor{gray}{0.0} & 12.9 & \textcolor{gray}{0.1} & \textcolor{gray}{0.0} & 21.2 & \textcolor{gray}{0.0} & \textcolor{gray}{0.0} & 4.7 \\
        \midrule
        nnInteractive Agent~\cite{isensee2026nninteractiveagent,isensee2025nninteractive,anthropic2026opus55}\textbf{\dag} & \textcolor{gray}{0.0} & \textcolor{gray}{0.0} & \textbf{39.9} & \textcolor{gray}{0.0} & \textcolor{gray}{0.0} & \underline{41.8} & \textcolor{gray}{0.0} & \textcolor{gray}{0.0} & \textbf{37.7} \\
        \bottomrule
    \end{tabular}
    }
    \label{tab:sizes-single-by-organ-dice}
\end{table}

\begin{table}[t]
    \centering

    \caption{\textbf{Segmentation results by lesion size.} F1 (\%), per organ. Lesions binned by their size. Gray figures: fewer than 5 targets, not ranked. \textbf{\dag} Short split.}
    \fontsize{8}{9.6}\selectfont
    \setlength{\tabcolsep}{1pt}
    \resizebox{\ifdim\width>\columnwidth\columnwidth\else\width\fi}{!}{%
    \begin{tabular}{l|ccc|ccc|ccc}
        \toprule
        \multicolumn{1}{c|}{\multirow{2}{*}[-\dimexpr(\aboverulesep+\cmidrulewidth+\belowrulesep)*1/2+1.3pt\relax]{\normalsize\textbf{F1}}} & \multicolumn{3}{c|}{\textbf{All prompts}} & \multicolumn{3}{c|}{\textbf{Whole organ}} & \multicolumn{3}{c}{\textbf{Grounded}} \\
        \cmidrule(lr){2-4} \cmidrule(lr){5-7} \cmidrule(lr){8-10}
         & \scriptsize $<$8\,mm & \scriptsize 8--16\,mm & \scriptsize $\geq$16\,mm & \scriptsize $<$8\,mm & \scriptsize 8--16\,mm & \scriptsize $\geq$16\,mm & \scriptsize $<$8\,mm & \scriptsize 8--16\,mm & \scriptsize $\geq$16\,mm \\
        \midrule
        \rowcolor{gray!12}\multicolumn{10}{l}{\textbf{Lung}} \\
        SAT-Pro~\cite{zhao2025sat} & 1.2 & 4.3 & 6.1 & 9.0 & 26.2 & 30.7 & 0.0 & 0.0 & 0.4 \\
        Text3DSAM~\cite{xin2025text3dsam} & 0.0 & 0.4 & 0.0 & 0.0 & 0.0 & 0.0 & 0.0 & 0.4 & 0.0 \\
        SegVol~\cite{du2024segvol} & 0.1 & 4.5 & 27.0 & 0.1 & 5.8 & 54.3 & 0.1 & 4.2 & 20.7 \\
        MedSAM3~\cite{liu2025medsam3} & 3.5 & 6.4 & 18.3 & 4.4 & 8.9 & 15.3 & 3.4 & 5.9 & 19.0 \\
        BiomedParse~v2~\cite{zhao2025biomedparse,zhao2025boltzformer,biomedparsev2026} & 0.5 & 6.7 & 19.9 & 1.9 & 17.5 & 50.7 & 0.3 & 4.5 & 12.8 \\
        VoxTell~\cite{rokuss2025voxtell} & \underline{32.1} & \underline{62.6} & \underline{79.7} & \underline{21.6} & \underline{63.9} & \underline{78.1} & \underline{33.7} & \underline{62.3} & \underline{80.1} \\
        \midrule
        nnInteractive Agent~\cite{isensee2026nninteractiveagent,isensee2025nninteractive,anthropic2026opus55}\textbf{\dag} & \textbf{49.2} & \textbf{78.5} & \textbf{97.1} & \textbf{45.4} & \textbf{74.3} & \textbf{100.0} & \textbf{51.9} & \textbf{81.7} & \textbf{94.4} \\
        \midrule
        \rowcolor{gray!12}\multicolumn{10}{l}{\textbf{Liver}} \\
        SAT-Pro~\cite{zhao2025sat} & 1.4 & 2.9 & 4.9 & 3.7 & 17.9 & 30.9 & 1.0 & 0.8 & 0.3 \\
        Text3DSAM~\cite{xin2025text3dsam} & 0.0 & 0.6 & 4.7 & 0.0 & 3.2 & 18.2 & 0.0 & 0.2 & 2.3 \\
        SegVol~\cite{du2024segvol} & 0.6 & 7.4 & 19.5 & 1.3 & 22.5 & 56.6 & 0.5 & 5.2 & 13.0 \\
        MedSAM3~\cite{liu2025medsam3} & 1.8 & 4.0 & 16.7 & 3.0 & 7.8 & 28.4 & 1.7 & 3.4 & 14.6 \\
        BiomedParse~v2~\cite{zhao2025biomedparse,zhao2025boltzformer,biomedparsev2026} & 0.8 & 9.2 & 20.2 & 4.1 & 28.3 & 54.9 & 0.3 & 6.5 & 14.1 \\
        VoxTell~\cite{rokuss2025voxtell} & \underline{18.0} & \underline{54.4} & \underline{64.8} & \underline{20.1} & \textbf{76.7} & \textbf{89.6} & \underline{17.7} & \underline{51.2} & \underline{60.4} \\
        \midrule
        nnInteractive Agent~\cite{isensee2026nninteractiveagent,isensee2025nninteractive,anthropic2026opus55}\textbf{\dag} & \textbf{35.6} & \textbf{59.6} & \textbf{76.7} & \textbf{27.6} & \underline{59.6} & \underline{83.7} & \textbf{42.3} & \textbf{59.6} & \textbf{68.8} \\
        \midrule
        \rowcolor{gray!12}\multicolumn{10}{l}{\textbf{Kidney}} \\
        SAT-Pro~\cite{zhao2025sat} & 0.0 & 0.0 & 0.2 & 0.0 & 0.0 & 0.6 & 0.0 & 0.0 & 0.0 \\
        Text3DSAM~\cite{xin2025text3dsam} & 0.6 & 3.7 & 15.3 & 0.0 & 2.2 & 8.3 & 0.9 & 4.3 & 18.0 \\
        SegVol~\cite{du2024segvol} & 0.1 & 1.6 & 5.7 & 0.0 & 1.5 & 6.9 & 0.1 & 1.7 & 5.2 \\
        MedSAM3~\cite{liu2025medsam3} & 1.2 & 2.9 & 15.1 & 2.5 & 5.8 & 22.5 & 0.7 & 1.8 & 12.4 \\
        BiomedParse~v2~\cite{zhao2025biomedparse,zhao2025boltzformer,biomedparsev2026} & 0.6 & 11.5 & 40.4 & 0.8 & 15.9 & 46.1 & 0.6 & 9.9 & 38.3 \\
        VoxTell~\cite{rokuss2025voxtell} & \underline{9.4} & \underline{38.6} & \underline{77.2} & \underline{3.4} & \underline{23.5} & \underline{80.2} & \underline{11.9} & \underline{44.1} & \underline{76.2} \\
        \midrule
        nnInteractive Agent~\cite{isensee2026nninteractiveagent,isensee2025nninteractive,anthropic2026opus55}\textbf{\dag} & \textbf{21.7} & \textbf{53.0} & \textbf{86.2} & \textbf{19.5} & \textbf{49.0} & \textbf{83.5} & \textbf{23.6} & \textbf{56.7} & \textbf{88.6} \\
        \midrule
        \rowcolor{gray!12}\multicolumn{10}{l}{\textbf{Pancreas}} \\
        SAT-Pro~\cite{zhao2025sat} & 0.0 & 1.9 & 3.0 & \textcolor{gray}{0.0} & 3.4 & 6.0 & \textcolor{gray}{0.0} & 0.0 & 0.0 \\
        Text3DSAM~\cite{xin2025text3dsam} & 0.0 & 1.6 & 14.5 & \textcolor{gray}{0.0} & 3.0 & 14.9 & \textcolor{gray}{0.0} & 0.0 & 14.2 \\
        SegVol~\cite{du2024segvol} & 0.0 & 4.9 & 31.9 & \textcolor{gray}{0.0} & \underline{9.0} & 37.4 & \textcolor{gray}{0.0} & 0.0 & 26.3 \\
        MedSAM3~\cite{liu2025medsam3} & 0.1 & 1.5 & 21.3 & \textcolor{gray}{0.1} & 1.5 & 25.7 & \textcolor{gray}{0.0} & 1.5 & 16.7 \\
        BiomedParse~v2~\cite{zhao2025biomedparse,zhao2025boltzformer,biomedparsev2026} & 0.0 & 3.0 & 33.9 & \textcolor{gray}{0.0} & 4.9 & \underline{39.8} & \textcolor{gray}{0.0} & 0.7 & 27.7 \\
        VoxTell~\cite{rokuss2025voxtell} & \textbf{30.0} & \underline{5.3} & \textbf{54.8} & \textcolor{gray}{50.0} & 8.3 & \textbf{57.4} & \textcolor{gray}{0.0} & \underline{1.8} & \textbf{52.1} \\
        \midrule
        nnInteractive Agent~\cite{isensee2026nninteractiveagent,isensee2025nninteractive,anthropic2026opus55}\textbf{\dag} & \underline{20.0} & \textbf{9.3} & \underline{43.6} & \textcolor{gray}{0.0} & \textbf{9.1} & 36.7 & \textcolor{gray}{50.0} & \textbf{9.7} & \underline{51.5} \\
        \midrule
        \rowcolor{gray!12}\multicolumn{10}{l}{\textbf{Colon}} \\
        SAT-Pro~\cite{zhao2025sat} & \textcolor{gray}{0.0} & \textcolor{gray}{0.0} & 1.0 & \textcolor{gray}{0.0} & \textcolor{gray}{0.0} & 2.0 & \textcolor{gray}{0.0} & \textcolor{gray}{0.0} & 0.0 \\
        Text3DSAM~\cite{xin2025text3dsam} & \textcolor{gray}{0.0} & \textcolor{gray}{0.0} & 3.9 & \textcolor{gray}{0.0} & \textcolor{gray}{0.0} & 4.3 & \textcolor{gray}{0.0} & \textcolor{gray}{0.0} & 3.4 \\
        SegVol~\cite{du2024segvol} & \textcolor{gray}{0.0} & \textcolor{gray}{0.0} & 16.7 & \textcolor{gray}{0.0} & \textcolor{gray}{0.0} & 16.7 & \textcolor{gray}{0.0} & \textcolor{gray}{0.0} & 16.7 \\
        MedSAM3~\cite{liu2025medsam3} & \textcolor{gray}{0.0} & \textcolor{gray}{0.0} & 8.3 & \textcolor{gray}{0.0} & \textcolor{gray}{0.0} & 7.5 & \textcolor{gray}{0.0} & \textcolor{gray}{0.0} & 9.2 \\
        BiomedParse~v2~\cite{zhao2025biomedparse,zhao2025boltzformer,biomedparsev2026} & \textcolor{gray}{0.0} & \textcolor{gray}{0.0} & \underline{21.4} & \textcolor{gray}{0.0} & \textcolor{gray}{0.0} & 16.7 & \textcolor{gray}{0.0} & \textcolor{gray}{0.0} & \underline{26.1} \\
        VoxTell~\cite{rokuss2025voxtell} & \textcolor{gray}{0.0} & \textcolor{gray}{0.0} & 13.0 & \textcolor{gray}{0.0} & \textcolor{gray}{0.0} & \underline{22.6} & \textcolor{gray}{0.0} & \textcolor{gray}{0.0} & 3.3 \\
        \midrule
        nnInteractive Agent~\cite{isensee2026nninteractiveagent,isensee2025nninteractive,anthropic2026opus55}\textbf{\dag} & \textcolor{gray}{0.0} & \textcolor{gray}{0.0} & \textbf{52.6} & \textcolor{gray}{0.0} & \textcolor{gray}{0.0} & \textbf{55.0} & \textcolor{gray}{0.0} & \textcolor{gray}{0.0} & \textbf{50.0} \\
        \bottomrule
    \end{tabular}
    }
    \label{tab:sizes-single-by-organ-f1}
\end{table}

\begin{table}[t]
    \centering

    \caption{\textbf{Segmentation results by lesion size, short split.} Dice (top) and F1 (bottom), in \%. Lesions binned by their size.}
    \fontsize{8}{9.6}\selectfont
    \setlength{\tabcolsep}{1pt}
    \resizebox{\ifdim\width>\columnwidth\columnwidth\else\width\fi}{!}{%
    \begin{tabular}{l|ccc|ccc|ccc}
        \toprule
        \multicolumn{1}{c|}{\multirow{2}{*}[-\dimexpr(\aboverulesep+\cmidrulewidth+\belowrulesep)*1/2+1.3pt\relax]{\normalsize\textbf{Dice}}} & \multicolumn{3}{c|}{\textbf{All prompts}} & \multicolumn{3}{c|}{\textbf{Whole organ}} & \multicolumn{3}{c}{\textbf{Grounded}} \\
        \cmidrule(lr){2-4} \cmidrule(lr){5-7} \cmidrule(lr){8-10}
         & \scriptsize $<$8\,mm & \scriptsize 8--16\,mm & \scriptsize $\geq$16\,mm & \scriptsize $<$8\,mm & \scriptsize 8--16\,mm & \scriptsize $\geq$16\,mm & \scriptsize $<$8\,mm & \scriptsize 8--16\,mm & \scriptsize $\geq$16\,mm \\
        \midrule
        SAT-Pro~\cite{zhao2025sat} & 0.6 & 2.5 & 4.5 & 0.7 & 4.9 & 9.0 & 0.5 & 0.3 & 0.1 \\
        Text3DSAM~\cite{xin2025text3dsam} & 0.1 & 0.8 & 9.1 & 0.1 & 1.0 & 7.9 & 0.0 & 0.6 & 10.2 \\
        SegVol~\cite{du2024segvol} & 1.1 & 7.0 & 17.3 & 2.2 & 11.2 & 23.8 & 0.2 & 3.0 & 10.9 \\
        MedSAM3~\cite{liu2025medsam3} & 3.6 & 15.7 & 35.9 & 5.5 & 24.8 & 51.2 & 2.0 & 7.2 & 20.8 \\
        BiomedParse~v2~\cite{zhao2025biomedparse,zhao2025boltzformer,biomedparsev2026} & \underline{12.8} & 24.3 & 48.1 & \textbf{21.0} & \textbf{37.4} & \textbf{62.0} & 6.0 & 12.0 & 34.3 \\
        VoxTell~\cite{rokuss2025voxtell} & 10.2 & \underline{33.0} & \underline{54.4} & 6.7 & 31.8 & \underline{59.4} & \underline{13.1} & \underline{34.1} & \underline{49.4} \\
        \midrule
        nnInteractive Agent~\cite{isensee2026nninteractiveagent,isensee2025nninteractive,anthropic2026opus55} & \textbf{20.8} & \textbf{37.1} & \textbf{58.8} & \underline{14.3} & \underline{34.3} & 58.5 & \textbf{26.3} & \textbf{39.8} & \textbf{59.2} \\
        \bottomrule
    \end{tabular}
    }

    \vspace{0.8em}
    \resizebox{\ifdim\width>\columnwidth\columnwidth\else\width\fi}{!}{%
    \begin{tabular}{l|ccc|ccc|ccc}
        \toprule
        \multicolumn{1}{c|}{\multirow{2}{*}[-\dimexpr(\aboverulesep+\cmidrulewidth+\belowrulesep)*1/2+1.3pt\relax]{\normalsize\textbf{F1}}} & \multicolumn{3}{c|}{\textbf{All prompts}} & \multicolumn{3}{c|}{\textbf{Whole organ}} & \multicolumn{3}{c}{\textbf{Grounded}} \\
        \cmidrule(lr){2-4} \cmidrule(lr){5-7} \cmidrule(lr){8-10}
         & \scriptsize $<$8\,mm & \scriptsize 8--16\,mm & \scriptsize $\geq$16\,mm & \scriptsize $<$8\,mm & \scriptsize 8--16\,mm & \scriptsize $\geq$16\,mm & \scriptsize $<$8\,mm & \scriptsize 8--16\,mm & \scriptsize $\geq$16\,mm \\
        \midrule
        SAT-Pro~\cite{zhao2025sat} & 1.2 & 3.4 & 5.2 & 1.5 & 6.9 & 10.5 & 0.8 & 0.2 & 0.0 \\
        Text3DSAM~\cite{xin2025text3dsam} & 0.0 & 1.8 & 12.0 & 0.0 & 2.6 & 11.6 & 0.0 & 1.2 & 12.4 \\
        SegVol~\cite{du2024segvol} & 0.3 & 6.9 & 22.1 & 0.5 & 10.5 & 29.4 & 0.1 & 3.5 & 14.9 \\
        MedSAM3~\cite{liu2025medsam3} & 2.2 & 4.8 & 19.8 & 2.3 & 5.6 & 22.8 & 2.2 & 3.9 & 16.8 \\
        BiomedParse~v2~\cite{zhao2025biomedparse,zhao2025boltzformer,biomedparsev2026} & 1.5 & 12.9 & 39.6 & 2.8 & 19.9 & 47.2 & 0.5 & 6.3 & 32.0 \\
        VoxTell~\cite{rokuss2025voxtell} & \underline{18.1} & \underline{46.5} & \underline{69.7} & \underline{13.8} & \underline{45.3} & \textbf{73.5} & \underline{21.7} & \underline{47.6} & \underline{66.0} \\
        \midrule
        nnInteractive Agent~\cite{isensee2026nninteractiveagent,isensee2025nninteractive,anthropic2026opus55} & \textbf{34.4} & \textbf{52.3} & \textbf{73.2} & \textbf{29.1} & \textbf{48.3} & \underline{71.5} & \textbf{38.7} & \textbf{56.0} & \textbf{74.9} \\
        \bottomrule
    \end{tabular}
    }
    \label{tab:sizes-short}
\end{table}

\begin{table}[t]
    \centering

    \caption{\textbf{Segmentation results by lesion size, short split.} Dice (\%), per organ. Lesions binned by their size. Gray figures: fewer than 5 targets, not ranked.}
    \fontsize{8}{9.6}\selectfont
    \setlength{\tabcolsep}{1pt}
    \resizebox{\ifdim\width>\columnwidth\columnwidth\else\width\fi}{!}{%
    \begin{tabular}{l|ccc|ccc|ccc}
        \toprule
        \multicolumn{1}{c|}{\multirow{2}{*}[-\dimexpr(\aboverulesep+\cmidrulewidth+\belowrulesep)*1/2+1.3pt\relax]{\normalsize\textbf{Dice}}} & \multicolumn{3}{c|}{\textbf{All prompts}} & \multicolumn{3}{c|}{\textbf{Whole organ}} & \multicolumn{3}{c}{\textbf{Grounded}} \\
        \cmidrule(lr){2-4} \cmidrule(lr){5-7} \cmidrule(lr){8-10}
         & \scriptsize $<$8\,mm & \scriptsize 8--16\,mm & \scriptsize $\geq$16\,mm & \scriptsize $<$8\,mm & \scriptsize 8--16\,mm & \scriptsize $\geq$16\,mm & \scriptsize $<$8\,mm & \scriptsize 8--16\,mm & \scriptsize $\geq$16\,mm \\
        \midrule
        \rowcolor{gray!12}\multicolumn{10}{l}{\textbf{Lung}} \\
        SAT-Pro~\cite{zhao2025sat} & 0.3 & 1.4 & 3.5 & 0.6 & 3.2 & 7.1 & 0.0 & 0.0 & 0.0 \\
        Text3DSAM~\cite{xin2025text3dsam} & 0.0 & 0.1 & 0.2 & 0.0 & 0.1 & 0.1 & 0.0 & 0.1 & 0.3 \\
        SegVol~\cite{du2024segvol} & 0.4 & 3.1 & 30.4 & 0.7 & 2.5 & 40.3 & 0.2 & 3.6 & 21.0 \\
        MedSAM3~\cite{liu2025medsam3} & 10.1 & 25.0 & 42.7 & 17.1 & 38.4 & 52.1 & 5.0 & 14.7 & 33.8 \\
        BiomedParse~v2~\cite{zhao2025biomedparse,zhao2025boltzformer,biomedparsev2026} & \textbf{36.0} & \underline{43.6} & 55.3 & \textbf{66.2} & \textbf{81.3} & \underline{83.9} & 14.0 & 14.7 & 28.5 \\
        VoxTell~\cite{rokuss2025voxtell} & 16.8 & 43.5 & \underline{69.9} & 8.3 & 39.6 & 66.4 & \underline{23.1} & \underline{46.4} & \underline{73.1} \\
        \midrule
        nnInteractive Agent~\cite{isensee2026nninteractiveagent,isensee2025nninteractive,anthropic2026opus55} & \underline{35.5} & \textbf{58.6} & \textbf{83.9} & \underline{31.2} & \underline{54.9} & \textbf{86.8} & \textbf{38.6} & \textbf{61.4} & \textbf{81.2} \\
        \midrule
        \rowcolor{gray!12}\multicolumn{10}{l}{\textbf{Liver}} \\
        SAT-Pro~\cite{zhao2025sat} & 1.5 & 4.7 & 12.4 & 1.2 & 9.0 & 23.1 & 1.7 & 0.9 & 0.5 \\
        Text3DSAM~\cite{xin2025text3dsam} & 0.1 & 0.8 & 6.0 & 0.2 & 1.4 & 8.4 & 0.0 & 0.3 & 3.3 \\
        SegVol~\cite{du2024segvol} & 2.0 & 12.3 & 29.1 & 4.1 & 20.3 & 43.2 & 0.3 & 5.2 & 13.2 \\
        MedSAM3~\cite{liu2025medsam3} & 1.6 & 20.2 & 43.8 & 2.6 & 28.6 & 56.4 & 0.8 & 12.8 & 29.6 \\
        BiomedParse~v2~\cite{zhao2025biomedparse,zhao2025boltzformer,biomedparsev2026} & 4.5 & 24.0 & 43.9 & 8.2 & 37.4 & 63.0 & 1.5 & 12.2 & 22.7 \\
        VoxTell~\cite{rokuss2025voxtell} & \underline{10.5} & \textbf{43.1} & \underline{56.5} & \underline{8.6} & \textbf{42.4} & \underline{64.9} & \underline{12.1} & \textbf{43.6} & \underline{47.1} \\
        \midrule
        nnInteractive Agent~\cite{isensee2026nninteractiveagent,isensee2025nninteractive,anthropic2026opus55} & \textbf{18.9} & \underline{39.9} & \textbf{59.8} & \textbf{9.3} & \underline{38.6} & \textbf{65.5} & \textbf{26.9} & \underline{41.1} & \textbf{53.4} \\
        \midrule
        \rowcolor{gray!12}\multicolumn{10}{l}{\textbf{Kidney}} \\
        SAT-Pro~\cite{zhao2025sat} & 0.0 & 0.0 & 0.0 & 0.0 & 0.0 & 0.0 & 0.0 & 0.0 & 0.0 \\
        Text3DSAM~\cite{xin2025text3dsam} & 0.1 & 0.7 & 9.9 & 0.0 & 0.7 & 5.9 & 0.1 & 0.7 & 13.3 \\
        SegVol~\cite{du2024segvol} & 0.3 & 1.3 & 6.5 & 0.6 & 1.6 & 8.0 & 0.1 & 1.1 & 5.3 \\
        MedSAM3~\cite{liu2025medsam3} & 0.6 & 9.6 & 38.0 & 1.2 & 19.3 & 57.4 & 0.1 & 0.8 & 21.2 \\
        BiomedParse~v2~\cite{zhao2025biomedparse,zhao2025boltzformer,biomedparsev2026} & \underline{4.2} & 23.8 & 60.0 & \underline{6.1} & \textbf{34.6} & \textbf{75.3} & 2.4 & 14.0 & 46.7 \\
        VoxTell~\cite{rokuss2025voxtell} & 3.8 & \underline{26.5} & \underline{64.0} & 2.6 & 22.1 & \underline{68.5} & \underline{4.9} & \underline{30.4} & \underline{60.1} \\
        \midrule
        nnInteractive Agent~\cite{isensee2026nninteractiveagent,isensee2025nninteractive,anthropic2026opus55} & \textbf{11.9} & \textbf{35.5} & \textbf{68.5} & \textbf{9.2} & \underline{31.7} & 65.7 & \textbf{14.4} & \textbf{38.9} & \textbf{71.0} \\
        \midrule
        \rowcolor{gray!12}\multicolumn{10}{l}{\textbf{Pancreas}} \\
        SAT-Pro~\cite{zhao2025sat} & 0.0 & 1.3 & 2.4 & \textcolor{gray}{0.0} & 2.2 & 4.6 & \textcolor{gray}{0.0} & 0.0 & 0.0 \\
        Text3DSAM~\cite{xin2025text3dsam} & 0.3 & 1.4 & 13.8 & \textcolor{gray}{0.4} & 1.3 & 13.5 & \textcolor{gray}{0.2} & 1.5 & 14.2 \\
        SegVol~\cite{du2024segvol} & 0.0 & 4.2 & 20.4 & \textcolor{gray}{0.0} & 5.3 & 22.1 & \textcolor{gray}{0.0} & 2.6 & 18.4 \\
        MedSAM3~\cite{liu2025medsam3} & 0.2 & \underline{7.0} & 22.9 & \textcolor{gray}{0.3} & \textbf{11.4} & \underline{33.7} & \textcolor{gray}{0.0} & 0.7 & 10.6 \\
        BiomedParse~v2~\cite{zhao2025biomedparse,zhao2025boltzformer,biomedparsev2026} & 3.2 & 4.4 & 25.3 & \textcolor{gray}{5.2} & \underline{6.0} & 29.0 & \textcolor{gray}{0.2} & 2.2 & 21.1 \\
        VoxTell~\cite{rokuss2025voxtell} & \underline{9.2} & 4.1 & \textbf{34.9} & \textcolor{gray}{15.3} & 4.9 & \textbf{36.2} & \textcolor{gray}{0.0} & \underline{3.0} & \underline{33.3} \\
        \midrule
        nnInteractive Agent~\cite{isensee2026nninteractiveagent,isensee2025nninteractive,anthropic2026opus55} & \textbf{12.3} & \textbf{7.1} & \underline{32.1} & \textcolor{gray}{0.0} & 5.2 & 26.6 & \textcolor{gray}{30.6} & \textbf{9.9} & \textbf{38.3} \\
        \midrule
        \rowcolor{gray!12}\multicolumn{10}{l}{\textbf{Colon}} \\
        SAT-Pro~\cite{zhao2025sat} & \textcolor{gray}{0.0} & \textcolor{gray}{0.0} & 2.0 & \textcolor{gray}{0.0} & \textcolor{gray}{0.0} & 3.7 & \textcolor{gray}{0.0} & \textcolor{gray}{0.0} & 0.0 \\
        Text3DSAM~\cite{xin2025text3dsam} & \textcolor{gray}{0.0} & \textcolor{gray}{1.0} & 5.6 & \textcolor{gray}{0.0} & \textcolor{gray}{1.8} & 6.8 & \textcolor{gray}{0.0} & \textcolor{gray}{0.3} & 4.1 \\
        SegVol~\cite{du2024segvol} & \textcolor{gray}{0.0} & \textcolor{gray}{0.0} & 13.3 & \textcolor{gray}{0.0} & \textcolor{gray}{0.0} & 12.8 & \textcolor{gray}{0.0} & \textcolor{gray}{0.0} & 13.9 \\
        MedSAM3~\cite{liu2025medsam3} & \textcolor{gray}{0.0} & \textcolor{gray}{0.0} & 16.7 & \textcolor{gray}{0.1} & \textcolor{gray}{0.0} & 22.5 & \textcolor{gray}{0.0} & \textcolor{gray}{0.0} & 10.2 \\
        BiomedParse~v2~\cite{zhao2025biomedparse,zhao2025boltzformer,biomedparsev2026} & \textcolor{gray}{0.0} & \textcolor{gray}{1.2} & \underline{36.7} & \textcolor{gray}{0.0} & \textcolor{gray}{2.3} & \textbf{46.3} & \textcolor{gray}{0.0} & \textcolor{gray}{0.0} & \underline{26.0} \\
        VoxTell~\cite{rokuss2025voxtell} & \textcolor{gray}{0.1} & \textcolor{gray}{0.0} & 13.0 & \textcolor{gray}{0.2} & \textcolor{gray}{0.0} & 20.8 & \textcolor{gray}{0.0} & \textcolor{gray}{0.0} & 4.3 \\
        \midrule
        nnInteractive Agent~\cite{isensee2026nninteractiveagent,isensee2025nninteractive,anthropic2026opus55} & \textcolor{gray}{0.0} & \textcolor{gray}{0.0} & \textbf{39.9} & \textcolor{gray}{0.0} & \textcolor{gray}{0.0} & \underline{41.8} & \textcolor{gray}{0.0} & \textcolor{gray}{0.0} & \textbf{37.7} \\
        \bottomrule
    \end{tabular}
    }
    \label{tab:sizes-short-by-organ-dice}
\end{table}

\begin{table}[t]
    \centering

    \caption{\textbf{Segmentation results by lesion size, short split.} F1 (\%), per organ. Lesions binned by their size. Gray figures: fewer than 5 targets, not ranked.}
    \fontsize{8}{9.6}\selectfont
    \setlength{\tabcolsep}{1pt}
    \resizebox{\ifdim\width>\columnwidth\columnwidth\else\width\fi}{!}{%
    \begin{tabular}{l|ccc|ccc|ccc}
        \toprule
        \multicolumn{1}{c|}{\multirow{2}{*}[-\dimexpr(\aboverulesep+\cmidrulewidth+\belowrulesep)*1/2+1.3pt\relax]{\normalsize\textbf{F1}}} & \multicolumn{3}{c|}{\textbf{All prompts}} & \multicolumn{3}{c|}{\textbf{Whole organ}} & \multicolumn{3}{c}{\textbf{Grounded}} \\
        \cmidrule(lr){2-4} \cmidrule(lr){5-7} \cmidrule(lr){8-10}
         & \scriptsize $<$8\,mm & \scriptsize 8--16\,mm & \scriptsize $\geq$16\,mm & \scriptsize $<$8\,mm & \scriptsize 8--16\,mm & \scriptsize $\geq$16\,mm & \scriptsize $<$8\,mm & \scriptsize 8--16\,mm & \scriptsize $\geq$16\,mm \\
        \midrule
        \rowcolor{gray!12}\multicolumn{10}{l}{\textbf{Lung}} \\
        SAT-Pro~\cite{zhao2025sat} & 0.6 & 2.9 & 6.5 & 1.5 & 6.6 & 13.3 & 0.0 & 0.0 & 0.0 \\
        Text3DSAM~\cite{xin2025text3dsam} & 0.0 & 0.0 & 0.0 & 0.0 & 0.0 & 0.0 & 0.0 & 0.0 & 0.0 \\
        SegVol~\cite{du2024segvol} & 0.0 & 4.5 & 38.7 & 0.0 & 4.5 & 52.2 & 0.0 & 4.5 & 26.0 \\
        MedSAM3~\cite{liu2025medsam3} & 3.9 & 9.2 & 27.9 & 3.8 & 8.9 & 18.6 & 4.0 & 9.3 & 36.5 \\
        BiomedParse~v2~\cite{zhao2025biomedparse,zhao2025boltzformer,biomedparsev2026} & 1.9 & 17.7 & 52.9 & 3.7 & 31.6 & 72.7 & 0.5 & 7.0 & 34.5 \\
        VoxTell~\cite{rokuss2025voxtell} & \underline{29.1} & \underline{62.5} & \underline{82.8} & \underline{18.3} & \underline{62.1} & \underline{75.6} & \underline{37.0} & \underline{62.9} & \underline{89.6} \\
        \midrule
        nnInteractive Agent~\cite{isensee2026nninteractiveagent,isensee2025nninteractive,anthropic2026opus55} & \textbf{49.2} & \textbf{78.5} & \textbf{97.1} & \textbf{45.4} & \textbf{74.3} & \textbf{100.0} & \textbf{51.9} & \textbf{81.7} & \textbf{94.4} \\
        \midrule
        \rowcolor{gray!12}\multicolumn{10}{l}{\textbf{Liver}} \\
        SAT-Pro~\cite{zhao2025sat} & 3.2 & 7.9 & 17.9 & 3.7 & 16.2 & 33.9 & 2.8 & 0.5 & 0.0 \\
        Text3DSAM~\cite{xin2025text3dsam} & 0.0 & 1.6 & 12.6 & 0.0 & 3.0 & 17.9 & 0.0 & 0.4 & 6.7 \\
        SegVol~\cite{du2024segvol} & 1.0 & 14.3 & 37.7 & 1.8 & 22.9 & 54.0 & 0.3 & 6.7 & 19.3 \\
        MedSAM3~\cite{liu2025medsam3} & 2.3 & 5.9 & 25.8 & 2.5 & 7.8 & 29.0 & 2.1 & 4.1 & 22.2 \\
        BiomedParse~v2~\cite{zhao2025biomedparse,zhao2025boltzformer,biomedparsev2026} & 2.2 & 16.4 & 38.1 & 4.8 & 27.5 & 56.4 & 0.1 & 6.6 & 17.7 \\
        VoxTell~\cite{rokuss2025voxtell} & \underline{22.1} & \textbf{67.3} & \textbf{77.0} & \underline{21.1} & \textbf{77.1} & \textbf{90.1} & \underline{22.9} & \underline{58.6} & \underline{62.3} \\
        \midrule
        nnInteractive Agent~\cite{isensee2026nninteractiveagent,isensee2025nninteractive,anthropic2026opus55} & \textbf{35.6} & \underline{59.6} & \underline{76.7} & \textbf{27.6} & \underline{59.6} & \underline{83.7} & \textbf{42.3} & \textbf{59.6} & \textbf{68.8} \\
        \midrule
        \rowcolor{gray!12}\multicolumn{10}{l}{\textbf{Kidney}} \\
        SAT-Pro~\cite{zhao2025sat} & 0.0 & 0.0 & 0.0 & 0.0 & 0.0 & 0.0 & 0.0 & 0.0 & 0.0 \\
        Text3DSAM~\cite{xin2025text3dsam} & 0.0 & 3.1 & 12.8 & 0.0 & 3.3 & 8.7 & 0.0 & 2.8 & 16.4 \\
        SegVol~\cite{du2024segvol} & 0.0 & 2.1 & 9.0 & 0.0 & 3.0 & 12.3 & 0.0 & 1.3 & 6.1 \\
        MedSAM3~\cite{liu2025medsam3} & 0.8 & 3.2 & 17.0 & 1.1 & 4.5 & 21.3 & 0.5 & 2.1 & 13.2 \\
        BiomedParse~v2~\cite{zhao2025biomedparse,zhao2025boltzformer,biomedparsev2026} & 0.7 & 11.3 & 42.3 & 0.8 & 15.5 & 45.1 & 0.7 & 7.4 & 39.9 \\
        VoxTell~\cite{rokuss2025voxtell} & \underline{5.8} & \underline{37.8} & \underline{79.3} & \underline{4.5} & \underline{28.8} & \underline{81.3} & \underline{7.0} & \underline{46.0} & \underline{77.6} \\
        \midrule
        nnInteractive Agent~\cite{isensee2026nninteractiveagent,isensee2025nninteractive,anthropic2026opus55} & \textbf{21.7} & \textbf{53.0} & \textbf{86.2} & \textbf{19.5} & \textbf{49.0} & \textbf{83.5} & \textbf{23.6} & \textbf{56.7} & \textbf{88.6} \\
        \midrule
        \rowcolor{gray!12}\multicolumn{10}{l}{\textbf{Pancreas}} \\
        SAT-Pro~\cite{zhao2025sat} & 0.0 & 2.7 & 3.5 & \textcolor{gray}{0.0} & 4.5 & 6.7 & \textcolor{gray}{0.0} & 0.0 & 0.0 \\
        Text3DSAM~\cite{xin2025text3dsam} & 0.0 & 1.3 & 14.4 & \textcolor{gray}{0.0} & 2.3 & 14.7 & \textcolor{gray}{0.0} & 0.0 & 14.1 \\
        SegVol~\cite{du2024segvol} & 0.0 & 4.9 & 30.7 & \textcolor{gray}{0.0} & 8.3 & 34.1 & \textcolor{gray}{0.0} & 0.0 & 26.8 \\
        MedSAM3~\cite{liu2025medsam3} & 0.0 & 1.7 & 20.9 & \textcolor{gray}{0.0} & 1.7 & 23.8 & \textcolor{gray}{0.0} & 1.8 & 17.5 \\
        BiomedParse~v2~\cite{zhao2025biomedparse,zhao2025boltzformer,biomedparsev2026} & 0.0 & 4.4 & 37.1 & \textcolor{gray}{0.0} & 6.9 & \underline{43.7} & \textcolor{gray}{0.0} & 0.8 & 29.7 \\
        VoxTell~\cite{rokuss2025voxtell} & \textbf{20.0} & \underline{7.1} & \textbf{55.4} & \textcolor{gray}{33.3} & \textbf{10.6} & \textbf{56.2} & \textcolor{gray}{0.0} & \underline{2.2} & \textbf{54.5} \\
        \midrule
        nnInteractive Agent~\cite{isensee2026nninteractiveagent,isensee2025nninteractive,anthropic2026opus55} & \textbf{20.0} & \textbf{9.3} & \underline{43.6} & \textcolor{gray}{0.0} & \underline{9.1} & 36.7 & \textcolor{gray}{50.0} & \textbf{9.7} & \underline{51.5} \\
        \midrule
        \rowcolor{gray!12}\multicolumn{10}{l}{\textbf{Colon}} \\
        SAT-Pro~\cite{zhao2025sat} & \textcolor{gray}{0.0} & \textcolor{gray}{0.0} & 2.1 & \textcolor{gray}{0.0} & \textcolor{gray}{0.0} & 4.0 & \textcolor{gray}{0.0} & \textcolor{gray}{0.0} & 0.0 \\
        Text3DSAM~\cite{xin2025text3dsam} & \textcolor{gray}{0.0} & \textcolor{gray}{0.0} & 4.6 & \textcolor{gray}{0.0} & \textcolor{gray}{0.0} & 5.2 & \textcolor{gray}{0.0} & \textcolor{gray}{0.0} & 3.8 \\
        SegVol~\cite{du2024segvol} & \textcolor{gray}{0.0} & \textcolor{gray}{0.0} & 16.7 & \textcolor{gray}{0.0} & \textcolor{gray}{0.0} & 15.0 & \textcolor{gray}{0.0} & \textcolor{gray}{0.0} & 18.5 \\
        MedSAM3~\cite{liu2025medsam3} & \textcolor{gray}{0.0} & \textcolor{gray}{0.0} & 7.6 & \textcolor{gray}{0.0} & \textcolor{gray}{0.0} & 8.5 & \textcolor{gray}{0.0} & \textcolor{gray}{0.0} & 6.7 \\
        BiomedParse~v2~\cite{zhao2025biomedparse,zhao2025boltzformer,biomedparsev2026} & \textcolor{gray}{0.0} & \textcolor{gray}{0.0} & \underline{22.7} & \textcolor{gray}{0.0} & \textcolor{gray}{0.0} & 20.2 & \textcolor{gray}{0.0} & \textcolor{gray}{0.0} & \underline{25.4} \\
        VoxTell~\cite{rokuss2025voxtell} & \textcolor{gray}{0.0} & \textcolor{gray}{0.0} & 13.7 & \textcolor{gray}{0.0} & \textcolor{gray}{0.0} & \underline{22.7} & \textcolor{gray}{0.0} & \textcolor{gray}{0.0} & 3.7 \\
        \midrule
        nnInteractive Agent~\cite{isensee2026nninteractiveagent,isensee2025nninteractive,anthropic2026opus55} & \textcolor{gray}{0.0} & \textcolor{gray}{0.0} & \textbf{52.6} & \textcolor{gray}{0.0} & \textcolor{gray}{0.0} & \textbf{55.0} & \textcolor{gray}{0.0} & \textcolor{gray}{0.0} & \textbf{50.0} \\
        \bottomrule
    \end{tabular}
    }
    \label{tab:sizes-short-by-organ-f1}
\end{table}

\subsubsection{Fine-Tuning Setup}
\label{sec:app-seg-ft-setup}
\noindent\textbf{Dataset and setup.} All the models of this section are trained on the training split of \dataset, that is 3{,}229 scans and 47{,}727 (scan, prompt) pairs, each prompt having its own mask.
The test split is only used for the final evaluation: the last checkpoint of each run is evaluated (nnU-Net: its best-validation one), none is selected on test, and each model of the main tables is a single run.
Tab.~\ref{tab:ft-setup} lists the settings that differ between VoxTell, SAT-Pro, SegVol and nnFoundation-CNN; the rest is shared. From its original training procedure, each model keeps its text encoder, frozen, and its inputs as at inference (resampling and intensity normalization; SegVol, its zoom-out and zoom-in views); the objective and optimization below are shared.

\noindent\textbf{Prompts.} A prompt is encoded verbatim, without a template, by the model's own text encoder, which stays frozen: its embeddings are computed once and cached. Everything else in the network is trained.

\noindent\textbf{Training views.} A view is a window of a scan, resampled and normalized as at inference, that contains a random voxel of the mask of a randomly chosen prompt of the scan.
    Up to $K$ prompts of the scan are drawn at random for the view (Tab.~\ref{tab:ft-setup}); a prompt whose mask lies entirely outside the window is left out of that view, not trained as a negative.
    Axial rotations of up to $20^\circ$ are applied with probability~0.5.

\noindent\textbf{Objective and optimization.} The loss is the sum of the soft Dice loss and the binary cross-entropy of each prompt's mask, averaged over the prompts of the view.
    We use AdamW with PyTorch's defaults (weight decay $0.01$) and a single learning rate, a linear warm-up followed by a cosine decay to $10^{-8}$, gradient clipping at 1 and bf16 mixed precision, on 4~NVIDIA GH200 GPUs, data parallel, with a global batch of 16 scans per step.

\noindent\textbf{Model specifics.} The models differ as follows:
\begin{itemize}
    \item VoxTell~\cite{rokuss2025voxtell}, SAT-Pro~\cite{zhao2025sat} and SegVol~\cite{du2024segvol} are fine-tuned end to end from their released weights: every parameter but the text encoder's is updated, not only a head or the decoder.
    Their hyperparameters were set once and not tuned, and are the same for the three (peak learning rate $10^{-4}$, 16{,}200 steps, that is about 80 views per scan).
    SegVol keeps its own zoom-out and zoom-in views: one view in four is the whole scan resized to its input, the others are windows at its native spacing, and it is evaluated with its own zoom-out then zoom-in procedure, whereas VoxTell and SAT-Pro are evaluated with a sliding window at the scale they were trained at.
    \item nnFoundation-CNN is a ResEnc-L whose encoder is pretrained with a masked autoencoder~\cite{ulrich2026nnfoundation}, and whose decoder is nnU-Net's U-Net decoder on the six encoder stages, with its last $1{\times}1{\times}1$ convolution replaced by a dot product:
    the prompt embedding goes through a linear layer and an MLP to a 32-dimensional vector, which is multiplied with the 32 full-resolution feature channels to give the mask logits.
    Each prompt is thus decoded on its own, and text and image meet only there.
    Encoder, decoder and text layers are all trained with the same learning rate, $10^{-3}$.
    The text encoder of the models of the main tables is EmbeddingGemma-300M (medical)~\cite{vera2025embeddinggemma,aarsen2025embeddinggemmamedical}. App.~\ref{sec:app-seg-te} shows the performance with other text encoders.
    \item nnU-Net~\cite{isensee2021nnu,isensee2024nnu} is trained from scratch for 1{,}000 epochs on the same training scans using the official nnU-Net framework, with the validation splits of the benchmark as its validation set, and its best-validation checkpoint is evaluated.
\end{itemize}

The prompt categories are not balanced in training (Tab.~\ref{tab:dataset-prompts}): position-required prompts make up 5.4\% of the 47{,}727 training prompts, and bilateral prompts naming several lesions 1.1\%.

\begin{table}[t]
\centering\footnotesize
\setlength{\tabcolsep}{3pt}
\caption{Fine-tuning settings that differ between models. \emph{Window}: training input, in voxels; $K$: prompts per view, at most; \emph{Batch}: GPUs $\times$ per GPU $\times$ accumulation steps; \emph{LR}: peak, after a linear warm-up of 300 steps (2{,}000 for nnFoundation-CNN).}
\label{tab:ft-setup}
\resizebox{\columnwidth}{!}{%
\begin{tabular}{@{}lllcccc@{}}
\toprule
Model & Window & Spacing (mm) & $K$ & Batch & Steps & LR \\
\midrule
VoxTell & $192^3$ & 1 & 8 & $4{\times}2{\times}2$ & 16.2k & $10^{-4}$ \\
SAT-Pro & $96{\times}288^2$ & $3{\times}1{\times}1$ & 8 & $4{\times}1{\times}4$ & 16.2k & $10^{-4}$ \\
SegVol & $32{\times}256^2$ & native & 8 & $4{\times}4{\times}1$ & 16.2k & $10^{-4}$ \\
nnFoundation-CNN & $192^3$ & 1 & 5 & $4{\times}4{\times}1$ & 50k & $10^{-3}$ \\
\bottomrule
\end{tabular}}
\end{table}

\subsubsection{Supervised Results}
\label{sec:app-seg-ft}
Tab.~\ref{tab:ft-results-short} to~\ref{tab:ft-sizes-single-by-organ-f1} complete the supervised results of Tab.~\ref{tab:ft-results-single}. Note that nnU-Net is not text-prompted and is evaluated on all prompts with whole-organ predictions. More specifically:
\begin{itemize}
    \item Tab.~\ref{tab:ft-results-short} details the Dice and F1 results on the short split. These are comparable to nnInteractive Agent zero-shot results in Tab.~\ref{tab:zero-shot-short}, showing that VoxTell closes the gap after fine-tuning.
    \item Tab.~\ref{tab:ft-per-organ-single} details the Dice and F1 of whole-organ and grounded prompts for each organ.
    \item Tab.~\ref{tab:ft-categories-single} details the Dice and F1 by prompt category pooled over organs, while Tab.~\ref{tab:ft-categories-single-by-organ-dice} and~\ref{tab:ft-categories-single-by-organ-f1} give them for each organ.
    \item Tab.~\ref{tab:ft-benefit-categories-full} and~\ref{tab:ft-benefit-categories-short} detail the grounding benefit (Dice and F1) by prompt category pooled over organs on the full and short split, respectively, while Tab.~\ref{tab:ft-benefit-categories-single-by-organ-dice} and~\ref{tab:ft-benefit-categories-single-by-organ-f1} give them for each organ.
    \item Tab.~\ref{tab:ft-sizes-single} details the Dice and F1 by lesion size pooled over organs, while Tab.~\ref{tab:ft-sizes-single-by-organ-dice} and~\ref{tab:ft-sizes-single-by-organ-f1} give them for each organ.
\end{itemize}

\noindent\textbf{Grounded prompts after fine-tuning.} On the short split, fine-tuned VoxTell scores almost as well on grounded prompts as on whole-organ ones (56.0 against 57.5 Dice, 62.8 against 61.4 $F_1$; Tab.~\ref{tab:ft-results-short}), and exceeds the zero-shot agent on every score but the $F_1$ benefit (+13.8 against +14.9).

\noindent\textbf{What fine-tuning teaches.} Size is the cue fine-tuning teaches most: VoxTell's benefit on region-and-size prompts rises from +1.6 to +19.9 Dice, the largest increase of any category (Tab.~\ref{tab:ft-benefit-categories-full}). Position within a region stays the hardest: 27.7 Dice and 30.8 $F_1$ on position-required prompts, against 54.5 and 62.0 on single-lesion region prompts (Tab.~\ref{tab:ft-categories-single}). Bilateral prompts bring every model at most +2.2 points.

\noindent\textbf{Where a late fusion fails.} nnFoundation-CNN, whose prompt meets the image only in a final dot product, draws its benefit from liver regions and lesion sizes (Tab.~\ref{tab:ft-benefit-categories-single-by-organ-dice}): +12.3 Dice on liver region prompts and +13.4 on kidney size prompts, but within $\pm$0.5 in every lung category and +0.1 on the side of a kidney lesion. SAT-Pro, SegVol and VoxTell all gain in the lungs, VoxTell by +2.1 to +19.3 Dice. Either the full-resolution features of the dot product do not carry side and lobe, or the text embeddings barely separate them.

\noindent\textbf{Organs and sizes.} In the pancreas and colon, where only the size singles a lesion out, no fine-tuned model gains more than 4.3 Dice points (Tab.~\ref{tab:ft-benefit-categories-single-by-organ-dice}). Fine-tuning helps small lesions most: VoxTell's $F_1$ on lesions under 8\,mm rises by 31.4 points (21.4 to 52.8), against 13.1 above 16\,mm (Tab.~\ref{tab:ft-sizes-single}).

\begin{table*}[t]
    \centering

    \caption{\textbf{Fine-tuned segmentation results, short split.} Dice / F1 (\%). \emph{Whole organ}: prompts naming all lesions of an organ; \emph{Grounded}: prompts naming specific lesions; \emph{Grounded (whole-organ pred.)}: Whole organ predictions scored on the Grounded prompts; \emph{Grounding benefit}: Grounded minus Grounded (whole-organ pred.). Best in \textbf{bold}, second \underline{underlined}. \up{} / \down{}: change compared to the zero-shot model.}
    \fontsize{8}{9.6}\selectfont
    \setlength{\tabcolsep}{1pt}
    \resizebox{\ifdim\width>\textwidth\textwidth\else\width\fi}{!}{%
    \begin{tabular}{l|ccc|cc}
        \toprule
        \multicolumn{1}{c|}{\multirow{2}{*}[-\dimexpr(\aboverulesep+\cmidrulewidth+\belowrulesep)*0/2+1.3pt\relax]{\normalsize\textbf{Dice / F1}}} & \multirow{2}{*}[-\dimexpr(\aboverulesep+\cmidrulewidth+\belowrulesep)*0/2+1.3pt\relax]{\textbf{All prompts}} & \multirow{2}{*}[-\dimexpr(\aboverulesep+\cmidrulewidth+\belowrulesep)*0/2+1.3pt\relax]{\textbf{Whole organ}} & \multirow{2}{*}[-\dimexpr(\aboverulesep+\cmidrulewidth+\belowrulesep)*0/2+1.3pt\relax]{\textbf{Grounded}} & \textbf{Grounded} & \cellcolor{blue!5}\textbf{Grounding} \\
         &  &  &  & \textbf{(whole-organ pred.)} & \cellcolor{blue!5}\textbf{benefit} \\
        \midrule
        nnU-Net~\cite{isensee2021nnu,isensee2024nnu} & 44.7 / 45.0 & 51.5 / 51.1 & 39.4 / 40.2 & 39.4 / 40.2 & \cellcolor{blue!5}0.0 / 0.0 \\
        \midrule
        nnFoundation-CNN~\cite{ulrich2026nnfoundation,vera2025embeddinggemma,aarsen2025embeddinggemmamedical} & \underline{49.4} / 51.6 & \underline{53.7} / 55.4 & \underline{46.1} / 48.6 & \underline{41.4} / 44.0 & \cellcolor{blue!5}+4.7 / +4.6 \\
        \midrule
        SAT-Pro~\cite{zhao2025sat} & 48.2\,\up{45.2} / \underline{56.5}\,\up{53.4} & 52.0\,\up{45.5} / \underline{59.5}\,\up{52.8} & 45.3\,\up{45.0} / \underline{54.2}\,\up{53.9} & 40.2\,\up{36.2} / \underline{47.9}\,\up{43.2} & \cellcolor{blue!5}+5.1\,\up{8.8} / +6.3\,\up{10.7} \\
        SegVol~\cite{du2024segvol} & 41.1\,\up{32.3} / 39.5\,\up{33.1} & 42.8\,\up{29.9} / 39.8\,\up{30.0} & 39.7\,\up{34.0} / 39.2\,\up{35.5} & 32.5\,\up{22.8} / 31.7\,\up{24.2} & \cellcolor{blue!5}\underline{+7.2}\,\up{11.2} / \underline{+7.5}\,\up{11.3} \\
        VoxTell~\cite{rokuss2025voxtell} & \textbf{56.6}\,\up{19.0} / \textbf{62.2}\,\up{19.6} & \textbf{57.5}\,\up{15.9} / \textbf{61.4}\,\up{17.8} & \textbf{56.0}\,\up{21.5} / \textbf{62.8}\,\up{21.0} & \textbf{43.9}\,\up{13.7} / \textbf{49.0}\,\up{14.8} & \cellcolor{blue!5}\textbf{+12.1}\,\up{7.8} / \textbf{+13.8}\,\up{6.2} \\
        \bottomrule
    \end{tabular}
    }
    \label{tab:ft-results-short}
\end{table*}

\begin{table*}[t]
    \centering

    \caption{\textbf{Per-organ segmentation results.} Dice (top) and F1 (bottom), in \%. \emph{Whole organ}: prompts naming all lesions of an organ; \emph{Grounded}: prompts naming specific lesions. \up{} / \down{}: change compared to the zero-shot model.}
    \fontsize{8}{9.6}\selectfont
    \setlength{\tabcolsep}{1pt}
    \resizebox{\ifdim\width>\textwidth\textwidth\else\width\fi}{!}{%
    \begin{tabular}{l|cc|cc|cc|cc|cc}
        \toprule
         & \multicolumn{2}{c|}{\textbf{Lung}} & \multicolumn{2}{c|}{\textbf{Liver}} & \multicolumn{2}{c|}{\textbf{Kidney}} & \multicolumn{2}{c|}{\textbf{Pancreas}} & \multicolumn{2}{c}{\textbf{Colon}} \\
        \cmidrule(lr){2-3} \cmidrule(lr){4-5} \cmidrule(lr){6-7} \cmidrule(lr){8-9} \cmidrule(lr){10-11}
        \multicolumn{1}{c|}{\normalsize\textbf{Dice}} & \scriptsize Whole &  & \scriptsize Whole &  & \scriptsize Whole &  & \scriptsize Whole &  & \scriptsize Whole &  \\
         & \scriptsize organ & \scriptsize Grounded & \scriptsize organ & \scriptsize Grounded & \scriptsize organ & \scriptsize Grounded & \scriptsize organ & \scriptsize Grounded & \scriptsize organ & \scriptsize Grounded \\
        \midrule
        nnU-Net~\cite{isensee2021nnu,isensee2024nnu} & 53.7 & 35.0 & 55.5 & 22.2 & \underline{64.3} & 48.4 & 26.8 & 25.4 & 17.7 & 16.2 \\
        \midrule
        nnFoundation-CNN~\cite{ulrich2026nnfoundation,vera2025embeddinggemma,aarsen2025embeddinggemmamedical} & \underline{64.9} & \underline{41.6} & 53.0 & \underline{35.2} & 62.2 & 50.2 & 32.3 & \underline{32.1} & \underline{43.5} & \underline{42.4} \\
        \midrule
        SAT-Pro~\cite{zhao2025sat} & 49.8\,\up{35.2} & 37.6\,\up{37.5} & \underline{56.9}\,\up{38.3} & 29.6\,\up{28.8} & 61.8\,\up{61.4} & \underline{60.1}\,\up{60.1} & 29.1\,\up{25.3} & 27.8\,\up{27.8} & \textbf{51.7}\,\up{49.9} & \textbf{47.2}\,\up{47.2} \\
        SegVol~\cite{du2024segvol} & 28.9\,\up{20.6} & 27.1\,\up{24.3} & 48.6\,\up{21.7} & 25.1\,\up{21.4} & 49.0\,\up{46.5} & 51.7\,\up{48.8} & \underline{33.2}\,\up{15.1} & 31.9\,\up{19.4} & 40.6\,\up{27.7} & 38.7\,\up{27.0} \\
        VoxTell~\cite{rokuss2025voxtell} & \textbf{66.8}\,\up{28.2} & \textbf{56.1}\,\up{23.0} & \textbf{58.1}\,\up{3.5} & \textbf{42.2}\,\up{11.5} & \textbf{66.3}\,\up{21.5} & \textbf{69.1}\,\up{26.5} & \textbf{35.8}\,\up{8.9} & \textbf{35.9}\,\up{14.0} & 42.6\,\up{24.3} & 41.4\,\up{37.3} \\
        \bottomrule
    \end{tabular}
    }

    \vspace{0.8em}
    \resizebox{\ifdim\width>\textwidth\textwidth\else\width\fi}{!}{%
    \begin{tabular}{l|cc|cc|cc|cc|cc}
        \toprule
         & \multicolumn{2}{c|}{\textbf{Lung}} & \multicolumn{2}{c|}{\textbf{Liver}} & \multicolumn{2}{c|}{\textbf{Kidney}} & \multicolumn{2}{c|}{\textbf{Pancreas}} & \multicolumn{2}{c}{\textbf{Colon}} \\
        \cmidrule(lr){2-3} \cmidrule(lr){4-5} \cmidrule(lr){6-7} \cmidrule(lr){8-9} \cmidrule(lr){10-11}
        \multicolumn{1}{c|}{\normalsize\textbf{F1}} & \scriptsize Whole &  & \scriptsize Whole &  & \scriptsize Whole &  & \scriptsize Whole &  & \scriptsize Whole &  \\
         & \scriptsize organ & \scriptsize Grounded & \scriptsize organ & \scriptsize Grounded & \scriptsize organ & \scriptsize Grounded & \scriptsize organ & \scriptsize Grounded & \scriptsize organ & \scriptsize Grounded \\
        \midrule
        nnU-Net~\cite{isensee2021nnu,isensee2024nnu} & 50.0 & 33.1 & 52.1 & 22.6 & 65.5 & 51.3 & 30.6 & 29.3 & 11.2 & 10.2 \\
        \midrule
        nnFoundation-CNN~\cite{ulrich2026nnfoundation,vera2025embeddinggemma,aarsen2025embeddinggemmamedical} & \underline{64.8} & 42.6 & 55.6 & \underline{36.7} & 62.6 & 52.7 & 39.2 & \underline{40.5} & 29.5 & 25.4 \\
        \midrule
        SAT-Pro~\cite{zhao2025sat} & 56.9\,\up{40.7} & \underline{44.7}\,\up{44.6} & \textbf{66.1}\,\up{46.9} & 35.9\,\up{35.3} & \underline{67.6}\,\up{67.4} & \underline{66.4}\,\up{66.4} & 38.5\,\up{33.6} & 37.0\,\up{37.0} & \textbf{54.1}\,\up{53.2} & \textbf{50.3}\,\up{50.3} \\
        SegVol~\cite{du2024segvol} & 26.8\,\up{21.9} & 25.2\,\up{23.2} & 46.0\,\up{24.9} & 26.2\,\up{23.4} & 40.5\,\up{39.1} & 45.7\,\up{43.6} & \underline{39.4}\,\up{24.2} & \underline{40.5}\,\up{35.7} & \underline{37.3}\,\up{24.3} & \underline{34.0}\,\up{26.1} \\
        VoxTell~\cite{rokuss2025voxtell} & \textbf{69.6}\,\up{28.6} & \textbf{62.1}\,\up{18.6} & \underline{62.6}\,\up{4.3} & \textbf{47.5}\,\up{10.7} & \textbf{68.4}\,\up{27.0} & \textbf{73.3}\,\up{29.0} & \textbf{48.3}\,\up{10.2} & \textbf{45.3}\,\up{17.6} & 22.9\,\up{10.3} & 22.5\,\up{20.3} \\
        \bottomrule
    \end{tabular}
    }
    \label{tab:ft-per-organ-single}
\end{table*}

\begin{table*}[t]
    \centering

    \caption{\textbf{Segmentation results by prompt category.} Dice (top) and F1 (bottom), in \%. \emph{Single-lesion / Multi-lesion volume}: Single lesion prompts of the volumes with one lesion in total / with several. \emph{Optional}: the lesion is the only one of its region; \emph{required}: the position singles one lesion out of a region holding several. \up{} / \down{}: change compared to the zero-shot model.}
    \fontsize{8}{9.6}\selectfont
    \setlength{\tabcolsep}{2pt}
    \resizebox{\ifdim\width>\textwidth\textwidth\else\width\fi}{!}{%
    \begin{tabular}{l|cc|cccc|cccc}
        \toprule
         & \multicolumn{6}{c|}{\textbf{Single lesion}} & \multicolumn{4}{c}{\textbf{Multiple lesions}} \\
        \cmidrule(lr){2-7} \cmidrule(lr){8-11}
        \multicolumn{1}{c|}{\normalsize\textbf{Dice}} & \tiny Single-lesion & \tiny Multi-lesion & \tiny Region & \tiny Reg.~+~Pos. & \tiny Reg.~+~Pos. & \tiny Reg.~+~Size & \tiny Region & \tiny Reg.~+~Pos. & \tiny Bilateral & \tiny Multiple \\
         & \tiny volume & \tiny volume &  & \tiny (optional) & \tiny (required) &  &  &  &  & \tiny (stated) \\
        \midrule
        nnU-Net~\cite{isensee2021nnu,isensee2024nnu} & 52.2 & 24.5 & 36.2 & 27.7 & 13.3 & 31.8 & 37.8 & 26.3 & 42.6 & 46.6 \\
        \midrule
        nnFoundation-CNN~\cite{ulrich2026nnfoundation,vera2025embeddinggemma,aarsen2025embeddinggemmamedical} & \underline{60.7} & \underline{34.4} & \underline{43.0} & \underline{40.0} & \underline{18.7} & \underline{45.6} & 45.4 & \underline{35.3} & \underline{52.4} & 46.5 \\
        \midrule
        SAT-Pro~\cite{zhao2025sat} & 52.1\,\up{51.9} & 31.8\,\up{31.3} & 42.1\,\up{41.5} & 33.1\,\up{32.2} & 16.7\,\up{16.7} & 38.7\,\up{38.4} & \underline{47.8}\,\up{47.2} & 33.4\,\up{33.3} & 37.9\,\up{37.9} & \underline{64.0}\,\up{64.0} \\
        SegVol~\cite{du2024segvol} & 43.6\,\up{38.0} & 25.9\,\up{22.9} & 33.8\,\up{31.5} & 25.5\,\up{22.2} & 11.8\,\up{9.4} & 33.7\,\up{28.8} & 41.9\,\up{38.6} & 27.1\,\up{24.2} & 22.9\,\up{20.7} & 54.2\,\up{49.0} \\
        VoxTell~\cite{rokuss2025voxtell} & \textbf{66.2}\,\up{26.0} & \textbf{46.1}\,\up{19.6} & \textbf{54.5}\,\up{19.5} & \textbf{50.3}\,\up{16.6} & \textbf{27.7}\,\up{10.5} & \textbf{55.6}\,\up{27.9} & \textbf{58.0}\,\up{15.4} & \textbf{45.8}\,\up{12.8} & \textbf{58.8}\,\up{37.4} & \textbf{71.6}\,\up{15.9} \\
        \bottomrule
    \end{tabular}
    }

    \vspace{0.8em}
    \resizebox{\ifdim\width>\textwidth\textwidth\else\width\fi}{!}{%
    \begin{tabular}{l|cc|cccc|cccc}
        \toprule
         & \multicolumn{6}{c|}{\textbf{Single lesion}} & \multicolumn{4}{c}{\textbf{Multiple lesions}} \\
        \cmidrule(lr){2-7} \cmidrule(lr){8-11}
        \multicolumn{1}{c|}{\normalsize\textbf{F1}} & \tiny Single-lesion & \tiny Multi-lesion & \tiny Region & \tiny Reg.~+~Pos. & \tiny Reg.~+~Pos. & \tiny Reg.~+~Size & \tiny Region & \tiny Reg.~+~Pos. & \tiny Bilateral & \tiny Multiple \\
         & \tiny volume & \tiny volume &  & \tiny (optional) & \tiny (required) &  &  &  &  & \tiny (stated) \\
        \midrule
        nnU-Net~\cite{isensee2021nnu,isensee2024nnu} & 49.9 & 23.9 & 35.6 & 26.5 & 12.9 & 30.1 & 40.4 & 27.9 & 43.9 & 51.3 \\
        \midrule
        nnFoundation-CNN~\cite{ulrich2026nnfoundation,vera2025embeddinggemma,aarsen2025embeddinggemmamedical} & 61.6 & 34.8 & 45.3 & \underline{43.6} & 16.3 & 43.8 & 47.6 & 38.2 & \underline{56.9} & 53.4 \\
        \midrule
        SAT-Pro~\cite{zhao2025sat} & \underline{64.3}\,\up{64.2} & \underline{37.5}\,\up{37.1} & \underline{51.3}\,\up{50.8} & 42.1\,\up{41.4} & \underline{19.6}\,\up{19.6} & \underline{44.1}\,\up{43.9} & \underline{54.5}\,\up{53.9} & \underline{40.9}\,\up{40.9} & 41.2\,\up{41.2} & \underline{69.5}\,\up{69.5} \\
        SegVol~\cite{du2024segvol} & 43.2\,\up{40.0} & 27.2\,\up{25.2} & 34.2\,\up{32.7} & 29.0\,\up{26.2} & 12.3\,\up{10.8} & 33.7\,\up{30.8} & 37.7\,\up{35.4} & 25.3\,\up{22.7} & 17.8\,\up{16.1} & 45.9\,\up{41.6} \\
        VoxTell~\cite{rokuss2025voxtell} & \textbf{72.3}\,\up{23.1} & \textbf{50.8}\,\up{17.3} & \textbf{62.0}\,\up{18.5} & \textbf{57.8}\,\up{13.3} & \textbf{30.8}\,\up{9.2} & \textbf{58.1}\,\up{24.1} & \textbf{62.8}\,\up{17.2} & \textbf{52.4}\,\up{11.7} & \textbf{65.4}\,\up{37.1} & \textbf{75.1}\,\up{19.0} \\
        \bottomrule
    \end{tabular}
    }
    \label{tab:ft-categories-single}
\end{table*}

\begin{table*}[t]
    \centering

    \caption{\textbf{Segmentation results by prompt category.} Dice (\%), per organ. \emph{Single-lesion / Multi-lesion volume}: Single lesion prompts of the volumes with one lesion in total / with several. \emph{Optional}: the lesion is the only one of its region; \emph{required}: the position singles one lesion out of a region holding several. \up{} / \down{}: change compared to the zero-shot model.}
    \fontsize{8}{9.6}\selectfont
    \setlength{\tabcolsep}{2pt}
    \resizebox{\ifdim\width>\textwidth\textwidth\else\width\fi}{!}{%
    \begin{tabular}{l|cc|cccc|cccc}
        \toprule
         & \multicolumn{6}{c|}{\textbf{Single lesion}} & \multicolumn{4}{c}{\textbf{Multiple lesions}} \\
        \cmidrule(lr){2-7} \cmidrule(lr){8-11}
        \multicolumn{1}{c|}{\normalsize\textbf{Dice}} & \tiny Single-lesion & \tiny Multi-lesion & \tiny Region & \tiny Reg.~+~Pos. & \tiny Reg.~+~Pos. & \tiny Reg.~+~Size & \tiny Region & \tiny Reg.~+~Pos. & \tiny Bilateral & \tiny Multiple \\
         & \tiny volume & \tiny volume &  & \tiny (optional) & \tiny (required) &  &  &  &  & \tiny (stated) \\
        \midrule
        \rowcolor{gray!12}\multicolumn{11}{l}{\textbf{Lung}} \\
        nnU-Net~\cite{isensee2021nnu,isensee2024nnu} & 50.7 & 23.0 & 29.3 & 29.7 & 23.8 & 29.5 & 43.5 & 37.7 & 42.6 & 43.4 \\
        \midrule
        nnFoundation-CNN~\cite{ulrich2026nnfoundation,vera2025embeddinggemma,aarsen2025embeddinggemmamedical} & \underline{64.4} & 28.1 & \underline{37.1} & \underline{37.6} & \underline{27.2} & \underline{36.6} & \underline{47.9} & \underline{43.7} & \underline{52.4} & \underline{50.4} \\
        \midrule
        SAT-Pro~\cite{zhao2025sat} & 48.5\,\up{48.3} & \underline{29.1}\,\up{29.0} & 34.7\,\up{34.3} & 35.0\,\up{35.0} & 25.1\,\up{25.1} & 34.8\,\up{34.8} & 45.1\,\up{45.1} & 41.8\,\up{41.8} & 37.9\,\up{37.9} & 46.7\,\up{46.7} \\
        SegVol~\cite{du2024segvol} & 29.3\,\up{26.9} & 21.4\,\up{19.7} & 23.6\,\up{20.7} & 24.2\,\up{23.1} & 18.8\,\up{16.9} & 24.0\,\up{22.5} & 35.6\,\up{29.7} & 31.5\,\up{29.7} & 22.9\,\up{20.7} & 36.1\,\up{31.1} \\
        VoxTell~\cite{rokuss2025voxtell} & \textbf{73.5}\,\up{28.9} & \textbf{47.3}\,\up{21.4} & \textbf{55.2}\,\up{24.3} & \textbf{55.4}\,\up{22.1} & \textbf{37.9}\,\up{15.0} & \textbf{57.5}\,\up{28.1} & \textbf{63.1}\,\up{31.3} & \textbf{58.1}\,\up{19.7} & \textbf{58.8}\,\up{37.4} & \textbf{62.8}\,\up{6.4} \\
        \midrule
        \rowcolor{gray!12}\multicolumn{11}{l}{\textbf{Liver}} \\
        nnU-Net~\cite{isensee2021nnu,isensee2024nnu} & 44.9 & 19.8 & 27.5 & 26.6 & 6.6 & 24.9 & 30.7 & 17.3 & -- & -- \\
        \midrule
        nnFoundation-CNN~\cite{ulrich2026nnfoundation,vera2025embeddinggemma,aarsen2025embeddinggemmamedical} & \underline{58.0} & \underline{33.1} & \underline{39.3} & \underline{41.4} & \underline{13.4} & \underline{44.1} & \underline{44.1} & \underline{28.7} & -- & -- \\
        \midrule
        SAT-Pro~\cite{zhao2025sat} & 49.5\,\up{48.7} & 25.9\,\up{25.1} & 34.2\,\up{33.0} & 32.1\,\up{30.8} & 11.5\,\up{11.4} & 31.6\,\up{30.9} & 41.6\,\up{40.5} & 26.8\,\up{26.6} & -- & -- \\
        SegVol~\cite{du2024segvol} & 38.2\,\up{31.0} & 21.5\,\up{17.5} & 28.1\,\up{25.3} & 26.1\,\up{21.5} & 7.5\,\up{4.9} & 27.7\,\up{21.2} & 37.4\,\up{35.2} & 23.8\,\up{20.0} & -- & -- \\
        VoxTell~\cite{rokuss2025voxtell} & \textbf{62.7}\,\up{15.4} & \textbf{40.3}\,\up{13.5} & \textbf{45.8}\,\up{12.6} & \textbf{47.5}\,\up{13.5} & \textbf{21.3}\,\up{7.7} & \textbf{51.6}\,\up{20.1} & \textbf{51.2}\,\up{8.1} & \textbf{36.1}\,\up{7.3} & -- & -- \\
        \midrule
        \rowcolor{gray!12}\multicolumn{11}{l}{\textbf{Kidney}} \\
        nnU-Net~\cite{isensee2021nnu,isensee2024nnu} & 66.4 & 40.7 & 52.7 & -- & -- & 45.0 & 48.4 & -- & -- & 47.4 \\
        \midrule
        nnFoundation-CNN~\cite{ulrich2026nnfoundation,vera2025embeddinggemma,aarsen2025embeddinggemmamedical} & \underline{67.5} & 47.4 & 51.8 & -- & -- & \underline{57.2} & 46.3 & -- & -- & 45.6 \\
        \midrule
        SAT-Pro~\cite{zhao2025sat} & 60.7\,\up{60.7} & \underline{52.8}\,\up{52.8} & \underline{58.0}\,\up{58.0} & -- & -- & 52.6\,\up{52.6} & \underline{61.8}\,\up{61.8} & -- & -- & \underline{68.0}\,\up{68.0} \\
        SegVol~\cite{du2024segvol} & 55.4\,\up{54.0} & 42.9\,\up{41.9} & 48.3\,\up{47.2} & -- & -- & 45.6\,\up{44.5} & 54.5\,\up{50.4} & -- & -- & 58.4\,\up{53.2} \\
        VoxTell~\cite{rokuss2025voxtell} & \textbf{72.7}\,\up{30.2} & \textbf{64.1}\,\up{35.5} & \textbf{66.1}\,\up{25.9} & -- & -- & \textbf{68.2}\,\up{41.7} & \textbf{68.5}\,\up{20.4} & -- & -- & \textbf{73.6}\,\up{18.0} \\
        \midrule
        \rowcolor{gray!12}\multicolumn{11}{l}{\textbf{Pancreas}} \\
        nnU-Net~\cite{isensee2021nnu,isensee2024nnu} & 35.4 & 16.1 & -- & -- & -- & 25.4 & -- & -- & -- & -- \\
        \midrule
        nnFoundation-CNN~\cite{ulrich2026nnfoundation,vera2025embeddinggemma,aarsen2025embeddinggemmamedical} & \underline{42.7} & 22.2 & -- & -- & -- & \underline{32.1} & -- & -- & -- & -- \\
        \midrule
        SAT-Pro~\cite{zhao2025sat} & 38.0\,\up{38.0} & 18.2\,\up{18.2} & -- & -- & -- & 27.8\,\up{27.8} & -- & -- & -- & -- \\
        SegVol~\cite{du2024segvol} & 41.7\,\up{25.1} & \underline{22.8}\,\up{14.2} & -- & -- & -- & 31.9\,\up{19.4} & -- & -- & -- & -- \\
        VoxTell~\cite{rokuss2025voxtell} & \textbf{45.5}\,\up{18.4} & \textbf{27.1}\,\up{10.1} & -- & -- & -- & \textbf{35.9}\,\up{14.0} & -- & -- & -- & -- \\
        \midrule
        \rowcolor{gray!12}\multicolumn{11}{l}{\textbf{Colon}} \\
        nnU-Net~\cite{isensee2021nnu,isensee2024nnu} & 21.8 & 3.5 & -- & -- & -- & 16.2 & -- & -- & -- & -- \\
        \midrule
        nnFoundation-CNN~\cite{ulrich2026nnfoundation,vera2025embeddinggemma,aarsen2025embeddinggemmamedical} & 51.3 & 22.1 & -- & -- & -- & \underline{42.4} & -- & -- & -- & -- \\
        \midrule
        SAT-Pro~\cite{zhao2025sat} & \textbf{53.1}\,\up{53.1} & \textbf{33.6}\,\up{33.6} & -- & -- & -- & \textbf{47.2}\,\up{47.2} & -- & -- & -- & -- \\
        SegVol~\cite{du2024segvol} & 44.6\,\up{29.0} & \underline{25.3}\,\up{22.5} & -- & -- & -- & 38.7\,\up{27.0} & -- & -- & -- & -- \\
        VoxTell~\cite{rokuss2025voxtell} & \underline{53.0}\,\up{48.2} & 14.8\,\up{12.5} & -- & -- & -- & 41.4\,\up{37.3} & -- & -- & -- & -- \\
        \bottomrule
    \end{tabular}
    }
    \label{tab:ft-categories-single-by-organ-dice}
\end{table*}

\begin{table*}[t]
    \centering

    \caption{\textbf{Segmentation results by prompt category.} F1 (\%), per organ. \emph{Single-lesion / Multi-lesion volume}: Single lesion prompts of the volumes with one lesion in total / with several. \emph{Optional}: the lesion is the only one of its region; \emph{required}: the position singles one lesion out of a region holding several. \up{} / \down{}: change compared to the zero-shot model.}
    \fontsize{8}{9.6}\selectfont
    \setlength{\tabcolsep}{2pt}
    \resizebox{\ifdim\width>\textwidth\textwidth\else\width\fi}{!}{%
    \begin{tabular}{l|cc|cccc|cccc}
        \toprule
         & \multicolumn{6}{c|}{\textbf{Single lesion}} & \multicolumn{4}{c}{\textbf{Multiple lesions}} \\
        \cmidrule(lr){2-7} \cmidrule(lr){8-11}
        \multicolumn{1}{c|}{\normalsize\textbf{F1}} & \tiny Single-lesion & \tiny Multi-lesion & \tiny Region & \tiny Reg.~+~Pos. & \tiny Reg.~+~Pos. & \tiny Reg.~+~Size & \tiny Region & \tiny Reg.~+~Pos. & \tiny Bilateral & \tiny Multiple \\
         & \tiny volume & \tiny volume &  & \tiny (optional) & \tiny (required) &  &  &  &  & \tiny (stated) \\
        \midrule
        \rowcolor{gray!12}\multicolumn{11}{l}{\textbf{Lung}} \\
        nnU-Net~\cite{isensee2021nnu,isensee2024nnu} & 42.8 & 22.5 & 28.0 & 28.2 & 20.9 & 27.1 & 42.1 & 36.0 & 43.9 & 38.6 \\
        \midrule
        nnFoundation-CNN~\cite{ulrich2026nnfoundation,vera2025embeddinggemma,aarsen2025embeddinggemmamedical} & \underline{63.6} & 27.6 & 37.6 & 37.8 & 25.7 & 35.0 & 48.9 & 46.6 & \underline{56.9} & \underline{52.0} \\
        \midrule
        SAT-Pro~\cite{zhao2025sat} & 62.4\,\up{62.0} & \underline{36.1}\,\up{36.0} & \underline{44.2}\,\up{43.7} & \underline{44.4}\,\up{44.4} & \underline{30.0}\,\up{30.0} & \underline{43.5}\,\up{43.5} & \underline{52.4}\,\up{52.4} & \underline{49.9}\,\up{49.9} & 41.2\,\up{41.2} & \underline{52.0}\,\up{52.0} \\
        SegVol~\cite{du2024segvol} & 33.9\,\up{31.7} & 21.6\,\up{20.3} & 25.1\,\up{23.0} & 25.7\,\up{24.6} & 17.9\,\up{16.2} & 25.7\,\up{24.6} & 29.8\,\up{26.0} & 27.5\,\up{26.1} & 17.8\,\up{16.1} & 32.0\,\up{28.8} \\
        VoxTell~\cite{rokuss2025voxtell} & \textbf{80.3}\,\up{21.1} & \textbf{52.3}\,\up{15.7} & \textbf{61.7}\,\up{18.4} & \textbf{62.3}\,\up{16.6} & \textbf{43.6}\,\up{12.5} & \textbf{59.8}\,\up{18.4} & \textbf{68.0}\,\up{31.2} & \textbf{63.5}\,\up{15.9} & \textbf{65.4}\,\up{37.1} & \textbf{72.5}\,\down{1.7} \\
        \midrule
        \rowcolor{gray!12}\multicolumn{11}{l}{\textbf{Liver}} \\
        nnU-Net~\cite{isensee2021nnu,isensee2024nnu} & 38.2 & 19.2 & 26.1 & 25.6 & 7.8 & 22.0 & 32.7 & 21.5 & -- & -- \\
        \midrule
        nnFoundation-CNN~\cite{ulrich2026nnfoundation,vera2025embeddinggemma,aarsen2025embeddinggemmamedical} & 62.2 & \underline{34.5} & \underline{43.9} & \underline{46.8} & 10.5 & \underline{42.7} & 44.7 & 31.7 & -- & -- \\
        \midrule
        SAT-Pro~\cite{zhao2025sat} & \underline{67.1}\,\up{67.1} & 31.2\,\up{30.5} & 42.8\,\up{41.9} & 40.8\,\up{39.7} & \underline{13.1}\,\up{13.1} & 37.1\,\up{36.7} & \underline{47.6}\,\up{46.5} & \underline{33.8}\,\up{33.8} & -- & -- \\
        SegVol~\cite{du2024segvol} & 40.3\,\up{34.9} & 23.4\,\up{20.6} & 30.9\,\up{28.8} & 30.8\,\up{27.0} & 8.8\,\up{7.4} & 26.9\,\up{22.4} & 36.0\,\up{34.4} & 23.5\,\up{20.0} & -- & -- \\
        VoxTell~\cite{rokuss2025voxtell} & \textbf{75.4}\,\up{14.9} & \textbf{44.7}\,\up{11.8} & \textbf{53.6}\,\up{12.1} & \textbf{55.4}\,\up{11.6} & \textbf{22.8}\,\up{7.1} & \textbf{54.3}\,\up{17.1} & \textbf{55.5}\,\up{7.9} & \textbf{43.7}\,\up{8.4} & -- & -- \\
        \midrule
        \rowcolor{gray!12}\multicolumn{11}{l}{\textbf{Kidney}} \\
        nnU-Net~\cite{isensee2021nnu,isensee2024nnu} & 66.5 & 39.7 & 53.6 & -- & -- & 43.0 & 54.4 & -- & -- & 54.2 \\
        \midrule
        nnFoundation-CNN~\cite{ulrich2026nnfoundation,vera2025embeddinggemma,aarsen2025embeddinggemmamedical} & 65.4 & 45.5 & 52.4 & -- & -- & 52.1 & 52.4 & -- & -- & 53.7 \\
        \midrule
        SAT-Pro~\cite{zhao2025sat} & \underline{69.6}\,\up{69.6} & \underline{57.9}\,\up{57.9} & \underline{67.8}\,\up{67.8} & -- & -- & \underline{55.1}\,\up{55.1} & \underline{69.3}\,\up{69.3} & -- & -- & \underline{73.5}\,\up{73.5} \\
        SegVol~\cite{du2024segvol} & 47.6\,\up{46.5} & 42.7\,\up{42.4} & 44.8\,\up{44.4} & -- & -- & 43.0\,\up{42.3} & 45.9\,\up{43.2} & -- & -- & 49.2\,\up{44.6} \\
        VoxTell~\cite{rokuss2025voxtell} & \textbf{75.8}\,\up{28.0} & \textbf{69.5}\,\up{35.0} & \textbf{73.8}\,\up{27.4} & -- & -- & \textbf{69.8}\,\up{38.2} & \textbf{74.0}\,\up{26.9} & -- & -- & \textbf{75.7}\,\up{23.8} \\
        \midrule
        \rowcolor{gray!12}\multicolumn{11}{l}{\textbf{Pancreas}} \\
        nnU-Net~\cite{isensee2021nnu,isensee2024nnu} & 43.7 & 16.0 & -- & -- & -- & 29.3 & -- & -- & -- & -- \\
        \midrule
        nnFoundation-CNN~\cite{ulrich2026nnfoundation,vera2025embeddinggemma,aarsen2025embeddinggemmamedical} & \underline{56.9} & 25.2 & -- & -- & -- & \underline{40.5} & -- & -- & -- & -- \\
        \midrule
        SAT-Pro~\cite{zhao2025sat} & 52.1\,\up{52.1} & 23.0\,\up{23.0} & -- & -- & -- & 37.0\,\up{37.0} & -- & -- & -- & -- \\
        SegVol~\cite{du2024segvol} & 51.1\,\up{46.4} & \underline{30.7}\,\up{25.9} & -- & -- & -- & \underline{40.5}\,\up{35.7} & -- & -- & -- & -- \\
        VoxTell~\cite{rokuss2025voxtell} & \textbf{57.7}\,\up{23.5} & \textbf{33.7}\,\up{12.0} & -- & -- & -- & \textbf{45.3}\,\up{17.6} & -- & -- & -- & -- \\
        \midrule
        \rowcolor{gray!12}\multicolumn{11}{l}{\textbf{Colon}} \\
        nnU-Net~\cite{isensee2021nnu,isensee2024nnu} & 14.7 & 0.0 & -- & -- & -- & 10.2 & -- & -- & -- & -- \\
        \midrule
        nnFoundation-CNN~\cite{ulrich2026nnfoundation,vera2025embeddinggemma,aarsen2025embeddinggemmamedical} & 29.1 & \underline{17.1} & -- & -- & -- & 25.4 & -- & -- & -- & -- \\
        \midrule
        SAT-Pro~\cite{zhao2025sat} & \textbf{53.5}\,\up{53.5} & \textbf{42.9}\,\up{42.9} & -- & -- & -- & \textbf{50.3}\,\up{50.3} & -- & -- & -- & -- \\
        SegVol~\cite{du2024segvol} & \underline{42.1}\,\up{30.7} & 15.5\,\up{15.5} & -- & -- & -- & \underline{34.0}\,\up{26.1} & -- & -- & -- & -- \\
        VoxTell~\cite{rokuss2025voxtell} & 31.6\,\up{28.5} & 1.9\,\up{1.9} & -- & -- & -- & 22.5\,\up{20.3} & -- & -- & -- & -- \\
        \bottomrule
    \end{tabular}
    }
    \label{tab:ft-categories-single-by-organ-f1}
\end{table*}

\begin{table*}[t]
    \centering

    \caption{\textbf{Grounding benefit on Dice and F1 by segmentation prompt category, full split.} Dice (top) and F1 (bottom), in \%. \emph{Grounding benefit}: Grounded minus Grounded (whole-organ pred.). \emph{Single-lesion / Multi-lesion volume}: Single lesion prompts of the volumes with one lesion in total / with several. \emph{Optional}: the lesion is the only one of its region; \emph{required}: the position singles one lesion out of a region holding several. \up{} / \down{}: change compared to the zero-shot model.}
    \fontsize{8}{9.6}\selectfont
    \setlength{\tabcolsep}{2pt}
    \resizebox{\ifdim\width>\textwidth\textwidth\else\width\fi}{!}{%
    \begin{tabular}{l|cc|cccc|cccc}
        \toprule
         & \multicolumn{6}{c|}{\textbf{Single lesion}} & \multicolumn{4}{c}{\textbf{Multiple lesions}} \\
        \cmidrule(lr){2-7} \cmidrule(lr){8-11}
        \multicolumn{1}{c|}{\normalsize\textbf{Grounding Benefit (Dice)}} & \cellcolor{blue!5}\tiny Single-lesion & \cellcolor{blue!5}\tiny Multi-lesion & \tiny Region & \tiny Reg.~+~Pos. & \tiny Reg.~+~Pos. & \tiny Reg.~+~Size & \tiny Region & \tiny Reg.~+~Pos. & \tiny Bilateral & \tiny Multiple \\
         & \cellcolor{blue!5}\tiny volume & \cellcolor{blue!5}\tiny volume &  & \tiny (optional) & \tiny (required) &  &  &  &  & \tiny (stated) \\
        \midrule
        nnFoundation-CNN~\cite{ulrich2026nnfoundation,vera2025embeddinggemma,aarsen2025embeddinggemmamedical} & \cellcolor{blue!5}+2.1 & \cellcolor{blue!5}\underline{+9.7} & +5.6 & \underline{+9.6} & \underline{+5.4} & \underline{+12.2} & +9.8 & \underline{+9.1} & +0.2 & +1.1 \\
        \midrule
        SAT-Pro~\cite{zhao2025sat} & \cellcolor{blue!5}+0.3\,\up{9.9} & \cellcolor{blue!5}+6.9\,\up{10.9} & +6.2\,\up{11.7} & +5.5\,\up{12.9} & +4.2\,\up{8.6} & +5.7\,\up{10.5} & +10.5\,\up{17.0} & +6.7\,\up{14.0} & +0.1\,\up{9.0} & \underline{+17.3}\,\up{20.9} \\
        SegVol~\cite{du2024segvol} & \cellcolor{blue!5}\underline{+3.6}\,\up{7.7} & \cellcolor{blue!5}+6.5\,\up{10.0} & \underline{+6.8}\,\up{11.3} & +5.9\,\up{10.8} & +2.3\,\up{3.9} & +6.6\,\up{10.2} & \underline{+12.0}\,\up{20.0} & +7.3\,\up{10.2} & \underline{+0.9}\,\up{7.4} & +15.4\,\up{16.1} \\
        VoxTell~\cite{rokuss2025voxtell} & \cellcolor{blue!5}\textbf{+5.5}\,\up{10.9} & \cellcolor{blue!5}\textbf{+19.5}\,\up{11.3} & \textbf{+14.9}\,\up{7.6} & \textbf{+19.1}\,\up{8.2} & \textbf{+13.2}\,\up{5.4} & \textbf{+19.9}\,\up{18.3} & \textbf{+18.6}\,\up{6.0} & \textbf{+15.2}\,\up{2.7} & \textbf{+2.1}\,\up{3.8} & \textbf{+22.7}\,\up{2.0} \\
        \bottomrule
    \end{tabular}
    }

    \vspace{0.8em}
    \resizebox{\ifdim\width>\textwidth\textwidth\else\width\fi}{!}{%
    \begin{tabular}{l|cc|cccc|cccc}
        \toprule
         & \multicolumn{6}{c|}{\textbf{Single lesion}} & \multicolumn{4}{c}{\textbf{Multiple lesions}} \\
        \cmidrule(lr){2-7} \cmidrule(lr){8-11}
        \multicolumn{1}{c|}{\normalsize\textbf{Grounding Benefit (F1)}} & \cellcolor{blue!5}\tiny Single-lesion & \cellcolor{blue!5}\tiny Multi-lesion & \tiny Region & \tiny Reg.~+~Pos. & \tiny Reg.~+~Pos. & \tiny Reg.~+~Size & \tiny Region & \tiny Reg.~+~Pos. & \tiny Bilateral & \tiny Multiple \\
         & \cellcolor{blue!5}\tiny volume & \cellcolor{blue!5}\tiny volume &  & \tiny (optional) & \tiny (required) &  &  &  &  & \tiny (stated) \\
        \midrule
        nnFoundation-CNN~\cite{ulrich2026nnfoundation,vera2025embeddinggemma,aarsen2025embeddinggemmamedical} & \cellcolor{blue!5}+3.6 & \cellcolor{blue!5}\underline{+9.6} & +7.6 & \underline{+11.6} & +2.3 & \underline{+11.3} & +8.1 & \underline{+7.6} & \underline{+0.1} & +0.2 \\
        \midrule
        SAT-Pro~\cite{zhao2025sat} & \cellcolor{blue!5}+3.1\,\up{14.3} & \cellcolor{blue!5}+8.0\,\up{12.7} & \underline{+8.4}\,\up{14.7} & +7.0\,\up{15.7} & \underline{+4.1}\,\up{9.6} & +6.7\,\up{12.1} & \underline{+10.5}\,\up{17.7} & +6.9\,\up{15.7} & 0.0\,\up{10.6} & \underline{+16.3}\,\up{19.9} \\
        SegVol~\cite{du2024segvol} & \cellcolor{blue!5}\underline{+4.5}\,\up{9.5} & \cellcolor{blue!5}+7.9\,\up{10.7} & +8.3\,\up{11.8} & +8.6\,\up{11.9} & +2.0\,\up{3.9} & +7.7\,\up{11.3} & +9.3\,\up{15.6} & +6.2\,\up{8.8} & \textcolor{red}{$-$0.6}\,\up{3.0} & +11.3\,\up{10.4} \\
        VoxTell~\cite{rokuss2025voxtell} & \cellcolor{blue!5}\textbf{+9.0}\,\up{11.0} & \cellcolor{blue!5}\textbf{+21.6}\,\up{10.2} & \textbf{+19.1}\,\up{7.5} & \textbf{+21.9}\,\up{6.0} & \textbf{+15.1}\,\up{6.2} & \textbf{+20.9}\,\up{16.9} & \textbf{+18.5}\,\up{6.4} & \textbf{+17.8}\,\up{1.7} & \textbf{+2.2}\,\down{2.9} & \textbf{+19.2}\,\down{5.7} \\
        \bottomrule
    \end{tabular}
    }
    \label{tab:ft-benefit-categories-full}
\end{table*}

\begin{table*}[t]
    \centering

    \caption{\textbf{Grounding benefit on Dice and F1 by segmentation prompt category, short split.} Dice (top) and F1 (bottom), in \%. \emph{Grounding benefit}: Grounded minus Grounded (whole-organ pred.). \emph{Single-lesion / Multi-lesion volume}: Single lesion prompts of the volumes with one lesion in total / with several. \emph{Optional}: the lesion is the only one of its region; \emph{required}: the position singles one lesion out of a region holding several. \up{} / \down{}: change compared to the zero-shot model.}
    \fontsize{8}{9.6}\selectfont
    \setlength{\tabcolsep}{2pt}
    \resizebox{\ifdim\width>\textwidth\textwidth\else\width\fi}{!}{%
    \begin{tabular}{l|cc|cccc|cccc}
        \toprule
         & \multicolumn{6}{c|}{\textbf{Single lesion}} & \multicolumn{4}{c}{\textbf{Multiple lesions}} \\
        \cmidrule(lr){2-7} \cmidrule(lr){8-11}
        \multicolumn{1}{c|}{\normalsize\textbf{Grounding Benefit (Dice)}} & \cellcolor{blue!5}\tiny Single-lesion & \cellcolor{blue!5}\tiny Multi-lesion & \tiny Region & \tiny Reg.~+~Pos. & \tiny Reg.~+~Pos. & \tiny Reg.~+~Size & \tiny Region & \tiny Reg.~+~Pos. & \tiny Bilateral & \tiny Multiple \\
         & \cellcolor{blue!5}\tiny volume & \cellcolor{blue!5}\tiny volume &  & \tiny (optional) & \tiny (required) &  &  &  &  & \tiny (stated) \\
        \midrule
        nnFoundation-CNN~\cite{ulrich2026nnfoundation,vera2025embeddinggemma,aarsen2025embeddinggemmamedical} & \cellcolor{blue!5}+1.8 & \cellcolor{blue!5}+6.9 & +2.5 & \underline{+6.4} & +1.7 & \underline{+7.0} & +5.0 & \underline{+10.2} & 0.0 & +1.5 \\
        \midrule
        SAT-Pro~\cite{zhao2025sat} & \cellcolor{blue!5}+0.1\,\up{7.2} & \cellcolor{blue!5}+6.2\,\up{8.6} & +4.3\,\up{7.3} & +5.1\,\up{14.6} & \underline{+2.2}\,\up{2.9} & +3.3\,\up{7.8} & +6.6\,\up{11.9} & +5.2\,\up{9.2} & \textcolor{red}{$-$0.1}\,\down{0.1} & \underline{+12.7}\,\up{12.7} \\
        SegVol~\cite{du2024segvol} & \cellcolor{blue!5}\underline{+3.0}\,\up{4.6} & \cellcolor{blue!5}\underline{+7.7}\,\up{11.3} & \underline{+7.9}\,\up{11.8} & +5.1\,\up{11.4} & +1.3\,\up{2.1} & +5.3\,\up{7.3} & \underline{+11.6}\,\up{22.9} & +8.6\,\up{10.5} & \underline{+0.9}\,\up{3.0} & +10.6\,\up{16.1} \\
        VoxTell~\cite{rokuss2025voxtell} & \cellcolor{blue!5}\textbf{+4.5}\,\up{10.2} & \cellcolor{blue!5}\textbf{+16.0}\,\up{11.5} & \textbf{+9.4}\,\up{3.6} & \textbf{+16.1}\,\up{3.8} & \textbf{+10.0}\,\up{8.1} & \textbf{+12.1}\,\up{17.5} & \textbf{+12.8}\,\up{5.5} & \textbf{+11.2}\,\up{1.3} & \textbf{+1.1}\,\down{6.3} & \textbf{+19.0}\,\up{1.0} \\
        \bottomrule
    \end{tabular}
    }

    \vspace{0.8em}
    \resizebox{\ifdim\width>\textwidth\textwidth\else\width\fi}{!}{%
    \begin{tabular}{l|cc|cccc|cccc}
        \toprule
         & \multicolumn{6}{c|}{\textbf{Single lesion}} & \multicolumn{4}{c}{\textbf{Multiple lesions}} \\
        \cmidrule(lr){2-7} \cmidrule(lr){8-11}
        \multicolumn{1}{c|}{\normalsize\textbf{Grounding Benefit (F1)}} & \cellcolor{blue!5}\tiny Single-lesion & \cellcolor{blue!5}\tiny Multi-lesion & \tiny Region & \tiny Reg.~+~Pos. & \tiny Reg.~+~Pos. & \tiny Reg.~+~Size & \tiny Region & \tiny Reg.~+~Pos. & \tiny Bilateral & \tiny Multiple \\
         & \cellcolor{blue!5}\tiny volume & \cellcolor{blue!5}\tiny volume &  & \tiny (optional) & \tiny (required) &  &  &  &  & \tiny (stated) \\
        \midrule
        nnFoundation-CNN~\cite{ulrich2026nnfoundation,vera2025embeddinggemma,aarsen2025embeddinggemmamedical} & \cellcolor{blue!5}+0.8 & \cellcolor{blue!5}+7.3 & +3.9 & \underline{+11.9} & \textcolor{red}{$-$1.0} & +5.5 & +5.0 & \underline{+9.2} & +0.6 & +1.2 \\
        \midrule
        SAT-Pro~\cite{zhao2025sat} & \cellcolor{blue!5}+2.2\,\up{10.8} & \cellcolor{blue!5}+7.7\,\up{10.2} & +7.9\,\up{11.1} & +7.6\,\up{18.0} & +2.9\,\up{4.7} & +3.5\,\up{8.6} & +7.5\,\up{13.3} & +6.2\,\up{11.9} & 0.0 & \underline{+14.1}\,\up{14.1} \\
        SegVol~\cite{du2024segvol} & \cellcolor{blue!5}\underline{+2.4}\,\up{5.9} & \cellcolor{blue!5}\underline{+10.9}\,\up{14.3} & \underline{+9.8}\,\up{13.3} & +11.1\,\up{15.6} & \underline{+3.4}\,\up{5.7} & \underline{+6.6}\,\up{10.4} & \underline{+9.6}\,\up{18.8} & +6.9\,\up{7.6} & \underline{+1.1}\,\up{3.6} & +8.3\,\up{9.2} \\
        VoxTell~\cite{rokuss2025voxtell} & \cellcolor{blue!5}\textbf{+7.4}\,\up{10.2} & \cellcolor{blue!5}\textbf{+19.9}\,\up{11.2} & \textbf{+14.6}\,\up{0.8} & \textbf{+22.5}\,\up{4.6} & \textbf{+18.0}\,\up{16.7} & \textbf{+13.5}\,\up{17.6} & \textbf{+10.9}\,\up{3.1} & \textbf{+13.1}\,\down{2.0} & \textbf{+2.3}\,\down{17.3} & \textbf{+17.7}\,\down{5.6} \\
        \bottomrule
    \end{tabular}
    }
    \label{tab:ft-benefit-categories-short}
\end{table*}

\begin{table*}[t]
    \centering

    \caption{\textbf{Grounding benefit on Dice by segmentation prompt category.} Dice (\%), per organ. \emph{Grounding benefit}: Grounded minus Grounded (whole-organ pred.). \emph{Single-lesion / Multi-lesion volume}: Single lesion prompts of the volumes with one lesion in total / with several. \emph{Optional}: the lesion is the only one of its region; \emph{required}: the position singles one lesion out of a region holding several. \up{} / \down{}: change compared to the zero-shot model.}
    \fontsize{8}{9.6}\selectfont
    \setlength{\tabcolsep}{2pt}
    \resizebox{\ifdim\width>\textwidth\textwidth\else\width\fi}{!}{%
    \begin{tabular}{l|cc|cccc|cccc}
        \toprule
         & \multicolumn{6}{c|}{\textbf{Single lesion}} & \multicolumn{4}{c}{\textbf{Multiple lesions}} \\
        \cmidrule(lr){2-7} \cmidrule(lr){8-11}
        \multicolumn{1}{c|}{\normalsize\textbf{Grounding Benefit (Dice)}} & \cellcolor{blue!5}\tiny Single-lesion & \cellcolor{blue!5}\tiny Multi-lesion & \tiny Region & \tiny Reg.~+~Pos. & \tiny Reg.~+~Pos. & \tiny Reg.~+~Size & \tiny Region & \tiny Reg.~+~Pos. & \tiny Bilateral & \tiny Multiple \\
         & \cellcolor{blue!5}\tiny volume & \cellcolor{blue!5}\tiny volume &  & \tiny (optional) & \tiny (required) &  &  &  &  & \tiny (stated) \\
        \midrule
        \rowcolor{gray!12}\multicolumn{11}{l}{\textbf{Lung}} \\
        nnFoundation-CNN~\cite{ulrich2026nnfoundation,vera2025embeddinggemma,aarsen2025embeddinggemmamedical} & \cellcolor{blue!5}+0.2 & \cellcolor{blue!5}\textcolor{red}{$-$0.2} & +0.1 & +0.1 & \textcolor{red}{$-$0.1} & \textcolor{red}{$-$0.5} & +0.1 & 0.0 & +0.2 & \textcolor{red}{$-$0.1} \\
        \midrule
        SAT-Pro~\cite{zhao2025sat} & \cellcolor{blue!5}+3.4\,\up{18.0} & \cellcolor{blue!5}+6.1\,\up{12.6} & +6.5\,\up{14.2} & +6.5\,\up{14.7} & \underline{+3.3}\,\up{11.6} & +5.6\,\up{13.9} & +5.4\,\up{18.0} & +4.7\,\up{16.7} & +0.1\,\up{9.0} & \underline{+4.2}\,\up{20.2} \\
        SegVol~\cite{du2024segvol} & \cellcolor{blue!5}\textbf{+8.6}\,\up{10.5} & \cellcolor{blue!5}\underline{+6.5}\,\up{8.8} & \underline{+8.1}\,\up{8.5} & \underline{+8.5}\,\up{10.7} & +1.7\,\up{5.6} & \underline{+7.8}\,\up{10.6} & \underline{+8.8}\,\up{10.3} & \underline{+6.1}\,\up{9.8} & \underline{+0.9}\,\up{7.4} & +1.8\,\up{8.0} \\
        VoxTell~\cite{rokuss2025voxtell} & \cellcolor{blue!5}\underline{+7.2}\,\up{6.4} & \cellcolor{blue!5}\textbf{+18.7}\,\up{7.1} & \textbf{+17.6}\,\up{7.4} & \textbf{+17.3}\,\up{5.0} & \textbf{+10.2}\,\up{3.3} & \textbf{+19.3}\,\up{11.1} & \textbf{+11.6}\,\up{7.6} & \textbf{+12.3}\,\up{0.4} & \textbf{+2.1}\,\up{3.8} & \textbf{+12.9}\,\down{11.0} \\
        \midrule
        \rowcolor{gray!12}\multicolumn{11}{l}{\textbf{Liver}} \\
        nnFoundation-CNN~\cite{ulrich2026nnfoundation,vera2025embeddinggemma,aarsen2025embeddinggemmamedical} & \cellcolor{blue!5}\underline{+7.1} & \cellcolor{blue!5}\underline{+14.8} & \underline{+12.3} & \underline{+14.9} & \underline{+8.8} & \underline{+20.4} & \underline{+17.2} & \underline{+16.3} & -- & -- \\
        \midrule
        SAT-Pro~\cite{zhao2025sat} & \cellcolor{blue!5}\textcolor{red}{$-$1.0}\,\up{25.4} & \cellcolor{blue!5}+6.0\,\up{10.7} & +5.8\,\up{14.1} & +5.1\,\up{12.1} & +4.9\,\up{6.7} & +6.0\,\up{13.9} & +10.1\,\up{17.7} & +8.4\,\up{11.9} & -- & -- \\
        SegVol~\cite{du2024segvol} & \cellcolor{blue!5}0.0\,\up{15.0} & \cellcolor{blue!5}+5.0\,\up{9.7} & +5.0\,\up{14.6} & +4.4\,\up{10.7} & +2.7\,\up{2.9} & +5.9\,\up{11.6} & +9.7\,\up{23.9} & +8.4\,\up{10.7} & -- & -- \\
        VoxTell~\cite{rokuss2025voxtell} & \cellcolor{blue!5}\textbf{+9.7}\,\up{14.6} & \cellcolor{blue!5}\textbf{+20.4}\,\up{10.7} & \textbf{+17.0}\,\up{9.3} & \textbf{+20.0}\,\up{9.8} & \textbf{+15.1}\,\up{6.7} & \textbf{+25.7}\,\up{17.5} & \textbf{+19.8}\,\up{5.4} & \textbf{+17.5}\,\up{4.4} & -- & -- \\
        \midrule
        \rowcolor{gray!12}\multicolumn{11}{l}{\textbf{Kidney}} \\
        nnFoundation-CNN~\cite{ulrich2026nnfoundation,vera2025embeddinggemma,aarsen2025embeddinggemmamedical} & \cellcolor{blue!5}+0.6 & \cellcolor{blue!5}+8.9 & +0.1 & -- & -- & \underline{+13.4} & +1.0 & -- & -- & +1.4 \\
        \midrule
        SAT-Pro~\cite{zhao2025sat} & \cellcolor{blue!5}\textcolor{red}{$-$0.4}\,\down{0.4} & \cellcolor{blue!5}+11.8\,\up{12.0} & +6.7\,\up{6.7} & -- & -- & +8.3\,\up{8.6} & +14.5\,\up{15.2} & -- & -- & \underline{+20.4}\,\up{21.2} \\
        SegVol~\cite{du2024segvol} & \cellcolor{blue!5}\textbf{+3.9}\,\up{3.0} & \cellcolor{blue!5}\underline{+12.0}\,\up{13.7} & \underline{+8.3}\,\up{8.8} & -- & -- & +9.7\,\up{10.8} & \underline{+18.4}\,\up{17.7} & -- & -- & +18.6\,\up{18.0} \\
        VoxTell~\cite{rokuss2025voxtell} & \cellcolor{blue!5}\underline{+3.8}\,\up{11.1} & \cellcolor{blue!5}\textbf{+21.8}\,\up{19.3} & \textbf{+10.3}\,\up{5.5} & -- & -- & \textbf{+21.5}\,\up{27.8} & \textbf{+20.5}\,\up{6.3} & -- & -- & \textbf{+24.9}\,\up{4.9} \\
        \midrule
        \rowcolor{gray!12}\multicolumn{11}{l}{\textbf{Pancreas}} \\
        nnFoundation-CNN~\cite{ulrich2026nnfoundation,vera2025embeddinggemma,aarsen2025embeddinggemmamedical} & \cellcolor{blue!5}\underline{+1.9} & \cellcolor{blue!5}\textbf{+1.1} & -- & -- & -- & \textbf{+1.5} & -- & -- & -- & -- \\
        \midrule
        SAT-Pro~\cite{zhao2025sat} & \cellcolor{blue!5}\textcolor{red}{$-$0.4}\,\up{5.7} & \cellcolor{blue!5}\textcolor{red}{$-$0.6}\,\up{0.8} & -- & -- & -- & \textcolor{red}{$-$0.4}\,\up{3.3} & -- & -- & -- & -- \\
        SegVol~\cite{du2024segvol} & \cellcolor{blue!5}+0.3\,\up{7.2} & \cellcolor{blue!5}+0.2\,\up{4.1} & -- & -- & -- & \underline{+0.2}\,\up{5.5} & -- & -- & -- & -- \\
        VoxTell~\cite{rokuss2025voxtell} & \cellcolor{blue!5}\textbf{+2.3}\,\up{10.1} & \cellcolor{blue!5}\underline{+0.9}\,\up{1.2} & -- & -- & -- & \textbf{+1.5}\,\up{5.4} & -- & -- & -- & -- \\
        \midrule
        \rowcolor{gray!12}\multicolumn{11}{l}{\textbf{Colon}} \\
        nnFoundation-CNN~\cite{ulrich2026nnfoundation,vera2025embeddinggemma,aarsen2025embeddinggemmamedical} & \cellcolor{blue!5}\underline{+2.0} & \cellcolor{blue!5}\textbf{+4.3} & -- & -- & -- & \textbf{+2.7} & -- & -- & -- & -- \\
        \midrule
        SAT-Pro~\cite{zhao2025sat} & \cellcolor{blue!5}0.0\,\up{0.1} & \cellcolor{blue!5}\textcolor{red}{$-$0.2}\,\up{5.0} & -- & -- & -- & 0.0\,\up{1.6} & -- & -- & -- & -- \\
        SegVol~\cite{du2024segvol} & \cellcolor{blue!5}\textbf{+2.4}\,\up{2.8} & \cellcolor{blue!5}\textcolor{red}{$-$0.1}\,\down{0.7} & -- & -- & -- & +1.6\,\up{1.7} & -- & -- & -- & -- \\
        VoxTell~\cite{rokuss2025voxtell} & \cellcolor{blue!5}\underline{+2.0}\,\up{17.1} & \cellcolor{blue!5}\underline{+3.5}\,\up{10.5} & -- & -- & -- & \underline{+2.5}\,\up{15.1} & -- & -- & -- & -- \\
        \bottomrule
    \end{tabular}
    }
    \label{tab:ft-benefit-categories-single-by-organ-dice}
\end{table*}

\begin{table*}[t]
    \centering

    \caption{\textbf{Grounding benefit on F1 by segmentation prompt category.} F1 (\%), per organ. \emph{Grounding benefit}: Grounded minus Grounded (whole-organ pred.). \emph{Single-lesion / Multi-lesion volume}: Single lesion prompts of the volumes with one lesion in total / with several. \emph{Optional}: the lesion is the only one of its region; \emph{required}: the position singles one lesion out of a region holding several. \up{} / \down{}: change compared to the zero-shot model.}
    \fontsize{8}{9.6}\selectfont
    \setlength{\tabcolsep}{2pt}
    \resizebox{\ifdim\width>\textwidth\textwidth\else\width\fi}{!}{%
    \begin{tabular}{l|cc|cccc|cccc}
        \toprule
         & \multicolumn{6}{c|}{\textbf{Single lesion}} & \multicolumn{4}{c}{\textbf{Multiple lesions}} \\
        \cmidrule(lr){2-7} \cmidrule(lr){8-11}
        \multicolumn{1}{c|}{\normalsize\textbf{Grounding Benefit (F1)}} & \cellcolor{blue!5}\tiny Single-lesion & \cellcolor{blue!5}\tiny Multi-lesion & \tiny Region & \tiny Reg.~+~Pos. & \tiny Reg.~+~Pos. & \tiny Reg.~+~Size & \tiny Region & \tiny Reg.~+~Pos. & \tiny Bilateral & \tiny Multiple \\
         & \cellcolor{blue!5}\tiny volume & \cellcolor{blue!5}\tiny volume &  & \tiny (optional) & \tiny (required) &  &  &  &  & \tiny (stated) \\
        \midrule
        \rowcolor{gray!12}\multicolumn{11}{l}{\textbf{Lung}} \\
        nnFoundation-CNN~\cite{ulrich2026nnfoundation,vera2025embeddinggemma,aarsen2025embeddinggemmamedical} & \cellcolor{blue!5}+0.9 & \cellcolor{blue!5}\textcolor{red}{$-$1.6} & \textcolor{red}{$-$0.9} & \textcolor{red}{$-$0.9} & +0.1 & \textcolor{red}{$-$2.2} & \textcolor{red}{$-$0.1} & \textcolor{red}{$-$0.4} & \underline{+0.1} & \textcolor{red}{$-$0.1} \\
        \midrule
        SAT-Pro~\cite{zhao2025sat} & \cellcolor{blue!5}+7.0\,\up{23.6} & \cellcolor{blue!5}\underline{+7.3}\,\up{15.5} & +7.7\,\up{17.0} & +7.8\,\up{17.8} & \underline{+5.4}\,\up{15.3} & +7.7\,\up{17.8} & \underline{+8.1}\,\up{22.0} & \underline{+7.8}\,\up{22.1} & 0.0\,\up{10.6} & \underline{+6.1}\,\up{23.3} \\
        SegVol~\cite{du2024segvol} & \cellcolor{blue!5}\textbf{+10.3}\,\up{11.8} & \cellcolor{blue!5}+6.3\,\up{8.0} & \underline{+8.2}\,\up{8.5} & \underline{+8.7}\,\up{10.0} & +2.1\,\up{5.2} & \underline{+8.1}\,\up{10.4} & +5.4\,\up{6.1} & +3.8\,\up{5.9} & \textcolor{red}{$-$0.6}\,\up{3.0} & +1.1\,\up{4.4} \\
        VoxTell~\cite{rokuss2025voxtell} & \cellcolor{blue!5}\underline{+9.8}\,\up{2.2} & \cellcolor{blue!5}\textbf{+21.3}\,\up{3.0} & \textbf{+20.1}\,\up{2.6} & \textbf{+20.4}\,\up{1.0} & \textbf{+15.4}\,\up{3.4} & \textbf{+19.7}\,\up{4.7} & \textbf{+16.0}\,\up{7.4} & \textbf{+15.9}\,\down{3.4} & \textbf{+2.2}\,\down{2.9} & \textbf{+16.9}\,\down{26.0} \\
        \midrule
        \rowcolor{gray!12}\multicolumn{11}{l}{\textbf{Liver}} \\
        nnFoundation-CNN~\cite{ulrich2026nnfoundation,vera2025embeddinggemma,aarsen2025embeddinggemmamedical} & \cellcolor{blue!5}\underline{+10.4} & \cellcolor{blue!5}\underline{+15.2} & \underline{+16.0} & \underline{+18.4} & \underline{+3.7} & \underline{+20.0} & \underline{+14.5} & \underline{+14.1} & -- & -- \\
        \midrule
        SAT-Pro~\cite{zhao2025sat} & \cellcolor{blue!5}+5.8\,\up{36.5} & \cellcolor{blue!5}+6.2\,\up{11.3} & +7.3\,\up{16.6} & +6.5\,\up{14.4} & +3.3\,\up{6.0} & +7.2\,\up{15.5} & +9.3\,\up{17.8} & +6.2\,\up{10.6} & -- & -- \\
        SegVol~\cite{du2024segvol} & \cellcolor{blue!5}+0.4\,\up{14.4} & \cellcolor{blue!5}+6.7\,\up{10.3} & +7.6\,\up{14.9} & +8.6\,\up{12.9} & +1.9\,\up{3.0} & +6.3\,\up{11.1} & +8.3\,\up{19.9} & +8.0\,\up{11.1} & -- & -- \\
        VoxTell~\cite{rokuss2025voxtell} & \cellcolor{blue!5}\textbf{+17.9}\,\up{14.4} & \cellcolor{blue!5}\textbf{+21.6}\,\up{10.8} & \textbf{+20.3}\,\up{10.4} & \textbf{+22.8}\,\up{8.9} & \textbf{+15.0}\,\up{8.0} & \textbf{+26.6}\,\up{16.7} & \textbf{+19.3}\,\up{7.6} & \textbf{+19.4}\,\up{5.8} & -- & -- \\
        \midrule
        \rowcolor{gray!12}\multicolumn{11}{l}{\textbf{Kidney}} \\
        nnFoundation-CNN~\cite{ulrich2026nnfoundation,vera2025embeddinggemma,aarsen2025embeddinggemmamedical} & \cellcolor{blue!5}+2.7 & \cellcolor{blue!5}+8.2 & +1.7 & -- & -- & +11.5 & +0.2 & -- & -- & +0.3 \\
        \midrule
        SAT-Pro~\cite{zhao2025sat} & \cellcolor{blue!5}+0.8\,\up{0.8} & \cellcolor{blue!5}\underline{+15.0}\,\up{15.2} & \underline{+10.5}\,\up{10.5} & -- & -- & +9.2\,\up{9.5} & \underline{+14.3}\,\up{14.9} & -- & -- & \underline{+18.6}\,\up{19.1} \\
        SegVol~\cite{du2024segvol} & \cellcolor{blue!5}\underline{+5.7}\,\up{4.6} & \cellcolor{blue!5}+13.7\,\up{14.7} & +9.4\,\up{9.7} & -- & -- & \underline{+12.1}\,\up{12.3} & +13.7\,\up{13.0} & -- & -- & +13.8\,\up{11.9} \\
        VoxTell~\cite{rokuss2025voxtell} & \cellcolor{blue!5}\textbf{+9.0}\,\up{13.0} & \cellcolor{blue!5}\textbf{+26.5}\,\up{18.7} & \textbf{+16.9}\,\up{6.9} & -- & -- & \textbf{+24.6}\,\up{26.8} & \textbf{+18.4}\,\up{3.3} & -- & -- & \textbf{+19.7}\,\down{1.0} \\
        \midrule
        \rowcolor{gray!12}\multicolumn{11}{l}{\textbf{Pancreas}} \\
        nnFoundation-CNN~\cite{ulrich2026nnfoundation,vera2025embeddinggemma,aarsen2025embeddinggemmamedical} & \cellcolor{blue!5}\textbf{+2.7} & \cellcolor{blue!5}\underline{+2.6} & -- & -- & -- & \textbf{+2.7} & -- & -- & -- & -- \\
        \midrule
        SAT-Pro~\cite{zhao2025sat} & \cellcolor{blue!5}\underline{+0.6}\,\up{8.9} & \cellcolor{blue!5}\textcolor{red}{$-$1.7}\,\down{0.3} & -- & -- & -- & \textcolor{red}{$-$0.6}\,\up{4.2} & -- & -- & -- & -- \\
        SegVol~\cite{du2024segvol} & \cellcolor{blue!5}\textcolor{red}{$-$1.0}\,\up{13.1} & \cellcolor{blue!5}\textbf{+4.9}\,\up{11.8} & -- & -- & -- & \underline{+2.0}\,\up{12.3} & -- & -- & -- & -- \\
        VoxTell~\cite{rokuss2025voxtell} & \cellcolor{blue!5}\textcolor{red}{$-$3.7}\,\up{13.5} & \cellcolor{blue!5}+1.3\,\up{2.8} & -- & -- & -- & \textcolor{red}{$-$1.1}\,\up{8.0} & -- & -- & -- & -- \\
        \midrule
        \rowcolor{gray!12}\multicolumn{11}{l}{\textbf{Colon}} \\
        nnFoundation-CNN~\cite{ulrich2026nnfoundation,vera2025embeddinggemma,aarsen2025embeddinggemmamedical} & \cellcolor{blue!5}\textcolor{red}{$-$4.0} & \cellcolor{blue!5}\textbf{+4.2} & -- & -- & -- & \textcolor{red}{$-$1.5} & -- & -- & -- & -- \\
        \midrule
        SAT-Pro~\cite{zhao2025sat} & \cellcolor{blue!5}\textcolor{red}{$-$0.8}\,\down{0.8} & \cellcolor{blue!5}0.0\,\up{3.2} & -- & -- & -- & \textcolor{red}{$-$0.5}\,\up{0.5} & -- & -- & -- & -- \\
        SegVol~\cite{du2024segvol} & \cellcolor{blue!5}\underline{+0.7}\,\up{6.4} & \cellcolor{blue!5}\textcolor{red}{$-$4.8}\,\down{4.8} & -- & -- & -- & \textcolor{red}{$-$1.0}\,\up{3.0} & -- & -- & -- & -- \\
        VoxTell~\cite{rokuss2025voxtell} & \cellcolor{blue!5}\textbf{+3.9}\,\up{14.3} & \cellcolor{blue!5}\textcolor{red}{$-$3.8}\,\up{3.8} & -- & -- & -- & \textbf{+1.5}\,\up{11.0} & -- & -- & -- & -- \\
        \bottomrule
    \end{tabular}
    }
    \label{tab:ft-benefit-categories-single-by-organ-f1}
\end{table*}

\begin{table*}[t]
    \centering

    \caption{\textbf{Segmentation results by lesion size.} Dice (top) and F1 (bottom), in \%. Lesions binned by their size. \up{} / \down{}: change compared to the zero-shot model.}
    \fontsize{8}{9.6}\selectfont
    \setlength{\tabcolsep}{1pt}
    \resizebox{\ifdim\width>\textwidth\textwidth\else\width\fi}{!}{%
    \begin{tabular}{l|ccc|ccc|ccc}
        \toprule
        \multicolumn{1}{c|}{\multirow{2}{*}[-\dimexpr(\aboverulesep+\cmidrulewidth+\belowrulesep)*1/2+1.3pt\relax]{\normalsize\textbf{Dice}}} & \multicolumn{3}{c|}{\textbf{All prompts}} & \multicolumn{3}{c|}{\textbf{Whole organ}} & \multicolumn{3}{c}{\textbf{Grounded}} \\
        \cmidrule(lr){2-4} \cmidrule(lr){5-7} \cmidrule(lr){8-10}
         & \scriptsize $<$8\,mm & \scriptsize 8--16\,mm & \scriptsize $\geq$16\,mm & \scriptsize $<$8\,mm & \scriptsize 8--16\,mm & \scriptsize $\geq$16\,mm & \scriptsize $<$8\,mm & \scriptsize 8--16\,mm & \scriptsize $\geq$16\,mm \\
        \midrule
        nnU-Net~\cite{isensee2021nnu,isensee2024nnu} & 24.1 & 36.8 & 56.8 & 33.2 & 46.7 & 63.0 & 22.3 & 34.4 & 54.7 \\
        \midrule
        nnFoundation-CNN~\cite{ulrich2026nnfoundation,vera2025embeddinggemma,aarsen2025embeddinggemmamedical} & \underline{33.0} & \underline{46.1} & \underline{61.1} & \underline{39.5} & \textbf{53.2} & \underline{66.0} & \underline{31.8} & \underline{44.4} & \underline{59.4} \\
        \midrule
        SAT-Pro~\cite{zhao2025sat} & 21.1\,\up{20.5} & 41.2\,\up{39.4} & 58.4\,\up{55.7} & 23.8\,\up{21.9} & 45.5\,\up{38.4} & 63.7\,\up{53.8} & 20.5\,\up{20.2} & 40.1\,\up{39.6} & 56.6\,\up{56.3} \\
        SegVol~\cite{du2024segvol} & 11.2\,\up{10.6} & 28.1\,\up{23.5} & 54.2\,\up{41.9} & 11.5\,\up{9.9} & 28.6\,\up{18.0} & 57.3\,\up{35.1} & 11.2\,\up{10.8} & 28.0\,\up{24.9} & 53.1\,\up{44.1} \\
        VoxTell~\cite{rokuss2025voxtell} & \textbf{39.5}\,\up{27.4} & \textbf{50.4}\,\up{16.5} & \textbf{68.0}\,\up{15.1} & \textbf{39.7}\,\up{32.5} & \underline{52.3}\,\up{21.2} & \textbf{70.0}\,\up{11.1} & \textbf{39.5}\,\up{26.5} & \textbf{49.9}\,\up{15.3} & \textbf{67.4}\,\up{16.5} \\
        \bottomrule
    \end{tabular}
    }

    \vspace{0.8em}
    \resizebox{\ifdim\width>\textwidth\textwidth\else\width\fi}{!}{%
    \begin{tabular}{l|ccc|ccc|ccc}
        \toprule
        \multicolumn{1}{c|}{\multirow{2}{*}[-\dimexpr(\aboverulesep+\cmidrulewidth+\belowrulesep)*1/2+1.3pt\relax]{\normalsize\textbf{F1}}} & \multicolumn{3}{c|}{\textbf{All prompts}} & \multicolumn{3}{c|}{\textbf{Whole organ}} & \multicolumn{3}{c}{\textbf{Grounded}} \\
        \cmidrule(lr){2-4} \cmidrule(lr){5-7} \cmidrule(lr){8-10}
         & \scriptsize $<$8\,mm & \scriptsize 8--16\,mm & \scriptsize $\geq$16\,mm & \scriptsize $<$8\,mm & \scriptsize 8--16\,mm & \scriptsize $\geq$16\,mm & \scriptsize $<$8\,mm & \scriptsize 8--16\,mm & \scriptsize $\geq$16\,mm \\
        \midrule
        nnU-Net~\cite{isensee2021nnu,isensee2024nnu} & 31.2 & 52.2 & 64.7 & 45.6 & 63.5 & 73.7 & 28.3 & 49.4 & 61.7 \\
        \midrule
        nnFoundation-CNN~\cite{ulrich2026nnfoundation,vera2025embeddinggemma,aarsen2025embeddinggemmamedical} & \underline{40.7} & 58.8 & 70.5 & \underline{51.5} & \underline{66.0} & 76.2 & \underline{38.6} & 57.1 & 68.6 \\
        \midrule
        SAT-Pro~\cite{zhao2025sat} & 34.5\,\up{33.5} & \underline{59.3}\,\up{57.0} & \underline{71.8}\,\up{69.0} & 42.6\,\up{38.9} & 64.3\,\up{54.4} & \underline{78.3}\,\up{67.8} & 33.0\,\up{32.5} & \underline{58.1}\,\up{57.7} & \underline{69.6}\,\up{69.4} \\
        SegVol~\cite{du2024segvol} & 13.7\,\up{13.4} & 40.8\,\up{35.6} & 68.3\,\up{52.3} & 14.0\,\up{13.6} & 41.8\,\up{31.7} & 73.6\,\up{44.9} & 13.6\,\up{13.3} & 40.5\,\up{36.5} & 66.5\,\up{54.8} \\
        VoxTell~\cite{rokuss2025voxtell} & \textbf{52.8}\,\up{31.4} & \textbf{67.9}\,\up{19.7} & \textbf{80.8}\,\up{13.1} & \textbf{57.9}\,\up{43.6} & \textbf{69.6}\,\up{26.5} & \textbf{81.5}\,\up{8.2} & \textbf{51.8}\,\up{29.1} & \textbf{67.5}\,\up{18.0} & \textbf{80.6}\,\up{14.7} \\
        \bottomrule
    \end{tabular}
    }
    \label{tab:ft-sizes-single}
\end{table*}

\begin{table*}[t]
    \centering

    \caption{\textbf{Segmentation results by lesion size.} Dice (\%), per organ. Lesions binned by their size. Gray figures: fewer than 5 targets, not ranked. \up{} / \down{}: change compared to the zero-shot model.}
    \fontsize{8}{9.6}\selectfont
    \setlength{\tabcolsep}{1pt}
    \resizebox{\ifdim\width>\textwidth\textwidth\else\width\fi}{!}{%
    \begin{tabular}{l|ccc|ccc|ccc}
        \toprule
        \multicolumn{1}{c|}{\multirow{2}{*}[-\dimexpr(\aboverulesep+\cmidrulewidth+\belowrulesep)*1/2+1.3pt\relax]{\normalsize\textbf{Dice}}} & \multicolumn{3}{c|}{\textbf{All prompts}} & \multicolumn{3}{c|}{\textbf{Whole organ}} & \multicolumn{3}{c}{\textbf{Grounded}} \\
        \cmidrule(lr){2-4} \cmidrule(lr){5-7} \cmidrule(lr){8-10}
         & \scriptsize $<$8\,mm & \scriptsize 8--16\,mm & \scriptsize $\geq$16\,mm & \scriptsize $<$8\,mm & \scriptsize 8--16\,mm & \scriptsize $\geq$16\,mm & \scriptsize $<$8\,mm & \scriptsize 8--16\,mm & \scriptsize $\geq$16\,mm \\
        \midrule
        \rowcolor{gray!12}\multicolumn{10}{l}{\textbf{Lung}} \\
        nnU-Net~\cite{isensee2021nnu,isensee2024nnu} & 32.0 & 49.2 & 72.6 & 45.2 & 57.9 & 77.3 & 30.0 & 47.4 & 71.5 \\
        \midrule
        nnFoundation-CNN~\cite{ulrich2026nnfoundation,vera2025embeddinggemma,aarsen2025embeddinggemmamedical} & \underline{40.0} & \underline{56.5} & 79.9 & \underline{52.7} & \underline{62.7} & \underline{85.5} & \underline{38.1} & \underline{55.3} & 78.6 \\
        \midrule
        SAT-Pro~\cite{zhao2025sat} & 24.8\,\up{24.1} & 49.5\,\up{46.6} & \underline{80.3}\,\up{75.7} & 28.6\,\up{23.0} & 53.6\,\up{36.1} & 80.3\,\up{57.4} & 24.2\,\up{24.2} & 48.8\,\up{48.8} & \underline{80.3}\,\up{80.0} \\
        SegVol~\cite{du2024segvol} & 12.4\,\up{12.2} & 32.1\,\up{28.9} & 69.2\,\up{48.0} & 11.4\,\up{11.0} & 30.0\,\up{25.1} & 63.7\,\up{25.0} & 12.6\,\up{12.4} & 32.5\,\up{29.6} & 70.5\,\up{53.3} \\
        VoxTell~\cite{rokuss2025voxtell} & \textbf{49.6}\,\up{30.8} & \textbf{63.3}\,\up{20.3} & \textbf{85.4}\,\up{18.9} & \textbf{56.6}\,\up{45.6} & \textbf{63.7}\,\up{22.1} & \textbf{86.2}\,\up{18.3} & \textbf{48.6}\,\up{28.6} & \textbf{63.3}\,\up{20.1} & \textbf{85.3}\,\up{19.2} \\
        \midrule
        \rowcolor{gray!12}\multicolumn{10}{l}{\textbf{Liver}} \\
        nnU-Net~\cite{isensee2021nnu,isensee2024nnu} & 13.6 & 31.3 & 46.1 & 23.2 & 48.2 & 64.3 & 12.3 & 28.9 & 42.9 \\
        \midrule
        nnFoundation-CNN~\cite{ulrich2026nnfoundation,vera2025embeddinggemma,aarsen2025embeddinggemmamedical} & \underline{24.5} & \underline{41.8} & \underline{52.0} & \textbf{31.5} & \textbf{55.7} & \underline{66.4} & \underline{23.6} & \underline{39.8} & \underline{49.4} \\
        \midrule
        SAT-Pro~\cite{zhao2025sat} & 14.0\,\up{13.3} & 36.8\,\up{34.7} & 44.4\,\up{40.4} & 16.6\,\up{15.4} & 47.3\,\up{36.5} & 61.8\,\up{38.1} & 13.6\,\up{12.9} & 35.3\,\up{34.4} & 41.3\,\up{40.8} \\
        SegVol~\cite{du2024segvol} & 9.4\,\up{8.4} & 26.4\,\up{20.5} & 43.5\,\up{29.3} & 12.2\,\up{9.1} & 34.9\,\up{16.1} & 57.5\,\up{15.3} & 9.0\,\up{8.3} & 25.2\,\up{21.1} & 41.1\,\up{31.8} \\
        VoxTell~\cite{rokuss2025voxtell} & \textbf{28.0}\,\up{18.7} & \textbf{45.2}\,\up{8.5} & \textbf{59.5}\,\up{8.8} & \underline{27.5}\,\up{19.0} & \underline{52.7}\,\up{9.8} & \textbf{70.5}\,\up{5.8} & \textbf{28.1}\,\up{18.7} & \textbf{44.2}\,\up{8.3} & \textbf{57.5}\,\up{9.2} \\
        \midrule
        \rowcolor{gray!12}\multicolumn{10}{l}{\textbf{Kidney}} \\
        nnU-Net~\cite{isensee2021nnu,isensee2024nnu} & 32.4 & 44.2 & 73.8 & 39.5 & 52.0 & \underline{78.0} & 29.5 & 41.4 & 72.2 \\
        \midrule
        nnFoundation-CNN~\cite{ulrich2026nnfoundation,vera2025embeddinggemma,aarsen2025embeddinggemmamedical} & \underline{39.4} & \underline{54.2} & 73.5 & \underline{42.4} & \underline{60.4} & 76.7 & \underline{38.1} & \underline{51.9} & 72.3 \\
        \midrule
        SAT-Pro~\cite{zhao2025sat} & 29.8\,\up{29.8} & 51.3\,\up{51.3} & \underline{74.8}\,\up{74.6} & 31.3\,\up{31.3} & 53.4\,\up{53.4} & 76.0\,\up{75.4} & 29.2\,\up{29.2} & 50.5\,\up{50.5} & \underline{74.4}\,\up{74.4} \\
        SegVol~\cite{du2024segvol} & 12.5\,\up{12.3} & 30.8\,\up{29.8} & 66.9\,\up{62.1} & 10.6\,\up{10.3} & 23.0\,\up{22.0} & 65.7\,\up{61.2} & 13.3\,\up{13.2} & 33.7\,\up{32.6} & 67.3\,\up{62.3} \\
        VoxTell~\cite{rokuss2025voxtell} & \textbf{46.7}\,\up{41.2} & \textbf{59.8}\,\up{32.4} & \textbf{81.6}\,\up{21.4} & \textbf{45.4}\,\up{43.3} & \textbf{61.7}\,\up{43.1} & \textbf{82.3}\,\up{15.3} & \textbf{47.2}\,\up{40.2} & \textbf{59.2}\,\up{28.6} & \textbf{81.3}\,\up{23.7} \\
        \midrule
        \rowcolor{gray!12}\multicolumn{10}{l}{\textbf{Pancreas}} \\
        nnU-Net~\cite{isensee2021nnu,isensee2024nnu} & \underline{20.7} & 13.9 & 33.2 & \textcolor{gray}{34.2} & \textbf{15.9} & 33.4 & \textcolor{gray}{0.5} & 11.5 & 33.1 \\
        \midrule
        nnFoundation-CNN~\cite{ulrich2026nnfoundation,vera2025embeddinggemma,aarsen2025embeddinggemmamedical} & 0.0 & \underline{15.1} & 40.4 & \textcolor{gray}{0.0} & 14.5 & \underline{39.7} & \textcolor{gray}{0.0} & \underline{15.8} & 41.2 \\
        \midrule
        SAT-Pro~\cite{zhao2025sat} & 0.9\,\up{0.9} & 8.6\,\up{7.8} & 38.2\,\up{36.0} & \textcolor{gray}{1.5}\,\up{1.5} & 9.9\,\up{8.5} & 37.3\,\up{33.0} & \textcolor{gray}{0.0} & 7.0\,\up{7.0} & 39.0\,\up{39.0} \\
        SegVol~\cite{du2024segvol} & 17.6\,\up{16.7} & 14.0\,\up{9.6} & \underline{40.8}\,\up{20.1} & \textcolor{gray}{19.3}\,\up{17.8} & 14.7\,\up{8.5} & \underline{39.7}\,\up{16.4} & \textcolor{gray}{15.0}\,\up{15.0} & 13.2\,\up{11.0} & \underline{41.8}\,\up{23.8} \\
        VoxTell~\cite{rokuss2025voxtell} & \textbf{41.2}\,\up{26.5} & \textbf{15.7}\,\up{11.9} & \textbf{44.2}\,\up{9.9} & \textcolor{gray}{44.4}\,\up{19.8} & \underline{15.5}\,\up{10.6} & \textbf{42.4}\,\up{6.1} & \textcolor{gray}{36.3}\,\up{36.3} & \textbf{15.9}\,\up{13.4} & \textbf{46.1}\,\up{13.8} \\
        \midrule
        \rowcolor{gray!12}\multicolumn{10}{l}{\textbf{Colon}} \\
        nnU-Net~\cite{isensee2021nnu,isensee2024nnu} & \textcolor{gray}{0.0} & \textcolor{gray}{6.2} & 19.8 & \textcolor{gray}{0.0} & \textcolor{gray}{6.2} & 21.3 & \textcolor{gray}{0.0} & \textcolor{gray}{6.1} & 18.3 \\
        \midrule
        nnFoundation-CNN~\cite{ulrich2026nnfoundation,vera2025embeddinggemma,aarsen2025embeddinggemmamedical} & \textcolor{gray}{0.0} & \textcolor{gray}{12.3} & \underline{50.7} & \textcolor{gray}{0.0} & \textcolor{gray}{21.4} & \underline{52.7} & \textcolor{gray}{0.0} & \textcolor{gray}{3.2} & \underline{48.6} \\
        \midrule
        SAT-Pro~\cite{zhao2025sat} & \textcolor{gray}{0.0} & \textcolor{gray}{0.0} & \textbf{54.7}\,\up{53.7} & \textcolor{gray}{0.0} & \textcolor{gray}{0.0} & \textbf{55.2}\,\up{53.3} & \textcolor{gray}{0.0} & \textcolor{gray}{0.0} & \textbf{54.3}\,\up{54.3} \\
        SegVol~\cite{du2024segvol} & \textcolor{gray}{0.0} & \textcolor{gray}{13.4}\,\up{13.4} & 44.0\,\up{30.1} & \textcolor{gray}{0.0} & \textcolor{gray}{19.5}\,\up{19.5} & 44.0\,\up{29.8} & \textcolor{gray}{0.0} & \textcolor{gray}{7.2}\,\up{7.2} & 44.1\,\up{30.6} \\
        VoxTell~\cite{rokuss2025voxtell} & \textcolor{gray}{0.0}\,\down{0.1} & \textcolor{gray}{0.0} & 48.0\,\up{35.1} & \textcolor{gray}{0.0}\,\down{0.1} & \textcolor{gray}{0.0} & 48.5\,\up{27.3} & \textcolor{gray}{0.0} & \textcolor{gray}{0.0} & 47.6\,\up{42.9} \\
        \bottomrule
    \end{tabular}
    }
    \label{tab:ft-sizes-single-by-organ-dice}
\end{table*}

\begin{table*}[t]
    \centering

    \caption{\textbf{Segmentation results by lesion size.} F1 (\%), per organ. Lesions binned by their size. Gray figures: fewer than 5 targets, not ranked. \up{} / \down{}: change compared to the zero-shot model.}
    \fontsize{8}{9.6}\selectfont
    \setlength{\tabcolsep}{1pt}
    \resizebox{\ifdim\width>\textwidth\textwidth\else\width\fi}{!}{%
    \begin{tabular}{l|ccc|ccc|ccc}
        \toprule
        \multicolumn{1}{c|}{\multirow{2}{*}[-\dimexpr(\aboverulesep+\cmidrulewidth+\belowrulesep)*1/2+1.3pt\relax]{\normalsize\textbf{F1}}} & \multicolumn{3}{c|}{\textbf{All prompts}} & \multicolumn{3}{c|}{\textbf{Whole organ}} & \multicolumn{3}{c}{\textbf{Grounded}} \\
        \cmidrule(lr){2-4} \cmidrule(lr){5-7} \cmidrule(lr){8-10}
         & \scriptsize $<$8\,mm & \scriptsize 8--16\,mm & \scriptsize $\geq$16\,mm & \scriptsize $<$8\,mm & \scriptsize 8--16\,mm & \scriptsize $\geq$16\,mm & \scriptsize $<$8\,mm & \scriptsize 8--16\,mm & \scriptsize $\geq$16\,mm \\
        \midrule
        \rowcolor{gray!12}\multicolumn{10}{l}{\textbf{Lung}} \\
        nnU-Net~\cite{isensee2021nnu,isensee2024nnu} & 31.9 & 67.4 & 80.0 & 45.8 & \underline{78.8} & 80.0 & 29.8 & 65.1 & 80.0 \\
        \midrule
        nnFoundation-CNN~\cite{ulrich2026nnfoundation,vera2025embeddinggemma,aarsen2025embeddinggemmamedical} & \underline{43.4} & \underline{68.6} & 95.2 & \underline{61.8} & 78.4 & \textbf{100.0} & \underline{40.6} & \underline{66.7} & 94.1 \\
        \midrule
        SAT-Pro~\cite{zhao2025sat} & 36.0\,\up{34.8} & 66.6\,\up{62.3} & \underline{95.3}\,\up{89.2} & 42.8\,\up{33.8} & 75.1\,\up{48.9} & \underline{93.3}\,\up{62.6} & 35.0\,\up{35.0} & 64.9\,\up{64.9} & \underline{95.7}\,\up{95.3} \\
        SegVol~\cite{du2024segvol} & 12.5\,\up{12.4} & 45.3\,\up{40.8} & 83.8\,\up{56.8} & 12.4\,\up{12.3} & 46.8\,\up{41.0} & 75.6\,\up{21.3} & 12.6\,\up{12.5} & 45.0\,\up{40.8} & 85.7\,\up{65.0} \\
        VoxTell~\cite{rokuss2025voxtell} & \textbf{58.1}\,\up{26.0} & \textbf{79.8}\,\up{17.2} & \textbf{98.9}\,\up{19.2} & \textbf{65.4}\,\up{43.8} & \textbf{81.7}\,\up{17.8} & \textbf{100.0}\,\up{21.9} & \textbf{57.0}\,\up{23.3} & \textbf{79.4}\,\up{17.1} & \textbf{98.7}\,\up{18.6} \\
        \midrule
        \rowcolor{gray!12}\multicolumn{10}{l}{\textbf{Liver}} \\
        nnU-Net~\cite{isensee2021nnu,isensee2024nnu} & 22.1 & 46.9 & 51.3 & 38.2 & 77.1 & 77.3 & 19.9 & 42.6 & 46.7 \\
        \midrule
        nnFoundation-CNN~\cite{ulrich2026nnfoundation,vera2025embeddinggemma,aarsen2025embeddinggemmamedical} & \underline{34.3} & 56.7 & \underline{62.8} & \underline{43.1} & 75.3 & 79.0 & \underline{33.1} & 54.1 & \underline{60.0} \\
        \midrule
        SAT-Pro~\cite{zhao2025sat} & 26.1\,\up{24.7} & \underline{57.6}\,\up{54.7} & 55.6\,\up{50.7} & 39.4\,\up{35.7} & \textbf{81.1}\,\up{63.2} & \underline{80.0}\,\up{49.1} & 24.3\,\up{23.3} & \underline{54.3}\,\up{53.5} & 51.3\,\up{51.0} \\
        SegVol~\cite{du2024segvol} & 13.6\,\up{13.0} & 39.5\,\up{32.1} & 53.5\,\up{34.0} & 16.0\,\up{14.7} & 59.4\,\up{36.9} & 75.2\,\up{18.6} & 13.2\,\up{12.7} & 36.7\,\up{31.5} & 49.7\,\up{36.7} \\
        VoxTell~\cite{rokuss2025voxtell} & \textbf{41.9}\,\up{23.9} & \textbf{64.4}\,\up{10.0} & \textbf{72.5}\,\up{7.7} & \textbf{49.5}\,\up{29.4} & \underline{81.0}\,\up{4.3} & \textbf{81.8}\,\down{7.8} & \textbf{40.9}\,\up{23.2} & \textbf{62.0}\,\up{10.8} & \textbf{70.9}\,\up{10.5} \\
        \midrule
        \rowcolor{gray!12}\multicolumn{10}{l}{\textbf{Kidney}} \\
        nnU-Net~\cite{isensee2021nnu,isensee2024nnu} & 47.4 & 60.9 & 83.8 & 52.4 & 67.8 & \textbf{92.1} & 45.4 & 58.4 & 80.8 \\
        \midrule
        nnFoundation-CNN~\cite{ulrich2026nnfoundation,vera2025embeddinggemma,aarsen2025embeddinggemmamedical} & \underline{49.6} & 66.0 & 78.2 & \underline{53.0} & \underline{75.0} & 83.7 & 48.2 & 62.7 & 76.1 \\
        \midrule
        SAT-Pro~\cite{zhao2025sat} & 48.9\,\up{48.9} & \underline{69.3}\,\up{69.3} & \underline{89.3}\,\up{89.1} & 47.3\,\up{47.3} & 70.0\,\up{70.0} & 89.4\,\up{88.8} & \underline{49.5}\,\up{49.5} & \underline{69.0}\,\up{69.0} & \underline{89.3}\,\up{89.3} \\
        SegVol~\cite{du2024segvol} & 16.0\,\up{15.9} & 44.4\,\up{42.8} & 82.5\,\up{76.8} & 14.2\,\up{14.2} & 34.0\,\up{32.5} & 79.3\,\up{72.4} & 16.8\,\up{16.7} & 48.2\,\up{46.5} & 83.7\,\up{78.5} \\
        VoxTell~\cite{rokuss2025voxtell} & \textbf{64.5}\,\up{55.1} & \textbf{77.5}\,\up{38.9} & \textbf{92.5}\,\up{15.3} & \textbf{59.5}\,\up{56.1} & \textbf{76.6}\,\up{53.1} & \underline{90.5}\,\up{10.3} & \textbf{66.6}\,\up{54.7} & \textbf{77.8}\,\up{33.7} & \textbf{93.3}\,\up{17.1} \\
        \midrule
        \rowcolor{gray!12}\multicolumn{10}{l}{\textbf{Pancreas}} \\
        nnU-Net~\cite{isensee2021nnu,isensee2024nnu} & \underline{26.7} & 21.1 & 50.4 & \textcolor{gray}{38.9} & 21.0 & 50.3 & \textcolor{gray}{8.3} & 21.2 & 50.5 \\
        \midrule
        nnFoundation-CNN~\cite{ulrich2026nnfoundation,vera2025embeddinggemma,aarsen2025embeddinggemmamedical} & 0.0 & 23.7 & 58.9 & \textcolor{gray}{0.0} & \underline{23.9} & 58.2 & \textcolor{gray}{0.0} & \underline{23.4} & 59.6 \\
        \midrule
        SAT-Pro~\cite{zhao2025sat} & 0.0 & 15.8\,\up{13.9} & 56.5\,\up{53.5} & \textcolor{gray}{0.0} & 16.7\,\up{13.3} & 56.0\,\up{50.0} & \textcolor{gray}{0.0} & 14.9\,\up{14.9} & 57.0\,\up{57.0} \\
        SegVol~\cite{du2024segvol} & 10.1\,\up{10.1} & \underline{26.0}\,\up{21.1} & \underline{65.9}\,\up{34.0} & \textcolor{gray}{8.5}\,\up{8.5} & 23.7\,\up{14.7} & \underline{65.8}\,\up{28.4} & \textcolor{gray}{12.5}\,\up{12.5} & \textbf{28.8}\,\up{28.8} & \textbf{66.1}\,\up{39.8} \\
        VoxTell~\cite{rokuss2025voxtell} & \textbf{60.0}\,\up{30.0} & \textbf{28.6}\,\up{23.3} & \textbf{66.8}\,\up{12.0} & \textcolor{gray}{66.7}\,\up{16.7} & \textbf{28.4}\,\up{20.1} & \textbf{68.2}\,\up{10.8} & \textcolor{gray}{50.0}\,\up{50.0} & \textbf{28.8}\,\up{27.0} & \underline{65.3}\,\up{13.2} \\
        \midrule
        \rowcolor{gray!12}\multicolumn{10}{l}{\textbf{Colon}} \\
        nnU-Net~\cite{isensee2021nnu,isensee2024nnu} & \textcolor{gray}{0.0} & \textcolor{gray}{0.0} & 21.7 & \textcolor{gray}{0.0} & \textcolor{gray}{0.0} & 21.7 & \textcolor{gray}{0.0} & \textcolor{gray}{0.0} & 21.7 \\
        \midrule
        nnFoundation-CNN~\cite{ulrich2026nnfoundation,vera2025embeddinggemma,aarsen2025embeddinggemmamedical} & \textcolor{gray}{0.0} & \textcolor{gray}{0.0} & \underline{67.1} & \textcolor{gray}{0.0} & \textcolor{gray}{0.0} & \underline{66.1} & \textcolor{gray}{0.0} & \textcolor{gray}{0.0} & \underline{68.1} \\
        \midrule
        SAT-Pro~\cite{zhao2025sat} & \textcolor{gray}{0.0} & \textcolor{gray}{0.0} & \textbf{72.3}\,\up{71.3} & \textcolor{gray}{0.0} & \textcolor{gray}{0.0} & \textbf{72.3}\,\up{70.3} & \textcolor{gray}{0.0} & \textcolor{gray}{0.0} & \textbf{72.3}\,\up{72.3} \\
        SegVol~\cite{du2024segvol} & \textcolor{gray}{0.0} & \textcolor{gray}{0.0} & 58.5\,\up{41.8} & \textcolor{gray}{0.0} & \textcolor{gray}{0.0} & 57.5\,\up{40.8} & \textcolor{gray}{0.0} & \textcolor{gray}{0.0} & 59.4\,\up{42.7} \\
        VoxTell~\cite{rokuss2025voxtell} & \textcolor{gray}{0.0} & \textcolor{gray}{0.0} & 57.8\,\up{44.8} & \textcolor{gray}{0.0} & \textcolor{gray}{0.0} & 57.4\,\up{34.8} & \textcolor{gray}{0.0} & \textcolor{gray}{0.0} & 58.1\,\up{54.8} \\
        \bottomrule
    \end{tabular}
    }
    \label{tab:ft-sizes-single-by-organ-f1}
\end{table*}

\subsubsection{Text-Encoder Ablation}
\label{sec:app-seg-te}
Tab.~\ref{tab:te-results-single} to~\ref{tab:te-sizes-single-by-organ-f1} report the text-encoder ablation. More specifically:
\begin{itemize}
    \item Tab.~\ref{tab:te-results-single} details the Dice and F1 of whole-organ and grounded prompts across text encoders.
    \item Tab.~\ref{tab:te-per-organ-single} details the Dice and F1 of whole-organ and grounded prompts for each organ.
    \item Tab.~\ref{tab:te-categories-single} details the Dice and F1 by prompt category pooled over organs, while Tab.~\ref{tab:te-categories-single-by-organ-dice} and~\ref{tab:te-categories-single-by-organ-f1} give them for each organ.
    \item Tab.~\ref{tab:te-sizes-single} details the Dice and F1 by lesion size pooled over organs, while Tab.~\ref{tab:te-sizes-single-by-organ-dice} and~\ref{tab:te-sizes-single-by-organ-f1} give them for each organ.
\end{itemize}

The text encoder matters more for the location than for the organ (Tab.~\ref{tab:te-results-single}): across the seven encoders, the whole-organ Dice spans 50.0 to 53.4 and the grounding benefit +2.5 to +8.7. The benefit does not follow model size, since Qwen3-Embedding-0.6B (+7.4) exceeds the 8B (+6.6) and 4B (+2.5) models. Medical fine-tuning helps EmbeddingGemma-300M (+7.1 to +8.7), but the two biomedical BERT encoders differ widely (+8.1 for PubMedBERT Embeddings, +2.6 for BiomedBERT). The encoder of the main tables was chosen here, on the validation set, for its grounding benefit (+8.7 Dice, +9.5 F1); Qwen3-Embedding-4B, which VoxTell uses, and BiomedBERT give the lowest benefits (+2.5 and +2.6 Dice, +1.4 and +1.1 F1). Each encoder is a single run.

\begin{table}[t]
    \centering

    \caption{\textbf{Segmentation results by text encoder on the validation set.} nnFoundation-CNN~\cite{ulrich2026nnfoundation} trained with the prompts embedded by each text encoder. Dice / F1 (\%). \emph{Whole organ}: prompts naming all lesions of an organ; \emph{Grounded}: prompts naming specific lesions; \emph{Grounded (whole-organ pred.)}: Whole organ predictions scored on the Grounded prompts; \emph{Grounding benefit}: Grounded minus Grounded (whole-organ pred.). Best in \textbf{bold}, second \underline{underlined}.}
    \fontsize{8}{9.6}\selectfont
    \setlength{\tabcolsep}{1pt}
    \resizebox{\ifdim\width>\columnwidth\columnwidth\else\width\fi}{!}{%
    \begin{tabular}{l|ccc|cc}
        \toprule
        \multicolumn{1}{c|}{\multirow{2}{*}[-\dimexpr(\aboverulesep+\cmidrulewidth+\belowrulesep)*0/2+1.3pt\relax]{\normalsize\textbf{Dice / F1}}} & \multirow{2}{*}[-\dimexpr(\aboverulesep+\cmidrulewidth+\belowrulesep)*0/2+1.3pt\relax]{\textbf{All prompts}} & \multirow{2}{*}[-\dimexpr(\aboverulesep+\cmidrulewidth+\belowrulesep)*0/2+1.3pt\relax]{\textbf{Whole organ}} & \multirow{2}{*}[-\dimexpr(\aboverulesep+\cmidrulewidth+\belowrulesep)*0/2+1.3pt\relax]{\textbf{Grounded}} & \textbf{Grounded} & \cellcolor{blue!5}\textbf{Grounding} \\
         &  &  &  & \textbf{(whole-organ pred.)} & \cellcolor{blue!5}\textbf{benefit} \\
        \midrule
        Qwen3-Embedding-8B~\cite{zhang2025qwen3embedding} & 42.7 / 45.7 & \underline{52.9} / \underline{55.7} & 40.2 / 43.4 & 33.6 / \underline{36.3} & \cellcolor{blue!5}+6.6 / +7.1 \\
        Qwen3-Embedding-4B~\cite{zhang2025qwen3embedding} & 40.1 / 42.8 & \underline{52.9} / \textbf{56.4} & 37.1 / 39.6 & \textbf{34.6} / \textbf{38.2} & \cellcolor{blue!5}+2.5 / +1.4 \\
        Qwen3-Embedding-0.6B~\cite{zhang2025qwen3embedding} & 41.8 / 44.4 & 50.4 / 53.5 & 39.7 / 42.3 & 32.3 / 35.2 & \cellcolor{blue!5}+7.4 / +7.1 \\
        \midrule
        EmbeddingGemma-300M~\cite{vera2025embeddinggemma} & \textbf{43.5} / \underline{46.3} & \textbf{53.4} / 55.5 & \textbf{41.2} / \underline{44.1} & \underline{34.1} / 35.9 & \cellcolor{blue!5}+7.1 / \underline{+8.2} \\
        EmbeddingGemma-300M (medical)~\cite{vera2025embeddinggemma,aarsen2025embeddinggemmamedical} & \underline{42.9} / \textbf{46.6} & 50.2 / 54.5 & \textbf{41.2} / \textbf{44.8} & 32.5 / 35.3 & \cellcolor{blue!5}\textbf{+8.7} / \textbf{+9.5} \\
        \midrule
        PubMedBERT Embeddings~\cite{neuml2023pubmedbertembeddings} & 42.2 / 44.7 & 50.0 / 52.3 & \underline{40.3} / 42.8 & 32.2 / 35.1 & \cellcolor{blue!5}\underline{+8.1} / +7.7 \\
        BiomedBERT~\cite{gu2021pubmedbert,microsoft2020biomedbert} & 38.8 / 40.4 & 51.4 / 54.5 & 35.8 / 37.1 & 33.2 / 36.0 & \cellcolor{blue!5}+2.6 / +1.1 \\
        \bottomrule
    \end{tabular}
    }
    \label{tab:te-results-single}
\end{table}

\begin{table}[t]
    \centering

    \caption{\textbf{Per-organ segmentation results on the validation set.} nnFoundation-CNN~\cite{ulrich2026nnfoundation} trained with the prompts embedded by each text encoder. Dice (top) and F1 (bottom), in \%. \emph{Whole organ}: prompts naming all lesions of an organ; \emph{Grounded}: prompts naming specific lesions.}
    \fontsize{8}{9.6}\selectfont
    \setlength{\tabcolsep}{1pt}
    \resizebox{\ifdim\width>\columnwidth\columnwidth\else\width\fi}{!}{%
    \begin{tabular}{l|cc|cc|cc|cc|cc}
        \toprule
         & \multicolumn{2}{c|}{\textbf{Lung}} & \multicolumn{2}{c|}{\textbf{Liver}} & \multicolumn{2}{c|}{\textbf{Kidney}} & \multicolumn{2}{c|}{\textbf{Pancreas}} & \multicolumn{2}{c}{\textbf{Colon}} \\
        \cmidrule(lr){2-3} \cmidrule(lr){4-5} \cmidrule(lr){6-7} \cmidrule(lr){8-9} \cmidrule(lr){10-11}
        \multicolumn{1}{c|}{\normalsize\textbf{Dice}} & \scriptsize Whole &  & \scriptsize Whole &  & \scriptsize Whole &  & \scriptsize Whole &  & \scriptsize Whole &  \\
         & \scriptsize organ & \scriptsize Grounded & \scriptsize organ & \scriptsize Grounded & \scriptsize organ & \scriptsize Grounded & \scriptsize organ & \scriptsize Grounded & \scriptsize organ & \scriptsize Grounded \\
        \midrule
        Qwen3-Embedding-8B~\cite{zhang2025qwen3embedding} & \underline{55.7} & 38.7 & 54.6 & 35.3 & \textbf{62.3} & \textbf{51.0} & 33.0 & 31.2 & 26.5 & 26.9 \\
        Qwen3-Embedding-4B~\cite{zhang2025qwen3embedding} & \textbf{56.2} & \textbf{39.7} & \textbf{58.4} & 28.6 & \underline{61.6} & 50.4 & 28.7 & 27.5 & \underline{29.4} & \underline{30.0} \\
        Qwen3-Embedding-0.6B~\cite{zhang2025qwen3embedding} & \textbf{56.2} & \underline{39.4} & 52.3 & 35.3 & 57.1 & 48.3 & \textbf{34.1} & \textbf{33.0} & 24.0 & 24.6 \\
        \midrule
        EmbeddingGemma-300M~\cite{vera2025embeddinggemma} & 54.8 & 38.4 & \underline{57.2} & 37.6 & \underline{61.6} & \underline{50.6} & 32.9 & 31.2 & \textbf{32.7} & \textbf{33.7} \\
        EmbeddingGemma-300M (medical)~\cite{vera2025embeddinggemma,aarsen2025embeddinggemmamedical} & 54.8 & 38.8 & 51.2 & \textbf{39.1} & 58.3 & 48.4 & 32.9 & 30.5 & 23.3 & 24.2 \\
        \midrule
        PubMedBERT Embeddings~\cite{neuml2023pubmedbertembeddings} & 54.4 & 38.3 & 54.2 & \underline{38.3} & 57.1 & 47.0 & 30.0 & 29.4 & 25.5 & 27.3 \\
        BiomedBERT~\cite{gu2021pubmedbert,microsoft2020biomedbert} & 54.2 & 37.9 & 54.8 & 27.2 & 59.1 & 49.0 & \underline{33.3} & \underline{32.0} & 17.8 & 18.4 \\
        \bottomrule
    \end{tabular}
    }

    \vspace{0.8em}
    \resizebox{\ifdim\width>\columnwidth\columnwidth\else\width\fi}{!}{%
    \begin{tabular}{l|cc|cc|cc|cc|cc}
        \toprule
         & \multicolumn{2}{c|}{\textbf{Lung}} & \multicolumn{2}{c|}{\textbf{Liver}} & \multicolumn{2}{c|}{\textbf{Kidney}} & \multicolumn{2}{c|}{\textbf{Pancreas}} & \multicolumn{2}{c}{\textbf{Colon}} \\
        \cmidrule(lr){2-3} \cmidrule(lr){4-5} \cmidrule(lr){6-7} \cmidrule(lr){8-9} \cmidrule(lr){10-11}
        \multicolumn{1}{c|}{\normalsize\textbf{F1}} & \scriptsize Whole &  & \scriptsize Whole &  & \scriptsize Whole &  & \scriptsize Whole &  & \scriptsize Whole &  \\
         & \scriptsize organ & \scriptsize Grounded & \scriptsize organ & \scriptsize Grounded & \scriptsize organ & \scriptsize Grounded & \scriptsize organ & \scriptsize Grounded & \scriptsize organ & \scriptsize Grounded \\
        \midrule
        Qwen3-Embedding-8B~\cite{zhang2025qwen3embedding} & 56.8 & \underline{39.0} & 59.7 & 40.0 & 62.1 & \textbf{53.2} & \underline{40.0} & \underline{37.2} & \underline{26.8} & \textbf{27.8} \\
        Qwen3-Embedding-4B~\cite{zhang2025qwen3embedding} & \textbf{59.8} & \textbf{41.0} & \textbf{66.7} & 33.0 & 61.6 & 51.1 & 34.2 & 30.0 & 20.2 & 18.1 \\
        Qwen3-Embedding-0.6B~\cite{zhang2025qwen3embedding} & 56.4 & \underline{39.0} & 59.0 & 40.4 & 57.4 & 48.9 & \textbf{40.3} & \textbf{37.6} & 23.3 & 20.4 \\
        \midrule
        EmbeddingGemma-300M~\cite{vera2025embeddinggemma} & 54.1 & 37.8 & 59.9 & 42.5 & \textbf{62.6} & \underline{52.7} & 38.8 & 35.9 & \textbf{32.1} & \underline{27.1} \\
        EmbeddingGemma-300M (medical)~\cite{vera2025embeddinggemma,aarsen2025embeddinggemmamedical} & \underline{58.2} & 38.5 & 57.5 & \textbf{44.4} & \underline{62.2} & 52.3 & 36.8 & 33.3 & 20.6 & 17.6 \\
        \midrule
        PubMedBERT Embeddings~\cite{neuml2023pubmedbertembeddings} & 52.0 & 37.3 & 60.2 & \underline{44.2} & 58.5 & 46.8 & 33.3 & 33.2 & 19.0 & 16.8 \\
        BiomedBERT~\cite{gu2021pubmedbert,microsoft2020biomedbert} & 52.6 & 36.7 & \underline{63.3} & 30.7 & 59.6 & 48.5 & 38.6 & 33.6 & 12.8 & 10.1 \\
        \bottomrule
    \end{tabular}
    }
    \label{tab:te-per-organ-single}
\end{table}

\begin{table}[t]
    \centering

    \caption{\textbf{Segmentation results by prompt category on the validation set.} nnFoundation-CNN~\cite{ulrich2026nnfoundation} trained with the prompts embedded by each text encoder. Dice (top) and F1 (bottom), in \%. \emph{Single-lesion / Multi-lesion volume}: Single lesion prompts of the volumes with one lesion in total / with several. \emph{Optional}: the lesion is the only one of its region; \emph{required}: the position singles one lesion out of a region holding several.}
    \fontsize{8}{9.6}\selectfont
    \setlength{\tabcolsep}{2pt}
    \resizebox{\ifdim\width>\columnwidth\columnwidth\else\width\fi}{!}{%
    \begin{tabular}{l|cc|cccc|cccc}
        \toprule
         & \multicolumn{6}{c|}{\textbf{Single lesion}} & \multicolumn{4}{c}{\textbf{Multiple lesions}} \\
        \cmidrule(lr){2-7} \cmidrule(lr){8-11}
        \multicolumn{1}{c|}{\normalsize\textbf{Dice}} & \tiny Single-lesion & \tiny Multi-lesion & \tiny Region & \tiny Reg.~+~Pos. & \tiny Reg.~+~Pos. & \tiny Reg.~+~Size & \tiny Region & \tiny Reg.~+~Pos. & \tiny Bilateral & \tiny Multiple \\
         & \tiny volume & \tiny volume &  & \tiny (optional) & \tiny (required) &  &  &  &  & \tiny (stated) \\
        \midrule
        Qwen3-Embedding-8B~\cite{zhang2025qwen3embedding} & 51.0 & 35.7 & 41.6 & 36.4 & 18.2 & 45.9 & 46.9 & 32.8 & 50.5 & \underline{49.7} \\
        Qwen3-Embedding-4B~\cite{zhang2025qwen3embedding} & 50.8 & 31.6 & 38.3 & 31.9 & 16.1 & 43.0 & 41.8 & 29.5 & \textbf{53.2} & \textbf{49.8} \\
        Qwen3-Embedding-0.6B~\cite{zhang2025qwen3embedding} & \textbf{52.2} & 34.7 & 39.8 & 36.3 & 18.9 & \underline{46.0} & 45.9 & \underline{33.5} & 50.7 & 47.8 \\
        \midrule
        EmbeddingGemma-300M~\cite{vera2025embeddinggemma} & \underline{51.7} & \underline{37.0} & \underline{42.7} & \underline{38.9} & 19.6 & \textbf{46.6} & \underline{47.7} & 33.4 & 51.2 & 48.7 \\
        EmbeddingGemma-300M (medical)~\cite{vera2025embeddinggemma,aarsen2025embeddinggemmamedical} & 50.0 & \textbf{37.1} & \textbf{42.8} & \textbf{39.7} & \underline{20.2} & 45.6 & \textbf{47.8} & \textbf{35.7} & \textbf{53.2} & 47.3 \\
        \midrule
        PubMedBERT Embeddings~\cite{neuml2023pubmedbertembeddings} & 50.3 & 36.6 & 42.2 & \underline{38.9} & \textbf{20.9} & 45.4 & 46.4 & 33.2 & 51.4 & 45.2 \\
        BiomedBERT~\cite{gu2021pubmedbert,microsoft2020biomedbert} & 49.1 & 31.1 & 37.6 & 31.4 & 14.4 & 42.0 & 39.3 & 28.1 & \underline{51.7} & 48.0 \\
        \bottomrule
    \end{tabular}
    }

    \vspace{0.8em}
    \resizebox{\ifdim\width>\columnwidth\columnwidth\else\width\fi}{!}{%
    \begin{tabular}{l|cc|cccc|cccc}
        \toprule
         & \multicolumn{6}{c|}{\textbf{Single lesion}} & \multicolumn{4}{c}{\textbf{Multiple lesions}} \\
        \cmidrule(lr){2-7} \cmidrule(lr){8-11}
        \multicolumn{1}{c|}{\normalsize\textbf{F1}} & \tiny Single-lesion & \tiny Multi-lesion & \tiny Region & \tiny Reg.~+~Pos. & \tiny Reg.~+~Pos. & \tiny Reg.~+~Size & \tiny Region & \tiny Reg.~+~Pos. & \tiny Bilateral & \tiny Multiple \\
         & \tiny volume & \tiny volume &  & \tiny (optional) & \tiny (required) &  &  &  &  & \tiny (stated) \\
        \midrule
        Qwen3-Embedding-8B~\cite{zhang2025qwen3embedding} & \underline{56.5} & 37.9 & 46.5 & 43.4 & 17.3 & 46.1 & 49.9 & 36.6 & \underline{53.8} & \textbf{53.0} \\
        Qwen3-Embedding-4B~\cite{zhang2025qwen3embedding} & 55.2 & 32.0 & 42.8 & 38.4 & 16.4 & 39.0 & 47.5 & 33.3 & \textbf{55.6} & \underline{52.9} \\
        Qwen3-Embedding-0.6B~\cite{zhang2025qwen3embedding} & 52.6 & 36.8 & 45.5 & 43.6 & 19.2 & 42.2 & 50.2 & 36.6 & \textbf{55.6} & 49.7 \\
        \midrule
        EmbeddingGemma-300M~\cite{vera2025embeddinggemma} & 55.9 & \underline{39.3} & \underline{46.8} & 44.6 & 19.6 & \textbf{47.9} & 50.6 & 37.5 & 52.1 & 50.2 \\
        EmbeddingGemma-300M (medical)~\cite{vera2025embeddinggemma,aarsen2025embeddinggemmamedical} & \textbf{56.6} & \textbf{39.4} & \textbf{47.7} & \textbf{46.5} & \underline{19.8} & \underline{46.9} & \textbf{52.5} & \textbf{40.0} & 50.9 & 50.8 \\
        \midrule
        PubMedBERT Embeddings~\cite{neuml2023pubmedbertembeddings} & 51.5 & 37.3 & 46.5 & \underline{45.3} & \textbf{20.8} & 41.2 & \underline{50.9} & \underline{39.5} & 52.0 & 48.4 \\
        BiomedBERT~\cite{gu2021pubmedbert,microsoft2020biomedbert} & 49.6 & 31.3 & 41.8 & 36.9 & 14.2 & 36.6 & 43.7 & 30.1 & 50.4 & 48.4 \\
        \bottomrule
    \end{tabular}
    }
    \label{tab:te-categories-single}
\end{table}

\begin{table}[t]
    \centering

    \caption{\textbf{Segmentation results by prompt category on the validation set.} nnFoundation-CNN~\cite{ulrich2026nnfoundation} trained with the prompts embedded by each text encoder. Dice (\%), per organ. \emph{Single-lesion / Multi-lesion volume}: Single lesion prompts of the volumes with one lesion in total / with several. \emph{Optional}: the lesion is the only one of its region; \emph{required}: the position singles one lesion out of a region holding several. Gray figures: fewer than 5 targets, not ranked.}
    \fontsize{8}{9.6}\selectfont
    \setlength{\tabcolsep}{2pt}
    \resizebox{\ifdim\width>\columnwidth\columnwidth\else\width\fi}{!}{%
    \begin{tabular}{l|cc|cccc|cccc}
        \toprule
         & \multicolumn{6}{c|}{\textbf{Single lesion}} & \multicolumn{4}{c}{\textbf{Multiple lesions}} \\
        \cmidrule(lr){2-7} \cmidrule(lr){8-11}
        \multicolumn{1}{c|}{\normalsize\textbf{Dice}} & \tiny Single-lesion & \tiny Multi-lesion & \tiny Region & \tiny Reg.~+~Pos. & \tiny Reg.~+~Pos. & \tiny Reg.~+~Size & \tiny Region & \tiny Reg.~+~Pos. & \tiny Bilateral & \tiny Multiple \\
         & \tiny volume & \tiny volume &  & \tiny (optional) & \tiny (required) &  &  &  &  & \tiny (stated) \\
        \midrule
        \rowcolor{gray!12}\multicolumn{11}{l}{\textbf{Lung}} \\
        Qwen3-Embedding-8B~\cite{zhang2025qwen3embedding} & \underline{46.8} & \underline{25.6} & \textbf{31.2} & \textbf{32.2} & 20.9 & 36.0 & 46.7 & 41.5 & 50.5 & 50.4 \\
        Qwen3-Embedding-4B~\cite{zhang2025qwen3embedding} & 45.7 & 25.3 & 30.0 & 30.6 & \underline{21.8} & 36.5 & \underline{48.4} & \textbf{43.8} & \textbf{53.2} & \underline{53.5} \\
        Qwen3-Embedding-0.6B~\cite{zhang2025qwen3embedding} & \textbf{47.7} & \textbf{25.8} & \underline{30.5} & \underline{31.1} & 21.7 & \textbf{38.9} & 48.0 & \underline{42.4} & 50.7 & 52.1 \\
        \midrule
        EmbeddingGemma-300M~\cite{vera2025embeddinggemma} & 45.8 & 25.3 & 29.2 & 30.2 & \textbf{22.2} & \underline{37.4} & 46.3 & 41.4 & 51.2 & 49.1 \\
        EmbeddingGemma-300M (medical)~\cite{vera2025embeddinggemma,aarsen2025embeddinggemmamedical} & 41.5 & 23.2 & 29.1 & 29.6 & 20.4 & 29.5 & \textbf{49.2} & \textbf{43.8} & \textbf{53.2} & \textbf{55.8} \\
        \midrule
        PubMedBERT Embeddings~\cite{neuml2023pubmedbertembeddings} & 43.5 & 24.9 & 29.4 & 30.0 & 21.5 & 34.8 & 47.6 & 40.4 & 51.4 & 51.5 \\
        BiomedBERT~\cite{gu2021pubmedbert,microsoft2020biomedbert} & 40.6 & 23.7 & 29.6 & 30.2 & 19.7 & 29.4 & 47.6 & 41.9 & \underline{51.7} & 53.0 \\
        \midrule
        \rowcolor{gray!12}\multicolumn{11}{l}{\textbf{Liver}} \\
        Qwen3-Embedding-8B~\cite{zhang2025qwen3embedding} & 56.8 & 33.4 & 38.8 & 38.2 & 16.3 & 48.0 & 44.5 & 25.9 & -- & -- \\
        Qwen3-Embedding-4B~\cite{zhang2025qwen3embedding} & 60.2 & 26.8 & 33.6 & 32.4 & 12.3 & 41.9 & 33.2 & 18.2 & -- & -- \\
        Qwen3-Embedding-0.6B~\cite{zhang2025qwen3embedding} & \textbf{62.8} & 32.8 & 38.3 & 38.5 & 17.1 & 47.5 & 43.9 & 26.4 & -- & -- \\
        \midrule
        EmbeddingGemma-300M~\cite{vera2025embeddinggemma} & \underline{60.8} & 36.3 & \underline{42.8} & \underline{42.6} & 17.9 & 49.3 & 46.0 & 27.1 & -- & -- \\
        EmbeddingGemma-300M (medical)~\cite{vera2025embeddinggemma,aarsen2025embeddinggemmamedical} & 55.8 & \textbf{37.6} & 42.6 & \textbf{43.9} & \underline{20.0} & \textbf{49.7} & \textbf{49.0} & \textbf{29.3} & -- & -- \\
        \midrule
        PubMedBERT Embeddings~\cite{neuml2023pubmedbertembeddings} & 59.3 & \underline{36.9} & \textbf{42.9} & \underline{42.6} & \textbf{20.5} & \underline{49.4} & \underline{46.7} & \underline{27.6} & -- & -- \\
        BiomedBERT~\cite{gu2021pubmedbert,microsoft2020biomedbert} & 56.6 & 26.1 & 32.7 & 31.9 & 10.9 & 40.2 & 30.4 & 17.2 & -- & -- \\
        \midrule
        \rowcolor{gray!12}\multicolumn{11}{l}{\textbf{Kidney}} \\
        Qwen3-Embedding-8B~\cite{zhang2025qwen3embedding} & 57.4 & \textbf{49.3} & \textbf{50.5} & -- & -- & 53.3 & 50.6 & -- & -- & \textbf{49.5} \\
        Qwen3-Embedding-4B~\cite{zhang2025qwen3embedding} & \underline{57.6} & 47.1 & 48.8 & -- & -- & 52.6 & \textbf{51.3} & -- & -- & \underline{48.9} \\
        Qwen3-Embedding-0.6B~\cite{zhang2025qwen3embedding} & 55.0 & 46.5 & 46.3 & -- & -- & 52.5 & 47.7 & -- & -- & 46.7 \\
        \midrule
        EmbeddingGemma-300M~\cite{vera2025embeddinggemma} & 56.5 & \underline{48.6} & 49.3 & -- & -- & \underline{53.4} & \underline{51.2} & -- & -- & 48.6 \\
        EmbeddingGemma-300M (medical)~\cite{vera2025embeddinggemma,aarsen2025embeddinggemmamedical} & \textbf{58.7} & 48.2 & \underline{49.7} & -- & -- & \textbf{53.6} & 45.3 & -- & -- & 45.1 \\
        \midrule
        PubMedBERT Embeddings~\cite{neuml2023pubmedbertembeddings} & 56.2 & 46.5 & 47.5 & -- & -- & 51.8 & 45.2 & -- & -- & 43.6 \\
        BiomedBERT~\cite{gu2021pubmedbert,microsoft2020biomedbert} & 56.6 & 47.5 & 48.2 & -- & -- & 52.8 & 48.1 & -- & -- & 46.8 \\
        \midrule
        \rowcolor{gray!12}\multicolumn{11}{l}{\textbf{Pancreas}} \\
        Qwen3-Embedding-8B~\cite{zhang2025qwen3embedding} & 38.4 & 21.6 & -- & -- & -- & 31.2 & -- & -- & -- & -- \\
        Qwen3-Embedding-4B~\cite{zhang2025qwen3embedding} & 32.1 & 21.3 & -- & -- & -- & 27.5 & -- & -- & -- & -- \\
        Qwen3-Embedding-0.6B~\cite{zhang2025qwen3embedding} & \textbf{40.8} & \underline{22.5} & -- & -- & -- & \textbf{33.0} & -- & -- & -- & -- \\
        \midrule
        EmbeddingGemma-300M~\cite{vera2025embeddinggemma} & 38.4 & 21.6 & -- & -- & -- & 31.2 & -- & -- & -- & -- \\
        EmbeddingGemma-300M (medical)~\cite{vera2025embeddinggemma,aarsen2025embeddinggemmamedical} & 38.3 & 20.1 & -- & -- & -- & 30.5 & -- & -- & -- & -- \\
        \midrule
        PubMedBERT Embeddings~\cite{neuml2023pubmedbertembeddings} & 36.3 & 20.2 & -- & -- & -- & 29.4 & -- & -- & -- & -- \\
        BiomedBERT~\cite{gu2021pubmedbert,microsoft2020biomedbert} & \underline{38.7} & \textbf{23.0} & -- & -- & -- & \underline{32.0} & -- & -- & -- & -- \\
        \midrule
        \rowcolor{gray!12}\multicolumn{11}{l}{\textbf{Colon}} \\
        Qwen3-Embedding-8B~\cite{zhang2025qwen3embedding} & 21.5 & \textcolor{gray}{70.3} & -- & -- & -- & 26.9 & -- & -- & -- & -- \\
        Qwen3-Embedding-4B~\cite{zhang2025qwen3embedding} & \underline{24.7} & \textcolor{gray}{71.7} & -- & -- & -- & \underline{30.0} & -- & -- & -- & -- \\
        Qwen3-Embedding-0.6B~\cite{zhang2025qwen3embedding} & 20.4 & \textcolor{gray}{58.3} & -- & -- & -- & 24.6 & -- & -- & -- & -- \\
        \midrule
        EmbeddingGemma-300M~\cite{vera2025embeddinggemma} & \textbf{29.3} & \textcolor{gray}{68.7} & -- & -- & -- & \textbf{33.7} & -- & -- & -- & -- \\
        EmbeddingGemma-300M (medical)~\cite{vera2025embeddinggemma,aarsen2025embeddinggemmamedical} & 19.8 & \textcolor{gray}{59.6} & -- & -- & -- & 24.2 & -- & -- & -- & -- \\
        \midrule
        PubMedBERT Embeddings~\cite{neuml2023pubmedbertembeddings} & 23.9 & \textcolor{gray}{54.2} & -- & -- & -- & 27.3 & -- & -- & -- & -- \\
        BiomedBERT~\cite{gu2021pubmedbert,microsoft2020biomedbert} & 11.6 & \textcolor{gray}{72.9} & -- & -- & -- & 18.4 & -- & -- & -- & -- \\
        \bottomrule
    \end{tabular}
    }
    \label{tab:te-categories-single-by-organ-dice}
\end{table}

\begin{table}[t]
    \centering

    \caption{\textbf{Segmentation results by prompt category on the validation set.} nnFoundation-CNN~\cite{ulrich2026nnfoundation} trained with the prompts embedded by each text encoder. F1 (\%), per organ. \emph{Single-lesion / Multi-lesion volume}: Single lesion prompts of the volumes with one lesion in total / with several. \emph{Optional}: the lesion is the only one of its region; \emph{required}: the position singles one lesion out of a region holding several. Gray figures: fewer than 5 targets, not ranked.}
    \fontsize{8}{9.6}\selectfont
    \setlength{\tabcolsep}{2pt}
    \resizebox{\ifdim\width>\columnwidth\columnwidth\else\width\fi}{!}{%
    \begin{tabular}{l|cc|cccc|cccc}
        \toprule
         & \multicolumn{6}{c|}{\textbf{Single lesion}} & \multicolumn{4}{c}{\textbf{Multiple lesions}} \\
        \cmidrule(lr){2-7} \cmidrule(lr){8-11}
        \multicolumn{1}{c|}{\normalsize\textbf{F1}} & \tiny Single-lesion & \tiny Multi-lesion & \tiny Region & \tiny Reg.~+~Pos. & \tiny Reg.~+~Pos. & \tiny Reg.~+~Size & \tiny Region & \tiny Reg.~+~Pos. & \tiny Bilateral & \tiny Multiple \\
         & \tiny volume & \tiny volume &  & \tiny (optional) & \tiny (required) &  &  &  &  & \tiny (stated) \\
        \midrule
        \rowcolor{gray!12}\multicolumn{11}{l}{\textbf{Lung}} \\
        Qwen3-Embedding-8B~\cite{zhang2025qwen3embedding} & 49.0 & 24.5 & \underline{33.8} & 34.2 & 19.8 & 31.1 & 48.9 & 39.8 & \underline{53.8} & \underline{50.6} \\
        Qwen3-Embedding-4B~\cite{zhang2025qwen3embedding} & \textbf{52.5} & 25.3 & \textbf{34.5} & \underline{34.9} & \underline{21.9} & 33.3 & \textbf{52.1} & \textbf{43.0} & \textbf{55.6} & \textbf{52.4} \\
        Qwen3-Embedding-0.6B~\cite{zhang2025qwen3embedding} & 49.0 & \textbf{26.4} & \textbf{34.5} & \textbf{35.1} & 21.6 & \underline{33.6} & 47.2 & 38.9 & \textbf{55.6} & 45.5 \\
        \midrule
        EmbeddingGemma-300M~\cite{vera2025embeddinggemma} & 46.4 & \underline{25.5} & 31.6 & 31.6 & \textbf{22.6} & \textbf{34.2} & 47.2 & 38.1 & 52.1 & 44.8 \\
        EmbeddingGemma-300M (medical)~\cite{vera2025embeddinggemma,aarsen2025embeddinggemmamedical} & \underline{51.3} & 23.2 & 33.1 & 33.3 & 21.5 & 29.7 & \underline{49.9} & \underline{39.9} & 50.9 & 49.7 \\
        \midrule
        PubMedBERT Embeddings~\cite{neuml2023pubmedbertembeddings} & 41.4 & 24.9 & 30.8 & 31.6 & 21.6 & 29.7 & 47.6 & 37.8 & 52.0 & 47.4 \\
        BiomedBERT~\cite{gu2021pubmedbert,microsoft2020biomedbert} & 39.7 & 24.0 & 30.6 & 30.6 & 20.5 & 27.4 & 47.2 & 38.8 & 50.4 & 48.0 \\
        \midrule
        \rowcolor{gray!12}\multicolumn{11}{l}{\textbf{Liver}} \\
        Qwen3-Embedding-8B~\cite{zhang2025qwen3embedding} & \underline{69.8} & 37.0 & 46.7 & 47.3 & 15.7 & 48.9 & 47.4 & 34.1 & -- & -- \\
        Qwen3-Embedding-4B~\cite{zhang2025qwen3embedding} & \textbf{70.7} & 29.0 & 40.4 & 39.9 & 12.7 & 38.5 & 40.6 & 25.7 & -- & -- \\
        Qwen3-Embedding-0.6B~\cite{zhang2025qwen3embedding} & 67.6 & 36.8 & 48.0 & 47.1 & 17.6 & 44.6 & 50.2 & 34.7 & -- & -- \\
        \midrule
        EmbeddingGemma-300M~\cite{vera2025embeddinggemma} & 68.4 & 40.1 & 48.5 & 50.1 & 17.6 & \textbf{52.1} & 49.9 & 36.9 & -- & -- \\
        EmbeddingGemma-300M (medical)~\cite{vera2025embeddinggemma,aarsen2025embeddinggemmamedical} & 65.9 & \textbf{41.5} & \underline{49.8} & \textbf{52.1} & \underline{18.6} & \underline{52.0} & \textbf{53.8} & \underline{40.0} & -- & -- \\
        \midrule
        PubMedBERT Embeddings~\cite{neuml2023pubmedbertembeddings} & 65.8 & \underline{40.8} & \textbf{51.1} & \underline{51.1} & \textbf{20.2} & 48.5 & \underline{53.6} & \textbf{40.9} & -- & -- \\
        BiomedBERT~\cite{gu2021pubmedbert,microsoft2020biomedbert} & 62.3 & 27.9 & 39.4 & 39.5 & 9.9 & 35.2 & 37.3 & 23.2 & -- & -- \\
        \midrule
        \rowcolor{gray!12}\multicolumn{11}{l}{\textbf{Kidney}} \\
        Qwen3-Embedding-8B~\cite{zhang2025qwen3embedding} & 57.2 & \textbf{51.3} & \textbf{52.4} & -- & -- & 52.6 & \underline{54.1} & -- & -- & \textbf{53.6} \\
        Qwen3-Embedding-4B~\cite{zhang2025qwen3embedding} & 56.0 & 44.7 & 50.2 & -- & -- & 45.6 & \textbf{55.4} & -- & -- & \underline{53.0} \\
        Qwen3-Embedding-0.6B~\cite{zhang2025qwen3embedding} & 48.6 & 45.9 & 47.5 & -- & -- & 45.4 & 52.0 & -- & -- & 50.8 \\
        \midrule
        EmbeddingGemma-300M~\cite{vera2025embeddinggemma} & \underline{59.6} & \underline{49.8} & 52.0 & -- & -- & \underline{53.7} & 53.7 & -- & -- & 51.5 \\
        EmbeddingGemma-300M (medical)~\cite{vera2025embeddinggemma,aarsen2025embeddinggemmamedical} & \textbf{61.4} & \underline{49.8} & \underline{52.2} & -- & -- & \textbf{54.1} & 51.9 & -- & -- & 51.1 \\
        \midrule
        PubMedBERT Embeddings~\cite{neuml2023pubmedbertembeddings} & 53.1 & 41.8 & 47.9 & -- & -- & 42.1 & 48.6 & -- & -- & 48.6 \\
        BiomedBERT~\cite{gu2021pubmedbert,microsoft2020biomedbert} & 52.8 & 44.8 & 50.6 & -- & -- & 43.5 & 51.5 & -- & -- & 48.5 \\
        \midrule
        \rowcolor{gray!12}\multicolumn{11}{l}{\textbf{Pancreas}} \\
        Qwen3-Embedding-8B~\cite{zhang2025qwen3embedding} & \textbf{48.8} & 21.7 & -- & -- & -- & \underline{37.2} & -- & -- & -- & -- \\
        Qwen3-Embedding-4B~\cite{zhang2025qwen3embedding} & 39.0 & 17.9 & -- & -- & -- & 30.0 & -- & -- & -- & -- \\
        Qwen3-Embedding-0.6B~\cite{zhang2025qwen3embedding} & \underline{48.5} & \textbf{23.1} & -- & -- & -- & \textbf{37.6} & -- & -- & -- & -- \\
        \midrule
        EmbeddingGemma-300M~\cite{vera2025embeddinggemma} & 45.5 & \underline{22.9} & -- & -- & -- & 35.9 & -- & -- & -- & -- \\
        EmbeddingGemma-300M (medical)~\cite{vera2025embeddinggemma,aarsen2025embeddinggemmamedical} & 46.1 & 16.2 & -- & -- & -- & 33.3 & -- & -- & -- & -- \\
        \midrule
        PubMedBERT Embeddings~\cite{neuml2023pubmedbertembeddings} & 44.7 & 17.8 & -- & -- & -- & 33.2 & -- & -- & -- & -- \\
        BiomedBERT~\cite{gu2021pubmedbert,microsoft2020biomedbert} & 43.3 & 20.5 & -- & -- & -- & 33.6 & -- & -- & -- & -- \\
        \midrule
        \rowcolor{gray!12}\multicolumn{11}{l}{\textbf{Colon}} \\
        Qwen3-Embedding-8B~\cite{zhang2025qwen3embedding} & \textbf{26.1} & \textcolor{gray}{41.7} & -- & -- & -- & \textbf{27.8} & -- & -- & -- & -- \\
        Qwen3-Embedding-4B~\cite{zhang2025qwen3embedding} & 17.3 & \textcolor{gray}{24.4} & -- & -- & -- & 18.1 & -- & -- & -- & -- \\
        Qwen3-Embedding-0.6B~\cite{zhang2025qwen3embedding} & 17.3 & \textcolor{gray}{45.0} & -- & -- & -- & 20.4 & -- & -- & -- & -- \\
        \midrule
        EmbeddingGemma-300M~\cite{vera2025embeddinggemma} & \underline{23.3} & \textcolor{gray}{57.5} & -- & -- & -- & \underline{27.1} & -- & -- & -- & -- \\
        EmbeddingGemma-300M (medical)~\cite{vera2025embeddinggemma,aarsen2025embeddinggemmamedical} & 14.1 & \textcolor{gray}{45.5} & -- & -- & -- & 17.6 & -- & -- & -- & -- \\
        \midrule
        PubMedBERT Embeddings~\cite{neuml2023pubmedbertembeddings} & 15.1 & \textcolor{gray}{29.8} & -- & -- & -- & 16.8 & -- & -- & -- & -- \\
        BiomedBERT~\cite{gu2021pubmedbert,microsoft2020biomedbert} & 4.7 & \textcolor{gray}{53.3} & -- & -- & -- & 10.1 & -- & -- & -- & -- \\
        \bottomrule
    \end{tabular}
    }
    \label{tab:te-categories-single-by-organ-f1}
\end{table}

\begin{table}[t]
    \centering

    \caption{\textbf{Segmentation results by lesion size on the validation set.} nnFoundation-CNN~\cite{ulrich2026nnfoundation} trained with the prompts embedded by each text encoder. Dice (top) and F1 (bottom), in \%. Lesions binned by their size.}
    \fontsize{8}{9.6}\selectfont
    \setlength{\tabcolsep}{1pt}
    \resizebox{\ifdim\width>\columnwidth\columnwidth\else\width\fi}{!}{%
    \begin{tabular}{l|ccc|ccc|ccc}
        \toprule
        \multicolumn{1}{c|}{\multirow{2}{*}[-\dimexpr(\aboverulesep+\cmidrulewidth+\belowrulesep)*1/2+1.3pt\relax]{\normalsize\textbf{Dice}}} & \multicolumn{3}{c|}{\textbf{All prompts}} & \multicolumn{3}{c|}{\textbf{Whole organ}} & \multicolumn{3}{c}{\textbf{Grounded}} \\
        \cmidrule(lr){2-4} \cmidrule(lr){5-7} \cmidrule(lr){8-10}
         & \scriptsize $<$8\,mm & \scriptsize 8--16\,mm & \scriptsize $\geq$16\,mm & \scriptsize $<$8\,mm & \scriptsize 8--16\,mm & \scriptsize $\geq$16\,mm & \scriptsize $<$8\,mm & \scriptsize 8--16\,mm & \scriptsize $\geq$16\,mm \\
        \midrule
        Qwen3-Embedding-8B~\cite{zhang2025qwen3embedding} & 36.8 & 48.4 & \underline{61.3} & 45.8 & 54.5 & \textbf{66.6} & 34.8 & 46.7 & \underline{59.5} \\
        Qwen3-Embedding-4B~\cite{zhang2025qwen3embedding} & 34.4 & 46.0 & 59.6 & 44.4 & 53.4 & 65.4 & 32.2 & 43.9 & 57.6 \\
        Qwen3-Embedding-0.6B~\cite{zhang2025qwen3embedding} & 36.1 & 48.7 & 61.1 & \underline{46.1} & \textbf{56.4} & 66.4 & 33.9 & 46.5 & 59.3 \\
        \midrule
        EmbeddingGemma-300M~\cite{vera2025embeddinggemma} & \underline{37.5} & \underline{49.1} & \textbf{61.5} & 45.8 & \underline{55.8} & 66.3 & \underline{35.7} & \textbf{47.3} & \textbf{59.9} \\
        EmbeddingGemma-300M (medical)~\cite{vera2025embeddinggemma,aarsen2025embeddinggemmamedical} & \textbf{39.2} & \textbf{49.2} & 61.2 & \textbf{48.5} & 55.7 & \underline{66.5} & \textbf{37.1} & \textbf{47.3} & 59.3 \\
        \midrule
        PubMedBERT Embeddings~\cite{neuml2023pubmedbertembeddings} & 36.3 & 48.7 & 59.3 & 45.8 & 54.7 & 65.3 & 34.2 & \underline{46.9} & 57.2 \\
        BiomedBERT~\cite{gu2021pubmedbert,microsoft2020biomedbert} & 33.9 & 45.8 & 59.7 & 45.4 & 54.0 & 66.2 & 31.4 & 43.5 & 57.4 \\
        \bottomrule
    \end{tabular}
    }

    \vspace{0.8em}
    \resizebox{\ifdim\width>\columnwidth\columnwidth\else\width\fi}{!}{%
    \begin{tabular}{l|ccc|ccc|ccc}
        \toprule
        \multicolumn{1}{c|}{\multirow{2}{*}[-\dimexpr(\aboverulesep+\cmidrulewidth+\belowrulesep)*1/2+1.3pt\relax]{\normalsize\textbf{F1}}} & \multicolumn{3}{c|}{\textbf{All prompts}} & \multicolumn{3}{c|}{\textbf{Whole organ}} & \multicolumn{3}{c}{\textbf{Grounded}} \\
        \cmidrule(lr){2-4} \cmidrule(lr){5-7} \cmidrule(lr){8-10}
         & \scriptsize $<$8\,mm & \scriptsize 8--16\,mm & \scriptsize $\geq$16\,mm & \scriptsize $<$8\,mm & \scriptsize 8--16\,mm & \scriptsize $\geq$16\,mm & \scriptsize $<$8\,mm & \scriptsize 8--16\,mm & \scriptsize $\geq$16\,mm \\
        \midrule
        Qwen3-Embedding-8B~\cite{zhang2025qwen3embedding} & \underline{42.6} & 64.0 & \underline{72.1} & \textbf{52.5} & 67.4 & \underline{78.2} & 40.5 & 63.1 & \underline{69.9} \\
        Qwen3-Embedding-4B~\cite{zhang2025qwen3embedding} & 39.5 & 61.2 & 68.0 & \underline{52.3} & 68.2 & 75.9 & 36.7 & 59.2 & 65.3 \\
        Qwen3-Embedding-0.6B~\cite{zhang2025qwen3embedding} & 41.1 & 64.3 & 71.6 & 49.0 & \underline{68.3} & 76.7 & 39.4 & \underline{63.2} & 69.8 \\
        \midrule
        EmbeddingGemma-300M~\cite{vera2025embeddinggemma} & 42.4 & \underline{64.6} & \textbf{72.7} & 50.9 & \textbf{69.6} & \textbf{78.8} & \underline{40.6} & \underline{63.2} & \textbf{70.6} \\
        EmbeddingGemma-300M (medical)~\cite{vera2025embeddinggemma,aarsen2025embeddinggemmamedical} & \textbf{43.4} & \textbf{64.7} & 70.4 & 51.7 & 66.5 & 75.8 & \textbf{41.6} & \textbf{64.2} & 68.6 \\
        \midrule
        PubMedBERT Embeddings~\cite{neuml2023pubmedbertembeddings} & 41.9 & 64.0 & 69.4 & 49.9 & 67.1 & 74.2 & 40.1 & 63.1 & 67.7 \\
        BiomedBERT~\cite{gu2021pubmedbert,microsoft2020biomedbert} & 38.3 & 59.1 & 68.5 & 51.1 & 67.6 & 77.6 & 35.5 & 56.7 & 65.3 \\
        \bottomrule
    \end{tabular}
    }
    \label{tab:te-sizes-single}
\end{table}

\begin{table}[t]
    \centering

    \caption{\textbf{Segmentation results by lesion size on the validation set.} nnFoundation-CNN~\cite{ulrich2026nnfoundation} trained with the prompts embedded by each text encoder. Dice (\%), per organ. Lesions binned by their size. Gray figures: fewer than 5 targets, not ranked.}
    \fontsize{8}{9.6}\selectfont
    \setlength{\tabcolsep}{1pt}
    \resizebox{\ifdim\width>\columnwidth\columnwidth\else\width\fi}{!}{%
    \begin{tabular}{l|ccc|ccc|ccc}
        \toprule
        \multicolumn{1}{c|}{\multirow{2}{*}[-\dimexpr(\aboverulesep+\cmidrulewidth+\belowrulesep)*1/2+1.3pt\relax]{\normalsize\textbf{Dice}}} & \multicolumn{3}{c|}{\textbf{All prompts}} & \multicolumn{3}{c|}{\textbf{Whole organ}} & \multicolumn{3}{c}{\textbf{Grounded}} \\
        \cmidrule(lr){2-4} \cmidrule(lr){5-7} \cmidrule(lr){8-10}
         & \scriptsize $<$8\,mm & \scriptsize 8--16\,mm & \scriptsize $\geq$16\,mm & \scriptsize $<$8\,mm & \scriptsize 8--16\,mm & \scriptsize $\geq$16\,mm & \scriptsize $<$8\,mm & \scriptsize 8--16\,mm & \scriptsize $\geq$16\,mm \\
        \midrule
        \rowcolor{gray!12}\multicolumn{10}{l}{\textbf{Lung}} \\
        Qwen3-Embedding-8B~\cite{zhang2025qwen3embedding} & 42.7 & \underline{60.9} & 63.4 & \underline{54.9} & \underline{71.0} & 64.5 & 41.0 & \underline{58.9} & 63.2 \\
        Qwen3-Embedding-4B~\cite{zhang2025qwen3embedding} & \underline{43.3} & 60.0 & 64.4 & \underline{54.9} & 66.8 & 65.5 & \underline{41.7} & 58.7 & 64.1 \\
        Qwen3-Embedding-0.6B~\cite{zhang2025qwen3embedding} & 41.8 & \textbf{63.1} & \textbf{67.6} & 52.7 & \textbf{72.0} & \textbf{70.3} & 40.3 & \textbf{61.2} & \textbf{66.9} \\
        \midrule
        EmbeddingGemma-300M~\cite{vera2025embeddinggemma} & 42.8 & 60.4 & 65.2 & 53.8 & 69.7 & \underline{69.3} & 41.2 & 58.5 & 64.3 \\
        EmbeddingGemma-300M (medical)~\cite{vera2025embeddinggemma,aarsen2025embeddinggemmamedical} & \textbf{44.0} & 58.1 & \underline{66.6} & \textbf{56.4} & 66.2 & \underline{69.3} & \textbf{42.2} & 56.4 & \underline{66.0} \\
        \midrule
        PubMedBERT Embeddings~\cite{neuml2023pubmedbertembeddings} & 41.6 & 58.4 & 64.3 & 54.5 & 70.3 & 64.7 & 39.7 & 56.0 & 64.2 \\
        BiomedBERT~\cite{gu2021pubmedbert,microsoft2020biomedbert} & 40.3 & 60.4 & 66.3 & 52.4 & 69.2 & 69.2 & 38.5 & 58.5 & 65.6 \\
        \midrule
        \rowcolor{gray!12}\multicolumn{10}{l}{\textbf{Liver}} \\
        Qwen3-Embedding-8B~\cite{zhang2025qwen3embedding} & 31.6 & 45.2 & 56.4 & 41.7 & 59.8 & \underline{73.2} & 29.9 & 42.7 & 53.0 \\
        Qwen3-Embedding-4B~\cite{zhang2025qwen3embedding} & 25.3 & 41.6 & 53.4 & 39.3 & 59.6 & 72.4 & 22.9 & 38.5 & 49.5 \\
        Qwen3-Embedding-0.6B~\cite{zhang2025qwen3embedding} & 31.3 & 45.3 & \underline{57.1} & \underline{45.7} & 63.1 & \textbf{73.8} & 28.9 & 42.2 & \underline{53.7} \\
        \midrule
        EmbeddingGemma-300M~\cite{vera2025embeddinggemma} & \underline{33.2} & 46.9 & \textbf{57.9} & 43.4 & 62.4 & 73.0 & \underline{31.5} & 44.2 & \textbf{54.7} \\
        EmbeddingGemma-300M (medical)~\cite{vera2025embeddinggemma,aarsen2025embeddinggemmamedical} & \textbf{35.5} & \textbf{48.7} & 56.3 & \textbf{46.9} & \textbf{64.5} & 72.1 & \textbf{33.6} & \underline{46.0} & 53.0 \\
        \midrule
        PubMedBERT Embeddings~\cite{neuml2023pubmedbertembeddings} & 32.2 & \underline{48.6} & 55.2 & 43.6 & \underline{63.2} & 73.1 & 30.2 & \textbf{46.1} & 51.5 \\
        BiomedBERT~\cite{gu2021pubmedbert,microsoft2020biomedbert} & 26.4 & 41.9 & 51.8 & 42.4 & 60.9 & 71.4 & 23.7 & 38.7 & 47.7 \\
        \midrule
        \rowcolor{gray!12}\multicolumn{10}{l}{\textbf{Kidney}} \\
        Qwen3-Embedding-8B~\cite{zhang2025qwen3embedding} & 37.4 & \textbf{53.9} & 73.0 & \underline{43.9} & 57.1 & 76.7 & 34.7 & \textbf{52.6} & \underline{71.7} \\
        Qwen3-Embedding-4B~\cite{zhang2025qwen3embedding} & 37.2 & 52.0 & \underline{73.1} & 42.6 & 55.5 & \underline{76.9} & 35.0 & 50.6 & \textbf{71.8} \\
        Qwen3-Embedding-0.6B~\cite{zhang2025qwen3embedding} & 36.1 & 52.9 & 71.1 & 42.1 & \underline{57.4} & 75.3 & 33.6 & 51.0 & 69.7 \\
        \midrule
        EmbeddingGemma-300M~\cite{vera2025embeddinggemma} & \underline{37.5} & \underline{53.4} & 71.8 & 43.0 & \textbf{57.6} & 75.5 & \underline{35.3} & \underline{51.8} & 70.5 \\
        EmbeddingGemma-300M (medical)~\cite{vera2025embeddinggemma,aarsen2025embeddinggemmamedical} & \textbf{38.6} & 52.3 & 72.5 & \textbf{44.9} & 56.5 & \underline{76.9} & \textbf{36.1} & 50.6 & 71.0 \\
        \midrule
        PubMedBERT Embeddings~\cite{neuml2023pubmedbertembeddings} & 36.0 & 50.4 & 69.7 & 42.2 & 54.2 & 74.3 & 33.5 & 48.9 & 68.2 \\
        BiomedBERT~\cite{gu2021pubmedbert,microsoft2020biomedbert} & 37.2 & 50.9 & \textbf{73.2} & 43.6 & 55.2 & \textbf{77.3} & 34.6 & 49.2 & \textbf{71.8} \\
        \midrule
        \rowcolor{gray!12}\multicolumn{10}{l}{\textbf{Pancreas}} \\
        Qwen3-Embedding-8B~\cite{zhang2025qwen3embedding} & \textcolor{gray}{0.0} & 10.2 & 41.6 & \textcolor{gray}{0.0} & 11.5 & 41.6 & \textcolor{gray}{0.0} & 8.8 & 41.5 \\
        Qwen3-Embedding-4B~\cite{zhang2025qwen3embedding} & \textcolor{gray}{0.0} & 9.7 & 35.7 & \textcolor{gray}{0.0} & 10.8 & 35.2 & \textcolor{gray}{0.0} & 8.5 & 36.3 \\
        Qwen3-Embedding-0.6B~\cite{zhang2025qwen3embedding} & \textcolor{gray}{3.6} & \textbf{13.6} & \underline{42.1} & \textcolor{gray}{0.0} & \textbf{15.1} & \underline{41.8} & \textcolor{gray}{7.3} & \textbf{12.1} & \underline{42.5} \\
        \midrule
        EmbeddingGemma-300M~\cite{vera2025embeddinggemma} & \textcolor{gray}{0.0} & \underline{11.7} & 40.5 & \textcolor{gray}{0.0} & 11.9 & 40.7 & \textcolor{gray}{0.0} & \underline{11.5} & 40.4 \\
        EmbeddingGemma-300M (medical)~\cite{vera2025embeddinggemma,aarsen2025embeddinggemmamedical} & \textcolor{gray}{8.9} & 9.1 & 41.5 & \textcolor{gray}{15.8} & 10.9 & \underline{41.8} & \textcolor{gray}{2.0} & 7.2 & 41.1 \\
        \midrule
        PubMedBERT Embeddings~\cite{neuml2023pubmedbertembeddings} & \textcolor{gray}{0.0} & 11.2 & 39.1 & \textcolor{gray}{0.0} & \underline{12.1} & 39.7 & \textcolor{gray}{0.0} & 10.2 & 38.4 \\
        BiomedBERT~\cite{gu2021pubmedbert,microsoft2020biomedbert} & \textcolor{gray}{15.8} & 8.8 & \textbf{42.9} & \textcolor{gray}{23.8} & 11.0 & \textbf{42.3} & \textcolor{gray}{7.7} & 6.5 & \textbf{43.5} \\
        \midrule
        \rowcolor{gray!12}\multicolumn{10}{l}{\textbf{Colon}} \\
        Qwen3-Embedding-8B~\cite{zhang2025qwen3embedding} & -- & \textcolor{gray}{0.0} & 31.8 & -- & \textcolor{gray}{0.0} & 33.3 & -- & \textcolor{gray}{0.0} & 30.3 \\
        Qwen3-Embedding-4B~\cite{zhang2025qwen3embedding} & -- & \textcolor{gray}{9.0} & \underline{37.5} & -- & \textcolor{gray}{17.4} & \underline{41.3} & -- & \textcolor{gray}{0.6} & \underline{33.6} \\
        Qwen3-Embedding-0.6B~\cite{zhang2025qwen3embedding} & -- & \textcolor{gray}{0.0} & 31.3 & -- & \textcolor{gray}{0.0} & 35.0 & -- & \textcolor{gray}{0.0} & 27.7 \\
        \midrule
        EmbeddingGemma-300M~\cite{vera2025embeddinggemma} & -- & \textcolor{gray}{14.1} & \textbf{39.8} & -- & \textcolor{gray}{25.2} & \textbf{42.1} & -- & \textcolor{gray}{3.1} & \textbf{37.5} \\
        EmbeddingGemma-300M (medical)~\cite{vera2025embeddinggemma,aarsen2025embeddinggemmamedical} & -- & \textcolor{gray}{3.8} & 29.7 & -- & \textcolor{gray}{7.3} & 32.2 & -- & \textcolor{gray}{0.3} & 27.2 \\
        \midrule
        PubMedBERT Embeddings~\cite{neuml2023pubmedbertembeddings} & -- & \textcolor{gray}{0.0} & 34.3 & -- & \textcolor{gray}{0.0} & 37.8 & -- & \textcolor{gray}{0.0} & 30.7 \\
        BiomedBERT~\cite{gu2021pubmedbert,microsoft2020biomedbert} & -- & \textcolor{gray}{0.0} & 21.8 & -- & \textcolor{gray}{0.0} & 22.8 & -- & \textcolor{gray}{0.0} & 20.7 \\
        \bottomrule
    \end{tabular}
    }
    \label{tab:te-sizes-single-by-organ-dice}
\end{table}

\begin{table}[t]
    \centering

    \caption{\textbf{Segmentation results by lesion size on the validation set.} nnFoundation-CNN~\cite{ulrich2026nnfoundation} trained with the prompts embedded by each text encoder. F1 (\%), per organ. Lesions binned by their size. Gray figures: fewer than 5 targets, not ranked.}
    \fontsize{8}{9.6}\selectfont
    \setlength{\tabcolsep}{1pt}
    \resizebox{\ifdim\width>\columnwidth\columnwidth\else\width\fi}{!}{%
    \begin{tabular}{l|ccc|ccc|ccc}
        \toprule
        \multicolumn{1}{c|}{\multirow{2}{*}[-\dimexpr(\aboverulesep+\cmidrulewidth+\belowrulesep)*1/2+1.3pt\relax]{\normalsize\textbf{F1}}} & \multicolumn{3}{c|}{\textbf{All prompts}} & \multicolumn{3}{c|}{\textbf{Whole organ}} & \multicolumn{3}{c}{\textbf{Grounded}} \\
        \cmidrule(lr){2-4} \cmidrule(lr){5-7} \cmidrule(lr){8-10}
         & \scriptsize $<$8\,mm & \scriptsize 8--16\,mm & \scriptsize $\geq$16\,mm & \scriptsize $<$8\,mm & \scriptsize 8--16\,mm & \scriptsize $\geq$16\,mm & \scriptsize $<$8\,mm & \scriptsize 8--16\,mm & \scriptsize $\geq$16\,mm \\
        \midrule
        \rowcolor{gray!12}\multicolumn{10}{l}{\textbf{Lung}} \\
        Qwen3-Embedding-8B~\cite{zhang2025qwen3embedding} & \underline{38.6} & \textbf{77.8} & 72.9 & 53.1 & \underline{80.9} & 69.2 & \underline{36.5} & \textbf{77.1} & 73.7 \\
        Qwen3-Embedding-4B~\cite{zhang2025qwen3embedding} & \textbf{41.2} & 72.3 & 75.4 & \textbf{57.6} & 76.3 & 73.1 & \textbf{38.9} & 71.5 & 76.0 \\
        Qwen3-Embedding-0.6B~\cite{zhang2025qwen3embedding} & 38.0 & \underline{77.6} & \textbf{81.0} & 51.2 & \textbf{84.0} & \textbf{80.8} & 36.1 & \underline{76.3} & \textbf{81.0} \\
        \midrule
        EmbeddingGemma-300M~\cite{vera2025embeddinggemma} & 37.9 & 72.7 & 75.4 & 52.2 & 75.3 & 73.1 & 35.8 & 72.1 & 76.0 \\
        EmbeddingGemma-300M (medical)~\cite{vera2025embeddinggemma,aarsen2025embeddinggemmamedical} & \underline{38.6} & 72.8 & 77.0 & \underline{55.4} & 74.9 & \underline{76.9} & 36.2 & 72.4 & 77.1 \\
        \midrule
        PubMedBERT Embeddings~\cite{neuml2023pubmedbertembeddings} & 36.9 & 73.5 & 72.1 & 50.3 & 77.3 & 69.2 & 34.9 & 72.7 & 72.7 \\
        BiomedBERT~\cite{gu2021pubmedbert,microsoft2020biomedbert} & 36.1 & 74.5 & \underline{78.0} & 49.5 & 77.8 & \underline{76.9} & 34.2 & 73.8 & \underline{78.3} \\
        \midrule
        \rowcolor{gray!12}\multicolumn{10}{l}{\textbf{Liver}} \\
        Qwen3-Embedding-8B~\cite{zhang2025qwen3embedding} & 42.4 & 62.9 & 68.5 & 52.0 & 76.1 & 85.8 & 40.8 & 60.6 & 65.0 \\
        Qwen3-Embedding-4B~\cite{zhang2025qwen3embedding} & 34.7 & 59.2 & 62.3 & \underline{54.0} & 82.5 & 86.5 & 31.5 & 55.2 & 57.3 \\
        Qwen3-Embedding-0.6B~\cite{zhang2025qwen3embedding} & 41.1 & 64.0 & \underline{71.2} & 49.2 & 81.2 & 86.5 & 39.8 & 61.0 & \underline{68.0} \\
        \midrule
        EmbeddingGemma-300M~\cite{vera2025embeddinggemma} & 43.3 & 64.8 & \textbf{71.7} & 52.3 & \underline{82.7} & \textbf{89.1} & 41.8 & 61.7 & \textbf{68.1} \\
        EmbeddingGemma-300M (medical)~\cite{vera2025embeddinggemma,aarsen2025embeddinggemmamedical} & \underline{45.1} & \textbf{66.4} & 67.9 & 49.1 & 76.8 & 81.8 & \underline{44.4} & \textbf{64.5} & 65.1 \\
        \midrule
        PubMedBERT Embeddings~\cite{neuml2023pubmedbertembeddings} & \textbf{45.7} & \underline{65.5} & 69.0 & 53.3 & 80.2 & \underline{87.3} & \textbf{44.5} & \underline{62.9} & 65.2 \\
        BiomedBERT~\cite{gu2021pubmedbert,microsoft2020biomedbert} & 35.7 & 55.4 & 60.7 & \textbf{55.3} & \textbf{83.1} & 85.8 & 32.4 & 50.6 & 55.5 \\
        \midrule
        \rowcolor{gray!12}\multicolumn{10}{l}{\textbf{Kidney}} \\
        Qwen3-Embedding-8B~\cite{zhang2025qwen3embedding} & \textbf{47.8} & 69.8 & \textbf{80.5} & \textbf{53.4} & \underline{76.9} & \textbf{89.7} & \textbf{45.6} & 67.0 & \textbf{77.4} \\
        Qwen3-Embedding-4B~\cite{zhang2025qwen3embedding} & 44.5 & 69.8 & 79.7 & 49.3 & 76.4 & 88.7 & 42.6 & 67.2 & 76.6 \\
        Qwen3-Embedding-0.6B~\cite{zhang2025qwen3embedding} & 44.9 & 68.9 & 76.1 & 48.6 & 73.9 & 85.0 & 43.4 & 66.9 & 73.0 \\
        \midrule
        EmbeddingGemma-300M~\cite{vera2025embeddinggemma} & 46.6 & \textbf{70.2} & 79.1 & 50.0 & \textbf{77.5} & 87.9 & \underline{45.2} & \underline{67.3} & 76.1 \\
        EmbeddingGemma-300M (medical)~\cite{vera2025embeddinggemma,aarsen2025embeddinggemmamedical} & \underline{46.7} & \underline{70.0} & 77.6 & \underline{52.5} & 76.4 & 87.5 & 44.3 & \textbf{67.4} & 74.3 \\
        \midrule
        PubMedBERT Embeddings~\cite{neuml2023pubmedbertembeddings} & 42.5 & 68.2 & 76.0 & 48.2 & 74.9 & 85.7 & 40.2 & 65.5 & 72.7 \\
        BiomedBERT~\cite{gu2021pubmedbert,microsoft2020biomedbert} & 44.5 & 68.2 & \underline{80.3} & 49.1 & 75.2 & \underline{89.5} & 42.7 & 65.3 & \underline{77.2} \\
        \midrule
        \rowcolor{gray!12}\multicolumn{10}{l}{\textbf{Pancreas}} \\
        Qwen3-Embedding-8B~\cite{zhang2025qwen3embedding} & \textcolor{gray}{0.0} & 15.1 & \underline{61.7} & \textcolor{gray}{0.0} & 16.3 & 60.5 & \textcolor{gray}{0.0} & 13.8 & \underline{63.0} \\
        Qwen3-Embedding-4B~\cite{zhang2025qwen3embedding} & \textcolor{gray}{0.0} & 10.4 & 53.5 & \textcolor{gray}{0.0} & 12.8 & 53.1 & \textcolor{gray}{0.0} & 7.7 & 53.9 \\
        Qwen3-Embedding-0.6B~\cite{zhang2025qwen3embedding} & \textcolor{gray}{0.0} & \underline{16.1} & \textbf{62.0} & \textcolor{gray}{0.0} & \underline{17.4} & \textbf{61.0} & \textcolor{gray}{0.0} & \underline{14.6} & \textbf{63.2} \\
        \midrule
        EmbeddingGemma-300M~\cite{vera2025embeddinggemma} & \textcolor{gray}{0.0} & \textbf{18.1} & 60.3 & \textcolor{gray}{0.0} & \textbf{17.8} & \textbf{61.0} & \textcolor{gray}{0.0} & \textbf{18.3} & 59.6 \\
        EmbeddingGemma-300M (medical)~\cite{vera2025embeddinggemma,aarsen2025embeddinggemmamedical} & \textcolor{gray}{0.0} & 10.9 & 59.6 & \textcolor{gray}{0.0} & 15.1 & 58.7 & \textcolor{gray}{0.0} & 6.5 & 60.5 \\
        \midrule
        PubMedBERT Embeddings~\cite{neuml2023pubmedbertembeddings} & \textcolor{gray}{0.0} & 13.1 & 55.1 & \textcolor{gray}{0.0} & 14.0 & 51.0 & \textcolor{gray}{0.0} & 12.2 & 59.4 \\
        BiomedBERT~\cite{gu2021pubmedbert,microsoft2020biomedbert} & \textcolor{gray}{16.7} & 8.0 & 61.2 & \textcolor{gray}{33.3} & 9.7 & \underline{60.6} & \textcolor{gray}{0.0} & 6.1 & 61.8 \\
        \midrule
        \rowcolor{gray!12}\multicolumn{10}{l}{\textbf{Colon}} \\
        Qwen3-Embedding-8B~\cite{zhang2025qwen3embedding} & -- & \textcolor{gray}{0.0} & \underline{47.7} & -- & \textcolor{gray}{0.0} & \underline{47.7} & -- & \textcolor{gray}{0.0} & \underline{47.7} \\
        Qwen3-Embedding-4B~\cite{zhang2025qwen3embedding} & -- & \textcolor{gray}{11.8} & 39.3 & -- & \textcolor{gray}{11.1} & 40.8 & -- & \textcolor{gray}{12.5} & 37.7 \\
        Qwen3-Embedding-0.6B~\cite{zhang2025qwen3embedding} & -- & \textcolor{gray}{0.0} & 39.8 & -- & \textcolor{gray}{0.0} & 39.0 & -- & \textcolor{gray}{0.0} & 40.7 \\
        \midrule
        EmbeddingGemma-300M~\cite{vera2025embeddinggemma} & -- & \textcolor{gray}{41.7} & \textbf{50.1} & -- & \textcolor{gray}{50.0} & \textbf{50.3} & -- & \textcolor{gray}{33.3} & \textbf{50.0} \\
        EmbeddingGemma-300M (medical)~\cite{vera2025embeddinggemma,aarsen2025embeddinggemmamedical} & -- & \textcolor{gray}{0.0} & 39.8 & -- & \textcolor{gray}{0.0} & 39.5 & -- & \textcolor{gray}{0.0} & 40.0 \\
        \midrule
        PubMedBERT Embeddings~\cite{neuml2023pubmedbertembeddings} & -- & \textcolor{gray}{0.0} & 40.6 & -- & \textcolor{gray}{0.0} & 40.4 & -- & \textcolor{gray}{0.0} & 40.8 \\
        BiomedBERT~\cite{gu2021pubmedbert,microsoft2020biomedbert} & -- & \textcolor{gray}{0.0} & 25.4 & -- & \textcolor{gray}{0.0} & 27.9 & -- & \textcolor{gray}{0.0} & 22.9 \\
        \bottomrule
    \end{tabular}
    }
    \label{tab:te-sizes-single-by-organ-f1}
\end{table}

\subsection{Visual Question Answering}

\subsubsection{Models}
\label{sec:app-vqa-models}
\noindent \textbf{RadFM}~\cite{wu2025radfm} feeds a 3D vision transformer and a perceiver into MedLLaMA-13B%
. It sees the scan through the display window of the question's organ, resized to $512\times512$ pixels and to at most 64 slices, and is asked as in its VQA training: the question, then its options on lines of their own, with no instruction. Asked this way, it leaves 794 of its 1,049 multiple choices unread (75.7\%), which count as wrong in Tab.~\ref{tab:vqa-main-pooled}: it stops without answering (376), continues the list with an option of its own, such as ``D.~gallbladder'' after three organs (277), or answers in words that name no option (119) or several (22). On yes/no questions, it answers yes 85\% of the time. Its training data include single slices of scans of the Medical Segmentation Decathlon (MSD)
and CHAOS%
, through SLAKE%
.

\noindent \textbf{M3D-LaMed}~\cite{bai2024m3d} (Phi-3-4B%
) and \textbf{Med3DVLM}~\cite{xin2025med3dvlm} (Qwen2.5-7B%
) see the whole scan resized to $32\times256\times256$ and $128\times256\times256$ voxels, through the display window of the question's organ, and are asked in the M3D-VQA wording: the question, then ``Choices: A.~\ldots{} B.~\ldots'' on one line. The instruction data of M3D-LaMed include M3D-Seg, which holds LUNA16%
, a selection of 888 LIDC-IDRI~\cite{armato2011lidc} scans (710 for training) with lung and trachea masks but no nodule masks, to which 75 of our 82 LIDC-IDRI test scans belong, and most of the source collections of AbdomenAtlas 3.0~\cite{bassi2025radgpt}, with organ and tumor masks. Med3DVLM is trained on the Radiopaedia captions and questions of M3D only.

\noindent \textbf{Hulu-Med-7B}~\cite{jiang2025hulumed} (a SigLIP
vision transformer and Qwen2.5-7B) reads the scan as a video, up to 180 slices through the display window of the question's organ, and is asked as in its authors' evaluation, with their system prompt. Its training data include captions and questions built on AMOS-MM%
, an extension of the AMOS challenge
(whether its scans include those of AbdomenAtlas 3.0 is not stated), and single slices of MSD and CHAOS scans, through SLAKE.

\noindent \textbf{NV-Reason-CT}~\cite{myronenko2026nvreasonct} (a 3D vision transformer and Qwen3.5-4B%
) sees a 384\,mm cube on a 2\,mm grid, placed on the lungs for LIDC-IDRI and from the lung bases down for AbdomenAtlas 3.0, in Hounsfield units clipped to $\pm$1,000, with no display window. It is asked in its own wording, its options spelled out rather than lettered, and reasons before it answers; only the text after its reasoning is read. It is trained on CT-RATE~\cite{hamamci2026ctrate}, CancerVerse
and an internal NIH dataset.

\noindent\textbf{Data contamination.} Our questions and answers are new, but a model may have seen our scans in training. AbdomenAtlas 3.0 gathers the CT scans of 17 public collections~\cite{bassi2025radgpt}: FLARE'23%
, KiTS'23%
, LiTS%
, Pancreas-CT%
, CT-ORG%
, the RSNA 2023 abdominal trauma challenge%
, BTCV%
, CHAOS%
, AbdomenCT-1K%
, six CT tasks of MSD%
, WORD
and AMOS%
, so that any training set built on one of them may hold some of our scans. M3D-LaMed has seen most of these collections through M3D-Seg, with their organ and tumor masks, and 75 of our 82 LIDC-IDRI test scans through LUNA16, without their nodule masks. RadFM and Hulu-Med-7B have seen single slices of MSD and CHAOS scans through SLAKE, and Hulu-Med-7B possibly AMOS scans through AMOS-MM. Med3DVLM is trained on Radiopaedia data only, and NV-Reason-CT's sources name none of our collections: CT-RATE, an internal NIH dataset, and CancerVerse, whose CT scans were collected at hospitals in Switzerland and Turkey and had not been released before%
. The VQA Agent's training data are not disclosed. Exposure does not explain the ranking: M3D-LaMed, the most exposed model, does not score above chance on the simple questions (Tab.~\ref{tab:vqa-main-pooled}), whereas NV-Reason-CT passes them.

\subsubsection{Setup and Metrics}
\label{sec:app-vqa-setup}
\noindent\textbf{Setup.} In the VQA task, the input is a 3D volume $X$ and a question $q$ about its lesions, with its options when $q$ is a multiple choice. Models are asked to answer $q$ in free text, which is read into an answer $\hat{a}$ and compared with the reference answer $a$. A yes/no question is answered \textit{yes} or \textit{no}; a multiple choice has two to four options, a single one correct, and is answered by a letter; an open question is answered by a count, a side, a lung lobe, a liver segment or a kidney (Tab.~\ref{tab:vqa-examples}). Each model is shown $X$ and asked $q$ as described in App.~\ref{sec:app-vqa-models}.

\noindent\textbf{Reading the answers.} Answers are read strictly: an answer that cannot be read counts as wrong, and none is matched to the option it resembles most. Each answer is first reduced to a sequence of words: the reasoning of a model that reasons is removed; the text is lower-cased, so that the case of a word does not matter; it is split at every character that is neither a letter nor a digit; and the number words \textit{one} to \textit{ten} are written as digits. A term is then searched for as a sequence of whole words. \textit{Yes/no.} The answer is its first word if this word is \textit{yes} or \textit{no}, otherwise the only one of the two among its words. \textit{Multiple choice.} The answer is first searched for the letter of an option. Letters are read in the answer as written, and only as capitals, so that the article in ``The answer is a lesion~\ldots'' is not read as option~A; they are searched for in this order: a letter opening the answer, alone or followed by a period, a parenthesis or a colon (``B'', ``(B)'', ``B.~liver''); a letter after \textit{answer} or \textit{answer is} (``The answer is~B''); a letter after \textit{option} or \textit{choice}. Without a letter, the answer is the option whose words it repeats exactly, or else the only option whose words it contains; if it contains several, it reads as nothing. Failing that, and unless it holds a negation (\textit{no}, \textit{not}, \textit{none}, \textit{without}), \textit{bilateral} reads as the only option saying \textit{both}, and an organ named in other words as the only option of that organ (``pancreatic head'' for ``pancreas'', through \textit{hepatic}, \textit{renal}, \textit{pancreatic} or \textit{colonic}). \textit{Open.} Only the words of the family's vocabulary are searched for: numbers for a count; \textit{left}, \textit{right}, \textit{both} or \textit{bilateral} for a side, or for the kidney holding the largest lesion; a lobe as a side, \textit{upper}, \textit{middle} or \textit{lower} and \textit{lobe}, in either order (``right upper lobe'', ``upper lobe of the right lung'') or abbreviated (``RUL''); a Couinaud segment as a numeral after \textit{segment} (``segment~VII'', ``segment~7''), as ``S7'' or as the caudate lobe. Two counts, lobes or segments (``2 or 3'', ``segments VII and VIII'') read as nothing, as do a bounded or vague count (``more than 10'', ``multiple lesions''), a negated side (``not left'') and a side said clear (``the right kidney appears unremarkable''); two sides read as \textit{both}. A number followed by a unit (``12\,mm'') or naming a segment is not a count; an answer opening on \textit{no} or \textit{none} counts zero, a single lesion named with \textit{a} or \textit{single} counts one, and a count stated before its breakdown is read (``two lesions, one in~\ldots{} and one in~\ldots''). The value read is then compared with the reference answer.

\noindent\textbf{Model-specific reading.} NV-Reason-CT is read after its reasoning; a reasoning cut before its end, or a refusal, reads as nothing. As it spells out its choice rather than giving a letter, its multiple-choice answer is also read as the one option holding all its words (``Left kidney.''). A multiple choice still unread is then completed by likelihood. Each option is first written as NV-Reason-CT writes its answers: without a leading \textit{the}, capitalized and closed by a period (``the left kidney'' becomes ``Left kidney.''); on a laterality question, an option naming a side is also written as that side alone (``Left.'', and ``Bilateral.'' for both). Each written form is scored by its log-likelihood where the answer starts, that is, after the scan, the question and, when the model reasons, its reasoning (closed if it was cut): the sum, over the tokens of the form, of the log-probability the model gives each token after all that precedes it, which is the log of the probability that the model writes this form as its answer. An option's probability is the sum of those of its forms, and the likeliest option is taken. This completes 336 of its 1,049 main multiple choices (288 when it answers without reasoning, none after fine-tuning). With its text alone, its multiple-choice accuracy is 36.1\% instead of 47.5\% (Tab.~\ref{tab:vqa-main-pooled}); the completed answers are right on 35.4\% of these questions, where chance is 28.6\%. Only NV-Reason-CT is completed, as the only model shown its options without letters: never trained on lettered options, it answers in words, which often answer the question without naming one of the options (``Multiple.'' for a count, ``Right hepatic lobe.'' among liver segments, ``Left upper lobe.'' when that lobe is not offered). The completion gives it the choice among the options that a letter gives the other models. These answer with a letter or an option's words: M3D-LaMed, Med3DVLM, Hulu-Med-7B and the VQA Agent leave at most 2.7\% of their multiple choices unread, so that completing them would add at most 2.7 points, and RadFM's unread answers mostly do not answer: it stops at once, or continues the list of options with one of its own (App.~\ref{sec:app-vqa-models}). The VQA Agent's answer is the last line of its reply.

\noindent\textbf{Chance.} Chance is one half on a yes/no question and one over the number of options on a multiple choice, averaged over the questions scored: 50.0\% on the simple questions and 31.0\% on the main multiple choices. Open questions have no chance level, since their answers are not drawn from given options; the per-question-type prior~\cite{antol2015vqa,johnson2017clevr}, which answers from the question alone, is their reference (App.~\ref{sec:app-vqa-ft}).

\subsubsection{Zero-Shot Results}
\label{sec:app-vqa-zs}
\begin{table}[t]
    \centering

    \caption{\textbf{Zero-shot VQA results per family.} Zero-shot accuracy (\%) per question family, the families of Tab.~\ref{tab:vqa-examples}. Main questions of the test split. Chance as in Tab.~\ref{tab:vqa-main-pooled}. Best in bold, second underlined.}
    \fontsize{8}{9.6}\selectfont
    \setlength{\tabcolsep}{2pt}
    \resizebox{\ifdim\width>\linewidth\linewidth\else\width\fi}{!}{%
    \begin{tabular}{l|cccccccc}
        \toprule
        \textbf{Yes / no (Closed)} & Presence & \begin{tabular}{@{}c@{}}Size\\category\end{tabular} & \begin{tabular}{@{}c@{}}Relative\\position\end{tabular} & \begin{tabular}{@{}c@{}}Size\\compare\end{tabular} &  &  &  &  \\
        \midrule
        Chance & 50.0 & 50.0 & 50.0 & 50.0 & & & & \\
        \midrule
        RadFM~\cite{wu2025radfm} & 50.4 & 45.0 & 43.9 & 43.8 & & & & \\
        M3D-LaMed~\cite{bai2024m3d} & 52.3 & 49.1 & 43.9 & 45.8 & & & & \\
        Med3DVLM~\cite{xin2025med3dvlm} & 50.9 & 50.0 & \underline{52.2} & 47.9 & & & & \\
        Hulu-Med-7B~\cite{jiang2025hulumed} & 57.6 & \underline{57.5} & 46.1 & 52.1 & & & & \\
        NV-Reason-CT~\cite{myronenko2026nvreasonct} & \underline{60.3} & 55.7 & 47.8 & \underline{54.2} & & & & \\
        \midrule
        VQA Agent & \textbf{67.8} & \textbf{73.6} & \textbf{68.9} & \textbf{83.3} & & & & \\
        \midrule
        \textbf{Multiple choice (MCQ)} & \begin{tabular}{@{}c@{}}Organ\\choice\end{tabular} & Count & \begin{tabular}{@{}c@{}}Region\\choice\end{tabular} & Laterality & \begin{tabular}{@{}c@{}}Absence\\choice\end{tabular} & \begin{tabular}{@{}c@{}}Size\\compare\end{tabular} & Location & Largest \\
        \midrule
        Chance & 33.0 & 25.0 & 25.8 & 40.2 & 29.2 & 50.0 & 25.0 & 25.0 \\
        \midrule
        RadFM~\cite{wu2025radfm} & 6.4 & 5.5 & 8.1 & 4.4 & 6.7 & 2.1 & 0.0 & 0.0 \\
        M3D-LaMed~\cite{bai2024m3d} & 27.3 & 20.0 & 31.2 & 47.1 & 18.3 & 36.2 & 20.0 & 27.8 \\
        Med3DVLM~\cite{xin2025med3dvlm} & 26.4 & 19.1 & 33.5 & 55.9 & 30.8 & 53.2 & 36.0 & 22.2 \\
        Hulu-Med-7B~\cite{jiang2025hulumed} & 43.1 & 24.3 & 39.3 & \textbf{67.6} & \underline{51.0} & \underline{68.1} & 48.0 & 33.3 \\
        NV-Reason-CT~\cite{myronenko2026nvreasonct} & \textbf{54.7} & \underline{34.0} & \underline{46.2} & \underline{64.0} & 26.0 & 63.8 & \textbf{56.0} & \textbf{55.6} \\
        \midrule
        VQA Agent & \underline{52.1} & \textbf{54.9} & \textbf{53.2} & 57.4 & \textbf{55.8} & \textbf{78.7} & \underline{52.0} & \underline{44.4} \\
        \midrule
        \textbf{Open} & Count & Laterality & Largest & Location &  &  &  &  \\
        \midrule
        Chance & -- & -- & -- & -- & & & & \\
        \midrule
        RadFM~\cite{wu2025radfm} & 13.0 & 41.7 & 32.7 & 18.8 & & & & \\
        M3D-LaMed~\cite{bai2024m3d} & 23.7 & 30.9 & 40.0 & 18.8 & & & & \\
        Med3DVLM~\cite{xin2025med3dvlm} & \textbf{30.0} & 43.9 & 23.6 & 12.5 & & & & \\
        Hulu-Med-7B~\cite{jiang2025hulumed} & 26.1 & 49.6 & 60.0 & \underline{37.5} & & & & \\
        NV-Reason-CT~\cite{myronenko2026nvreasonct} & 4.3 & \textbf{58.3} & \underline{63.6} & 28.1 & & & & \\
        \midrule
        VQA Agent~\cite{anthropic2026opus55} & \underline{29.5} & \underline{56.8} & \textbf{74.5} & \textbf{43.8} & & & & \\
        \bottomrule
    \end{tabular}
    }
    \label{tab:vqa-by-family}
\end{table}
\begin{table}[t]
    \centering

    \caption{\textbf{Zero-shot VQA results per organ.} Zero-shot accuracy (\%) per organ. Main questions of the test split. Chance as in Tab.~\ref{tab:vqa-main-pooled}. Best in bold, second underlined.}
    \fontsize{8}{9.6}\selectfont
    \setlength{\tabcolsep}{3pt}
    \resizebox{\ifdim\width>\linewidth\linewidth\else\width\fi}{!}{%
    \begin{tabular}{l|ccccc}
        \toprule
        \multicolumn{1}{c|}{\multirow{2}{*}[-\dimexpr(\aboverulesep+\cmidrulewidth+\belowrulesep)*1/2+1.3pt\relax]{\normalsize\textbf{Model}}} & \multicolumn{5}{c}{\textbf{Organ}} \\
        \cmidrule(lr){2-6}
         & Lung & Liver & Kidney & Pancreas & Colon \\
        \midrule
        \rowcolor{gray!12} \textbf{Yes / no (Closed)} & & & & & \\
        Chance & 50.0 & 50.0 & 50.0 & 50.0 & 50.0 \\
        \midrule
        RadFM~\cite{wu2025radfm} & 49.3 & 47.1 & 51.1 & 47.8 & 50.0 \\
        M3D-LaMed~\cite{bai2024m3d} & 51.6 & 50.4 & 51.9 & 49.1 & 57.9 \\
        Med3DVLM~\cite{xin2025med3dvlm} & 50.0 & 51.3 & 51.0 & 48.7 & \textbf{65.8} \\
        Hulu-Med-7B~\cite{jiang2025hulumed} & \underline{54.4} & 53.7 & \underline{60.1} & \underline{57.3} & \underline{60.5} \\
        NV-Reason-CT~\cite{myronenko2026nvreasonct} & 54.2 & \underline{62.2} & 58.2 & 56.0 & 44.7 \\
        \midrule
        VQA Agent~\cite{anthropic2026opus55} & \textbf{66.1} & \textbf{71.8} & \textbf{67.9} & \textbf{70.3} & 47.4 \\
        \rowcolor{gray!12} \textbf{Multiple choice (MCQ)} & & & & & \\
        Chance & 29.8 & 28.9 & 33.0 & 31.7 & 25.9 \\
        \midrule
        RadFM~\cite{wu2025radfm} & 6.6 & 6.5 & 4.3 & 6.9 & 5.6 \\
        M3D-LaMed~\cite{bai2024m3d} & 23.5 & 33.0 & 26.7 & 30.4 & 16.7 \\
        Med3DVLM~\cite{xin2025med3dvlm} & 32.7 & 34.8 & 29.3 & 25.5 & 27.8 \\
        Hulu-Med-7B~\cite{jiang2025hulumed} & 45.1 & 38.6 & 44.3 & 45.1 & \textbf{55.6} \\
        NV-Reason-CT~\cite{myronenko2026nvreasonct} & \underline{50.4} & \underline{44.8} & \underline{47.4} & \underline{54.9} & 5.6 \\
        \midrule
        VQA Agent~\cite{anthropic2026opus55} & \textbf{54.0} & \textbf{55.5} & \textbf{52.0} & \textbf{62.7} & \underline{50.0} \\
        \rowcolor{gray!12} \textbf{Open} & & & & & \\
        Chance & -- & -- & -- & -- & -- \\
        \midrule
        RadFM~\cite{wu2025radfm} & 25.0 & 11.9 & 31.0 & 13.3 & 0.0 \\
        M3D-LaMed~\cite{bai2024m3d} & 19.2 & 6.0 & 37.1 & 36.7 & 0.0 \\
        Med3DVLM~\cite{xin2025med3dvlm} & 29.8 & \underline{22.4} & 35.4 & \underline{43.3} & 0.0 \\
        Hulu-Med-7B~\cite{jiang2025hulumed} & 35.6 & \underline{22.4} & \underline{47.2} & 23.3 & \underline{33.3} \\
        NV-Reason-CT~\cite{myronenko2026nvreasonct} & \underline{37.5} & 7.5 & 38.9 & 3.3 & 0.0 \\
        \midrule
        VQA Agent~\cite{anthropic2026opus55} & \textbf{39.4} & \textbf{34.3} & \textbf{49.8} & \textbf{50.0} & \textbf{66.7} \\
        \bottomrule
    \end{tabular}
    }
    \label{tab:vqa-by-organ}
\end{table}

Tab.~\ref{tab:vqa-by-family} and~\ref{tab:vqa-by-organ} split the zero-shot results by question family and by
organ. The VQA Agent leads on every yes/no family and on 10 of the 16 families, while counting stays hard for every
model: no medical VLM exceeds 34.0\% on multiple-choice counts, and no model 30.0\% on open ones. By organ, the VQA
Agent leads on the lungs, liver, kidneys and pancreas in every format; only the colon, with few questions (38 yes/no,
18 multiple-choice and 3 open), goes otherwise.

\subsubsection{Supervised Results}
\label{sec:app-vqa-ft}
\begin{table}[t]
    \centering

    \caption{\textbf{Fine-tuned VQA results per family.} Accuracy (\%) of the fine-tuned models of Tab.~\ref{tab:vqa-ft-results} per question family; questions, blocks and columns as in Tab.~\ref{tab:vqa-by-family}, and the per-question-type prior as in Tab.~\ref{tab:vqa-ft-results}. nnFoundation-CNN answers no open question. Best in bold, second underlined.}
    \fontsize{8}{9.6}\selectfont
    \setlength{\tabcolsep}{2pt}
    \resizebox{\ifdim\width>\linewidth\linewidth\else\width\fi}{!}{%
    \begin{tabular}{l|cccccccc}
        \toprule
        \textbf{Yes / no (Closed)} & Presence & \begin{tabular}{@{}c@{}}Size\\category\end{tabular} & \begin{tabular}{@{}c@{}}Relative\\position\end{tabular} & \begin{tabular}{@{}c@{}}Size\\compare\end{tabular} &  &  &  &  \\
        \midrule
        Per-question-type prior~\cite{antol2015vqa,johnson2017clevr} & 50.0 & 50.0 & 50.0 & 50.0 & & & & \\
        \midrule
        M3D-LaMed~\cite{bai2024m3d} & 60.5 & 64.8 & 45.6 & 64.6 & & & & \\
        Med3DVLM~\cite{xin2025med3dvlm} & 60.0 & 61.3 & 48.9 & 58.3 & & & & \\
        Hulu-Med-7B~\cite{jiang2025hulumed} & \underline{68.0} & \underline{83.0} & \underline{55.0} & \textbf{77.1} & & & & \\
        NV-Reason-CT~\cite{myronenko2026nvreasonct} & \textbf{72.0} & \textbf{85.2} & \textbf{61.1} & \underline{75.0} & & & & \\
        \midrule
        nnFoundation-CNN~\cite{ulrich2026nnfoundation,vera2025embeddinggemma} & 58.9 & 63.5 & 50.6 & 56.2 & & & & \\
        \midrule
        \textbf{Multiple choice (MCQ)} & \begin{tabular}{@{}c@{}}Organ\\choice\end{tabular} & Count & \begin{tabular}{@{}c@{}}Region\\choice\end{tabular} & Laterality & \begin{tabular}{@{}c@{}}Absence\\choice\end{tabular} & \begin{tabular}{@{}c@{}}Size\\compare\end{tabular} & Location & Largest \\
        \midrule
        Per-question-type prior~\cite{antol2015vqa,johnson2017clevr} & 51.4 & 48.1 & 39.3 & 40.4 & 51.9 & 51.1 & 40.0 & 22.2 \\
        \midrule
        M3D-LaMed~\cite{bai2024m3d} & 57.2 & 52.3 & 32.9 & 64.0 & 44.2 & 51.1 & 32.0 & 16.7 \\
        Med3DVLM~\cite{xin2025med3dvlm} & \underline{59.8} & \underline{53.2} & 34.7 & \underline{66.2} & 48.1 & 55.3 & 36.0 & 27.8 \\
        Hulu-Med-7B~\cite{jiang2025hulumed} & \textbf{71.1} & 50.6 & \underline{48.0} & \textbf{67.6} & \underline{52.9} & \textbf{72.3} & \underline{44.0} & \underline{55.6} \\
        NV-Reason-CT~\cite{myronenko2026nvreasonct} & \textbf{71.1} & \textbf{60.9} & \textbf{55.5} & 65.4 & \textbf{61.5} & \underline{61.7} & \textbf{60.0} & \textbf{66.7} \\
        \midrule
        nnFoundation-CNN~\cite{ulrich2026nnfoundation,vera2025embeddinggemma} & 53.7 & 48.1 & 36.4 & 61.8 & 50.0 & 51.1 & 36.0 & 5.6 \\
        \midrule
        \textbf{Open} & Count & Laterality & Largest & Location &  &  &  &  \\
        \midrule
        Per-question-type prior~\cite{antol2015vqa,johnson2017clevr} & 46.9 & 56.1 & 47.3 & 28.1 & & & & \\
        \midrule
        M3D-LaMed~\cite{bai2024m3d} & 44.9 & 55.4 & 50.9 & 28.1 & & & & \\
        Med3DVLM~\cite{xin2025med3dvlm} & 44.9 & 53.2 & 52.7 & \underline{34.4} & & & & \\
        Hulu-Med-7B~\cite{jiang2025hulumed} & \underline{48.8} & \underline{69.1} & \underline{65.5} & 25.0 & & & & \\
        NV-Reason-CT~\cite{myronenko2026nvreasonct} & \textbf{49.8} & \textbf{72.7} & \textbf{69.1} & \textbf{43.8} & & & & \\
        \midrule
        nnFoundation-CNN~\cite{ulrich2026nnfoundation,vera2025embeddinggemma} & -- & -- & -- & -- & & & & \\
        \bottomrule
    \end{tabular}
    }
    \label{tab:vqa-ft-by-family}
\end{table}
\begin{table}[t]
    \centering

    \caption{\textbf{Fine-tuned VQA results per organ.} Accuracy (\%) of the fine-tuned models of Tab.~\ref{tab:vqa-ft-results} per organ; blocks and columns as in Tab.~\ref{tab:vqa-by-organ} and the per-question-type prior as in Tab.~\ref{tab:vqa-ft-results}. nnFoundation-CNN answers no open question. Best in bold, second underlined.}
    \fontsize{8}{9.6}\selectfont
    \setlength{\tabcolsep}{3pt}
    \resizebox{\ifdim\width>\linewidth\linewidth\else\width\fi}{!}{%
    \begin{tabular}{l|ccccc}
        \toprule
        \multicolumn{1}{c|}{\multirow{2}{*}[-\dimexpr(\aboverulesep+\cmidrulewidth+\belowrulesep)*1/2+1.3pt\relax]{\normalsize\textbf{Model}}} & \multicolumn{5}{c}{\textbf{Organ}} \\
        \cmidrule(lr){2-6}
         & Lung & Liver & Kidney & Pancreas & Colon \\
        \midrule
        \rowcolor{gray!12} \textbf{Yes / no (Closed)} & & & & & \\
        Per-question-type prior~\cite{antol2015vqa,johnson2017clevr} & 50.0 & 50.0 & 50.1 & 50.0 & 50.0 \\
        \midrule
        M3D-LaMed~\cite{bai2024m3d} & 49.8 & 56.0 & 66.8 & 66.8 & 78.9 \\
        Med3DVLM~\cite{xin2025med3dvlm} & 50.5 & 56.6 & 63.2 & 65.1 & 89.5 \\
        Hulu-Med-7B~\cite{jiang2025hulumed} & \underline{60.7} & \underline{67.6} & \underline{72.5} & \textbf{75.0} & \textbf{94.7} \\
        NV-Reason-CT~\cite{myronenko2026nvreasonct} & \textbf{72.0} & \textbf{70.4} & \textbf{75.1} & \underline{72.8} & \underline{92.1} \\
        \midrule
        nnFoundation-CNN~\cite{ulrich2026nnfoundation,vera2025embeddinggemma,aarsen2025embeddinggemmamedical} & 51.6 & 57.6 & 62.6 & 62.1 & 68.4 \\
        \rowcolor{gray!12} \textbf{Multiple choice (MCQ)} & & & & & \\
        Per-question-type prior~\cite{antol2015vqa,johnson2017clevr} & 40.7 & 44.0 & 63.5 & 12.7 & 5.6 \\
        \midrule
        M3D-LaMed~\cite{bai2024m3d} & 34.5 & 48.7 & 58.9 & 53.9 & \underline{77.8} \\
        Med3DVLM~\cite{xin2025med3dvlm} & 43.4 & 47.8 & 60.1 & 54.9 & \textbf{83.3} \\
        Hulu-Med-7B~\cite{jiang2025hulumed} & \underline{51.3} & \underline{56.0} & \underline{66.4} & \textbf{62.7} & 66.7 \\
        NV-Reason-CT~\cite{myronenko2026nvreasonct} & \textbf{61.5} & \textbf{58.7} & \textbf{71.8} & \underline{58.8} & 55.6 \\
        \midrule
        nnFoundation-CNN~\cite{ulrich2026nnfoundation,vera2025embeddinggemma,aarsen2025embeddinggemmamedical} & 41.6 & 48.1 & 58.0 & 39.2 & 11.1 \\
        \rowcolor{gray!12} \textbf{Open} & & & & & \\
        Per-question-type prior~\cite{antol2015vqa,johnson2017clevr} & 50.0 & 35.8 & 48.5 & 70.0 & 66.7 \\
        \midrule
        M3D-LaMed~\cite{bai2024m3d} & 48.1 & 35.8 & 47.6 & \textbf{70.0} & \textbf{100.0} \\
        Med3DVLM~\cite{xin2025med3dvlm} & 46.2 & \textbf{41.8} & 48.0 & 63.3 & \underline{66.7} \\
        Hulu-Med-7B~\cite{jiang2025hulumed} & \underline{60.6} & \underline{40.3} & \underline{55.9} & \textbf{70.0} & \underline{66.7} \\
        NV-Reason-CT~\cite{myronenko2026nvreasonct} & \textbf{62.5} & 38.8 & \textbf{62.4} & \underline{66.7} & \underline{66.7} \\
        \midrule
        nnFoundation-CNN~\cite{ulrich2026nnfoundation,vera2025embeddinggemma,aarsen2025embeddinggemmamedical} & -- & -- & -- & -- & -- \\
        \bottomrule
    \end{tabular}
    }
    \label{tab:vqa-ft-by-organ}
\end{table}

\noindent\textbf{Training setup.} The four medical VLMs share one LoRA~\cite{hu2022lora} recipe (Tab.~\ref{tab:vqa-ft-setup}). Each learns to write its answer as it is read at test time, in its own style, from the same inputs as in the zero-shot evaluation, over one epoch of the 28,289 training questions (17,030 yes/no, 8,410 multiple-choice and 2,849 open) on 3,224 scans, 8 questions per step; the frozen vision encoder runs in evaluation mode, and the last step is tested. The four models take the same 3,537 steps; Hulu-Med-7B and NV-Reason-CT take more GPU time per step only because they read far more visual tokens per question (up to 16,384 and 13,824, against 256 for M3D-LaMed and Med3DVLM). The targets are the answers alone: NV-Reason-CT, whose zero-shot answers follow a written reasoning, is fine-tuned to answer directly.

\noindent\textbf{Baseline.} nnFoundation-CNN has no language model. Its ResEnc-L encoder~\cite{isensee2024nnu}, initialized
from nnFoundation~\cite{ulrich2026nnfoundation} (pretrained at about 1\,mm, used here at 2\,mm), reads NV-Reason-CT's
view of the scan (a 384\,mm cube on a 2\,mm grid, Hounsfield units clipped to $\pm$1{,}000), and its three deepest
stages become tokens. The question, embedded by the frozen EmbeddingGemma-300M (medical)~\cite{vera2025embeddinggemma,aarsen2025embeddinggemmamedical}, is added to
learned queries that read these tokens through a small transformer decoder; the decoded queries score the embedding of
each option (\textit{yes} and \textit{no} for a yes/no question), under a cross-entropy over the options. It is trained
on the yes/no and multiple-choice questions of every training scan for 100 epochs (learning rate $2\times10^{-4}$,
2 scans per batch), the epoch best on the validation split is tested, and it answers no open question.

\begin{table*}[t]
    \centering
    \caption{\textbf{Fine-tuning VQA setup.} Shared by every model: LoRA~\cite{hu2022lora} of rank 16 ($\alpha=32$, dropout 0.05) on every linear layer of the language model, the vision encoder (in evaluation mode), its projector, the embeddings and the output head frozen; AdamW%
, learning rate $10^{-4}$, no weight decay, 177 warm-up steps (5\%) then cosine decay%
, gradient norm clipped at 1; one epoch of 3{,}537 steps of 8 questions (batches of one, accumulated or spread over the GPUs), each training question once; loss on the answer tokens and the end of text.}
    \fontsize{8}{9.6}\selectfont
    \setlength{\tabcolsep}{6pt}
    \resizebox{\ifdim\width>\linewidth\linewidth\else\width\fi}{!}{%
    \begin{tabular}{l|cccc}
        \toprule
         & \textbf{M3D-LaMed} & \textbf{Med3DVLM} & \textbf{Hulu-Med-7B} & \textbf{NV-Reason-CT} \\
        \midrule
        Language model & Phi-3-4B & Qwen2.5-7B & Qwen2.5-7B & Qwen3.5-4B \\
        Volume shown & $32\times256\times256$ & $128\times256\times256$ & up to 180 slices & 2\,mm grid, 384\,mm cube \\
        Display window & organ & organ & organ & none \\
        Reasoning & -- & -- & -- & off \\
        Target (multiple choice) & ``B. liver segment VIII'' & ``B. liver segment VIII'' & ``B'' & ``Liver segment VIII.'' \\
        Target (open) & ``Liver segment VIII'' & ``Liver segment VIII'' & ``Liver segment VIII'' & ``Liver segment VIII.'' \\
        LoRA layers & 128 & 196 & 196 & 248 \\
        Trained parameters & 25.2\,M (0.62\%) & 40.4\,M (0.52\%) & 40.4\,M (0.50\%) & 32.5\,M (0.69\%) \\
        Precision & fp32 & bf16 & bf16 & bf16 \\
        GPU & RTX 4090 & RTX 4090 & 8 GH200 & 4 GH200 \\
        Training time & 1.6\,GPU-h & 1.6\,GPU-h & 30.6\,GPU-h & 19.6\,GPU-h \\
        Peak memory per GPU & 18.4\,GB & 18.3\,GB & 27.0\,GB & 16.6\,GB \\
        \bottomrule
    \end{tabular}
    }
    \label{tab:vqa-ft-setup}
\end{table*}

\noindent\textbf{Results.} The fine-tuned NV-Reason-CT is compared with its zero-shot answers without reasoning
(Tab.~\ref{tab:vqa-ft-results}), whose accuracy is 65.4\% on the simple questions, and 60.5\%, 46.1\% and 34.9\% on
the closed, multiple-choice and open main questions (53.3\% micro, 47.2\% macro). After fine-tuning
(Tab.~\ref{tab:vqa-ft-by-family} and~\ref{tab:vqa-ft-by-organ}), NV-Reason-CT is best on 13 of the 16 families (tied
with Hulu-Med-7B on organ choice). Open counting remains near the prior: no model exceeds it by more than 3 points
(49.8\% against 46.9\%). M3D-LaMed and Med3DVLM stay below the prior on the multiple choices about where a lesion lies
(the region with a lesion, the region of the lesion), and at chance on the yes/no questions about the lungs (49.8\% and
50.5\%), whereas Hulu-Med-7B and NV-Reason-CT rise over their zero-shot results on every organ and in every format.

\noindent\textbf{Without a language model.} nnFoundation-CNN learns the yes/no questions on the abdominal organs (57.6\% to
68.4\%) but not on the lungs (51.6\%; Tab.~\ref{tab:vqa-ft-by-organ}). Among the multiple choices, it clearly learns
only the side of a lesion (61.8\% on laterality, against 40.4\% for the prior), and stays below the prior on region
choice, absence choice, location and largest (Tab.~\ref{tab:vqa-ft-by-family}).

\begin{table*}[t]
    \centering

    \caption{\textbf{Per-question-type prior.} The per-question-type prior of Tab.~\ref{tab:vqa-ft-results}: for each family and organ, the training split's most frequent answer (multiple choice: the option most often right, taken whenever offered; open: singular / plural questions when they differ) and, in brackets, its accuracy (\%) on the test split's main questions. Organ choice is keyed on the family alone, its answer being the organ: the prior takes the kidneys whenever they are offered, else the liver, else the pancreas. \textit{Across}: a comparison between two organs. --: no question.}
    \fontsize{8}{9.6}\selectfont
    \setlength{\tabcolsep}{3pt}
    \resizebox{\ifdim\width>\linewidth\linewidth\else\width\fi}{!}{%
    \begin{tabular}{l|p{2.8cm}p{2.8cm}p{2.4cm}p{1.5cm}p{1.5cm}p{1.7cm}}
        \toprule
        \multicolumn{1}{c|}{\multirow{2}{*}[-\dimexpr(\aboverulesep+\cmidrulewidth+\belowrulesep)*1/2+1.3pt\relax]{\normalsize\textbf{Family}}} & \multicolumn{6}{c}{\textbf{Organ}} \\
        \cmidrule(lr){2-7}
         & Lung & Liver & Kidney & Pancreas & Colon & Across \\
        \midrule
        \rowcolor{gray!12} \multicolumn{7}{l}{\textbf{Yes / no (Closed)}} \\
        Presence & {\raggedright no\,{\scriptsize(50.0)}\endgraf} & {\raggedright no\,{\scriptsize(50.0)}\endgraf} & {\raggedright no\,{\scriptsize(50.0)}\endgraf} & {\raggedright no\,{\scriptsize(50.0)}\endgraf} & {\raggedright no\,{\scriptsize(50.0)}\endgraf} & -- \\
        Size category & {\raggedright no\,{\scriptsize(50.0)}\endgraf} & {\raggedright no\,{\scriptsize(50.0)}\endgraf} & {\raggedright no\,{\scriptsize(50.0)}\endgraf} & {\raggedright no\,{\scriptsize(50.0)}\endgraf} & -- & -- \\
        Relative position & {\raggedright no\,{\scriptsize(50.0)}\endgraf} & {\raggedright no\,{\scriptsize(50.0)}\endgraf} & -- & -- & -- & -- \\
        Size compare & {\raggedright no\,{\scriptsize(50.0)}\endgraf} & {\raggedright no\,{\scriptsize(50.0)}\endgraf} & {\raggedright yes\,{\scriptsize(66.7)}\endgraf} & -- & -- & {\raggedright yes\,{\scriptsize(46.4)}\endgraf} \\
        \rowcolor{gray!12} \multicolumn{7}{l}{\textbf{Multiple choice (MCQ)}} \\
        Organ choice & -- & {\raggedright kidneys\,{\scriptsize(36.2)}\endgraf} & {\raggedright kidneys\,{\scriptsize(100.0)}\endgraf} & {\raggedright kidneys\,{\scriptsize(2.6)}\endgraf} & {\raggedright kidneys\,{\scriptsize(0.0)}\endgraf} & -- \\
        Count & {\raggedright 1\,{\scriptsize(41.7)}\endgraf} & {\raggedright 1\,{\scriptsize(46.5)}\endgraf} & {\raggedright 1\,{\scriptsize(52.1)}\endgraf} & {\raggedright 2\,{\scriptsize(42.3)}\endgraf} & {\raggedright 1\,{\scriptsize(100.0)}\endgraf} & -- \\
        Region choice & {\raggedright right upper lobe\,{\scriptsize(32.8)}\endgraf} & {\raggedright liver segment VIII\,{\scriptsize(43.4)}\endgraf} & -- & -- & -- & -- \\
        Laterality & {\raggedright both lungs\,{\scriptsize(56.8)}\endgraf} & -- & {\raggedright the left kidney\,{\scriptsize(34.3)}\endgraf} & -- & -- & -- \\
        Absence choice & {\raggedright right middle lobe\,{\scriptsize(50.0)}\endgraf} & {\raggedright liver segment I\,{\scriptsize(53.1)}\endgraf} & -- & -- & -- & -- \\
        Size compare & {\raggedright the lesion in the right upper lobe\,{\scriptsize(45.5)}\endgraf} & {\raggedright the lesion in the liver segment V\,{\scriptsize(41.7)}\endgraf} & {\raggedright the lesion in the right kidney\,{\scriptsize(25.0)}\endgraf} & -- & -- & {\raggedright the pancreatic lesion\,{\scriptsize(75.0)}\endgraf} \\
        Location & {\raggedright left lower lobe\,{\scriptsize(18.2)}\endgraf} & {\raggedright liver segment VIII\,{\scriptsize(57.1)}\endgraf} & -- & -- & -- & -- \\
        Largest & {\raggedright right upper lobe\,{\scriptsize(16.7)}\endgraf} & {\raggedright liver segment II\,{\scriptsize(33.3)}\endgraf} & -- & -- & -- & -- \\
        \rowcolor{gray!12} \multicolumn{7}{l}{\textbf{Open}} \\
        Count & {\raggedright 1\,{\scriptsize(45.8)}\endgraf} & {\raggedright 1\,{\scriptsize(48.6)}\endgraf} & {\raggedright 1\,{\scriptsize(38.2)}\endgraf} & {\raggedright 1\,{\scriptsize(70.0)}\endgraf} & {\raggedright 1\,{\scriptsize(66.7)}\endgraf} & -- \\
        Laterality & {\raggedright right / both\,{\scriptsize(70.3)}\endgraf} & -- & {\raggedright left / both\,{\scriptsize(51.0)}\endgraf} & -- & -- & -- \\
        Largest & {\raggedright left upper lobe\,{\scriptsize(16.7)}\endgraf} & {\raggedright liver segment VIII\,{\scriptsize(0.0)}\endgraf} & {\raggedright left kidney\,{\scriptsize(65.8)}\endgraf} & -- & -- & -- \\
        Location & {\raggedright right lower lobe\,{\scriptsize(23.1)}\endgraf} & {\raggedright liver segment VII\,{\scriptsize(31.6)}\endgraf} & -- & -- & -- & -- \\
        \bottomrule
    \end{tabular}
    }
    \label{tab:vqa-prior}
\end{table*}
\noindent\textbf{Per-question-type prior.} Tab.~\ref{tab:vqa-prior} details the per-question-type prior of
Tab.~\ref{tab:vqa-ft-results}: for each family and organ, the answer most often right on the training split, and its
accuracy on the test split. The organ is part of the question type whenever the question names it, that is for every
family but organ choice, whose answer is the organ. The answer statistics alone can go far: answering \textit{right}
to every open question on the side of a lung nodule, and \textit{both} when the question asks about several, gives
70.3\%.

\end{document}